\documentclass[10pt]{article}
\usepackage[preprint]{tmlr}

\usepackage{amsmath,amsfonts,bm}

\def\eqref#1{equation~\ref{#1}}

\def\1{\bm{1}}

\DeclareMathAlphabet{\mathsfit}{\encodingdefault}{\sfdefault}{m}{sl}
\SetMathAlphabet{\mathsfit}{bold}{\encodingdefault}{\sfdefault}{bx}{n}

\usepackage{hyperref}
\usepackage{url}
\usepackage{booktabs}
\usepackage{graphicx}
\usepackage{rotating}
\usepackage{placeins}
\usepackage{tabularx}
\usepackage{enumitem}
\usepackage{microtype}
\ifdefined\pdfnoligatures
  \DisableLigatures[-]{encoding = T1, family = tt*}
\fi
\usepackage{tikz}
\usetikzlibrary{arrows.meta,positioning}
\usepackage{etoolbox}
\AtBeginEnvironment{table}{%
  \setlength{\abovecaptionskip}{0pt}%
  \setlength{\belowcaptionskip}{7pt}%
}
\makeatletter
\patchcmd{\NAT@citex}
  {\@citea\NAT@hyper@{\NAT@nmfmt{\NAT@nm}\NAT@date}}
  {\@citea\NAT@nmfmt{\NAT@nm}\NAT@hyper@{\NAT@date}}{}{}
\patchcmd{\NAT@citex}
  {\@citea\NAT@hyper@{%
     \NAT@nmfmt{\NAT@nm}%
     \hyper@natlinkbreak{\NAT@aysep\NAT@spacechar}{\@citeb\@extra@b@citeb}%
     \NAT@date}}
  {\@citea\NAT@nmfmt{\NAT@nm}\NAT@aysep\NAT@spacechar\NAT@hyper@{\NAT@date}}{}{}
\patchcmd{\NAT@citex}
  {\@citea\NAT@hyper@{%
     \NAT@nmfmt{\NAT@nm}%
     \hyper@natlinkbreak{\NAT@spacechar\NAT@@open\if*#1*\else#1\NAT@spacechar\fi}%
       {\@citeb\@extra@b@citeb}%
     \NAT@date}}
  {\@citea\NAT@nmfmt{\NAT@nm}\NAT@spacechar\NAT@@open\if*#1*\else#1\NAT@spacechar\fi\NAT@hyper@{\NAT@date}}{}{}
\makeatother
\definecolor{unirlblue}{HTML}{2D5B9A}
\definecolor{unirlcyan}{HTML}{DCEEF7}
\definecolor{unirlgreen}{HTML}{DCEEDC}
\definecolor{unirlorange}{HTML}{FBE6C5}
\newcolumntype{Y}{>{\raggedright\arraybackslash}X}
\newcolumntype{L}[1]{>{\raggedright\arraybackslash}p{#1}}
\newcommand{\HiThreeRewardFirst}{0.762}
\newcommand{\HiThreeRewardFinal}{0.870}

\newcommand{\HThreeRewardFirst}{0.194}
\newcommand{\HThreeRewardFinal}{0.375}

\newcommand{\EARUniRLRewardMean}{2.271}

\newcommand{\EARUniRLPublicationMean}{3.084}

\newcommand{\EARUniRLTrainingTokensPerSecond}{35119}

\newcommand{\EARVeRLTrainingTokensPerSecond}{34735}
\newcommand{\EAREndToEndPercent}{2.6}
\newcommand{\EARResponsePercent}{11.0}
\newcommand{\EAREndToEndThroughputPercent}{8.2}
\newcommand{\EARGenerationThroughputPercent}{17.6}
\newcommand{\EARTrainingThroughputPercent}{1.1}
\newcommand{\EARGenerationSecondsDifference}{-4.56}
\newcommand{\EARGenerationSecondsPercent}{-5.7}
\newcommand{\EARTrainingSecondsDifference}{5.45}
\newcommand{\EARTrainingSecondsPercent}{9.8}

\newcommand{\EFourChecks}{24}
\newcommand{\ESixQualityEarly}{0.798}
\newcommand{\ESixQualityLate}{0.773}

\newcommand{\RFMainGenerate}{49.2}
\newcommand{\RFFixGenerate}{36.8}
\newcommand{\RFCanvasGenerate}{36.5}
\newcommand{\RFPackGenerate}{28.4}
\newcommand{\RFFixSaving}{25\%}
\newcommand{\RFPackSaving}{22\%}
\newcommand{\RFTotalSaving}{42\%}
\newcommand{\RFMainReward}{2.80}
\newcommand{\RFFixReward}{4.62}
\newcommand{\RFPostFixRewardMin}{4.45}
\newcommand{\RFPostFixRewardMax}{4.77}

\newcommand{\RFWorkerKv}{5,938}
\newcommand{\RFTrainerKv}{2,263}
\newcommand{\RFRatioBuggy}{5.0}
\newcommand{\RFRatioHealthy}{3.4}
\newcommand{\RFRatioHealthyEdit}{5.4}
\newcommand{\RFTailMin}{1.16}
\newcommand{\RFTailMax}{1.84}
\newcommand{\RFSmallBase}{99.3}
\newcommand{\RFSmallOverlap}{93.7}
\newcommand{\RFSmallSteal}{77.4}
\newcommand{\RFSmallBoth}{71.5}
\newcommand{\RFSmallBothSaving}{28\%}
\newcommand{\RFLargeBase}{128.4}
\newcommand{\RFLargeSteal}{131.1}
\newcommand{\RFLargeFirstBase}{118.3}
\newcommand{\RFLargeFirstSteal}{131.5}
\newcommand{\RFLargeStealNoOverlap}{132.2}
\newcommand{\RFLargeFirstStealNoOverlap}{133.3}
\newcommand{\RFSmallFirstStepSteal}{2.7}
\newcommand{\RFTrainSlowSteadyMin}{1}
\newcommand{\RFTrainSlowSteadyMax}{5}
\newcommand{\RFTrainSlowFirstMin}{3}
\newcommand{\RFTrainSlowFirstMax}{12}
\newcommand{\RFTrainSlowOwnerMin}{2}
\newcommand{\RFTrainSlowOwnerMax}{3}
\newcommand{\RFLargeTail}{90.8}
\newcommand{\RFLargeTailSteal}{68.4}
\newcommand{\RFTtoiBase}{150.2}
\newcommand{\RFTtoiBalanced}{108.6}
\newcommand{\RFTtoiIdle}{29\%}
\newcommand{\RFNaiveBalanced}{133.9}
\newcommand{\RFNaiveSteal}{115.9}
\newcommand{\RFNaiveGap}{25}
\newcommand{\RFStealRecovered}{18}
\newcommand{\RFStealPixelsEditMax}{2}
\newcommand{\RFPackedGroupEight}{13.96}
\newcommand{\RFUnpackedGroupEight}{18.04}

\newcommand{\EOneMathBase}{0.6695}

\newcommand{\EOneMathGRPODeficitMin}{0.0380}
\newcommand{\EOneMathGRPODeficitMax}{0.3665}
\newcommand{\EOneMathGRPODeficitMean}{0.1607}

\newcommand{\EOneMathDRPOGainMin}{14.2}
\newcommand{\EOneMathDRPOGainMax}{20.2}
\newcommand{\EOneMathDRPOChangeLow}{+0.11}
\newcommand{\EOneMathDRPOChangeHigh}{+0.21}
\newcommand{\EOneArmRankP}{0.05}
\newcommand{\EOneLimitBase}{3.0\%}
\newcommand{\EOneLimitCorrectGRPOMax}{6.4\%}
\newcommand{\EOneLimitGRPOTwentyTwoEarly}{9.4\%}
\newcommand{\EOneLimitGRPOThirtyThreeEarly}{4.6\%}
\newcommand{\EOneRestGRPOTwentyTwoEarly}{0.893}
\newcommand{\EOneRestGRPOTwentyTwoEnd}{0.407}
\newcommand{\EOneRestGRPOThirtyThreeEarly}{0.825}
\newcommand{\EOneRestGRPOThirtyThreeEnd}{0.773}
\newcommand{\EOneLimitShareOfFallTwentyTwo}{34\%}
\newcommand{\EOneLimitShareOfFallThirtyThree}{74\%}
\newcommand{\EOneLimitDRPOTwentyTwo}{74.9\%}

\newcommand{\EOneStrictArmRankP}{0.35}
\newcommand{\EOneCapDRPOTwentyTwo}{87.7\%}

\newcommand{\EOneMathDRPOEndEleven}{0.8488}
\newcommand{\EOneLimitGRPOEleven}{10.6\%}
\newcommand{\EOneStrictGRPOEleven}{0.5878}
\newcommand{\EOneStrictDRPOEleven}{0.8485}
\newcommand{\EOneRewardEarlyEleven}{0.375}
\newcommand{\EOneRewardLateEleven}{0.183}
\newcommand{\EOneMathGRPOEndTwentyTwo}{0.3030}
\newcommand{\EOneMathDRPOEndTwentyTwo}{0.8120}
\newcommand{\EOneLimitGRPOTwentyTwo}{30.3\%}
\newcommand{\EOneStrictGRPOTwentyTwo}{0.2835}
\newcommand{\EOneStrictDRPOTwentyTwo}{0.2480}
\newcommand{\EOneRewardEarlyTwentyTwo}{0.420}
\newcommand{\EOneRewardLateTwentyTwo}{0.079}
\newcommand{\EOneMathGRPOEndThirtyThree}{0.6315}

\newcommand{\EOneLimitGRPOThirtyThree}{20.0\%}
\newcommand{\EOneStrictGRPOThirtyThree}{0.6190}
\newcommand{\EOneStrictDRPOThirtyThree}{0.8235}
\newcommand{\EOneRewardEarlyThirtyThree}{0.405}
\newcommand{\EOneRewardLateThirtyThree}{0.216}
\newcommand{\EOneParityChecks}{5{,}600}
\newcommand{\EOneParityMedianMin}{0.0032}
\newcommand{\EOneParityMedianMax}{0.0079}
\newcommand{\EOneParityMeanLargest}{0.044}
\newcommand{\EOneParityTokenLargest}{27.1}

\newcommand{\EOneValidGRPOEndMin}{0.001}
\newcommand{\EOneValidGRPOEndMax}{0.022}
\newcommand{\EOneValidDRPOEndMin}{0.144}
\newcommand{\EOneValidDRPOEndMax}{0.159}
\newcommand{\EOneValidDRPOPeakMin}{0.222}
\newcommand{\EOneValidDRPOPeakMax}{0.248}

\newcommand{\EOneLimitAimeDRPOTwentyTwoFirst}{479}
\newcommand{\EOneLimitAimeDRPOTwentyTwoSecond}{476}
\newcommand{\EOneTrainPrompts}{17{,}917}
\newcommand{\EOneOverlapMath}{9}
\newcommand{\EOneOverlapMathVerbatim}{8}
\newcommand{\EOneOverlapMathNear}{1}
\newcommand{\EOneOverlapTemplate}{20}
\newcommand{\EOneOverlapShiftMax}{0.0057}

\newcommand{\EOneLenGRPOEarlyMin}{1{,}614}
\newcommand{\EOneLenGRPOEarlyMax}{2{,}276}
\newcommand{\EOneLenGRPOLateMin}{4{,}074}
\newcommand{\EOneLenGRPOLateMax}{4{,}483}
\newcommand{\EOneCapGRPOEarlyMin}{3.6\%}
\newcommand{\EOneCapGRPOEarlyMax}{9.1\%}
\newcommand{\EOneCapGRPOLateMin}{15.0\%}
\newcommand{\EOneCapGRPOLateMax}{30.5\%}
\newcommand{\EOneZeroGRPOEarlyMin}{46\%}
\newcommand{\EOneZeroGRPOEarlyMax}{48\%}
\newcommand{\EOneZeroGRPOLateMin}{62\%}
\newcommand{\EOneZeroGRPOLateMax}{80\%}
\newcommand{\EOneClipLargest}{2.4\%}
\newcommand{\EOneRatioLargest}{62.9}
\newcommand{\EOneRatioMedianLargest}{2.9}
\newcommand{\EOneKLLargest}{0.032}
\newcommand{\EOneKLMedianLargest}{0.0014}
\newcommand{\ETwoHPSGain}{8.6102}

\newcommand{\ETwoDiversityChange}{$-$24.78\%}

\newcommand{\ETwoDiversityEarly}{$-$14.23\%}

\newcommand{\ETwoDiversityEarlyShare}{57\%}

\newcommand{\ETwoRLPIPSEndAbs}{0.5616}

\newcommand{\ETwoRDiversityChange}{$-$29.69\%}
\newcommand{\EFourVTwoMean}{$-$1.01}
\newcommand{\EFourVTwoLow}{$-$5.65}
\newcommand{\EFourVTwoHigh}{+3.64}
\newcommand{\EFourVTwoHalfWidth}{4.65}

\newcommand{\EFourVTwoGainMin}{3.1}
\newcommand{\EFourVTwoGainMax}{6.2}
\newcommand{\EFourVTwoIntervals}{24}

\newcommand{\EZeroDiffusionBeforeLargest}{$1.0\times10^{-5}$}
\newcommand{\EZeroDiffusionAfterLargest}{$1.1\times10^{-5}$}
\newcommand{\EZeroARBeforeMean}{0.0152}
\newcommand{\EZeroSplitOverlap}{32}

\renewcommand{\EOneMathBase}{0.6695}

\renewcommand{\EOneMathGRPODeficitMin}{0.0380}
\renewcommand{\EOneMathGRPODeficitMax}{0.3665}
\renewcommand{\EOneMathGRPODeficitMean}{0.2387}

\renewcommand{\EOneMathDRPOGainMin}{14.2}
\renewcommand{\EOneMathDRPOGainMax}{20.2}
\renewcommand{\EOneMathDRPOChangeLow}{+0.11}
\renewcommand{\EOneMathDRPOChangeHigh}{+0.21}
\renewcommand{\EOneArmRankP}{0.05}
\renewcommand{\EOneLimitBase}{3.0\%}
\renewcommand{\EOneLimitCorrectGRPOMax}{9.4\%}
\renewcommand{\EOneLimitGRPOTwentyTwoEarly}{9.4\%}
\renewcommand{\EOneLimitGRPOThirtyThreeEarly}{4.6\%}
\renewcommand{\EOneRestGRPOTwentyTwoEarly}{0.893}
\renewcommand{\EOneRestGRPOTwentyTwoEnd}{0.407}
\renewcommand{\EOneRestGRPOThirtyThreeEarly}{0.825}
\renewcommand{\EOneRestGRPOThirtyThreeEnd}{0.773}
\renewcommand{\EOneLimitShareOfFallTwentyTwo}{34\%}
\renewcommand{\EOneLimitShareOfFallThirtyThree}{74\%}
\renewcommand{\EOneLimitDRPOTwentyTwo}{74.9\%}

\renewcommand{\EOneStrictArmRankP}{0.35}
\renewcommand{\EOneCapDRPOTwentyTwo}{87.7\%}

\renewcommand{\EOneMathDRPOEndEleven}{0.8488}
\renewcommand{\EOneLimitGRPOEleven}{37.9\%}
\renewcommand{\EOneStrictGRPOEleven}{0.3225}
\renewcommand{\EOneStrictDRPOEleven}{0.8485}
\renewcommand{\EOneRewardEarlyEleven}{0.423}
\renewcommand{\EOneRewardLateEleven}{0.082}
\renewcommand{\EOneMathGRPOEndTwentyTwo}{0.3030}
\renewcommand{\EOneMathDRPOEndTwentyTwo}{0.8120}
\renewcommand{\EOneLimitGRPOTwentyTwo}{30.3\%}
\renewcommand{\EOneStrictGRPOTwentyTwo}{0.2835}
\renewcommand{\EOneStrictDRPOTwentyTwo}{0.2480}
\renewcommand{\EOneRewardEarlyTwentyTwo}{0.420}
\renewcommand{\EOneRewardLateTwentyTwo}{0.079}
\renewcommand{\EOneMathGRPOEndThirtyThree}{0.6315}

\renewcommand{\EOneLimitGRPOThirtyThree}{20.0\%}
\renewcommand{\EOneStrictGRPOThirtyThree}{0.6190}
\renewcommand{\EOneStrictDRPOThirtyThree}{0.8235}
\renewcommand{\EOneRewardEarlyThirtyThree}{0.405}
\renewcommand{\EOneRewardLateThirtyThree}{0.216}
\renewcommand{\EOneParityChecks}{4{,}800}
\renewcommand{\EOneParityMedianMin}{0.0036}
\renewcommand{\EOneParityMedianMax}{0.0079}
\renewcommand{\EOneParityMeanLargest}{0.044}
\renewcommand{\EOneParityTokenLargest}{27.1}

\renewcommand{\EOneValidGRPOEndMin}{0.000}
\renewcommand{\EOneValidGRPOEndMax}{0.022}
\renewcommand{\EOneValidDRPOEndMin}{0.144}
\renewcommand{\EOneValidDRPOEndMax}{0.159}
\renewcommand{\EOneValidDRPOPeakMin}{0.222}
\renewcommand{\EOneValidDRPOPeakMax}{0.248}

\renewcommand{\EOneLimitAimeDRPOTwentyTwoFirst}{479}
\renewcommand{\EOneLimitAimeDRPOTwentyTwoSecond}{476}
\renewcommand{\EOneTrainPrompts}{17{,}917}
\renewcommand{\EOneOverlapMath}{9}
\renewcommand{\EOneOverlapMathVerbatim}{8}
\renewcommand{\EOneOverlapMathNear}{1}
\renewcommand{\EOneOverlapTemplate}{20}
\renewcommand{\EOneOverlapShiftMax}{0.0057}

\renewcommand{\EOneLenGRPOEarlyMin}{1{,}614}
\renewcommand{\EOneLenGRPOEarlyMax}{2{,}276}
\renewcommand{\EOneLenGRPOLateMin}{4{,}443}
\renewcommand{\EOneLenGRPOLateMax}{5{,}784}
\renewcommand{\EOneCapGRPOEarlyMin}{3.6\%}
\renewcommand{\EOneCapGRPOEarlyMax}{9.1\%}
\renewcommand{\EOneCapGRPOLateMin}{17.5\%}
\renewcommand{\EOneCapGRPOLateMax}{52.7\%}
\renewcommand{\EOneZeroGRPOEarlyMin}{45\%}
\renewcommand{\EOneZeroGRPOEarlyMax}{48\%}
\renewcommand{\EOneZeroGRPOLateMin}{62\%}
\renewcommand{\EOneZeroGRPOLateMax}{80\%}
\renewcommand{\EOneClipLargest}{3.5\%}
\renewcommand{\EOneRatioLargest}{19.3}
\renewcommand{\EOneRatioMedianLargest}{3.3}
\renewcommand{\EOneKLLargest}{0.032}
\renewcommand{\EOneKLMedianLargest}{0.0016}

\newcommand{\RefreshTThreeHardPenalty}{0.8305}
\newcommand{\RefreshTThreeSoftPenalty}{0.8395}
\newcommand{\RefreshETwoHPSEarlyShare}{85.9}
\newcommand{\RefreshEFourCaptures}{12}
\newcommand{\RefreshEFourDoubleDifference}{0.00000710}
\newcommand{\RefreshEFourPEWorkflowLOC}{683}
\newcommand{\RefreshEFourSharedCoreLOC}{3{,}812}
\newcommand{\RefreshEFourTotalLOC}{4{,}495}
\newcommand{\RefreshETwoRHPSGainSZero}{7.3779}

\newcommand{\RefreshNativeRatio}{2.495}
\newcommand{\RefreshTopologyRatio}{1.663}

\newcommand{\RefreshARFixedTwoKEndPct}{9.1}
\newcommand{\RefreshARFixedFourKEndPct}{16.0}
\newcommand{\RefreshARFixedEightKEndPct}{25.1}
\newcommand{\RefreshARFixedGenMinPct}{62.4}
\newcommand{\RefreshARFixedGenMaxPct}{64.5}
\newcommand{\RefreshARFixedTrainMinDropPct}{1.3}
\newcommand{\RefreshARFixedTrainMaxDropPct}{6.1}
\newcommand{\RefreshARNatEndPct}{15.4}
\newcommand{\RefreshARNatEndAltPct}{11.1}
\newcommand{\RefreshARNatGenPct}{45.4}
\newcommand{\RefreshARNatTrainDropPct}{11.9}

\newcommand{\RefreshARRepMaxDiffPct}{4.48}

\newcommand{\EFiveRVTwoRecordedRollouts}{12}
\newcommand{\EFiveRVTwoCells}{38}
\newcommand{\EFiveRVTwoTreeEExactColocTotalMs}{13.67}
\newcommand{\EFiveRVTwoRefFlatEExactColocTotalMs}{6.77}
\newcommand{\EFiveRVTwoDriverFlatEExactColocTotalMs}{293.34}

\newcommand{\EFiveRVTwoTreeEExactDisaggTotalMs}{34.38}

\newcommand{\EFiveRVTwoTreeEExactRpcKiB}{99.2}
\newcommand{\EFiveRVTwoRefFlatEExactRpcKiB}{166.0}
\newcommand{\EFiveRVTwoDriverFlatEExactRpcMiB}{1{,}526.2}
\newcommand{\EFiveRVTwoTreeEExactPctTwentyNine}{0.0468\%}

\newcommand{\EFiveRVTwoDriverFlatPThirtyTwoSixtyFourColocMs}{23{,}291.88}
\newcommand{\EFiveRVTwoTreePOneTwoEightSixtyFourColocMs}{31.01}
\newcommand{\EFiveRVTwoRefFlatPOneTwoEightSixtyFourColocMs}{52.43}
\newcommand{\EFiveRVTwoTreePOneTwoEightSixtyFourDisaggMs}{352.54}

\newcommand{\POnePrompts}{64}
\newcommand{\POneSequences}{512}
\newcommand{\POneActiveTokens}{390{,}864}
\newcommand{\POneStepTwelveTokens}{505{,}841}
\newcommand{\POneStepOneMean}{0.0106}
\newcommand{\POneStepOneMedian}{4.59\times10^{-5}}
\newcommand{\POneStepOnePNinetyNine}{0.1621}
\newcommand{\POneStepOneMax}{1.25}
\newcommand{\POneShiftMean}{0.7794}
\newcommand{\POneShiftMax}{16.55}
\newcommand{\POneFPTwoPackedMean}{3.53\times10^{-6}}
\newcommand{\POneFPTwoPackedMax}{0.0044}
\newcommand{\POneFPTwoBalanceMean}{2.65\times10^{-6}}
\newcommand{\POneFPTwoBalanceMax}{0.0015}
\newcommand{\POneSGLangSelfMax}{0.63}
\newcommand{\POneFSDPKeys}{399}
\newcommand{\POneSyncedKeys}{398}
\newcommand{\POneSyncBuckets}{182}
\newcommand{\POneNormParams}{145}
\newcommand{\POneStepTwelveSyncMax}{0.50}
\newcommand{\POneStepTwelveTrainerMax}{0.69}
\newcommand{\POneRollOneUZeroMax}{0.41}
\newcommand{\POneRollOneAllMicrosMax}{0.64}
\newcommand{\POneLFiveClipCount}{1{,}817}
\newcommand{\POneLFiveClipPct}{0.46\%}
\newcommand{\PTwoRunsTotal}{15}

\newcommand{\PTwoCheckpoints}{60}

\newcommand{\PTwoMathBase}{0.6895}
\newcommand{\PTwoMathBaseStrict}{0.6865}

\newcommand{\PTwoOverlapShiftMax}{0.0075}
\newcommand{\PTwoVeRLRollOneParityMeanMin}{0.0132}
\newcommand{\PTwoVeRLRollOneParityMeanMax}{0.0147}
\newcommand{\PTwoVeRLRollOneParityMaxMin}{0.98}
\newcommand{\PTwoVeRLRollOneParityMaxMax}{1.49}
\newcommand{\PTwoVeRLParityPeak}{61.7}
\newcommand{\PTwoUniRLParityPeak}{30.8}
\newcommand{\PTwoVeRLMeanTwoHundred}{0.7742}

\newcommand{\PTwoVeRLMeanEightHundred}{0.3568}
\newcommand{\PTwoVeRLStrictMeanEightHundred}{0.2842}

\newcommand{\PTwoVeRLEndEleven}{0.1030}

\newcommand{\PTwoVeRLEndThirtyThree}{0.5510}

\newcommand{\PTwoStdMeanTwoHundred}{0.8122}

\newcommand{\PTwoStdMeanEightHundred}{0.3298}
\newcommand{\PTwoStdStrictMeanEightHundred}{0.3065}

\newcommand{\PTwoStdEndEleven}{0.0835}

\newcommand{\PTwoStdEndTwentyTwo}{0.5500}

\newcommand{\PTwoStdEndThirtyThree}{0.3560}

\newcommand{\PTwoAOneMeanTwoHundred}{0.8113}
\newcommand{\PTwoAOneMeanFourHundred}{0.7452}

\newcommand{\PTwoAOneMeanEightHundred}{0.5235}

\newcommand{\PTwoATwoMeanFourHundred}{0.4953}

\newcommand{\PTwoATwoMeanEightHundred}{0.3692}

\newcommand{\PTwoAThreeMeanFourHundred}{0.5702}
\newcommand{\PTwoAThreeMeanSixHundred}{0.5897}
\newcommand{\PTwoAThreeMeanEightHundred}{0.5677}
\newcommand{\PTwoAThreeStrictMeanEightHundred}{0.5090}

\newcommand{\PTwoAThreeEndEleven}{0.4155}

\newcommand{\PTwoAThreeEndTwentyTwo}{0.5705}

\newcommand{\PTwoAThreeEndThirtyThree}{0.7170}

\newcommand{\PTwoPairVeRLMeanTwo}{+0.03}
\newcommand{\PTwoPairVeRLLow}{$-$0.38}
\newcommand{\PTwoPairVeRLHigh}{+0.44}

\newcommand{\PTwoPairAOneMeanTwo}{+0.19}
\newcommand{\PTwoPairAOneLow}{$-$0.49}
\newcommand{\PTwoPairAOneHigh}{+0.88}

\newcommand{\PTwoPairATwoMeanTwo}{+0.04}
\newcommand{\PTwoPairATwoLow}{$-$0.63}
\newcommand{\PTwoPairATwoHigh}{+0.71}

\newcommand{\PTwoPairAThreeMeanTwo}{+0.24}
\newcommand{\PTwoPairAThreeLow}{$-$0.23}
\newcommand{\PTwoPairAThreeHigh}{+0.71}
\newcommand{\PThreeTotalTrials}{5{,}290}
\newcommand{\PThreeArmCells}{114}
\newcommand{\PThreeOomArmCells}{5}

\newcommand{\PThreeRefFlatPOneTwoEightSixtyFourDisaggMs}{305.32}

\newcommand{\PThreeTreePEightOneColocCtrlMs}{7.36}
\newcommand{\PThreeTreePEightSixtyFourColocCtrlMs}{7.83}
\newcommand{\PThreeRefEFourStepSec}{29.2}
\newcommand{\PThreeDriverFlatPThirtyTwoSixtyFourRpcGiB}{128.00}
\newcommand{\PThreeTreePOneTwoEightSixtyFourCreditMs}{3.33}
\newcommand{\PThreeRefFlatPOneTwoEightSixtyFourCreditMs}{18.57}
\newcommand{\PThreeTreePOneTwoEightSixtyFourRpcKiB}{608.2}
\newcommand{\PThreeRefFlatPOneTwoEightSixtyFourRpcMiB}{2.2}

\newcommand{\VisBlindImproved}{15}
\newcommand{\VisBlindTotal}{16}
\newcommand{\VisClipBase}{24.30}
\newcommand{\VisClipGainMean}{+1.75}
\newcommand{\VisClipRThreeHigh}{26.16}
\newcommand{\VisClipRThreeLow}{25.95}
\newcommand{\VisClipRThreeMean}{26.05}
\newcommand{\VisLimBaseHPS}{3.44}
\newcommand{\VisLimBaseIR}{0.16}
\newcommand{\VisLimEndHPS}{10.18}
\newcommand{\VisLimEndIR}{$-$0.79}
\newcommand{\VisOversatBasePct}{2.41}
\newcommand{\VisOversatRThreePct}{0.35}
\newcommand{\VisSatBase}{0.326}
\newcommand{\VisSatDropPct}{22.0}
\newcommand{\VisSatRThreeMean}{0.255}
\newcommand{\VisStrictClipBase}{24.29}
\newcommand{\VisStrictClipRThreeMean}{26.04}
\newcommand{\VisStrictZeroCount}{1{,}627}
\newcommand{\VisTotalAuditedImages}{11{,}424}

\newcommand{\RSGenEstimate}{73}
\newcommand{\RSSmallBase}{102.2}
\newcommand{\RSSmallSerial}{86.6}
\newcommand{\RSSmallOverlap}{82.6}
\newcommand{\RSSmallSerialSaving}{15.2\%}
\newcommand{\RSSmallOverlapSaving}{19.1\%}
\newcommand{\RSSmallOverlapWindow}{54.4}
\newcommand{\RSLargeBase}{156.4}
\newcommand{\RSLargeSerial}{140.8}
\newcommand{\RSLargeOverlap}{139.8}
\newcommand{\RSLargeSerialSaving}{10.0\%}

\newcommand{\RSLargeSerialMin}{140.1}
\newcommand{\RSLargeSerialMax}{141.8}
\newcommand{\RSLargeOverlapMin}{139.1}
\newcommand{\RSLargeOverlapMax}{140.2}
\newcommand{\RSLargeWindow}{54.8}
\newcommand{\RSSmallWholeService}{3.00}

\newcommand{\RSSmallWholeWork}{24.0}
\newcommand{\RSSmallMicroWork}{37.5}
\newcommand{\RSSmallWholeWaitMax}{23.6}
\newcommand{\RSSmallSerialFirstWaitMax}{9.3}
\newcommand{\RSSmallSerialLaterWait}{1.4}
\newcommand{\RSSmallOverlapWork}{38.2}
\newcommand{\RSLargeWholeService}{9.83}
\newcommand{\RSLargeWholeWork}{78.7}
\newcommand{\RSLargeFirstArrival}{18.2}
\newcommand{\RSLargeSerialService}{3.82}
\newcommand{\RSLargeSerialWork}{122.2}
\newcommand{\RSLargeSerialWorkMin}{121.5}
\newcommand{\RSLargeSerialWorkMax}{123.3}

\newcommand{\RSLargeOverlapWorkMin}{120.6}
\newcommand{\RSLargeOverlapWorkMax}{121.5}
\newcommand{\RSLocalBase}{56.0}
\newcommand{\RSLocalSerial}{52.4}
\newcommand{\RSSmallShallowBase}{52.6}
\newcommand{\RSSmallShallowSplit}{56.8}
\newcommand{\RSSmallShallowSerial}{47.2}
\newcommand{\RSSmallShallowOverlap}{45.5}
\newcommand{\RSLargeShallowBase}{84.8}
\newcommand{\RSLargeShallowSplit}{98.6}
\newcommand{\RSLargeShallowSerial}{78.7}
\newcommand{\RSLargeShallowOverlap}{78.9}
\newcommand{\RSSmallPackedBase}{85.3}
\newcommand{\RSSmallPackedSerial}{69.8}
\newcommand{\RSSmallPackedOverlap}{65.7}
\newcommand{\RSSmallPackedSaving}{23.0\%}

\newcommand{\RSLargeWholePerPair}{0.31}
\newcommand{\RSLargeMicroPerPair}{0.48}
\newcommand{\RSSmallWholePerPair}{0.094}
\newcommand{\RSSmallMicroPerPair}{0.146}

\newcommand{\RSCChildOffloadSeconds}{5.1}
\newcommand{\RSCChildActiveGB}{47.0}
\newcommand{\RSCChildIdleGB}{1.0}
\newcommand{\RSCChildWakeSeconds}{0.3}
\newcommand{\RSCLocalOverlap}{52.3}
\newcommand{\RSCTracedRuns}{6}
\newcommand{\RSCRemoteBaseTrainNoCollect}{189.2}
\newcommand{\RSCRemoteSerialTrainNoCollect}{184.7}
\newcommand{\RSCRemoteOverlapTrainNoCollect}{184.8}
\newcommand{\RSCRemoteBaseTrainCollect}{178.3}
\newcommand{\RSCRemoteSerialTrainCollect}{177.6}
\newcommand{\RSCRemoteOverlapTrainCollect}{177.8}

\newcommand{\RSCRemoteBaseFullCollect}{282.1}
\newcommand{\RSCRemoteSerialFullCollect}{266.3}
\newcommand{\RSCRemoteOverlapFullCollect}{262.0}

\newcommand{\RSCRemoteSameFlushSerialPct}{5.6}
\newcommand{\RSCRemoteSameFlushOverlapPct}{7.1}

\newcommand{\RSCRemoteReleaseBaseFullCollect}{265.3}

\newcommand{\RSCRemoteReleaseOverlapFullCollect}{246.4}
\newcommand{\RSCRemoteReleaseSameFlushOverlapPct}{7.1}
\newcommand{\RSCRemoteWallBaseCollect}{286.3}
\newcommand{\RSCRemoteWallOverlapCollect}{266.0}
\newcommand{\RSCRemoteReleaseWallBaseCollect}{269.3}
\newcommand{\RSCRemoteReleaseWallOverlapCollect}{250.7}
\newcommand{\RSCRemoteBaseGCSavingSec}{10.9}
\newcommand{\RSCRemoteOverlapGCSavingSec}{7.7}

\newcommand{\RSCRemoteScheduleSavingCollectSec}{20.1}
\newcommand{\RSCRemoteMicroSavingCollectSec}{15.8}
\newcommand{\RSCRemoteParallelSavingCollectSec}{4.3}

\newcommand{\RSCLocalSameFlushOverlapPct}{3.2}
\newcommand{\RSCLocalBaseGCPct}{7.1}
\newcommand{\RSCLocalReleaseBaseGCPct}{0.5}
\newcommand{\RSCLocalReleaseSameFlushOverlapPct}{3.5}

\newcommand{\RSCSmallWholeExposed}{28.8}
\newcommand{\RSCSmallWholeOverhead}{4.8}
\newcommand{\RSCSmallSerialGenSum}{72.7}

\newcommand{\RSCLargeBaseGenSum}{73.8}
\newcommand{\RSCSmallSerialGenEnd}{84.8}
\newcommand{\RSCLargeSerialGenEnd}{128.1}
\newcommand{\RSCSmallTimelineSleepGap}{1.1}
\newcommand{\RSCLargeTimelineSleepGap}{0.9}
\newcommand{\RFCCanvasPeakGiB}{40.7}
\newcommand{\RFCPackedPeakGiB}{42.9}
\newcommand{\RFCPackingExtraGiB}{2.2}

\makeatletter
\providecommand{\openreview}{\url{https://openreview.net/forum?id=to-be-assigned}}
\title{UniRL: A Unified Framework for Generative Reinforcement Learning}
\if@accepted
  \hypersetup{
    pdftitle={UniRL: A Unified Framework for Generative Reinforcement Learning},
    pdfauthor={Haonan Wang, Linyu Wu, Jianghai Chen, Lewei Jin, Zhuoxin Zhou, Bowen Ping, Keming Wu, Yiheng Du, Zuhao Ding, Shengzhi Chen, Guangxin He, Rizhen Hu, Zhanchao Zhou, Xiangxin Zhou, Ruilin Gao, Xuefei Ning, Yongguang Lin, Jianwei Wen, Haitao Wu, Jiarui Yao, Tianyu Pang}
  }
\else
  \hypersetup{
    pdftitle={UniRL: A Unified Framework for Generative Reinforcement Learning},
    pdfauthor={Anonymous authors}
  }
\fi
\if@preprint
  \author{\name UniRL Team \\
          {\addr Tencent Hunyuan} \\
          {\addr Correspondence: Jianghai Chen (\texttt{cjh18671720497@outlook.com}), Linyu Wu (\texttt{celve03@gmail.com}),} \\
          {\addr \phantom{Correspondence: }Tianyu Pang (\texttt{tianyupang3@gmail.com})} \\
          {\addr Code: \url{https://github.com/Tencent-Hunyuan/UniRL}} \\
          {\addr Full contributor list is provided at the end of the paper.}}
\else
  \author{\raggedright\name Haonan Wang$^{1,*}$, Linyu Wu$^{1,*,\ddagger}$, Jianghai Chen$^{1,*,\ddagger}$, Lewei Jin$^{1,*}$, Zhuoxin Zhou$^{1}$, Bowen Ping$^{1}$, Keming Wu$^{1}$, Yiheng Du$^{1}$, Zuhao Ding$^{1}$, Shengzhi Chen$^{1}$, Guangxin He$^{1}$, Rizhen Hu$^{1}$, Zhanchao Zhou$^{1}$, Xiangxin Zhou$^{1}$, Ruilin Gao$^{2}$, Xuefei Ning$^{3}$, Yongguang Lin$^{1}$, Jianwei Wen$^{4}$, Haitao Wu$^{1}$, Jiarui Yao$^{1}$, Tianyu Pang$^{1,\dagger,\ddagger}$ \\
          {\addr $^{1}$Tencent Hunyuan \quad $^{2}$Carnegie Mellon University \quad $^{3}$Tsinghua University} \\
          {\addr $^{4}$Institute of Computing Technology, Chinese Academy of Sciences \quad $^{*}$Equal contribution \quad $^{\dagger}$Project lead} \\
          {\addr $^{\ddagger}$Corresponding authors: Jianghai Chen (\texttt{cjh18671720497@outlook.com}), Linyu Wu (\texttt{celve03@gmail.com}),} \\
          {\addr \phantom{$^{\ddagger}$Corresponding authors: }Tianyu Pang (\texttt{tianyupang3@gmail.com})} \\
          {\addr Code: \url{https://github.com/Tencent-Hunyuan/UniRL}}}
\fi
\makeatother

\begin{document}
\maketitle
\begin{abstract}
Autoregressive and diffusion models share a reinforcement learning loop of generation, reward evaluation, and policy updates, yet their learning objectives require different intermediate states and computations. We present UniRL, a unified programming model and distributed runtime for single-stage and composed multimodal workflows. UniRL records each stage's outputs, conditioning inputs, rewards, and replay state in a shared trajectory tree. Parent--child links route rewards across stages and define groups for credit assignment. Explicit stage contracts separate model adapters from RL algorithms and training stacks. A single controller partitions complete trees across workers, keeping large tensors on the workers and preserving credit groups. It coordinates GPU placement, pipelined scoring, and weight synchronization across colocated or disaggregated roles. In our experiments, divergence-regularized RL improves math reasoning, while text-to-image RL improves held-out preference and compositional alignment at the cost of lower within-prompt diversity. High-resolution image and joint audio--video models share one FlowGRPO implementation and training stack. In a pipeline with a frozen prompt rewriter, grouping images by either the original prompt or its rewrite improves preference scores against the original prompt. Both strategies reproduce the advantages of an explicit ID join directly from the tree. Reference-based transport avoids coordinator payload serialization and colocated memory duplication with millisecond-scale overhead. Microbatched scoring accelerates image-editing rollouts when remote vision--language judges have spare capacity. On native colocated diffusion benchmarks, UniRL achieves $2.50\times$ the throughput of VeRL-Omni.

\end{abstract}

\section{Introduction}
\label{sec:introduction}

Reinforcement learning provides a way to train generative models against feedback on their outputs. In language models, this feedback can be mathematical correctness~\citep{shao2024deepseekmath}; in diffusion and flow models, it can be visual preferences or prompt--image alignment~\citep{black2023ddpo,liu2025flowgrpo}. Despite differences in model architecture, these workloads follow the same execution loop: rollout, reward evaluation, credit assignment, and policy update. Sharing infrastructure across them requires preserving their distinct state and computation requirements.

An autoregressive (AR) objective may consume token histories and log probabilities, whereas a diffusion objective may require latent states, denoising transitions or a forward-noising process. The learning rule determines which information must be retained from generation and which computations the model must provide. Shared training infrastructure must accommodate these requirements when it batches samples, computes the loss, and applies updates.

HybridFlow/veRL~\citep{sheng2024hybridflow} has advanced scalable LLM post-training through flexible device mapping and distributed orchestration. More recent systems address broader workloads: Relax~\citep{zhang2026relax} focuses on asynchronous service-decoupled RL for omni-modal and agentic LLMs, while VeRL-Omni~\citep{verlomni2026} targets RL post-training for diffusion and omni-modality generative models. These developments motivate a programming-model question: how can model computation, learning rules, and execution components be reused across autoregressive and diffusion workloads while preserving their distinct learning requirements and supporting composition?

We present \textbf{UniRL}, a unified programming model and distributed runtime for reinforcement learning across autoregressive, diffusion, and composed multimodal workloads. UniRL separates model computation, learning rules, and execution through stage contracts that specify the data, operations, and execution layout each component requires. A model adapter can support several objectives, and models that provide the same replay operations and state can share an algorithm. For example, the HunyuanImage-3.0 image and MiniMax-H3 audio--video recipes use different model adapters but share a FlowGRPO implementation and training stack (Section~\ref{sec:fold}).

At the core of UniRL is a unified trajectory programming model that represents a trajectory batch as a forest of prompt-rooted trees organized into typed stage layers. Within each layer, a stage records its decoded outputs, conditioning inputs, rewards, and a modality-specific \emph{replay state}---such as token histories and log probabilities for AR models or sampled latent transitions and noise schedules for diffusion models. Rollout populates the outputs and replay state, scoring attaches feedback, and training replays the recorded state to compute policy updates. Across layers, parent--child lineage naturally supports multi-stage composition: for example, a text-rewriting stage can branch into an image-generation stage, using the tree hierarchy to route conditioning inputs, propagate leaf rewards to upstream stages, and group sibling rollouts (e.g., by root prompt or by intermediate rewrite) for advantage estimation (Section~\ref{sec:trajectory}).

Over this representation, a single-controller runtime coordinates rollout, scoring, and training roles across colocated or disaggregated GPU allocations (Section~\ref{sec:execution}). The driver partitions and merges complete trajectory trees using lightweight tensor references while heavy payloads remain on workers, and manages memory offloading and weight publication across synchronous and asynchronous schedules.

This paper makes three contributions:
\begin{enumerate}[leftmargin=*,topsep=3pt,itemsep=3pt]
\item \textbf{A unified trajectory programming model} for AR and diffusion RL (Section~\ref{sec:trajectory}). Stage-specific replay records preserve the data each objective needs, while shared lineage connects generation, scoring, and credit assignment across stages.
\item \textbf{A distributed runtime} for trajectory-centric RL (Section~\ref{sec:execution}). The runtime partitions complete trajectory trees, moves tensor payloads directly between workers, and coordinates memory residency and weight synchronization across execution roles.
\item \textbf{A cross-modal evaluation} (Section~\ref{sec:evaluation}). We study how learning recipes affect single-stage post-training, how the choice of credit group affects composed generation, and how placement and tensor transport affect execution efficiency.
\end{enumerate}

On Qwen3-4B-Base, divergence-regularized RL improves held-out math accuracy. On SD3.5-Medium, preference optimization improves held-out text-to-image scores ($+8.61$ HPSv3, $+53.5\%$ relative Soft-TIFA, $+1.75$ CLIPScore) while reducing within-prompt diversity. When a frozen rewriter supplies prompts to the image model, grouping images by original prompt or by rewrite raises mean original-prompt HPSv3 from $2.98$ to $7.66$ and $8.66$, respectively. Reference transport keeps tensor payloads off the coordinator with sub-percent step overhead on this workload, and microbatched scoring accelerates image editing with remote judges. In native-stack comparisons, UniRL achieves $2.50\times$ the diffusion throughput of VeRL-Omni and, with SGLang, \EAREndToEndThroughputPercent{}\% higher autoregressive output-token throughput than veRL with asynchronous vLLM.

\section{Related Work}
\label{sec:related}

\paragraph{Modular and distributed RL frameworks.}
RL post-training frameworks coordinate generation, reward evaluation and policy updates through reusable distributed components. HybridFlow/veRL~\citep{sheng2024hybridflow} separates model computation from inter-model data transfer through hierarchical APIs; OpenRLHF and ROLL~\citep{hu2024openrlhf,wang2025roll} organize these roles through worker and scheduling abstractions. NeMo RL~\citep{nemorl2025} provides distinct policy, generation and environment interfaces with configurable loss functions. Colocated and disaggregated execution arrange these roles differently, while asynchronous systems including AReaL, slime and Relax~\citep{fu2025areal,slime2025,zhang2026relax} overlap rollout with learning. Such scheduling choices affect learning: AReaL combines staleness control with a modified PPO objective, while Relax connects independent RL services through a streaming multimodal data pipeline. VeRL-Omni~\citep{verlomni2026} extends RL support to diffusion and omni-modality models using specialized rollout engines, reward pipelines and modular training backends. These systems illustrate how component reuse interacts with model support, data exchange and execution policy.

\paragraph{RL across autoregressive and diffusion models.}
Sharing this infrastructure across model families requires preserving the computations used by each learning objective. Autoregressive PPO and GRPO updates use token likelihoods with different advantage estimators: PPO~\citep{schulman2017ppo} can use generalized advantage estimation~\citep{schulman2015gae}, a value-based temporal estimator, while GRPO compares responses sampled for the same prompt~\citep{shao2024deepseekmath}, and Dr.~GRPO removes its per-response length and group-standard-deviation normalizations~\citep{liu2025drgrpo}. DDPO~\citep{black2023ddpo} formulates diffusion denoising as sequential decision-making; Flow-GRPO and DanceGRPO~\citep{liu2025flowgrpo,xue2025dancegrpo} adapt group-relative optimization to flow and diffusion generation. These approaches evaluate reverse-transition likelihoods, whereas DiffusionNFT~\citep{zheng2025diffusionnft} optimizes a forward-process objective using clean generated samples without retaining the full sampling trajectory. Feedback granularity is a separate choice: \citet{uesato2022process} and \citet{lightman2023verify} compare outcome and process supervision for mathematical reasoning and verification. Together, these methods motivate shared infrastructure that accommodates objective-specific operations and learning data, including different advantage estimators and sources of feedback.

\paragraph{Structured generation and workflow learning.}
Composed workloads additionally introduce dependencies among model invocations. SGLang~\citep{zheng2024sglang} exposes generation and fork/join primitives for language-model programs, while vLLM-Omni~\citep{yin2026vllmomni} serves heterogeneous model components through stage graphs, specialized engines and data-transfer connectors. Agent Lightning~\citep{luo2025agentlightning} connects agent execution to RL through a unified data interface, call-level training transitions and hierarchical credit assignment from episodes to calls and tokens. Execution dependencies, training units, and credit groups form distinct design axes: UniRL pairs recorded sample ancestry with explicit per-stage credit grouping and learning rules so the same generated tree supports alternative normalization scopes without manual table joins. Sections~\ref{sec:trajectory} and~\ref{sec:execution} develop this programming model and its distributed execution.

\section{A Unified Trajectory Programming Model}
\label{sec:trajectory}

\begin{figure}[t]
\centering
\begin{tikzpicture}[x=1cm,y=1cm,
 every node/.style={font=\footnotesize,align=center},
 card/.style={draw=unirlblue,rounded corners,inner sep=4pt,minimum height=22mm},
 comp/.style={draw=unirlblue,rounded corners,inner sep=4pt,minimum height=16.5mm},
 arr/.style={-{Latex[length=1.8mm]},thick,draw=unirlblue},
 credit/.style={-{Latex[length=1.8mm]},thick,dashed,draw=orange!80!black}]
\node[card,fill=unirlgreen,text width=42mm] (roll) at (2.24,-1.18) {\textbf{1. Staged rollout}\\[3.5pt]\scriptsize Single: $p \to$ text / media\\[2.5pt]\scriptsize Composed: $p \to$ rewrite $\to$ media};
\node[card,fill=unirlcyan,text width=38mm] (traj) at (7.52,-1.18) {\textbf{Shared trajectory $\mathcal{T}$}\\[3.5pt]\scriptsize Layers $P_0,\ldots,P_L$: $I_i, X_i$,\\[2.5pt]\scriptsize $C_i$, replay $Z_i$, and $(R_i, A_i)$};
\node[card,fill=unirlorange,text width=36mm] (score) at (12.56,-1.18) {\textbf{2. Score \& credit}\\[3.5pt]\scriptsize Score $X_L$ with context;\\[2.5pt]\scriptsize group $A_i$ via $I_i$; free $X_L$};
\draw[arr] (roll.east) -- node[above=1.5pt,font=\scriptsize] {populate} (traj.west);
\draw[arr] ([yshift=3.4mm]traj.east) -- node[above=1.5pt,font=\scriptsize] {$X_L, I_i$} ([yshift=3.4mm]score.west);
\draw[credit] ([yshift=-3.4mm]score.west) -- node[below=1.5pt,font=\scriptsize] {$R_i, A_i$} ([yshift=-3.4mm]traj.east);
\draw[draw=unirlblue,rounded corners,fill=unirlgreen!28] (0.0,-3.28) rectangle (14.50,-6.00);
\draw[arr] (traj.south) -- node[right=4pt,font=\scriptsize,pos=0.48] {dispatch trainable stage $(C_i, Z_i, A_i)$} (7.52,-3.28);
\node[anchor=west,font=\footnotesize] at (0.40,-3.70) {\textbf{3. Per-stage policy update} {\scriptsize (executes per trainable layer $P_i$; skips frozen stages)}};
\node[comp,fill=unirlcyan,text width=33.5mm] (adap) at (2.22,-4.92) {\textbf{Model adapter}\\[3.5pt]\scriptsize Recompute log-probs\\[2.5pt]\scriptsize from recorded $(C_i, Z_i)$};
\node[comp,fill=unirlgreen,text width=36mm] (alg) at (7.38,-4.92) {\textbf{Stage algorithm}\\[3.5pt]\scriptsize Evaluate RL loss with $A_i$\\[2.5pt]\scriptsize and run backward pass};
\node[comp,fill=unirlorange!75,text width=34mm] (stack) at (12.26,-4.92) {\textbf{Training stack}\\[3.5pt]\scriptsize Microbatches, grad accum.,\\[2.5pt]\scriptsize and optimizer step};
\draw[arr] (adap.east) -- node[above=1.5pt,font=\scriptsize] {log-probs} (alg.west);
\draw[arr] (alg.east) -- node[above=1.5pt,font=\scriptsize] {gradients} (stack.west);
\end{tikzpicture}
\caption{Overview of UniRL's trajectory programming model. Single-stage or composed rollout populates a stage-layered trajectory $\mathcal{T}$, scoring and ancestry $I_i$ attach rewards and group-relative advantages, and each trainable stage updates its policy through a decoupled model adapter, stage algorithm, and training stack.}
\label{fig:programming-overview}
\end{figure}
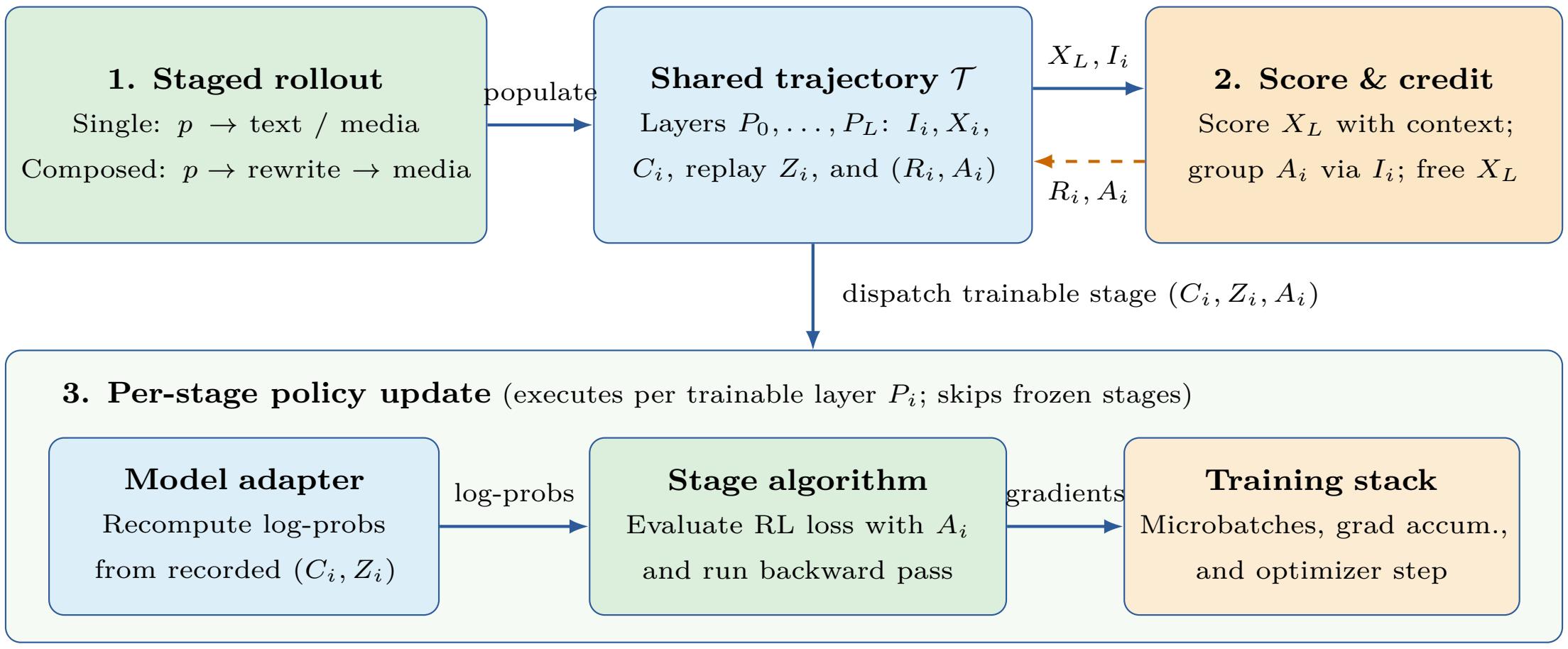

UniRL organizes generation into stages: a single-stage workflow generates text or images directly, while a composed workflow may rewrite a prompt and then generate images from each rewrite. A shared trajectory records each stage's outputs, conditioning inputs, and the state needed for learning. Rollout fills these records, reward evaluation attaches feedback, and training uses the recorded conditions and state to compute policy updates (Figure~\ref{fig:programming-overview}).

Within each trainable stage, a model adapter supplies model-specific computations, such as recomputing token or denoising-transition log probabilities. A stage algorithm uses these quantities to evaluate its objective and perform the backward pass, while the training stack manages microbatches, gradient accumulation, and optimizer steps. For composed workflows, sample ancestry records which upstream outputs led to each downstream sample, supporting conditioning, reward propagation, and credit grouping. We describe the trajectory representation, its construction during rollout, and its use in scoring and training; Section~\ref{sec:execution} describes their distributed execution.

\subsection{A shared trajectory representation}
\label{sec:trajectory-layers}

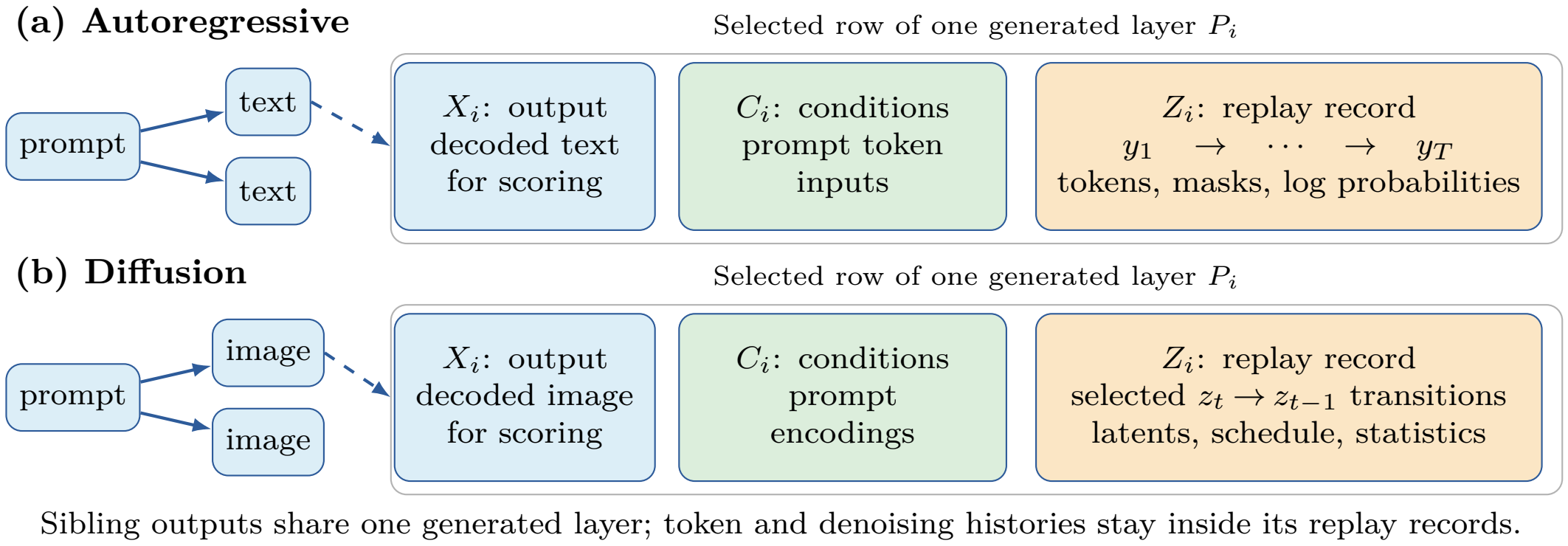
\begin{figure}[t]
\centering
\begin{tikzpicture}[x=1cm,y=1cm,
 every node/.style={font=\footnotesize,align=center},
 sample/.style={draw=unirlblue,rounded corners,fill=unirlcyan,minimum height=6mm},
 field/.style={draw=unirlblue,rounded corners,minimum height=15mm},
 arr/.style={-{Latex[length=1.7mm]},draw=unirlblue,thick}]
\node[anchor=west,font=\small\bfseries] at (0,0.25) {(a) Autoregressive};
\node[sample] (ap) at (0.65,-0.85) {prompt};
\node[sample] (a0) at (2.4,-0.45) {text};
\node[sample] (a1) at (2.4,-1.25) {text};
\draw[arr] (ap) -- (a0);
\draw[arr] (ap) -- (a1);
\draw[draw=gray!60,rounded corners] (3.5,-1.72) rectangle (14,-0.02);
\node[font=\scriptsize] at (8.75,0.22) {Selected row of one generated layer $P_i$};
\node[field,fill=unirlcyan,text width=21mm] (ax) at (4.7,-0.85) {$X_i$: output\\decoded text\\for scoring};
\node[field,fill=unirlgreen,text width=27mm] at (7.55,-0.85) {$C_i$: conditions\\prompt token\\inputs};
\node[field,fill=unirlorange,text width=43mm] at (11.55,-0.85) {$Z_i$: replay record\\$y_1\;\to\;\cdots\;\to\;y_T$\\tokens, masks, log probabilities};
\draw[arr,dashed] (a0.east) -- (3.5,-0.85);
\node[anchor=west,font=\small\bfseries] at (0,-2.0) {(b) Diffusion};
\node[sample] (dp) at (0.65,-3.1) {prompt};
\node[sample] (d0) at (2.4,-2.7) {image};
\node[sample] (d1) at (2.4,-3.5) {image};
\draw[arr] (dp) -- (d0);
\draw[arr] (dp) -- (d1);
\draw[draw=gray!60,rounded corners] (3.5,-3.97) rectangle (14,-2.27);
\node[font=\scriptsize] at (8.75,-2.03) {Selected row of one generated layer $P_i$};
\node[field,fill=unirlcyan,text width=21mm] (dx) at (4.7,-3.1) {$X_i$: output\\decoded image\\for scoring};
\node[field,fill=unirlgreen,text width=27mm] at (7.55,-3.1) {$C_i$: conditions\\prompt\\encodings};
\node[field,fill=unirlorange,text width=43mm] at (11.55,-3.1) {$Z_i$: replay record\\selected $z_t\!\to\!z_{t-1}$ transitions\\latents, schedule, statistics};
\draw[arr,dashed] (d0.east) -- (3.5,-3.1);
\node[font=\footnotesize,align=center] at (7,-4.25) {Sibling outputs share one generated layer; token and denoising histories stay inside its replay records.};
\end{tikzpicture}
\caption{Shared stage structure with specialized learning data. Each panel expands a generated row into outputs $X_i$, conditions $C_i$, and replay state $Z_i$ from Equation~\ref{eq:sample} for autoregressive token-likelihood replay (top) and reverse-transition diffusion replay (bottom); required replay statistics follow the chosen objective (Appendix~\ref{app:algorithms}).}
\label{fig:stage-state}
\end{figure}

Consider sampling several text responses or images for each prompt. Training on those samples requires three kinds of information: \emph{decoded outputs} for scoring, \emph{conditioning inputs} for the model, and a \emph{replay state} for computing the policy update. Conditioning inputs store model-facing encodings (such as prompt embeddings or reference-image latents) rather than raw text or media, allowing training to reuse them directly. Separating these fields also decouples their lifetimes: decoded outputs can be freed once scored and logged, while conditions and replay states are retained for policy updates (Figure~\ref{fig:stage-state}; Table~\ref{tab:stage-representations}).

\suppressfloats[t]

\begin{table}[t]
\centering\small
\caption{Stage-level trajectory structures and specialized replay states across autoregressive, diffusion, and composed workflows.}
\label{tab:stage-representations}
\begin{tabularx}{\textwidth}{@{}L{0.19\textwidth}L{0.28\textwidth}Y@{}}
\toprule
Workflow & Trajectory structure & State retained for the chosen objective \\
\midrule
Autoregressive & Prompt $\to$ generated text & Token histories, lengths, masks and log probabilities; critic values when required. \\
Diffusion or flow & Prompt $\to$ generated media & Latents, selected transition indices, schedules and transition statistics; clean latents for forward-process objectives. \\
Composed & Prompt $\to$ rewrites $\to$ media & Linked text and latent segments, each with its own conditions; ancestry connects media credit to rewrite and root groups. \\
\bottomrule
\end{tabularx}
\end{table}

A trajectory batch (\texttt{Sample}) is organized as an ordered sequence of stage layers (\texttt{Part}) encoding a forest of prompt-rooted trees: each layer $P_i$ batches all nodes at depth $i$, while individual token steps or denoising transitions remain encapsulated inside the stage's replay state. Formally, we write a trajectory batch as
\begin{equation}
\mathcal{T}=[P_0,P_1,\ldots,P_L],\qquad
P_i=(I_i,X_i,C_i,Z_i,R_i,A_i,V_i,M_i).
\label{eq:sample}
\end{equation}
Here $X_i$, $C_i$, and $Z_i$ hold the decoded outputs (or input primitives), conditioning inputs, and replay state just described. $I_i$ records row identifiers and their parent ancestry; $R_i$ and $A_i$ store rewards and advantages; $V_i$ records the behavior-policy version; and $M_i$ carries auxiliary metadata.

Across layers, row identifiers $I_i$ explicitly encode parent--child lineage: every non-root row in $P_i$ references its parent in $P_{i-1}$, so a generated sample identified by $p/j/k$ in $P_2$ descends from intermediate output $p/j$ in $P_1$ and root prompt $p$ in $P_0$. This realizes a core design principle: \emph{the tree structure used to compose rollout also organizes credit assignment and training}. Downstream stages resolve conditioning inputs along their ancestor chain, leaf rewards fold back to upstream layers, and group-relative advantages normalize over sibling subtrees under a chosen ancestor (such as $p/j$ or $p$). Because branching operators construct siblings in contiguous parent-major order and batch-level slicing or partitioning operates on complete root trees, sibling groups remain contiguous through reward propagation and advantage estimation without manual ID joins, after which training shards may rebalance rows alongside their assigned advantages.

Before training reorders rows across shards, each batch maintains three structural invariants: (i)~root IDs in $I_0$ are unique, (ii)~non-root layers store sibling rows in contiguous parent-major blocks with valid parent links, and (iii)~concatenated batches share the same layer depth $L$ and compatible layer-wide attributes (such as modality tags, noise schedules, and policy versions). These invariants are maintained across the \texttt{Sample} constructor, grouping operators, and batching contracts (with exact enforcement boundaries in Appendix~\ref{app:representation}); Section~\ref{sec:execution} further details how behavior-policy versions $V_i$ and conditioning checks are preserved during distributed execution.

\subsection{Constructing and generating trajectories}
\label{sec:unfold}

\begin{figure}[t]
\centering
\begin{tikzpicture}[x=1cm,y=1cm,
 every node/.style={font=\footnotesize,align=center},
 stage/.style={draw=unirlblue,rounded corners,minimum height=7mm,minimum width=19mm},
 arr/.style={-{Latex[length=1.7mm]},thick,draw=unirlblue}]
\node[stage,fill=unirlcyan] (root) at (7.3,0) {prompt $p$};
\node[stage,fill=unirlgreen] (r0) at (4.7,-1.05) {rewrite $p/0$};
\node[stage,fill=unirlgreen] (r1) at (9.9,-1.05) {rewrite $p/1$};
\node[stage,fill=unirlcyan] (i00) at (3.4,-2.15) {media $p/0/0$};
\node[stage,fill=unirlcyan] (i01) at (6.0,-2.15) {media $p/0/1$};
\node[stage,fill=unirlcyan] (i10) at (8.6,-2.15) {media $p/1/0$};
\node[stage,fill=unirlcyan] (i11) at (11.2,-2.15) {media $p/1/1$};
\draw[arr] (root) -- (r0);
\draw[arr] (root) -- (r1);
\draw[arr] (r0) -- (i00);
\draw[arr] (r0) -- (i01);
\draw[arr] (r1) -- (i10);
\draw[arr] (r1) -- (i11);
\node (s00) at (3.4,-2.8) {$r_{00}$};
\node (s01) at (6.0,-2.8) {$r_{01}$};
\node at (8.6,-2.8) {$r_{10}$};
\node at (11.2,-2.8) {$r_{11}$};
\draw[arr] (i00.south) -- (3.4,-2.58);
\draw[arr] (i01.south) -- (6.0,-2.58);
\draw[arr] (i10.south) -- (8.6,-2.58);
\draw[arr] (i11.south) -- (11.2,-2.58);
\draw[thick,draw=unirlblue] (2.9,-3.25) -- (2.9,-3.45) -- (6.5,-3.45) -- (6.5,-3.25);
\draw[thick,draw=unirlblue] (8.1,-3.25) -- (8.1,-3.45) -- (11.7,-3.45) -- (11.7,-3.25);
\node[font=\scriptsize] at (4.7,-3.75) {rewrite group $p/0$};
\node[font=\scriptsize] at (9.9,-3.75) {rewrite group $p/1$};
\draw[thick,draw=orange!75!black] (2.7,-4.05) -- (2.7,-4.25) -- (11.9,-4.25) -- (11.9,-4.05);
\node[font=\scriptsize] at (7.3,-4.55) {alternative: one root group $p$};
\draw[draw=unirlblue,dashed] (s00.south) -- (3.4,-3.08);
\draw[arr,dashed] (s01.south) -- (6.0,-3.08) -- (1.7,-3.08) -- (1.7,-1.05) -- (r0.west);
\node[font=\scriptsize,align=right,anchor=east] at (1.5,-1.9) {optional\\reward\\reduction};
\node[font=\scriptsize,align=left,anchor=west] at (12.4,-2.05) {$P_2$: media stage\\latent replay};
\node[font=\scriptsize,align=left,anchor=west] at (12.4,-1.05) {$P_1$: rewrite stage\\text replay};
\end{tikzpicture}
\caption{Lineage-based credit grouping over a shared generated ancestry. Leaf media scores can be normalized within each intermediate rewrite group ($p/0$, $p/1$) or across the full root group ($p$), instantiated with a frozen rewriter in Section~\ref{sec:composition}. The dashed path illustrates optional reward reduction into an unscored parent stage.}
\label{fig:trajectory-ir}
\end{figure}
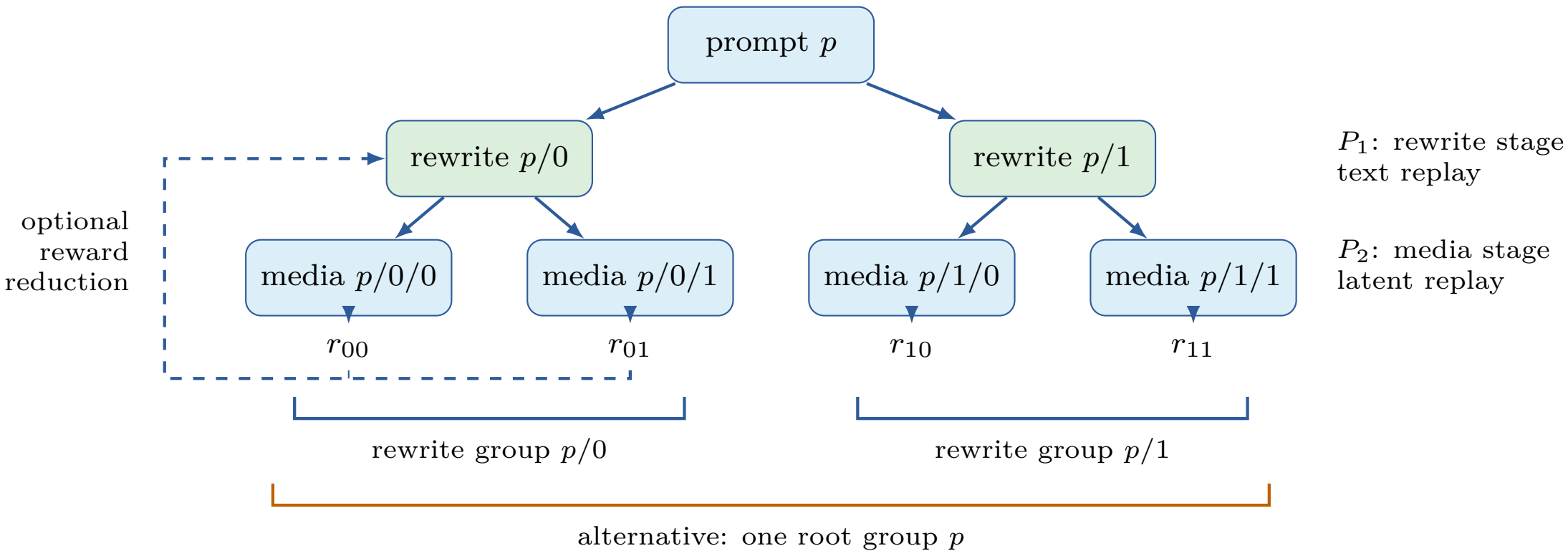

A rollout request declares the trajectory skeleton before any token or latent is sampled. Starting from a root input layer $P_0$, the request builds this skeleton by chaining \texttt{fork}$(k, s)$ calls: each call appends an unfilled generation layer $P_i$, expanding every row of $P_{i-1}$ into $k$ child slots with pre-allocated row identifiers $I_i$ and stage sampling parameters $s$. A single-stage autoregressive or diffusion request makes one call, whereas a composed workflow chains multiple calls, such as the prompt-rewrite-to-image skeleton illustrated in Figure~\ref{fig:trajectory-ir}:
\begin{equation}
\mathcal{T}_{\rm request}
=\texttt{Sample}([P_0]).\texttt{fork}(k_1,s_{\rm AR})
                         .\texttt{fork}(k_2,s_{\rm diff}).
\label{eq:skeleton}
\end{equation}
For a batch of $B$ root prompts in $P_0$, Equation~\ref{eq:skeleton} pre-allocates $Bk_1$ rewrite rows in $P_1$ and $Bk_1k_2$ image rows in $P_2$ with fixed parent--child lineage prior to rollout.

Every rollout engine implements generation as a transformation from a requested skeleton to a filled trajectory, whether executed by an in-process model pipeline, a dedicated serving engine (e.g., vLLM, SGLang, or vLLM-Omni), or a sequential composition of child engines. For each target layer $P_i$, the engine gathers ancestor inputs from $P_0,\ldots,P_{i-1}$, uses its model adapter to encode conditioning inputs, and writes decoded outputs $X_i$, conditions $C_i$, and replay state $Z_i$ into the pre-allocated row slots. Writing into these fixed slots preserves parent--child alignment even when a serving engine completes requests out of order; when version tracking is enabled, the engine also stamps the layer with its behavior-policy version $V_i$. In Equation~\ref{eq:skeleton}, the autoregressive stage first populates $P_1$ with text rewrites, after which the diffusion stage resolves each image row's ancestor chain to encode its conditioning context (such as the intermediate rewrite in $P_1$) into $C_2$.

\subsection{Scoring, credit assignment, and stage training}
\label{sec:fold}

After rollout completes, the trajectory batch passes through reward evaluation, lineage-based credit assignment, and per-stage policy updates. First, the scoring stage evaluates the frontier layer $P_L$. Rather than inspecting $X_L$ in isolation, the scorer traverses each row's ancestor chain $I_0,\ldots,I_L$ to package $X_L$ together with ancestor primitives---such as source images from $P_0$ in image editing, or both the original root prompt in $P_0$ and intermediate text rewrites in $P_1$---allowing the configured reward backend to evaluate fidelity to the root request or alignment to the rewrite, and to attach scalar and component rewards to $R_L$ (Appendix~\ref{sec:reward}). Once scoring and logging finish, large decoded outputs $X_L$ can be released.

Next, credit assignment converts leaf rewards into per-stage advantages $A_i$. In multi-stage workflows, leaf rewards can be propagated backward from $P_L$ by reducing each parent's contiguous child block (via mean, maximum, or sum) into $R_{i-1}$ for any unscored upstream layer (the dashed path in Figure~\ref{fig:trajectory-ir}). On each trainable layer $P_i$, advantage estimation then groups rows by their ancestor ID at a chosen tree depth---for example, grouping by rewrite $p/j$ in $P_1$ or by root prompt $p$ in $P_0$ in Figure~\ref{fig:trajectory-ir}---and normalizes rewards within each group, while skipping frozen stages (for critic-based objectives, token-level GAE is computed per sequence during training).

With $(C_i,Z_i,A_i)$ prepared, each trainable layer is dispatched to its training track, where four components divide the update work. The trajectory layer supplies the aligned conditions $C_i$, replay state $Z_i$, and advantages $A_i$; the model-stage adapter provides architecture-specific forward replay; a stage algorithm defines pre-update preparation (such as old-policy anchors or GAE targets), the RL objective, and the backward pass; and the training stack and backend arrange microbatches, accumulate gradients, and step the optimizer. Autoregressive algorithms consume packed token replay records, while diffusion algorithms consume the transition statistics or noise predictions required by their estimator.

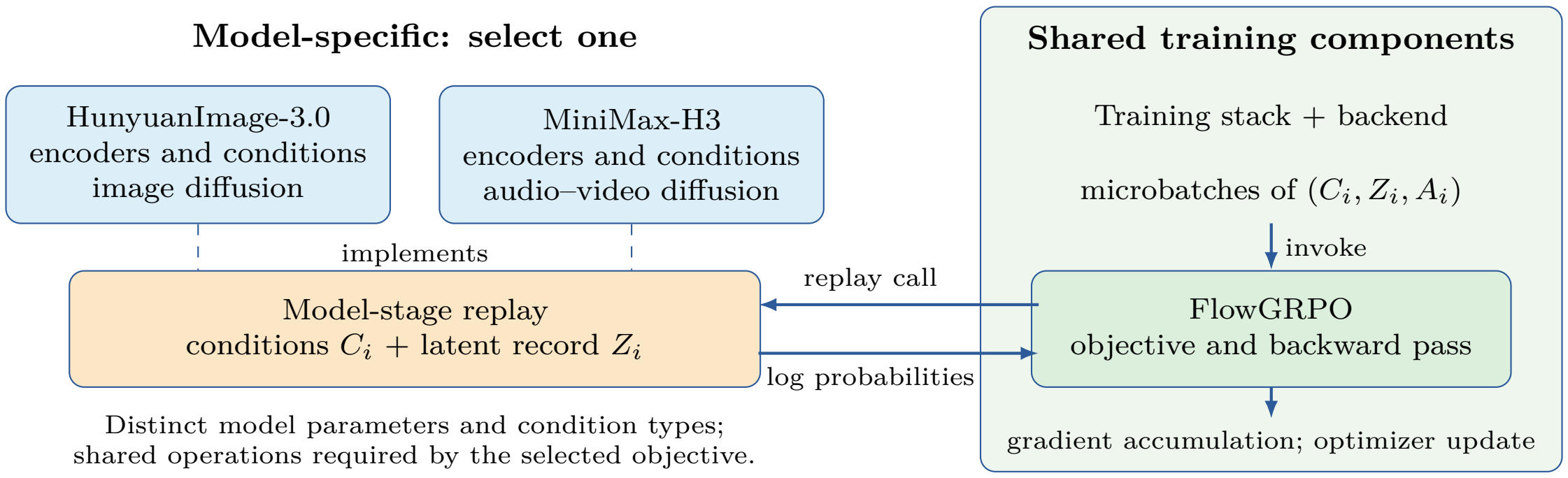
\begin{figure}[t]
\centering
\begin{tikzpicture}[x=1cm,y=1cm,
 every node/.style={font=\footnotesize,align=center},
 model/.style={draw=unirlblue,rounded corners,fill=unirlcyan,minimum height=13mm},
 arr/.style={-{Latex[length=1.7mm]},thick,draw=unirlblue}]
\node[font=\small\bfseries] at (3.8,0.1) {Model-specific: select one};
\node[model,text width=34mm] (sd3) at (1.75,-1.0) {HunyuanImage-3.0\\encoders and conditions\\image diffusion};
\node[model,text width=34mm] (qwen) at (5.85,-1.0) {MiniMax-H3\\encoders and conditions\\audio--video diffusion};
\node[model,fill=unirlorange,text width=63mm,minimum height=11mm] (replay) at (3.8,-2.65) {Model-stage replay\\conditions $C_i$ + latent record $Z_i$};
\draw[draw=unirlblue,dashed] (sd3.south) -- (sd3.south |- replay.north);
\draw[draw=unirlblue,dashed] (qwen.south) -- (qwen.south |- replay.north);
\node[font=\scriptsize] at (3.8,-1.95) {implements};
\draw[draw=unirlblue,rounded corners,fill=unirlgreen!50] (9.15,0.4) rectangle (14.65,-4.0);
\node[font=\small\bfseries] at (11.9,0.08) {Shared training components};
\node at (11.9,-0.65) {Training stack + backend};
\node at (11.9,-1.35) {microbatches of $(C_i,Z_i,A_i)$};
\node[draw=unirlblue,rounded corners,fill=unirlgreen,text width=43mm,minimum height=11mm] (alg) at (11.9,-2.65) {FlowGRPO\\objective and backward pass};
\draw[arr] (11.9,-1.65) -- node[right,font=\scriptsize] {invoke} (alg.north);
\draw[arr] (alg.south) -- (11.9,-3.5);
\node[font=\scriptsize] at (11.9,-3.72) {gradient accumulation; optimizer update};
\draw[arr] (9.7,-2.42) -- node[above,font=\scriptsize,pos=0.6] {replay call} (7.05,-2.42);
\draw[arr] (7.05,-2.88) -- node[below,font=\scriptsize,pos=0.4] {log probabilities} (9.7,-2.88);
\node[font=\scriptsize,align=center] at (3.8,-3.72) {Distinct model parameters and condition types;\\shared operations required by the selected objective.};
\end{tikzpicture}
\caption{Component reuse across the HunyuanImage-3.0 and MiniMax-H3 FlowGRPO recipes. Separate runs supply architecture-specific encoders and diffusion replay adapters while sharing the same FlowGRPO objective and training stack; objectives requiring additional statistics or auxiliary models declare them through the stage contract (Appendix~\ref{app:algorithms}).}
\label{fig:compatible-reuse}
\end{figure}

\paragraph{Reusing an algorithm across compatible model stages.}
Because model-specific encoders and denoising or decoding kernels stay behind the model-stage interface, a single stage algorithm and training stack implementation can be reused across architectures that populate and replay compatible state $Z_i$. For example, the HunyuanImage-3.0 image and MiniMax-H3 joint audio--video recipes evaluated in Section~\ref{sec:learning} share the same FlowGRPO algorithm and training stack while supplying their own conditioning encoders and diffusion replay adapters (Figure~\ref{fig:compatible-reuse}). Adding a new objective over an existing replay representation requires only implementing its pre-update preparation and loss; objectives that require additional state (such as critic values, reference-model log probabilities, or forward-noising predictions) specify those requirements explicitly at the stage contract boundary (Appendix~\ref{app:algorithms}). Section~\ref{sec:execution} describes how these trajectory operations map onto distributed execution.

\section{From Trajectory Programs to Distributed Execution}
\label{sec:execution}

Executing a trajectory workflow requires coordinating rollout, scoring, and training across distributed workers. UniRL maps these stages to logical execution roles, partitions complete trajectory trees while keeping heavy tensor payloads on workers, and coordinates GPU memory residency and weight synchronization. We first trace these mechanisms through a synchronous, colocated execution of the prompt--rewrite--image workflow (Figure~\ref{fig:architecture}), and then extend them to disaggregated rollout engines and asynchronous schedules.

\subsection{Mapping trajectory operations to execution roles}
\label{sec:roles}

A single-controller coordinator (driver) executes the RL loop by invoking distributed worker roles---rollout, scoring, and training---over the shared \texttt{Sample} representation, while computing group-relative advantages on the driver between scoring and training. Each role runs as a set of Ray~\citep{moritz2018ray} workers with its own data-, tensor-, sequence-, or pipeline-parallel layout. While this single-controller orchestration and multi-controller worker execution parallels HybridFlow~\citep{sheng2024hybridflow}, UniRL routes a multi-stage, multimodal trajectory tree rather than flat token batches across roles.

\begin{figure}[t]
\centering
\begin{tikzpicture}[x=1cm,y=1cm,
 every node/.style={font=\footnotesize},
 box/.style={draw=unirlblue,rounded corners,align=center,inner sep=4pt},
 call/.style={-{Latex[length=2mm]},thick,draw=unirlblue},
 result/.style={-{Latex[length=2mm]},thick,dashed,draw=orange!80!black},
 access/.style={thick,draw=green!45!black}]
\node[box,fill=unirlcyan,minimum width=128mm,minimum height=9mm] (driver) at (7.2,0) {Coordinator / driver: construct requests and invoke roles\\materialize score vectors $\to$ \textbf{3. Assign group credit}};
\draw[draw=unirlblue,rounded corners] (0.25,-1.45) rectangle (14.15,-4.45);
\node[box,fill=unirlgreen,minimum width=36mm,minimum height=12mm] (gen) at (2.4,-2.15) {\textbf{1. Generate}\\live AR $\to$ diffusion pipelines};
\node[box,fill=unirlorange,minimum width=36mm,minimum height=12mm] (score) at (7.2,-2.15) {\textbf{2. Score}\\outputs + selected context};
\node[box,fill=unirlgreen,minimum width=36mm,minimum height=12mm] (learn) at (12,-2.15) {\textbf{4. Replay and update}\\algorithm + stack/backend};
\foreach \x in {2.4,7.2,12} {
 \draw[call] (\x-0.25,-0.45) -- (\x-0.25,-1.55);
 \draw[result] (\x+0.25,-1.55) -- (\x+0.25,-0.45);
}
\node[box,fill=unirlcyan,minimum width=128mm,minimum height=6mm] (data) at (7.2,-3.45) {Worker-held payloads: decoded media, conditions and replay state};
\draw[access] (gen.south) -- (2.4,-3.15);
\draw[access] (score.south) -- (7.2,-3.15);
\draw[access] (learn.south) -- (12,-3.15);
\node[anchor=west,font=\scriptsize] at (0.5,-4.1) {Shared worker processes/devices in the illustrated placement; generation and replay access live models.};
\draw[call] (0.5,-4.85) -- (1.2,-4.85);
\node[anchor=west,font=\scriptsize] at (1.3,-4.85) {role call};
\draw[result] (4.1,-4.85) -- (4.8,-4.85);
\node[anchor=west,font=\scriptsize] at (4.9,-4.85) {structure/references and small results};
\draw[access] (11.1,-4.85) -- (11.8,-4.85);
\node[anchor=west,font=\scriptsize] at (11.9,-4.85) {payload access};
\node[box,fill=unirlgreen,minimum width=26mm] (s1) at (1.7,-5.65) {1. Generate};
\node[box,fill=unirlorange,minimum width=26mm] (s2) at (5.4,-5.65) {2. Score};
\node[box,fill=unirlcyan,minimum width=26mm] (s3) at (9.1,-5.65) {3. Credit};
\node[box,fill=unirlgreen,minimum width=26mm] (s4) at (12.8,-5.65) {4. Update};
\draw[call] (s1) -- (s2);
\draw[call] (s2) -- (s3);
\draw[call] (s3) -- (s4);
\end{tikzpicture}
\caption{Roles, data ownership, and step order in a synchronous colocated train-side iteration. Role calls pass trajectory structure and \texttt{TensorRef} handles while heavy payloads remain on workers (green links), materializing only scalar rewards on the coordinator for group credit; the bottom strip indicates phase order. Dedicated serving engines synchronize updated weights prior to rollout (see Appendix~\ref{app:execution} for disaggregated and asynchronous placements).}
\label{fig:architecture}
\end{figure}
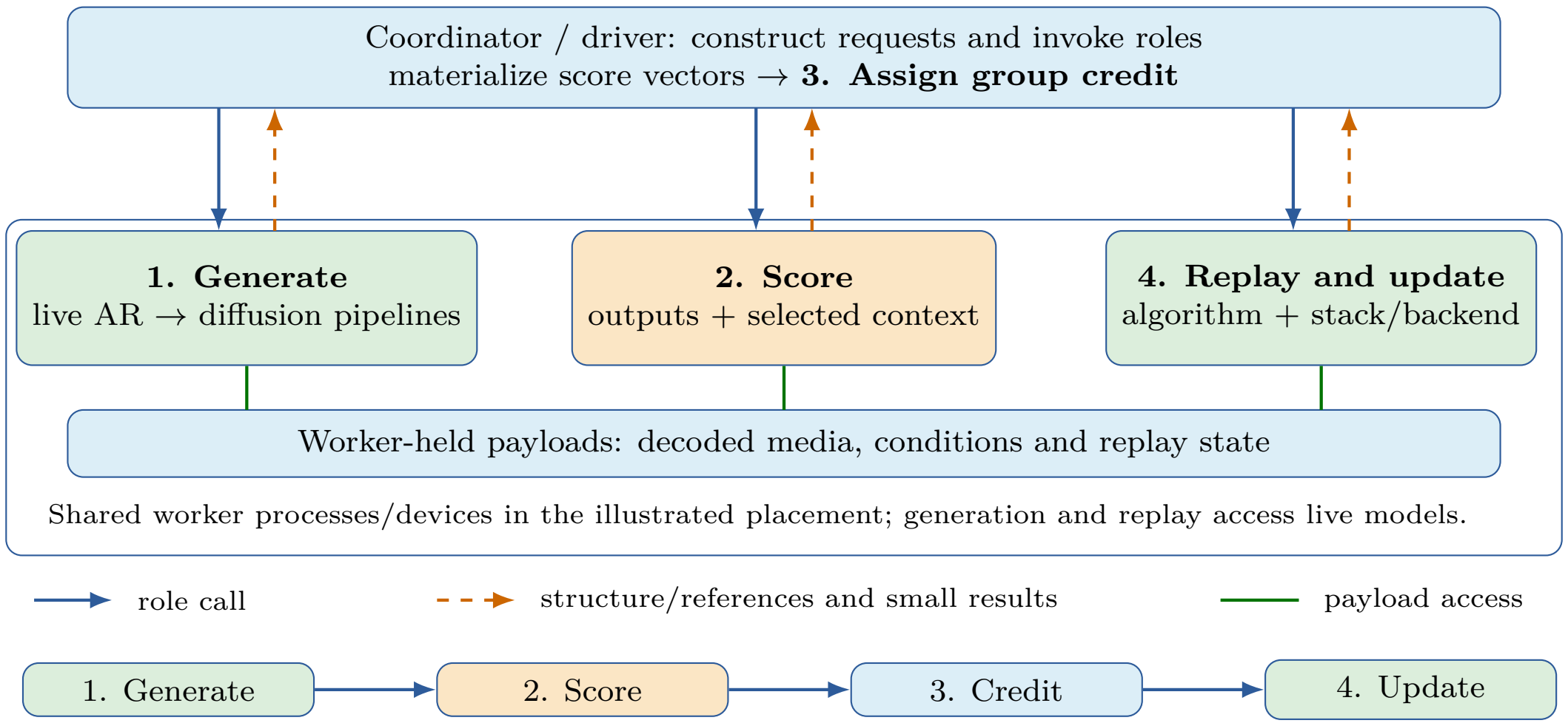

Logical roles decouple stage semantics from physical GPU allocation, supporting three execution placements suited to different workload regimes:
\begin{enumerate}[leftmargin=*,topsep=2pt,itemsep=2pt]
\item \textbf{In-process train-side rollout} (illustrated in Figure~\ref{fig:architecture}): rollout and training share the same worker process and model instance, so generation runs directly on the live training parameters in evaluation mode without separate engine weights or weight-publication overhead. This suits diffusion models or smaller pipelines where a dedicated serving runtime is unnecessary.
\item \textbf{Colocated serving and training}: a dedicated serving engine (e.g., vLLM, SGLang, or vLLM-Omni) and the training backend share the same GPU allocation---either in the same worker slot or in isolated slots on the same GPUs---and time-share device memory via sleep/wake and host-offload lifecycles. This allows all allocated GPUs to participate in both high-throughput serving and synchronous training phases.
\item \textbf{Separate (disaggregated) GPU slabs}: rollout and training occupy disjoint subsets of GPUs, avoiding memory-offload swaps and enabling asynchronous overlap between rollout and training at the cost of cross-slab tensor transport and weight synchronization.
\end{enumerate}
The scoring role follows the same boundary and can run in-process, on a dedicated GPU slab, inside an environment-isolated child process, or as an external multi-model reward service (Appendix~\ref{sec:reward}).

\subsection{Distributing trajectory data}
\label{sec:distribution}

When dispatching work across data-parallel (DP) shards, the driver partitions a \texttt{Sample} along complete root-tree boundaries rather than splitting individual layers independently. Each DP shard receives a subset of root prompts together with their entire descendant subtrees, preserving ancestor chains during multi-stage rollout and scoring. Upon completion, the driver collects one result per DP shard and merges each layer by concatenating its row-aligned and packed variable-length fields while preserving shared layer attributes (Appendix~\ref{app:operators}). Because each shard holds complete root trees, this merge keeps sibling groups contiguous for group-relative advantage estimation. Once advantages $A_i$ are attached, a trainable layer $(C_i,Z_i,A_i)$ can be further rebalanced across training workers at the row level (e.g., to balance sequence lengths in autoregressive training) without affecting the computed credit.

Although trajectory structure passes through the coordinator between roles, heavy GPU payloads---such as multi-step latent histories and device-resident conditions---remain on the workers (Figure~\ref{fig:architecture}). Workers keep dense GPU tensors in local device memory, place host-CPU tensors such as packed decoded media in shared host storage (e.g., the Ray Object Store; Appendix~\ref{app:execution}), and return lightweight tensor references (\texttt{TensorRef}) carrying only storage keys or object handles plus shape, dtype, and device metadata. The coordinator splits, selects, and merges complete root trees by updating these references without copying tensor data on the driver, materializing only small scalar vectors such as rewards when computing group credit. Before the next role executes, the transport backend transfers any non-local tensor data worker-to-worker (via in-process GPU registry lookup, CUDA IPC/NCCL, or shared-memory object-store resolution) and materializes the dense tensors on the destination workers. Section~\ref{sec:efficiency} evaluates the runtime cost and memory savings of this reference-based tree transport against flat ID-joined tables.

\paragraph{Verifying rollout--training conditioning consistency.}
\label{sec:fidelity-layout}
While sample IDs and \texttt{TensorRef} handles preserve row correspondence across dispatch, external serving engines and training backends must also construct matching multimodal conditions $C_i$. Relying on first-update importance ratios ($|\rho - 1|$) is insufficient for diffusion workloads: because transition log-densities are averaged across latent elements (and the ratio equals one by construction under trainer-recomputed anchors), substantial conditioning mismatches between generation and replay can remain indistinguishable from numerical noise. UniRL's multimodal serving adapters (evaluated on vLLM-Omni BAGEL) therefore record the structural layout of the conditioning context---token length, positional offset, and output canvas dimensions---into $C_i$ during generation and verify row-by-row agreement against the trainer's reconstructed context before replay whenever layout metadata is present, raising an error on mismatch; importance-ratio checks are retained for parameter desynchronization on paths whose anchor log probabilities are recorded by the rollout engine (Appendix~\ref{sec:fidelity}).

\subsection{Scheduling rollout and training}
\label{sec:lifecycle}

\paragraph{Memory residency and weight synchronization.}
When a dedicated serving engine and a training backend share a colocated GPU allocation, the runtime coordinates device memory and weight updates across each iteration (Appendix~\ref{app:residency}). Under the default colocated schedule, before rollout begins, the runtime wakes the serving engine, publishes any updated policy weights (via LoRA transfer, serialized tensor buckets, or CUDA IPC), and offloads enabled training states to host memory; once rollout finishes, it puts the serving engine to sleep---releasing engine weights and KV caches---before restoring training states (with staged-wake, split-offload, host-staged, and per-role schedules reducing co-residency in Appendix~\ref{app:residency}). By contrast, in-process rollouts require neither weight publication nor offloading, whereas disaggregated slabs skip offload swaps and synchronize weights via NCCL broadcast or remote LoRA at publication boundaries.

\paragraph{Pipelined scoring and asynchronous execution.}
Beyond sequential synchronous execution, UniRL supports two forms of execution overlap. First, within synchronous rollouts, a worker-side wrapper can partition each shard into microbatches and overlap remote reward evaluation of a completed microbatch with generation of the next (Appendix~\ref{sec:reward}). Second, across separate rollout and training slabs, an asynchronous rollout manager overlaps generation with policy updates while enforcing group and version integrity (Appendix~\ref{app:async}): it assembles completions into complete root trees, rejects mixed behavior versions $v_b$ (the stamps $V_i$ of generated layers) within a training batch, and, when collecting a training batch, filters stale trees by bounding policy lag $\ell = v_t - v_b \leq U b$ in committed optimizer-step units $v_t$, where $U$ denotes optimizer updates per rollout batch and $b$ denotes the allowed staleness in rollout batches; the batch's own $U$ updates then age its data by at most $U-1$ further steps (Appendix~\ref{app:async}). Before publishing new weights or running evaluation/checkpoint steps, the manager pauses admission and drains in-flight work so weight updates occur at clean version barriers.

\section{Evaluation}
\label{sec:evaluation}

We evaluate UniRL along three dimensions: (RQ1) \textbf{single-stage learning} with autoregressive and diffusion models (Section~\ref{sec:learning}), (RQ2) \textbf{credit assignment} across stages of a prompt--rewrite--image workflow (Section~\ref{sec:composition}), and (RQ3) \textbf{execution efficiency} across frameworks, GPU placements, and trajectory representations (Section~\ref{sec:efficiency}).

\subsection{Experimental setup}
\label{sec:setup}

Table~\ref{tab:workloads} summarizes the models, objectives, trained stages, GPU allocations, and evaluation budgets across our learning, composed-workflow, and systems studies. Experiments run on 8-GPU NVIDIA H20 (96\,GB HBM3) nodes with full 18-link NVLink intra-node connectivity, spanning one- to four-node allocations (up to 32 GPUs per job) across colocated, disaggregated rollout--training, and dedicated remote-judge topologies (per-run allocations and standalone vision--language judge setups are detailed in Appendices~\ref{app:e1}, \ref{app:systems}, and~\ref{sec:reward}--\ref{sec:fidelity}). Framework systems benchmarks match hardware allocations against veRL~\citep{sheng2024hybridflow} for autoregressive models and VeRL-Omni~\citep{verlomni2026} for diffusion workloads; software revisions and artifact manifests are detailed in Appendix~\ref{app:methods}.

\paragraph{Shared and model-specific components.}
Across the UniRL workloads, model adapters supply conditioning and token or latent replay, while the selected stage algorithm supplies its learning rule. Compatible stages reuse algorithm and training-stack implementations, as the HunyuanImage-3.0 and MiniMax-H3 recipes in Section~\ref{sec:fold} illustrate. Trajectory batching, tensor transport, and execution roles follow the common interfaces in Sections~\ref{sec:trajectory}--\ref{sec:execution}.

Throughout the evaluation, a rollout denotes one collected batch of trajectories followed by one or more optimizer updates. We separate training reward (the optimized signal) from held-out evaluation (generalization on a fixed benchmark), and measure iteration throughput as steady-state execution speed. Learning uncertainty is estimated across independent seeds for single-stage comparisons and paired seeds for ablation and grouping contrasts, while completion-level standard errors reflect test-time sampling at a fixed checkpoint (full statistical protocols and per-study recipes appear in Appendices~\ref{app:methods}--\ref{app:systems}).

\begin{table}[t]
\centering\scriptsize
\caption{Workloads and recorded allocations on NVIDIA H20 GPUs. Learning comparisons evaluate against a frozen base model. All diffusion rows use a FlowGRPO-family objective with model-specific transitions and replay; the composed workflow freezes its autoregressive stage.}
\label{tab:workloads}
\begin{tabularx}{\textwidth}{@{}L{0.27\textwidth}L{0.23\textwidth}L{0.19\textwidth}Y@{}}
\toprule
Model and trained stage & Algorithm / comparator & Allocation / budget & Endpoint / independent runs \\
\midrule
Qwen3-4B-Base, full AR model & GRPO vs.\ DRPO recipes; frozen base & 32 GPUs; 800 rollouts & MATH-500 avg@4 (unseeded); three seeds per recipe \\
Qwen3-4B-Base, full AR model & GRPO (UniRL/veRL) \& $2\times 2$ norm.\ ablations & 16--32 GPUs; 800 rollouts & MATH-500 avg@4 (eval seed 42); \PTwoRunsTotal{} runs (three seeds/variant) \\
SD3.5-Medium, LoRA & Native FlowGRPO / CPS recipes; frozen base & 8 GPUs; 300 rollouts & HPSv3 and LPIPS; three seeds per recipe \\
HunyuanImage-3.0-Instruct, image stage & FlowGRPO; training reward only & 8 GPUs; checkpoint 360 & PickScore; one run \\
MiniMax-H3, audio--video stage & FlowGRPO; training reward only & 8 GPUs; checkpoint 200 & ImageBind + CLAP; one run \\
Frozen Qwen3-0.6B $\to$ trained SD3.5-Medium & Root vs.\ rewrite grouping; frozen base & 8 GPUs; 300 rollouts & Original-prompt HPSv3; three paired seeds \\
Qwen3-4B-Base, full AR model & GRPO: UniRL (SGLang) vs.\ veRL (async vLLM) & 16 GPUs each; 500 rollouts + controls & Time, lengths, token rates; 500-step + same-allocation controls \\
SD3.5-Medium, LoRA & Native FlowGRPO / CPS; colocated vs.\ separate & 8 GPUs; 30 iterations (5 warm-up) & Iteration time; three process runs per setting \\
BAGEL image editing, LoRA & Layout check; reward overlap and rank assignment & 8 GPUs + remote judge; 1--4 rollouts/setting & Generation and rollout+scoring latency; one run per setting \\
Composed 3-stage trajectory benchmark & Tree vs.\ flat refs vs.\ driver-routed flat & 8 GPUs; 38 configurations & Critical-path latency, RPC bytes, GPU memory \\
\bottomrule
\end{tabularx}
\end{table}

\subsection{RQ1: Learning outcomes across model families}
\label{sec:learning}

\textit{How do different RL recipes affect reasoning accuracy, image quality, and diversity?} We compare each recipe with its frozen base model at a prespecified rollout horizon. We also examine how the same FlowGRPO implementation transfers to high-resolution image and joint audio--video generation.

\begin{figure}[t]
\centering
\includegraphics[width=\textwidth]{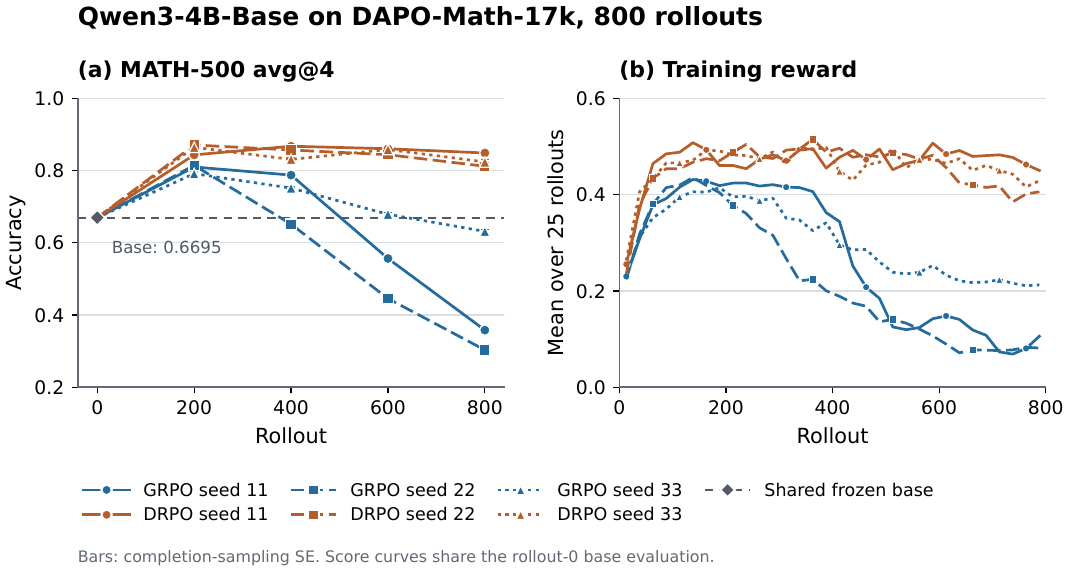}
\caption{GRPO/DRPO recipe comparison for Qwen3-4B-Base on DAPO-Math-17k: MATH-500 avg@4 (left) and training reward (right).
The dashed line marks the frozen base; bars are completion-sampling standard errors.}
\label{fig:e1-endpoint}
\end{figure}

\paragraph{Autoregressive math reasoning: GRPO and DRPO recipes.}
We train Qwen3-4B-Base~\citep{yang2025qwen3} on DAPO-Math-17k~\citep{yu2025dapo} for 800 rollouts and evaluate held-out MATH-500~\citep{hendrycks2021math,lightman2023verify} avg@4 (mean accuracy over four sampled completions per problem; Figure~\ref{fig:e1-endpoint}, Appendix Table~\ref{tab:rq1-ar}). Under standard GRPO~\citep{shao2024deepseekmath}, accuracy peaks near rollout 200 before degrading below the frozen base (\EOneMathBase{}) in all three seeds by rollout 800 (seed range \EOneMathGRPOEndTwentyTwo{}--\EOneMathGRPOEndThirtyThree{}, mean deficit \EOneMathGRPODeficitMean{}). By contrast, Divergence-Regularized Policy Optimization (DRPO)~\citep{yao2026rethinking}---which replaces ratio clipping with an adaptive divergence penalty, removes group-standard-deviation scaling, adopts constant-horizon token normalization, and enables cross-shard token balancing---finishes above base in all three seeds under default grading (\EOneMathDRPOEndTwentyTwo{}--\EOneMathDRPOEndEleven{}).

\paragraph{Rollout--replay consistency.}
As GRPO accuracy declines, responses grow longer, more reach the length cap, and more prompt groups have zero reward variance. We compare rollout and trainer log probabilities before the first optimizer update ($u=0$). The absolute differences (mean \POneStepOneMean{}, median $\POneStepOneMedian{}$) are consistent with differences in \texttt{bf16} reduction order across engines. In \texttt{fp32}, packed attention agrees with single-sequence eager execution to within \POneFPTwoPackedMax{}. Replay is bit-identical across the two revisions tested, and all \POneSyncedKeys{} parameter tensors round-trip exactly during weight synchronization (Appendix~\ref{app:correctness}, Table~\ref{tab:p0-1-isolation}).

\paragraph{Framework and normalization comparisons.}
We repeat standard GRPO in veRL and UniRL under a matched protocol and vary two normalization choices in UniRL following Dr.~GRPO~\citep{liu2025drgrpo}: whether to scale by the group standard deviation and whether to aggregate tokens over a constant horizon. The veRL baseline and the $2\times 2$ UniRL design use three seeds per variant and symmetric $0.2$ clipping (\PTwoRunsTotal{} runs; Appendix~\ref{app:e1}, Table~\ref{tab:p0-2-summary}). In both frameworks, standard GRPO peaks near rollout 200 and finishes below the matched frozen base (\PTwoMathBase{}) in every seed. At rollout 800, mean accuracy is \PTwoVeRLMeanEightHundred{} in veRL and \PTwoStdMeanEightHundred{} in UniRL. Combining both normalization changes yields the highest mean accuracy among the four UniRL variants (\PTwoAThreeMeanEightHundred{}, a paired gain of \PTwoPairAThreeMeanTwo{} over standard GRPO). All three 95\% paired-seed $t$ intervals for the normalization contrasts include zero.

\paragraph{Sensitivity to grading and data overlap.}
For DRPO seed~22, \EOneLimitDRPOTwentyTwo{} of final MATH-500 responses reach the 16,384-token evaluation cap. Counting all such responses as incorrect reduces accuracy from \EOneMathDRPOEndTwentyTwo{} to \EOneStrictDRPOTwentyTwo{}, below GRPO for the same seed under this rule (Appendix~\ref{app:e1}, Table~\ref{tab:e1-limit}). Excluding the \EOneOverlapMath{} MATH-500 problems that overlap with training data preserves the direction of every checkpoint's difference from the frozen base in both autoregressive studies.

\paragraph{Diffusion: higher preference scores with reduced diversity.}
On single-stage text-to-image generation, we train SD3.5-Medium~\citep{sd35medium2024} LoRA with PickScore~\citep{kirstain2023pickapic} over 300 rollouts (Table~\ref{tab:rq1}). On held-out PartiPrompts~\citep{yu2022parti}, UniRL raises 16-image mean HPSv3~\citep{ma2025hpsv3} by \ETwoHPSGain{}---with consistent gains on the single-image subset, ImageReward, PickScore, and Soft-TIFA compositional alignment (Table~\ref{tab:rq1}; Appendix Table~\ref{tab:e2-one-image})---while narrowing within-prompt diversity (relative LPIPS~\citep{zhang2018lpips} change \ETwoDiversityChange{}). Across all 1,632 PartiPrompts, unoptimized CLIPScore~\citep{radford2021clip} also improves (\VisClipBase{} to \VisClipRThreeMean{}) without aggregate pixel-saturation inflation, though matched-noise visual grids reveal reduced stylistic variation and stylization bias on non-photorealistic prompts (Appendix~\ref{app:e2}). A three-seed native VeRL-Omni reference using Coefficients-Preserving Sampling (CPS)~\citep{wang2025cps} exhibits the same pattern (sample-zero HPSv3 $+\RefreshETwoRHPSGainSZero{}$, relative LPIPS \ETwoRDiversityChange{}), indicating that this preference--diversity trade-off persists across native framework recipes.

\begin{table}[t]
\centering\small
\caption{SD3.5-Medium LoRA text-to-image RL: scores and diversity after 300 rollouts under native UniRL/VeRL-Omni recipes.
UniRL preference rows evaluate 16 images/prompt and VeRL-Omni preference rows evaluate sample index zero against its matched base across 1,632 PartiPrompts (5 overlapping PickScore training; see Appendix Table~\ref{tab:e2-one-image} for UniRL's sample-zero subset), ImageReward~\citep{xu2023imagereward} and PickScore are secondary preference judges, Soft-TIFA~\citep{kamath2025geneval2} scores compositional alignment with a Qwen3-VL-8B judge on 800 synthetic prompts $\times$ 1 image, and LPIPS evaluates 16 images/prompt in both; 95\% $t$ intervals across three training seeds cover $\Delta$ score on quality rows and $\Delta$ relative on LPIPS rows.}
\label{tab:rq1}
\begin{tabularx}{\textwidth}{@{}Xrrrrr@{}}
\toprule
Metric & Base & Rollout 300 & $\Delta$ score & 95\% interval & $\Delta$ relative \\
\midrule
\multicolumn{6}{@{}l}{\textbf{UniRL (3 training seeds; 16 images/prompt for preference \& LPIPS)}} \\
HPSv3 & 1.2024 & 9.8126 & +8.6102 & [+8.3831, +8.8373] & -- \\
ImageReward & $-$0.2784 & 1.1148 & +1.3932 & [+1.3147, +1.4718] & -- \\
PickScore & 0.8021 & 0.8991 & +0.0970 & [+0.0936, +0.1005] & -- \\
Composition (Soft-TIFA) & 0.1011 & 0.1552 & +0.0541 & [+0.0473, +0.0608] & +53.5\% \\
LPIPS diversity & 0.7987 & 0.6007 & $-$0.1980 & [$-$26.58\%, $-$22.98\%] & $-$24.78\% \\
\midrule
\multicolumn{6}{@{}l}{\textbf{VeRL-Omni reference (3 training seeds; sample-0 preference, 16-image LPIPS)}} \\
HPSv3 & 1.3490 & 8.7269 & +7.3779 & [+5.0582, +9.6976] & -- \\
ImageReward & $-$0.2711 & 0.8349 & +1.1060 & [+0.3554, +1.8566] & -- \\
PickScore & 0.8024 & 0.8849 & +0.0825 & [+0.0536, +0.1115] & -- \\
Composition (Soft-TIFA) & 0.1011 & 0.1124 & +0.0113 & [$-$0.0757, +0.0983] & +11.2\% \\
LPIPS diversity & 0.7987 & 0.5616 & $-$0.2371 & [$-$39.31\%, $-$20.06\%] & $-$29.69\% \\
\bottomrule
\end{tabularx}

\end{table}

\paragraph{FlowGRPO reuse across image and audio--video models.}
HunyuanImage-3.0-\allowbreak Instruct~\citep{hunyuanimage3} and MiniMax-H3~\citep{minimaxh3} use the same FlowGRPO implementation and training stack with different model adapters. In one run per model, mean PickScore training reward rises from \HiThreeRewardFirst{} to \HiThreeRewardFinal{} by checkpoint 360 for HunyuanImage-3.0. For MiniMax-H3, the composite training reward combining ImageBind~\citep{girdhar2023imagebind} audio--video correspondence and CLAP~\citep{wu2023clap} text--audio alignment rises from \HThreeRewardFirst{} to \HThreeRewardFinal{} by checkpoint 200 (Appendix~\ref{app:coverage}).

\FloatBarrier
\paragraph{Answer to RQ1.}
At rollout 800, standard GRPO falls below the frozen base in both frameworks, while DRPO finishes above base in all three seeds under default grading. On SD3.5-Medium, both native recipes improve image preference scores at the cost of lower within-prompt diversity.

\subsection{RQ2: Credit grouping in composed generation}
\label{sec:composition}

\textit{How does the choice of credit group affect learning in a composed workflow?} A frozen Qwen3-0.6B rewriter produces four rewrites per prompt, and SD3.5-Medium generates eight images per rewrite. We train the image model with LoRA, normalizing rewards either across all 32 images for an original prompt or within each group of eight images for a rewrite. Training optimizes rewrite-conditioned PickScore. We evaluate HPSv3 against 64 held-out original prompts using the same cached rewrites and seeds for both strategies (Appendix~\ref{app:e4-grouping}).

At rollout 300, all six runs improve on the frozen base by \EFourVTwoGainMin{}--\EFourVTwoGainMax{} HPSv3 points (Table~\ref{tab:e4-grouping}, Figure~\ref{fig:e4-checkpoints}; example trees in Appendix Figure~\ref{fig:e4-qualitative}). The mean paired difference between root and rewrite grouping is \EFourVTwoMean{} points (95\% paired-seed $t$ interval [\EFourVTwoLow{}, \EFourVTwoHigh{}]). The interval half-width of \EFourVTwoHalfWidth{} points is comparable to the gains from training.

\begin{figure}[t]
\centering
\includegraphics[width=\textwidth]{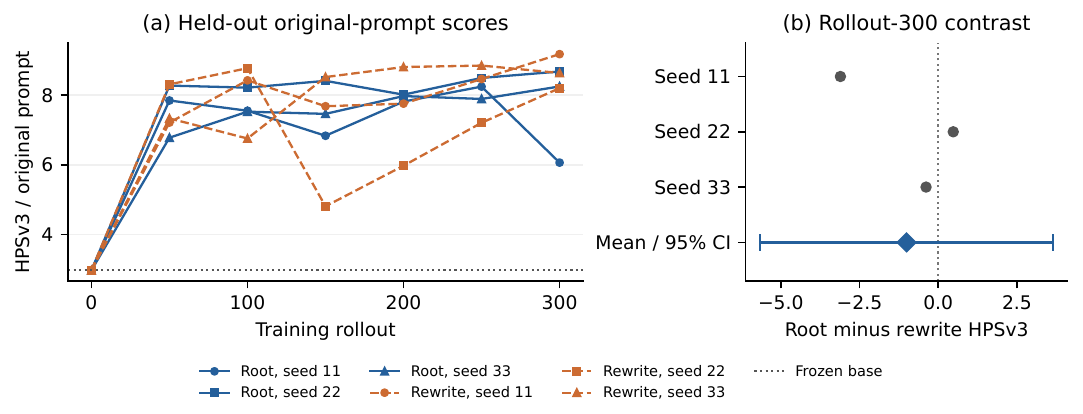}
\caption{Root versus rewrite credit grouping in composed text-to-image RL (frozen Qwen3-0.6B rewriter, trainable SD3.5-Medium).
Left: original-prompt HPSv3; right: rollout-300 root-minus-rewrite contrast with a 95\% paired-seed $t$ interval ($n=3$).}
\label{fig:e4-checkpoints}
\end{figure}

\begin{table}[t]
\centering\small
\caption{Composed text-to-image RL with a frozen Qwen3-0.6B rewriter and trainable SD3.5-Medium: original-prompt HPSv3 at rollout 300 for root versus rewrite grouping.
The contrast and 95\% $t$ interval use three paired seeds.}
\label{tab:e4-grouping}
\begin{tabularx}{\textwidth}{@{}Xrrrrr@{}}
\toprule
 & Seed 11 & Seed 22 & Seed 33 & Mean & 95\% interval \\
\midrule
Frozen base (no training) & \multicolumn{4}{c}{2.98} & -- \\
Root scope & 6.06 & 8.67 & 8.24 & 7.66 & -- \\
Rewrite scope & 9.17 & 8.19 & 8.63 & 8.66 & -- \\
\midrule
Root scope minus rewrite scope & $-$3.11 & +0.48 & $-$0.39 & $-$1.01 & [$-$5.65, +3.64] \\
\bottomrule
\end{tabularx}

\end{table}

On synthetic trees and \RefreshEFourCaptures{} recorded training rollouts, lineage-based grouping and an explicit flat-table ID join produce identical group memberships and \texttt{float32} advantages. The \texttt{split}, \texttt{select}, and \texttt{concat} operations preserve conditioning and replay tensors exactly (Appendix~\ref{app:e4-checks}).

\paragraph{Answer to RQ2.}
Both grouping strategies improve held-out image preference. Switching between them changes only the ancestor used to form credit groups, leaving the rollout and training interfaces unchanged.

\subsection{RQ3: Execution efficiency and configuration trade-offs}
\label{sec:efficiency}

\textit{How efficiently does UniRL execute these workloads, and what configuration trade-offs matter?} We evaluate end-to-end framework throughput on autoregressive and diffusion workloads, compare colocated versus disaggregated GPU placement, and benchmark multi-process reference-based trajectory transport.

\paragraph{Autoregressive throughput and response-length dynamics.}
We run standard GRPO on Qwen3-4B-Base for 500 rollouts on 16 H20 GPUs per framework, matching batch size and optimizer work. UniRL uses SGLang and veRL uses asynchronous vLLM~\citep{zheng2024sglang,kwon2023vllm} (Table~\ref{tab:ar-systems}; Appendix~\ref{app:ar-current}). Over steps 2--500, UniRL generates \EARResponsePercent{}\% longer responses and takes \EAREndToEndPercent{}\% longer per step. Its end-to-end output-token throughput is \EAREndToEndThroughputPercent{}\% higher overall and remains higher in every 100-step window. Generation throughput is \EARGenerationThroughputPercent{}\% higher.

To separate serving from training costs, we run both systems sequentially on the same GPUs (Appendix Table~\ref{tab:ar-short-refresh}). At fixed response lengths of $2{,}048\text{--}8{,}192$ tokens, UniRL's end-to-end token throughput is $\RefreshARFixedTwoKEndPct{}\%$ to $\RefreshARFixedEightKEndPct{}\%$ higher, while its training-phase token rates are $\RefreshARFixedTrainMinDropPct{}\%$--$\RefreshARFixedTrainMaxDropPct{}\%$ lower. The serving gains thus outweigh the slower FSDP updates. With natural response lengths, the end-to-end gain is $\RefreshARNatEndPct{}\%$ over 50 steps.

\begin{table}[t]
\centering\scriptsize
\caption{Qwen3-4B-Base GRPO training: UniRL versus veRL on 16 H20 GPUs each.
Means $\pm$ population SD cover rollouts 2--500 of one run per system; token rates divide total output tokens by total time.}
\label{tab:ar-systems}
\resizebox{\textwidth}{!}{
\begin{tabular}{lrrrrrrr}
\toprule
System & E2E (s) & Gen. (s) & Train (s) & \shortstack{Output tokens\\per response} & Truncation & E2E tok/s & Gen. tok/s \\
\midrule
UniRL & $143.519 \pm 28.601$ & $76.059 \pm 15.129$ & $61.196 \pm 13.458$ & $4197.6 \pm 1005.4$ & $0.307 \pm 0.122$ & 14975 & 28257 \\
veRL & $139.894 \pm 30.731$ & $80.619 \pm 16.308$ & $55.743 \pm 14.577$ & $3781.8 \pm 1039.1$ & $0.203 \pm 0.082$ & 13841 & 24018 \\
\bottomrule
\end{tabular}
}
\end{table}

\paragraph{Diffusion execution and placement trade-offs.}
Table~\ref{tab:diffusion-systems} compares native SD3.5-Medium recipes across frameworks (top) and colocated versus disaggregated placement in UniRL (bottom) on eight H20 GPUs. Each setting uses three 30-iteration runs (five warm-up iterations each) with aligned FSDP2~\citep{zhao2023fsdp} and workload settings (Appendix Table~\ref{tab:diffusion-config}).
Each framework uses its native sampler and reward service. Colocated UniRL (Flow-SDE) achieves $2.50\times$ the end-to-end image throughput of VeRL-Omni's SDPA recipe (CPS) and $2.58\times$ that of its FA3 recipe. The largest timing gap is in generation and reward scoring: UniRL spends $21.48$\,s on these phases combined, while VeRL-Omni's SDPA recipe overlaps scoring with generation in a $68.03$\,s window ($\dagger$ in Table~\ref{tab:diffusion-systems}). UniRL also reuses rollout transition log probabilities from the trajectory record, avoiding a separate old-policy recomputation pass (Appendix~\ref{app:systems-native}).
Splitting UniRL's eight GPUs into four for rollout and four for training halves per-role data parallelism and increases synchronous step time by a factor of $1.66$, though disaggregated UniRL remains faster than colocated VeRL-Omni.

\begin{table}[t]
\centering\small
\caption{SD3.5-Medium LoRA RL timings on eight H20 GPUs per setting: native UniRL/VeRL-Omni (top) and colocated/separate UniRL (bottom; colocated UniRL runs shared across panels).
Times average three process-run medians, throughput averages run-level rates, and step-time intervals are 95\% $t$ intervals. $\dagger$~Native phase timers use framework-specific boundaries (UniRL times a synchronous post-generation reward RPC; VeRL-Omni overlaps single-worker scoring inside Gen., reports a $1/8$-scaled per-GPU figure, and runs a separate ${\sim}13\text{--}14$\,s old-$\log p$ pass outside Train; Appendix~\ref{app:systems-native}).}
\label{tab:diffusion-systems}
\begin{tabular}{@{}lrrrrrr@{}}
\toprule
Configuration & Step (s) & 95\% interval (s) & Gen.$^\dagger$ (s) & Reward$^\dagger$ (s) & Train$^\dagger$ (s) & Images/s \\
\midrule
\multicolumn{7}{@{}l}{\textit{Framework comparison (native recipes, colocated)}} \\
UniRL colocated & 42.657 & [42.407, 42.906] & 19.48 & 2.00 & 15.40 & 17.94 \\
VeRL-Omni SDPA & 107.088 & [102.350, 111.827] & 68.03 & 7.00 & 22.35 & 7.16 \\
VeRL-Omni FA3 & 110.397 & [102.343, 118.452] & 70.11 & 6.61 & 22.79 & 6.96 \\
\addlinespace\multicolumn{7}{@{}l}{\textit{Placement comparison (UniRL, 8 GPUs)}} \\
UniRL colocated & 42.657 & [42.407, 42.906] & 19.48 & 2.00 & 15.40 & 17.94 \\
UniRL separate & 70.821 & [70.676, 70.966] & 37.82 & 3.81 & 27.29 & 10.83 \\
\bottomrule
\end{tabular}

\end{table}

\paragraph{Image editing with remote judges.}
We evaluate BAGEL instruction-guided image editing with a remote EditScore judge on one 8-GPU rollout node (1--4 rollouts per setting; Appendices~\ref{sec:reward}--\ref{sec:fidelity}). UniRL's layout check (Section~\ref{sec:fidelity-layout}) detects a conditioning mismatch: the rollout engine uses \RFWorkerKv{} context tokens and the trainer uses \RFTrainerKv{}, even though $|\rho-1|<10^{-4}$. Restoring the intended conditioning and packing sibling requests reduces generation latency on the slowest rank by \RFTotalSaving{} (\RFMainGenerate{}\,s to \RFPackGenerate{}\,s).

With spare capacity on the 8B judge, overlapping scoring with generation across microbatches cuts rollout-plus-scoring latency by \RSSmallOverlapSaving{} (\RSSmallBase{}\,s to \RSSmallOverlap{}\,s). With garbage collection at rollout boundaries, the full iteration's summed phase time falls by \RSCRemoteSameFlushOverlapPct{}\%. For mixed-resolution inputs, cost-balanced rank assignment with work stealing reduces rollout-plus-scoring time from \RFSmallBase{}\,s to \RFSmallSteal{}\,s. Adding overlap brings it to \RFSmallBoth{}\,s, a total reduction of \RFSmallBothSaving{}. When the 72B judge is saturated, changing rank assignment slightly increases latency (\RFLargeBase{}\,s to \RFLargeSteal{}\,s).

\paragraph{Distributed trajectory representation and transport.}
To isolate single-controller data- and control-plane overhead, we benchmark three trajectory representations---UniRL's reference-backed trees (\texttt{unirl\_tree}), reference-backed flat tables (\texttt{ref\_flat}), and driver-routed flat tables (\texttt{driver\_flat})---across \EFiveRVTwoCells{} configurations on an eight-H20 node spanning colocated zero-copy, colocated CUDA IPC, and disaggregated $4\to 4$ NCCL placements (Appendix~\ref{app:systems-pilots}, Table~\ref{tab:transport-v2}). Routing dense tensors through the coordinator serializes \EFiveRVTwoDriverFlatEExactRpcMiB{}\,MiB even at the composed workflow shape ($P=8$ root prompts, 256 leaves; \EFiveRVTwoDriverFlatEExactColocTotalMs{}\,ms), doubles colocated worker GPU memory during concatenation, and fails across all \PThreeOomArmCells{} large-scale settings ($P=128$, $\ge 64$\,MiB/leaf) due to object-store capacity limits or GPU OOM. By contrast, keeping payloads on workers via \texttt{TensorRef} cuts composed-shape coordinator metadata to \EFiveRVTwoTreeEExactRpcKiB{}\,KiB for trajectory trees and \EFiveRVTwoRefFlatEExactRpcKiB{}\,KiB for flat tables, avoids worker memory duplication, and scales up to $64$\,GiB/shard without OOM.

Comparing the two reference-backed designs isolates tree versus flat-table control-plane scaling (Table~\ref{tab:transport-v2}). At the composed workflow shape ($P=8$, colocated), UniRL's trajectory trees add only \EFiveRVTwoTreeEExactColocTotalMs{}\,ms (\EFiveRVTwoTreeEExactPctTwentyNine{} of a \PThreeRefEFourStepSec{}\,s composed step, versus \EFiveRVTwoRefFlatEExactColocTotalMs{}\,ms for flat tables). At $P=128$ ($4{,}096$ leaves), contiguous sibling slicing avoids hash-table ID joins and outperforms flat tables under both colocated transports (\EFiveRVTwoTreePOneTwoEightSixtyFourColocMs{}\,ms vs.\ \EFiveRVTwoRefFlatPOneTwoEightSixtyFourColocMs{}\,ms at $64$\,MiB/leaf). Under $4\to 4$ cross-GPU disaggregation, per-row span fragmentation makes trees modestly slower than flat tables, though total overhead remains small (\EFiveRVTwoTreeEExactDisaggTotalMs{}\,ms at $P=8$, or $0.12\%$ of step time; \EFiveRVTwoTreePOneTwoEightSixtyFourDisaggMs{}\,ms at $P=128$, $64$\,MiB/leaf, or $1.21\%$ of that reference step). Short asynchronous scheduling pilots are summarized in Appendix~\ref{app:systems-pilots}.

\paragraph{Answer to RQ3.}
UniRL processes more output tokens per second on the 16-GPU autoregressive workload despite longer steps, and more images per second on the colocated 8-GPU diffusion workload. For image editing, overlapping scoring with generation helps when the remote judge has spare capacity. On the composed workload, \texttt{TensorRef} keeps payloads off the coordinator and avoids duplicating them on colocated workers at millisecond-scale overhead.

\section{Discussion and Limitations}
\label{sec:limitations}

\paragraph{What transfers across models.}
HunyuanImage-3.0 and MiniMax-H3 share the FlowGRPO algorithm and training stack because their adapters implement the same replay operations (Section~\ref{sec:fold}). Integrating a new architecture requires model-specific encoders, schedules, and replay adapters. The objective determines whether training also needs a critic, an exponential moving average (EMA) teacher, or a reference model (Appendix~\ref{app:algorithms}).

\paragraph{Representation and runtime constraints.}
Regular branching and ordered layers keep sibling groups contiguous within each complete root tree. Ragged or dynamically branching workflows therefore use separate per-episode containers (Appendix~\ref{app:instantiations}). Online checks compare conditioning layouts, not tensor values; token replay and tensor round trips are tested offline (Section~\ref{sec:fidelity-layout}; Appendices~\ref{app:correctness} and~\ref{app:e4-checks}). GPU placement is manual, and asynchronous workers drain in-flight work before weight publication (Appendix~\ref{app:async}). The single Ray driver coordinates all roles but cannot recover failed workers independently.

\paragraph{Interpreting learning outcomes.}
The diffusion results illustrate a trade-off: higher preference scores accompany lower within-prompt diversity. For reasoning, the treatment of truncated responses can change the ranking of recipes (Section~\ref{sec:learning}). Across three seeds, uncertainty remains large for both the normalization ablations and the choice of credit group. Freezing the rewriter lets us study grouping for a fixed upstream policy; how credit assignment affects two jointly trained stages remains open (Section~\ref{sec:composition}). The HunyuanImage-3.0 and MiniMax-H3 runs measure training reward, leaving generalization to held-out prompts untested (Appendix~\ref{app:coverage}).

\paragraph{Interpreting systems performance.}
The throughput comparisons measure complete training stacks, including their serving engines and samplers (Appendices~\ref{app:ar-current} and~\ref{app:systems-native}). Higher throughput need not shorten the time to a target quality. In short single-node image-editing runs, the benefit of overlapping scoring depends on spare judge capacity (Appendices~\ref{sec:reward}--\ref{sec:fidelity}). The transport sweep covers one eight-GPU node, and the asynchronous pilots cover short training horizons (Appendix~\ref{app:systems-pilots}). Longer multi-node runs could quantify how cross-node transport and policy lag affect time to target quality.

\section{Conclusion}
\label{sec:conclusion}

UniRL uses the same trajectory tree to organize generation, assign credit, and distribute work. Each stage retains the replay state its learning rule needs, so autoregressive and diffusion models can share execution infrastructure while using different objectives. This separation also lets high-resolution image and joint audio--video models share a FlowGRPO implementation and training stack.

In our experiments, divergence-regularized RL improves math reasoning, while text-to-image RL improves preference and compositional alignment at the cost of lower within-prompt diversity. In the prompt--rewrite--image workflow, grouping by either the original prompt or its rewrite improves image preference. Both strategies reproduce the advantages of an explicit ID join directly from the recorded lineage.

Keeping tensor payloads on workers avoids coordinator serialization and colocated memory duplication. Transport takes $0.05\%\text{--}0.12\%$ of a reference step at the composed workload's batch shape and \EFiveRVTwoTreePOneTwoEightSixtyFourDisaggMs{}\,ms in the $256$\,GiB disaggregated stress test. For image editing, layout checks detect mismatched conditioning, and microbatching overlaps generation with remote scoring. In native-stack comparisons, UniRL achieves $2.50\times$ the diffusion throughput of VeRL-Omni on eight GPUs and, with SGLang, \EAREndToEndThroughputPercent{}\% higher output-token throughput than veRL with asynchronous vLLM on 16 GPUs. A next step is to study how credit grouping and policy lag interact when multiple stages learn jointly.

\subsubsection*{Broader Impact Statement}
UniRL provides distributed post-training infrastructure for language, image, image-editing, and audio--video generative models. Lowering the engineering barrier to reward-guided optimization across modalities can benefit reasoning reliability, controllable visual synthesis, and creative workflows, yet also carries dual-use risks associated with synthetic media generation and reward-model bias amplification. As our diffusion evaluation illustrates directly, optimizing learned preference judges narrows within-prompt stylistic diversity and can shift outputs toward preferred visual styles over requested layouts (Appendix~\ref{app:e2}). Practically mitigating these risks requires pairing learned preference rewards with orthogonal semantic and diversity diagnostics, enforcing output-validity and prompt-alignment guards at the scoring boundary (Appendix~\ref{sec:reward-contract}), and adding deployment-time content-safety filters and provenance controls.

\makeatletter
\if@accepted
\section*{Contributors}

{\raggedright Authors are grouped into Core Contributors and Contributors. $^{1}$Tencent Hunyuan; $^{2}$Carnegie Mellon University; $^{3}$Tsinghua University; $^{4}$Institute of Computing Technology, Chinese Academy of Sciences; $^{*}$Equal contribution; $^{\dagger}$Project lead; $^{\ddagger}$Corresponding authors: \mbox{Jianghai Chen (\texttt{cjh18671720497@outlook.com})}, \mbox{Linyu Wu (\texttt{celve03@gmail.com})}, \mbox{Tianyu Pang (\texttt{tianyupang3@gmail.com})}.\par}

\paragraph{Core Contributors.}
Haonan Wang$^{1,*}$, Linyu Wu$^{1,*,\ddagger}$, Jianghai Chen$^{1,*,\ddagger}$, Lewei Jin$^{1,*}$, Zhuoxin Zhou$^{1}$, Bowen Ping$^{1}$, Keming Wu$^{1}$, Yiheng Du$^{1}$, Zuhao Ding$^{1}$, Tianyu Pang$^{1,\dagger,\ddagger}$.

\paragraph{Contributors.}
Shengzhi Chen$^{1}$, Guangxin He$^{1}$, Rizhen Hu$^{1}$, Zhanchao Zhou$^{1}$, Xiangxin Zhou$^{1}$, Ruilin Gao$^{2}$, Xuefei Ning$^{3}$, Yongguang Lin$^{1}$, Jianwei Wen$^{4}$, Haitao Wu$^{1}$, Jiarui Yao$^{1}$.

\section*{Acknowledgments}

UniRL builds upon the open-source inference, distributed systems, and reinforcement learning ecosystems. We are especially grateful to the \textbf{SGLang} (including SGLang Diffusion) and \textbf{vLLM / vLLM-Omni} communities for their high-performance multimodal serving engines, upstream infrastructure, and active collaboration on rollout integration and weight synchronization. We also thank the developers and maintainers of Ray, PyTorch FSDP, VeOmni, FastVideo, veRL, slime, OpenRLHF, and ROLL for foundational infrastructure and design inspiration, as well as all open-source community contributors who submitted pull requests, bug reports, and code reviews to UniRL.

\fi
\makeatother

\bibliography{main,references-added}
\bibliographystyle{tmlr}
\clearpage
\appendix
\renewcommand{\arraystretch}{1.22}
\section{Trajectory representation and operations}
\label{app:trajectory}

This appendix specifies the trajectory representation introduced in Section~\ref{sec:trajectory}: the fields and structural invariants of a \texttt{Sample} (Appendix~\ref{app:representation}), the operators that split, merge, and fold trajectory trees (Appendix~\ref{app:operators}), the contract between stage algorithms and model adapters (Appendix~\ref{app:algorithms}), and the workloads that deviate from the fixed-stage layout (Appendix~\ref{app:instantiations}). Throughout Appendices~\ref{app:trajectory}--\ref{app:execution}, core mechanism descriptions correspond to UniRL at commit \texttt{fd344ad} (announcing \texttt{v0.2.0}); software revisions across all experiments, including the published \texttt{v0.2.0} tag, are cataloged in Appendix~\ref{app:source-audit}.

\subsection{Representation and structural invariants}
\label{app:representation}

Section~\ref{sec:trajectory-layers} represents a trajectory batch as an ordered sequence of stage layers $\mathcal{T}=[P_0,\ldots,P_L]$ with $P_i=(I_i,X_i,C_i,Z_i,R_i,A_i,V_i,M_i)$ (Equation~\ref{eq:sample}), implemented as a \texttt{Sample} container holding an ordered list of \texttt{Part} layers. Field annotations on \texttt{Sample}, \texttt{Part}, and nested batch records determine how generic batching operators transform data across four categories: \emph{row-aligned fields} indexed along the batch dimension, \emph{packed variable-length fields} stored contiguously alongside per-row lengths, cumulative offsets, or media shapes, \emph{layer-wide shared fields} (the default for unannotated attributes) that apply uniformly across all rows in $P_i$, and \emph{scalar reduction fields} (\texttt{max}, \texttt{min}, \texttt{sum}, or \texttt{mean}, such as per-shard reward-evaluation timings) that aggregate across shards on concatenation. Table~\ref{tab:requirements} maps the components of Equation~\ref{eq:sample} to their concrete \texttt{Part} fields, batch layouts, and lifecycle roles.

\begin{table}[htbp]
\centering\small
\caption{Mapping between stage-layer symbols in Equation~\ref{eq:sample}, concrete \texttt{Part} fields, batch-layout semantics, and lifecycle roles.}
\label{tab:requirements}
\begin{tabularx}{\textwidth}{@{}L{0.135\textwidth}L{0.21\textwidth}L{0.20\textwidth}Y@{}}
\toprule
Symbol & \texttt{Part} fields & Batch layout & Lifecycle role \\
\midrule
$I_i$ (lineage) & \texttt{sample\_ids} & Row-aligned string list & Root IDs in $P_0$ (without \texttt{/}) or slash-delimited ancestor paths in $P_{i\ge 1}$; retained throughout. \\\addlinespace[5pt]
$X_i$ (outputs) & \texttt{primitives}, \texttt{primitive\_metadata} & Row-aligned or packed media; shared modality tags & Populated for root/observed inputs or after rollout decoding; may be released after scoring and logging. \\\addlinespace[5pt]
$C_i$ (conditions) & \texttt{conditions} & Row-aligned or packed model encodings & Populated during rollout; retained through policy updates. \\\addlinespace[5pt]
$Z_i$ (replay) & \texttt{segment} & Packed AR token records or row-aligned diffusion latents with shared schedule & Populated during rollout (plus packed critic \texttt{values}/\allowbreak\texttt{returns}/\allowbreak\texttt{token\_advantages} when used); consumed by stage replay. \\\addlinespace[5pt]
$R_i, A_i$ (signals) & \texttt{rewards}, \texttt{component\_rewards}, \texttt{advantages} & Row-aligned tensors & Rewards attached by scoring; group or sequence advantages attached by credit assignment. \\\addlinespace[5pt]
$V_i$ (version) & \texttt{output\_version} & Layer-wide shared & Optional path-dependent policy stamp recorded when rollout fills $P_i$ (enforced as optimizer-step age in Appendix~\ref{app:async}). \\\addlinespace[5pt]
$M_i$ (metadata) & \texttt{sampling\_params}, \texttt{role}, \texttt{control}, \texttt{harness\_status}; \texttt{status}, \texttt{metadata} & Layer-wide shared (stage config/role/control); row-aligned (\texttt{status}, \texttt{metadata}) & Stage config or \texttt{role} set on construction; per-row status tensors and metadata dicts carried with the layer. \\
\bottomrule
\end{tabularx}
\end{table}

\paragraph{Stage-payload schema across the lifecycle.}
Before rollout, calling \texttt{fork} appends an unfilled layer $P_i$ carrying slash-delimited child identifiers in $I_i$ (e.g., \texttt{p} $\to$ \texttt{p/0} $\to$ \texttt{p/0/1}) and stage sampling parameters in $M_i$ (plus an optional pre-allocated replay shell), leaving generated payload fields empty; message roles are set explicitly on root inputs and observed layers, whereas generated layers resolve to the assistant role. Rollout populates decoded outputs $X_i$ (text, images, video, audio, or external media references paired with shared modality tags and per-item shapes or cumulative offsets for variable-size packed media), model-facing conditions $C_i$, and replay state $Z_i$ (packed token sequences, lengths, loss masks, and rollout log probabilities for autoregressive stages, or latent states, selected step indices, shared noise schedules, and optional transition statistics for diffusion stages), while stamping the behavior-policy version $V_i$. After scoring and credit assignment attach scalar rewards, component rewards, and advantages in $(R_i, A_i)$ (with packed token-level critic values, returns, and advantages stored inside $Z_i$ only when required by the objective), decoded outputs $X_i$ may be released while $C_i$ and $Z_i$ persist through policy updates.

\paragraph{Structural invariants and enforcement boundaries.}
To keep hot-path batching lightweight, the trajectory containers enforce inexpensive structural checks on construction and grouping while leaving cross-shard compatibility, layout verification, and numerical parity to caller preconditions, execution-layer guards, and empirical audits:
\begin{enumerate}[leftmargin=*]
\item \textbf{Unique roots and valid parent lineage.} Within a batch, root IDs in $I_0$ must be unique without the \texttt{/} delimiter, and every non-root identifier in $P_i$ ($i\ge 1$) must reference an existing parent in $P_{i-1}$. Standard trajectory builders and \texttt{fork} enforce these lineage checks, whereas low-level layer construction validates only modality tags and primary batch lengths.
\item \textbf{Contiguous parent-major sibling order.} Group-sensitive operators require complete sibling groups stored in contiguous parent-major blocks, which \texttt{fork} establishes by construction and root-level \texttt{Sample} partitioning preserves. Group-relative advantage estimation verifies uniform group sizes and contiguous ancestor prefixes at the selected tree depth, whereas backward reward folding checks row-count divisibility and assumes parent-major ordering. Row-level rebalancing across training workers is permitted after order-sensitive group credit, provided $(I_i, C_i, Z_i, A_i)$ remain aligned and no later group normalization assumes sibling contiguity (Appendix~\ref{app:instantiations}).
\item \textbf{Cross-batch merge compatibility.} Merging batches (e.g., collecting root-partitioned data-parallel shards) requires complete root trees, equal layer depth $L$, and compatible layer-wide shared attributes---including modality tags, diffusion schedules, and any required behavior-policy version. Layer concatenation verifies matching modality metadata and retains shared layer-wide attributes from the leading shard.
\item \textbf{Replay, conditioning, and policy-version provenance.} Each row retains the conditioning encodings $C_i$ and replay state $Z_i$ (including sparse diffusion step indices and shared schedules) from its rollout, alongside the layer-wide policy-version stamp $V_i$ (recording committed optimizer updates in asynchronous runs, a monotonic publication counter under streaming native-vLLM IPC, and zero when version filtering is disabled). Asynchronous version-lag filtering, conditioning-layout verification, and rollout--replay parity audits are enforced at the execution layer and in offline checks (Appendices~\ref{app:async}, \ref{app:correctness}, and~\ref{sec:fidelity}).
\end{enumerate}

\subsection{Tree operators and batch algebra}
\label{app:operators}

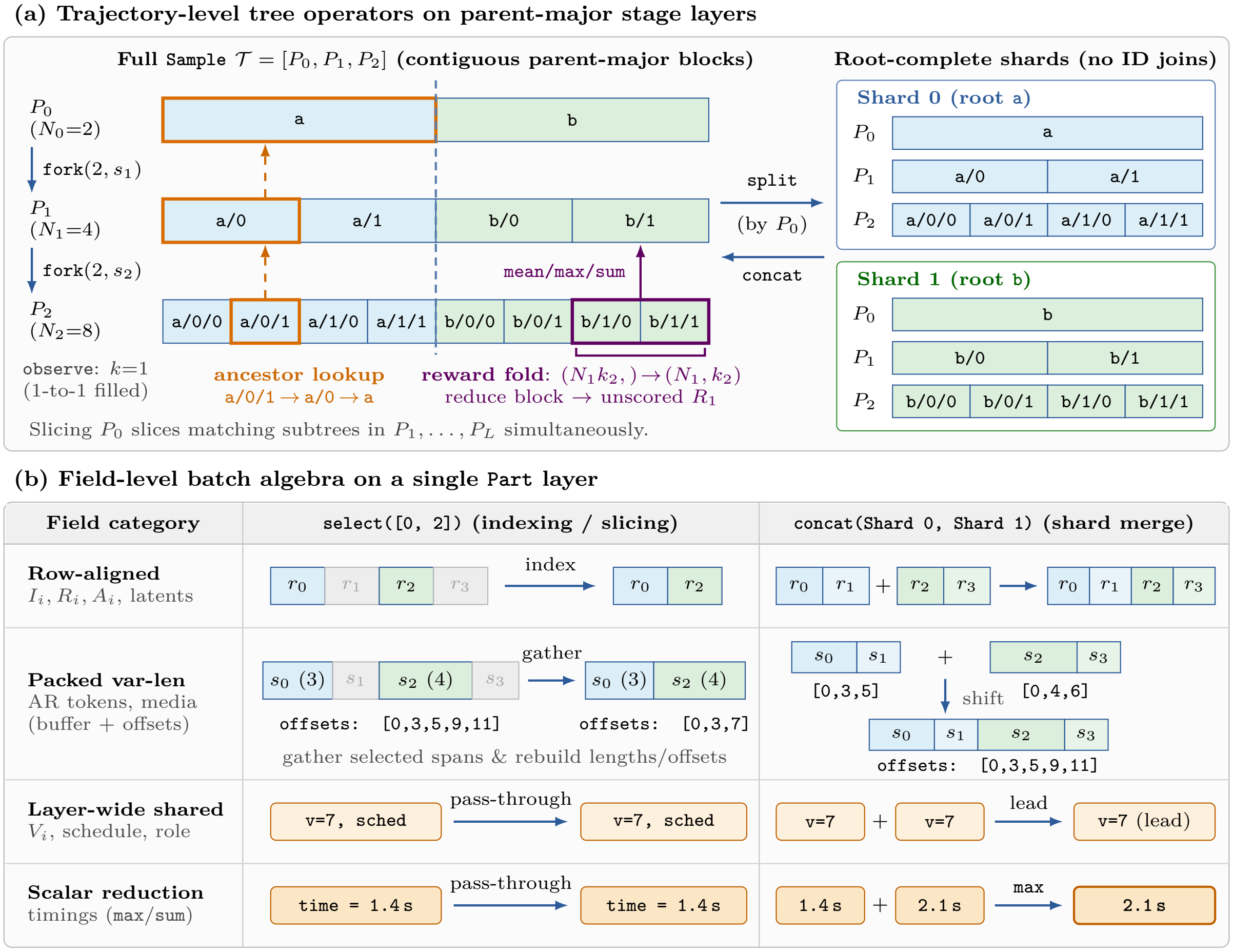
\begin{figure}[t]
\centering
\begin{tikzpicture}[x=1cm,y=1cm,
 every node/.style={font=\scriptsize,align=center},
 arr/.style={-{Latex[length=1.7mm]},thick,draw=unirlblue},
 trace/.style={-{Latex[length=1.7mm]},thick,dashed,draw=orange!80!black},
 fold/.style={-{Latex[length=1.7mm]},thick,draw=violet!75!black},
 panel/.style={draw=gray!55,rounded corners=3pt,fill=gray!3}]

\node[anchor=west,font=\footnotesize\bfseries] at (0.0,0.0) {(a) Trajectory-level tree operators on parent-major stage layers};
\draw[panel] (0.0,-0.28) rectangle (15.80,-5.62);

\node[font=\scriptsize\bfseries] at (5.57,-0.58) {Full \texttt{Sample} $\mathcal{T}=[P_0,P_1,P_2]$ (contiguous parent-major blocks)};

\node[anchor=west,align=left] at (0.20,-1.35) {$P_0$\\{\scriptsize ($N_0{=}2$)}};
\node[anchor=west,align=left] at (0.20,-2.65) {$P_1$\\{\scriptsize ($N_1{=}4$)}};
\node[anchor=west,align=left] at (0.20,-3.95) {$P_2$\\{\scriptsize ($N_2{=}8$)}};

\draw[arr] (0.36,-1.70) -- (0.36,-2.30);
\node[anchor=west,align=left,inner sep=1pt] at (0.46,-2.00) {\texttt{fork}$(2,s_1)$};
\draw[arr] (0.36,-3.00) -- (0.36,-3.60);
\node[anchor=west,align=left,inner sep=1pt] at (0.46,-3.30) {\texttt{fork}$(2,s_2)$};
\node[anchor=west,align=left,text=black!75,inner sep=1pt] at (0.20,-4.72) {\texttt{observe}: $k{=}1$\\(1-to-1 filled)};

\draw[draw=unirlblue,fill=unirlcyan] (2.05,-1.07) rectangle (5.57,-1.63);
\node at (3.81,-1.35) {\texttt{a}};
\draw[draw=unirlblue,fill=unirlgreen] (5.57,-1.07) rectangle (9.09,-1.63);
\node at (7.33,-1.35) {\texttt{b}};

\draw[draw=unirlblue,fill=unirlcyan] (2.05,-2.37) rectangle (3.81,-2.93);
\node at (2.93,-2.65) {\texttt{a/0}};
\draw[draw=unirlblue,fill=unirlcyan] (3.81,-2.37) rectangle (5.57,-2.93);
\node at (4.69,-2.65) {\texttt{a/1}};
\draw[draw=unirlblue,fill=unirlgreen] (5.57,-2.37) rectangle (7.33,-2.93);
\node at (6.45,-2.65) {\texttt{b/0}};
\draw[draw=unirlblue,fill=unirlgreen] (7.33,-2.37) rectangle (9.09,-2.93);
\node at (8.21,-2.65) {\texttt{b/1}};

\foreach \idx/\lbl in {0/{a/0/0},1/{a/0/1},2/{a/1/0},3/{a/1/1}} {
  \pgfmathsetmacro{\xl}{2.05 + \idx*0.88}
  \pgfmathsetmacro{\xr}{\xl + 0.88}
  \pgfmathsetmacro{\xc}{\xl + 0.44}
  \draw[draw=unirlblue,fill=unirlcyan] (\xl,-3.67) rectangle (\xr,-4.23);
  \node[inner sep=0pt] at (\xc,-3.95) {\texttt{\lbl}};
}
\foreach \idx/\lbl in {4/{b/0/0},5/{b/0/1},6/{b/1/0},7/{b/1/1}} {
  \pgfmathsetmacro{\xl}{2.05 + \idx*0.88}
  \pgfmathsetmacro{\xr}{\xl + 0.88}
  \pgfmathsetmacro{\xc}{\xl + 0.44}
  \draw[draw=unirlblue,fill=unirlgreen] (\xl,-3.67) rectangle (\xr,-4.23);
  \node[inner sep=0pt] at (\xc,-3.95) {\texttt{\lbl}};
}

\draw[draw=orange!85!black,very thick] (2.93,-3.67) rectangle (3.81,-4.23);
\draw[draw=orange!85!black,very thick] (2.05,-2.37) rectangle (3.81,-2.93);
\draw[draw=orange!85!black,very thick] (2.05,-1.07) rectangle (5.57,-1.63);
\draw[trace] (3.37,-3.65) -- (3.37,-2.95);
\draw[trace] (3.37,-2.35) -- (3.37,-1.65);
\node[align=center,text=orange!80!black,inner sep=1pt] at (3.81,-4.78) {\textbf{ancestor lookup}\\\texttt{a/0/1}\,$\to$\,\texttt{a/0}\,$\to$\,\texttt{a}};

\draw[draw=violet!75!black,very thick] (7.33,-3.67) rectangle (9.09,-4.23);
\draw[draw=violet!75!black,thick] (7.38,-4.29) -- (7.38,-4.39) -- (9.04,-4.39) -- (9.04,-4.29);
\draw[fold] (8.21,-3.65) -- (8.21,-2.95);
\node[anchor=east,fill=gray!3,inner sep=1pt,text=violet!75!black] at (8.06,-3.30) {\texttt{mean/max/sum}};
\node[align=center,text=violet!75!black,inner sep=1pt] at (7.45,-4.78) {\textbf{reward fold}: $(N_1 k_2,)\!\to\!(N_1,k_2)$\\reduce block $\to$ unscored $R_1$};

\draw[thick,densely dashed,unirlblue!80] (5.57,-0.84) -- (5.57,-4.38);

\node[anchor=west,text=black!75] at (0.20,-5.36) {Slicing $P_0$ slices matching subtrees in $P_1,\ldots,P_L$ simultaneously.};

\draw[arr] (9.24,-2.42) -- node[above=1pt] {\texttt{split}} node[below=1pt,font=\scriptsize] {(by $P_0$)} (10.58,-2.42);
\draw[arr] (10.58,-3.12) -- node[below=1pt] {\texttt{concat}} (9.24,-3.12);

\node[font=\scriptsize\bfseries] at (13.18,-0.58) {Root-complete shards (no ID joins)};

\draw[draw=unirlblue!80,rounded corners=2pt,fill=white] (10.74,-0.84) rectangle (15.62,-3.02);
\node[anchor=west,font=\scriptsize\bfseries,text=unirlblue] at (10.88,-1.08) {Shard 0 (root \texttt{a})};
\node[anchor=east] at (11.38,-1.52) {$P_0$};
\node[anchor=east] at (11.38,-2.08) {$P_1$};
\node[anchor=east] at (11.38,-2.64) {$P_2$};
\draw[draw=unirlblue,fill=unirlcyan] (11.46,-1.31) rectangle (15.46,-1.73);
\node at (13.46,-1.52) {\texttt{a}};
\draw[draw=unirlblue,fill=unirlcyan] (11.46,-1.87) rectangle (13.46,-2.29);
\node at (12.46,-2.08) {\texttt{a/0}};
\draw[draw=unirlblue,fill=unirlcyan] (13.46,-1.87) rectangle (15.46,-2.29);
\node at (14.46,-2.08) {\texttt{a/1}};
\foreach \idx/\lbl in {0/{a/0/0},1/{a/0/1},2/{a/1/0},3/{a/1/1}} {
  \pgfmathsetmacro{\xl}{11.46 + \idx*1.00}
  \pgfmathsetmacro{\xr}{\xl + 1.00}
  \pgfmathsetmacro{\xc}{\xl + 0.50}
  \draw[draw=unirlblue,fill=unirlcyan] (\xl,-2.43) rectangle (\xr,-2.85);
  \node[inner sep=0pt] at (\xc,-2.64) {\texttt{\lbl}};
}

\draw[draw=green!45!black!80,rounded corners=2pt,fill=white] (10.74,-3.18) rectangle (15.62,-5.36);
\node[anchor=west,font=\scriptsize\bfseries,text=green!40!black] at (10.88,-3.42) {Shard 1 (root \texttt{b})};
\node[anchor=east] at (11.38,-3.86) {$P_0$};
\node[anchor=east] at (11.38,-4.42) {$P_1$};
\node[anchor=east] at (11.38,-4.98) {$P_2$};
\draw[draw=unirlblue,fill=unirlgreen] (11.46,-3.65) rectangle (15.46,-4.07);
\node at (13.46,-3.86) {\texttt{b}};
\draw[draw=unirlblue,fill=unirlgreen] (11.46,-4.21) rectangle (13.46,-4.63);
\node at (12.46,-4.42) {\texttt{b/0}};
\draw[draw=unirlblue,fill=unirlgreen] (13.46,-4.21) rectangle (15.46,-4.63);
\node at (14.46,-4.42) {\texttt{b/1}};
\foreach \idx/\lbl in {0/{b/0/0},1/{b/0/1},2/{b/1/0},3/{b/1/1}} {
  \pgfmathsetmacro{\xl}{11.46 + \idx*1.00}
  \pgfmathsetmacro{\xr}{\xl + 1.00}
  \pgfmathsetmacro{\xc}{\xl + 0.50}
  \draw[draw=unirlblue,fill=unirlgreen] (\xl,-4.77) rectangle (\xr,-5.19);
  \node[inner sep=0pt] at (\xc,-4.98) {\texttt{\lbl}};
}

\node[anchor=west,font=\footnotesize\bfseries] at (0.0,-6.00) {(b) Field-level batch algebra on a single \texttt{Part} layer};
\draw[panel] (0.0,-6.28) rectangle (15.80,-12.02);

\fill[gray!12] (0.02,-6.30) rectangle (15.78,-6.82);
\draw[gray!55] (0.0,-6.82) -- (15.80,-6.82);
\draw[gray!45] (3.08,-6.28) -- (3.08,-12.02);
\draw[gray!45] (9.74,-6.28) -- (9.74,-12.02);

\node[font=\scriptsize\bfseries] at (1.54,-6.56) {Field category};
\node[font=\scriptsize\bfseries] at (6.41,-6.56) {\texttt{select([0, 2])} (indexing / slicing)};
\node[font=\scriptsize\bfseries] at (12.77,-6.56) {\texttt{concat(Shard 0, Shard 1)} (shard merge)};

\node[anchor=west,align=left] at (0.18,-7.36) {\textbf{Row-aligned}\\{\color{black!70}$I_i, R_i, A_i$, latents}};

\draw[draw=unirlblue,fill=unirlcyan] (3.44,-7.12) rectangle (4.14,-7.60); \node at (3.79,-7.36) {$r_0$};
\draw[draw=gray!55,fill=gray!14] (4.14,-7.12) rectangle (4.84,-7.60); \node[text=gray!70] at (4.49,-7.36) {$r_1$};
\draw[draw=unirlblue,fill=unirlgreen] (4.84,-7.12) rectangle (5.54,-7.60); \node at (5.19,-7.36) {$r_2$};
\draw[draw=gray!55,fill=gray!14] (5.54,-7.12) rectangle (6.24,-7.60); \node[text=gray!70] at (5.89,-7.36) {$r_3$};
\draw[arr] (6.46,-7.36) -- node[above=2pt] {index} (7.64,-7.36);
\draw[draw=unirlblue,fill=unirlcyan] (7.86,-7.12) rectangle (8.56,-7.60); \node at (8.21,-7.36) {$r_0$};
\draw[draw=unirlblue,fill=unirlgreen] (8.56,-7.12) rectangle (9.26,-7.60); \node at (8.91,-7.36) {$r_2$};

\draw[draw=unirlblue,fill=unirlcyan] (9.96,-7.12) rectangle (10.56,-7.60); \node at (10.26,-7.36) {$r_0$};
\draw[draw=unirlblue,fill=unirlcyan!65] (10.56,-7.12) rectangle (11.16,-7.60); \node at (10.86,-7.36) {$r_1$};
\node at (11.34,-7.36) {$+$};
\draw[draw=unirlblue,fill=unirlgreen] (11.52,-7.12) rectangle (12.12,-7.60); \node at (11.82,-7.36) {$r_2$};
\draw[draw=unirlblue,fill=unirlgreen!65] (12.12,-7.12) rectangle (12.72,-7.60); \node at (12.42,-7.36) {$r_3$};
\draw[arr] (12.84,-7.36) -- (13.34,-7.36);
\draw[draw=unirlblue,fill=unirlcyan] (13.46,-7.12) rectangle (14.00,-7.60); \node at (13.73,-7.36) {$r_0$};
\draw[draw=unirlblue,fill=unirlcyan!65] (14.00,-7.12) rectangle (14.54,-7.60); \node at (14.27,-7.36) {$r_1$};
\draw[draw=unirlblue,fill=unirlgreen] (14.54,-7.12) rectangle (15.08,-7.60); \node at (14.81,-7.36) {$r_2$};
\draw[draw=unirlblue,fill=unirlgreen!65] (15.08,-7.12) rectangle (15.62,-7.60); \node at (15.35,-7.36) {$r_3$};

\draw[gray!35] (0.0,-7.90) -- (15.80,-7.90);

\node[anchor=west,align=left] at (0.18,-8.88) {\textbf{Packed var-len}\\{\color{black!70}AR tokens, media}\\{\color{black!70}(buffer + offsets)}};

\draw[draw=unirlblue,fill=unirlcyan] (3.34,-8.34) rectangle (4.24,-8.82); \node at (3.79,-8.58) {$s_0$ (3)};
\draw[draw=gray!55,fill=gray!14] (4.24,-8.34) rectangle (4.84,-8.82); \node[text=gray!70] at (4.54,-8.58) {$s_1$};
\draw[draw=unirlblue,fill=unirlgreen] (4.84,-8.34) rectangle (6.04,-8.82); \node at (5.44,-8.58) {$s_2$ (4)};
\draw[draw=gray!55,fill=gray!14] (6.04,-8.34) rectangle (6.64,-8.82); \node[text=gray!70] at (6.34,-8.58) {$s_3$};
\node at (4.99,-9.14) {\texttt{offsets: [0,3,5,9,11]}};

\draw[arr] (6.76,-8.58) -- node[above=3pt] {gather} (7.38,-8.58);

\draw[draw=unirlblue,fill=unirlcyan] (7.50,-8.34) rectangle (8.38,-8.82); \node at (7.94,-8.58) {$s_0$ (3)};
\draw[draw=unirlblue,fill=unirlgreen] (8.38,-8.34) rectangle (9.56,-8.82); \node at (8.97,-8.58) {$s_2$ (4)};
\node at (8.53,-9.14) {\texttt{offsets: [0,3,7]}};
\node[text=black!70] at (6.46,-9.58) {gather selected spans \& rebuild lengths/offsets};

\draw[draw=unirlblue,fill=unirlcyan] (10.16,-8.08) rectangle (11.00,-8.48); \node at (10.58,-8.28) {$s_0$};
\draw[draw=unirlblue,fill=unirlcyan!65] (11.00,-8.08) rectangle (11.56,-8.48); \node at (11.28,-8.28) {$s_1$};
\node at (10.86,-8.72) {\texttt{[0,3,5]}};
\node at (12.14,-8.28) {$+$};
\draw[draw=unirlblue,fill=unirlgreen] (12.72,-8.08) rectangle (13.84,-8.48); \node at (13.28,-8.28) {$s_2$};
\draw[draw=unirlblue,fill=unirlgreen!65] (13.84,-8.08) rectangle (14.40,-8.48); \node at (14.12,-8.28) {$s_3$};
\node at (13.56,-8.72) {\texttt{[0,4,6]}};

\draw[arr] (12.14,-8.56) -- (12.14,-9.02);
\node[anchor=west,text=black!70] at (12.24,-8.80) {shift};

\draw[draw=unirlblue,fill=unirlcyan] (11.16,-9.08) rectangle (12.00,-9.48); \node at (11.58,-9.28) {$s_0$};
\draw[draw=unirlblue,fill=unirlcyan!65] (12.00,-9.08) rectangle (12.56,-9.48); \node at (12.28,-9.28) {$s_1$};
\draw[draw=unirlblue,fill=unirlgreen] (12.56,-9.08) rectangle (13.68,-9.48); \node at (13.12,-9.28) {$s_2$};
\draw[draw=unirlblue,fill=unirlgreen!65] (13.68,-9.08) rectangle (14.24,-9.48); \node at (13.96,-9.28) {$s_3$};
\node at (12.70,-9.68) {\texttt{offsets: [0,3,5,9,11]}};

\draw[gray!35] (0.0,-9.86) -- (15.80,-9.86);

\node[anchor=west,align=left] at (0.18,-10.40) {\textbf{Layer-wide shared}\\{\color{black!70}$V_i$, schedule, role}};

\draw[draw=orange!75!black,rounded corners=2pt,fill=unirlorange!60] (3.44,-10.16) rectangle (5.64,-10.64);
\node at (4.54,-10.40) {\texttt{v=7, sched}};
\draw[arr] (5.80,-10.40) -- node[above=1pt] {pass-through} (7.28,-10.40);
\draw[draw=orange!75!black,rounded corners=2pt,fill=unirlorange!60] (7.44,-10.16) rectangle (9.58,-10.64);
\node at (8.51,-10.40) {\texttt{v=7, sched}};

\draw[draw=orange!75!black,rounded corners=2pt,fill=unirlorange!60] (9.96,-10.16) rectangle (11.10,-10.64);
\node at (10.53,-10.40) {\texttt{v=7}};
\node at (11.30,-10.40) {$+$};
\draw[draw=orange!75!black,rounded corners=2pt,fill=unirlorange!60] (11.50,-10.16) rectangle (12.64,-10.64);
\node at (12.07,-10.40) {\texttt{v=7}};
\draw[arr] (12.78,-10.40) -- node[above=1pt] {lead} (13.66,-10.40);
\draw[draw=orange!75!black,rounded corners=2pt,fill=unirlorange!60] (13.80,-10.16) rectangle (15.62,-10.64);
\node at (14.71,-10.40) {\texttt{v=7} (lead)};

\draw[gray!35] (0.0,-10.94) -- (15.80,-10.94);

\node[anchor=west,align=left] at (0.18,-11.48) {\textbf{Scalar reduction}\\{\color{black!70}timings (\texttt{max}/\texttt{sum})}};

\draw[draw=orange!75!black,rounded corners=2pt,fill=unirlorange] (3.44,-11.24) rectangle (5.64,-11.72);
\node at (4.54,-11.48) {\texttt{time = 1.4\,s}};
\draw[arr] (5.80,-11.48) -- node[above=1pt] {pass-through} (7.28,-11.48);
\draw[draw=orange!75!black,rounded corners=2pt,fill=unirlorange] (7.44,-11.24) rectangle (9.58,-11.72);
\node at (8.51,-11.48) {\texttt{time = 1.4\,s}};

\draw[draw=orange!75!black,rounded corners=2pt,fill=unirlorange] (9.96,-11.24) rectangle (11.10,-11.72);
\node at (10.53,-11.48) {\texttt{1.4\,s}};
\node at (11.30,-11.48) {$+$};
\draw[draw=orange!75!black,rounded corners=2pt,fill=unirlorange] (11.50,-11.24) rectangle (12.64,-11.72);
\node at (12.07,-11.48) {\texttt{2.1\,s}};
\draw[arr] (12.78,-11.48) -- node[above=1pt] {\texttt{max}} (13.66,-11.48);
\draw[draw=orange!75!black,thick,rounded corners=2pt,fill=unirlorange] (13.80,-11.24) rectangle (15.62,-11.72);
\node at (14.71,-11.48) {\textbf{\texttt{2.1\,s}}};

\end{tikzpicture}
\caption{Trajectory-level tree operators and single-layer batch algebra. (a)~A \texttt{Sample} stores a forest of prompt-rooted trees as contiguous parent-major stage layers $[P_0,P_1,P_2]$: \texttt{fork} expands each parent row into $k$ contiguous child slots (and \texttt{observe} appends a 1-to-1 filled layer), ancestor lookup follows slash-delimited lineage paths upward, backward reward folding reshapes contiguous child blocks to reduce into unscored parents, and whole-tree \texttt{split}/\texttt{concat} partitions complete root subtrees across all layers without ID joins. (b)~Within a \texttt{Part}, recursive \texttt{select} and \texttt{concat} dispatch by field category across row-aligned, packed variable-length (rebuilding cumulative offsets), layer-wide shared, and scalar reduction fields.}
\label{fig:tree-operators}
\end{figure}

Sections~\ref{sec:trajectory} and~\ref{sec:execution} rely on trajectory-level operators to expand multi-stage requests, resolve ancestor context, fold leaf rewards back to upstream layers, and partition batches across workers without manual ID joins (Figure~\ref{fig:tree-operators}). Below we specify how these operators act on $\mathcal{T}=[P_0,\ldots,P_L]$ (writing $N_i$ for the row count of $P_i$) under the invariants in Appendix~\ref{app:representation}.

\paragraph{Forward expansion and ancestor lookup.}
Two operators extend a trajectory along its depth axis: \texttt{fork}$(k, s)$ appends an unfilled generation layer $P_i$ of size $N_i = k N_{i-1}$ by expanding each parent row in $P_{i-1}$ into $k$ contiguous child slots under stage sampling configuration $s$, whereas \texttt{observe} appends a populated one-to-one non-generated layer ($N_i = N_{i-1}$, e.g., tool or environment feedback in Appendix~\ref{app:instantiations}). During generation at layer $P_i$, ancestor lookup traces each row's slash-delimited path in $I_i$ back through $P_0,\ldots,P_{i-1}$ to gather modality-tagged primitives along its ancestor chain (such as pairing each image slot in $P_2$ with its rewrite in $P_1$ and root prompt in $P_0$), while scoring similarly packages frontier outputs with their ancestor turns.

\paragraph{Backward reward folding and ancestor-scoped credit.}
Once frontier scalar rewards $R_L$ are attached, backward reward propagation sweeps from $P_L$ to $P_0$: any parent layer $P_{i-1}$ that already carries explicit scores is left unchanged, while an unscored parent layer receives the reduction (mean, maximum, or sum) of its contiguous child block after reshaping $R_i$ from $(N_{i-1} k_i,)$ to $(N_{i-1}, k_i)$ (with $k_i = N_i / N_{i-1}$, including $k_i=1$ across \texttt{observe} layers). On each trainable layer $P_i$, group-relative advantage estimation truncates each row's lineage path in $I_i$ to a chosen ancestor depth $d < i$ (defaulting to immediate parents $d=i-1$, or configurable to an earlier ancestor such as root prompts $d=0$) to form contiguous, uniform-size descendant groups, centers finite rewards (assigning zero to non-finite entries), and applies optional group or global scale normalization according to the configured objective.

\paragraph{Field-level batch algebra.}
At the single-layer level (Figure~\ref{fig:tree-operators}(b)), recursive batch operators (selection, slicing, repetition, and concatenation) transform a \texttt{Part} and its nested batch records according to the field annotations in Appendix~\ref{app:representation}: row-aligned tensors and lists are indexed or concatenated along their leading dimension, packed variable-length payloads gather or concatenate spans in contiguous storage while rebuilding per-row lengths and cumulative offsets, and layer-wide shared fields pass through unchanged. Scalar reduction fields pass through unchanged under selection or slicing and combine via their declared reduction (\texttt{max}, \texttt{min}, \texttt{sum}, or \texttt{mean}) during concatenation---such as taking the maximum across shard timing gauges---while device transfers recursively traverse underlying tensor leaves.

\paragraph{Whole-tree partitioning and training-shard projection.}
At the trajectory level (Figure~\ref{fig:tree-operators}(a)), partitioning, slicing, and selection on \texttt{Sample} index complete root trees at $P_0$, slicing or gathering the corresponding descendant subtrees across every layer $P_1,\ldots,P_L$ simultaneously, while concatenation reassembles compatible root-tree shards in shard order, preserving exact stage-layer payloads across round trips (Appendix~\ref{app:correctness}). Data-parallel rollout and scoring scatter a \texttt{Sample} along complete-root boundaries; once any order-sensitive group credit has been computed, each trainable stage dispatches its arranged \texttt{Part} shard to the training role, where the stage update consumes $(C_i,Z_i,A_i)$ and may perform row-level scattering or sequence-length balancing (Appendix~\ref{app:roles}).

\subsection{Stage and algorithm contract}
\label{app:algorithms}

Section~\ref{sec:fold} decouples architecture-specific replay, objective evaluation, and optimizer orchestration across each trainable layer $P_i$. Concretely, the training stack, stage algorithm, and model-stage adapter coordinate through a three-phase update protocol and explicit objective requirements.

\paragraph{Update protocol and execution invariants.}
Given an arranged worker shard of a trainable layer $P_i$, the training stack partitions the shard into microbatches and executes a stage update in three phases: (i)~\emph{replay and anchor preparation} optionally runs forward-only passes across the planned microbatches under the pre-update parameters to populate missing replay statistics (such as critic value predictions) or freeze old-policy log-probability anchors; (ii)~\emph{shard-level signal derivation} consumes the full shard and row metadata $M_i$ after anchor preparation to construct shard-wide learning targets prior to parameter updates (such as computing token-level GAE returns and advantages from prepared critic values); and (iii)~\emph{microbatch objective evaluation} computes the scaled RL loss on $(C_i,Z_i,A_i)$ and runs the backward pass over each microbatch, after which the training backend synchronizes gradients, aggregates metrics, and steps the optimizer (updating any auxiliary EMA shadow policy required by the objective). Performing multiple optimizer updates per rollout batch requires an objective with explicit off-policy anchor support and single-layer gradient accumulation, ensuring that importance ratios remain well-defined across updates rather than mixing multiple stage layers inside one multi-epoch accumulation window. In multi-stage workflows, separate autoregressive and diffusion models maintain independent optimizers, whereas shared-backbone models coordinate stage losses under a single optimizer schedule (Table~\ref{tab:stage-coverage}).

\paragraph{Objective-specific requirements.}
Concrete objectives declare distinct requirements across replay state $Z_i$, model-stage operations, and auxiliary machinery:
\begin{itemize}[leftmargin=*,topsep=2pt,itemsep=2pt]
\item \textbf{Autoregressive objectives.} Group-relative objectives such as GRPO~\citep{shao2024deepseekmath} and DRPO~\citep{yao2026rethinking} consume packed token sequences, masks, rollout or recomputed old-policy log probabilities, and group advantages $A_i$, requiring packed token log-probability replay from the AR adapter. Token-level PPO~\citep{schulman2017ppo} additionally requires value-head replay to populate critic values during replay preparation, from which shard-level preparation derives packed token-level advantages and returns via GAE, whereas supervised and teacher-distillation objectives consume $(C_i,Z_i)$ without using trajectory advantages $A_i$.
\item \textbf{Reverse-transition diffusion (FlowGRPO)~\citep{liu2025flowgrpo}.} Consumes recorded latent states, selected SDE transition indices, and the shared noise schedule in $Z_i$, requiring the diffusion adapter to replay transition log probabilities (plus previous-state means and a LoRA-disabled reference forward pass when KL regularization is nonzero). During anchor preparation, it freezes either a rollout-sourced or trainer-recomputed old-policy anchor, the latter making the initial replay ratio identically one under matching computation.
\item \textbf{Forward-process diffusion (DiffusionNFT)~\citep{zheng2025diffusionnft}.} Consumes clean generated latents in $Z_i$ rather than reverse-sampling trajectories, constructs forward-noised inputs, and requires single-step noise prediction at a specified noisy state and schedule value alongside EMA-shadow policy evaluation (and optional base-reference regularization).
\end{itemize}
Reusing an objective across architectures therefore requires both a compatible replay record $Z_i$ and any adapter operations or auxiliary models declared in the stage contract.

\subsection{Instantiations and exceptions}
\label{app:instantiations}

Table~\ref{tab:stage-coverage} summarizes the stage-interface instantiations and their experimental coverage in this paper. The exceptions below explain where tree layout or episode handling modifies the fixed-stage contract.

\begin{table}[t]
\centering\small
\caption{Stage-interface instantiations and experimental coverage in this paper.}
\label{tab:stage-coverage}
\begin{tabularx}{\textwidth}{@{}L{0.20\textwidth}L{0.33\textwidth}Y@{}}
\toprule
Instantiation & Specialized computation & Coverage in this paper \\
\midrule
Single-stage AR & Token replay and group-relative objectives; optional critic/GAE path & Math reasoning and autoregressive systems studies exercise GRPO/DRPO recipes; critic/GAE is implemented as an optional path. \\\addlinespace[5pt]
Single-stage diffusion & Sparse transition replay for FlowGRPO; forward-noising operations for NFT & SD3.5-Medium, HunyuanImage-3.0, MiniMax-H3, and diffusion systems studies exercise FlowGRPO-family recipes. \\\addlinespace[5pt]
Separate-model composition & AR rewrites condition diffusion outputs; separate training tracks & Composed prompt--rewrite--image study trains diffusion behind a frozen rewriter. \\\addlinespace[5pt]
Shared-backbone composition & Both stage losses coordinated on shared parameters & Coordinated dual-track support is implemented; the evaluated HunyuanImage-3.0 run exercises single-stage diffusion. \\\addlinespace[5pt]
Agentic interaction & Branch-one episodes alternate generated actions and environment observations & Variable-depth episode handling is implemented but is outside the reported learning benchmarks. \\
\bottomrule
\end{tabularx}
\end{table}

\paragraph{Permutation after credit.}
In AR training, group credit can precede optional token-length shard balancing. The permutation keeps row-associated advantages and replay information aligned while intentionally breaking sibling contiguity. A later per-sequence GAE computation is invariant to the order of other sequences, but a later group reduction is not. In diffusion, selected transition indices and the schedule identify which latent states are replayed; the algorithm and model adapter retain their own estimator and numerical conventions.

\paragraph{Variable-depth episodes.}
The agentic path stores one branch-one \texttt{Sample} per episode. Episodes sharing a prompt can have different depths and repeated root identities across separate containers; they are not concatenated into an arbitrarily ragged fixed-depth \texttt{Sample}. The trainer groups episodes by prompt, assigns episode credit and flattens generated turns for learning, with turns inheriting their episode's advantage. Environment observations contribute conditioning without becoming policy-generated training targets. Lineage here records interaction history, whereas the grouping for credit is across episodes.

\FloatBarrier

\section{Distributed execution and validation}
\label{app:execution}

This appendix details the distributed execution described in Section~\ref{sec:execution}: role placement and tensor transport (Appendix~\ref{app:roles}), memory residency and weight publication (Appendix~\ref{app:residency}), asynchronous coordination, including staleness accounting and failure handling (Appendix~\ref{app:async}), and the rollout--replay checks on which the learning results in Section~\ref{sec:learning} rely (Appendix~\ref{app:correctness}).

\subsection{Roles, dispatch and transport}
\label{app:roles}

Section~\ref{sec:execution} routes multi-stage trajectories across rollout, scoring, and training roles while keeping dense payloads on distributed workers. Below we specify how the runtime maps roles onto GPU slots, dispatches batches across parallel worker groups, and resolves worker-resident tensors across role boundaries.

\paragraph{GPU allocations and worker slots.}
The placement manager creates one strict-packed Ray placement group per node, starting with one worker slot per GPU and allocating additional fractional-GPU slots on demand up to a configured per-device limit. Top-level GPU allocations draw from unclaimed GPUs in the device pool, nested sub-allocations partition their parent allocation's devices, and allocations over disjoint device sets form separate GPU slabs. Roles sharing a slot access in-process siblings directly, whereas isolated slots on the same GPUs run in separate processes and communicate through a multi-slot transport. Together, GPU allocations and worker slots express the three deployment regimes in Section~\ref{sec:execution}: in-process train-side rollout shares a worker slot and live model with training, colocated serving shares GPUs in either the same slot or isolated time-shared slots, and disaggregated execution places roles on separate GPU slabs.

\paragraph{Role handles, parallel dispatch, and collection.}
Each distributed role exposes a coordinator-side handle backed by worker replicas configured with data- (DP), tensor-, pipeline-, sequence-, and expert-parallel rank metadata. Behind the rollout role interface, train-side execution and dedicated serving adapters (vLLM, SGLang, vLLM-Omni, SGLang-Diffusion, and FastVideo) implement distinct generation paths under uniform dispatch semantics. Lifecycle calls broadcast across selected workers and return per-worker results so the coordinator can verify agreement. Data-parallel scatter calls partition an evenly divisible batch across DP groups---splitting complete \texttt{Sample} root trees for rollout and scoring, or rows of an arranged training \texttt{Part} for policy updates (Appendix~\ref{app:operators})---while replicating non-batched auxiliary arguments. All ranks required by a training collective participate even when only a designated head rank returns a payload; DP collection gathers one primary result per shard from the tensor- and sequence-parallel head at the final pipeline stage and merges structured fields across shards.

\paragraph{Lazy tensor references and transport backends.}
Before a worker returns a shard to the coordinator, dense tensor leaves are stored in the configured transport backend and replaced with lightweight \texttt{TensorRef} handles recording storage keys or object handles, ordered row-slice spans, and shape, dtype, and device metadata. Enclosing packed variable-length fields retain their per-row lengths, cumulative offsets, or media shapes alongside those handles. Coordinator-side selection and slicing update span metadata without copying dense payloads: contiguous index ranges coalesce, whereas strided or non-contiguous selections produce multiple disjoint spans (Appendix~\ref{app:correctness}). Explicit shape-changing or permutation operations materialize and re-store transformed tensors on workers, while coordinator reads of rewards or other small fields materialize only those scalar vectors. Before a destination worker executes, the trajectory data plane---configured independently of weight publication (Appendix~\ref{app:residency}) and benchmarked in Appendix~\ref{app:systems-pilots}---transfers any non-local spans and reconstructs dense tensors inside the structured batch. When concatenating shards of unequal sequence or media width, reconstruction zero-pads along the variable-length dimension while requiring matching trailing shapes. Three trajectory stores are supported:
\begin{itemize}[leftmargin=*,topsep=2pt,itemsep=2pt]
\item \textbf{Colocated store (\texttt{colocate\_store}):} keeps GPU tensors in an in-process worker registry for zero-copy same-slot lookup (with NCCL transfers across single-slot GPUs) while backing host-CPU tensors through the Ray Object Store.
\item \textbf{Per-GPU store (\texttt{gpu\_store}):} tracks reference-counted ownership in a per-GPU tensor service, moving slices via CUDA IPC across isolated slots on the same GPU and via NCCL for cross-GPU device-to-device transfers.
\item \textbf{Buffer store (\texttt{TransferQueue}):} provides alternative in-memory and Mooncake-backed~\citep{qin2024mooncake} trajectory storage paths.
\end{itemize}

\paragraph{Scoring role boundary.}
Scoring roles receive root-complete \texttt{Sample} shards under the same dispatch and \texttt{TensorRef} protocol. Each worker constructs evaluation requests from decoded frontier outputs ($X_L$), non-text ancestor primitives, row and group identities, metadata, and original or intermediate prompt views, before attaching scalar and component rewards to the matching frontier rows; prompt-based backends evaluate the immediate generation prompt by default unless configured to score against the original root request. Scorer placement and environment-isolation modes are detailed in Appendix~\ref{sec:reward}, together with optional microbatched inline pipelining (\texttt{RewardStack}), which overlaps background reward evaluation of completed microbatches with serial microbatch generation when rollout and a resident scorer share a single-rank worker slot.

\FloatBarrier
\subsection{Memory residency and weight publication}
\label{app:residency}

\begin{sidewaysfigure}
\centering
\resizebox{\linewidth}{!}{%
\begin{tikzpicture}[x=1cm,y=1cm,
 hdr/.style={draw=gray!55,fill=gray!10,rounded corners=2pt,minimum height=6.4mm,font=\footnotesize\bfseries,inner sep=1.5pt,align=center},
 pbox/.style={rounded corners=2pt,minimum height=8.4mm,font=\scriptsize,align=center,inner sep=1.2pt},
 sbox/.style={rounded corners=1.8pt,minimum height=6.2mm,font=\scriptsize,align=center,inner sep=1.0pt},
 tr/.style={pbox,draw=unirlblue,fill=unirlcyan!75},
 trgen/.style={pbox,draw=unirlblue,thick,fill=unirlcyan},
 ro/.style={pbox,draw=green!45!black,fill=unirlgreen},
 row/.style={pbox,draw=green!45!black,fill=unirlgreen!50},
 rw/.style={pbox,draw=orange!75!black,fill=unirlorange},
 pk/.style={pbox,draw=red!70!black,thick,fill=red!12},
 pklow/.style={pbox,draw=violet!70!black,thick,fill=violet!11},
 cpu/.style={pbox,draw=gray!65,densely dashed,fill=gray!8},
 str/.style={sbox,draw=unirlblue,fill=unirlcyan!75},
 sro/.style={sbox,draw=green!45!black,fill=unirlgreen},
 srow/.style={sbox,draw=green!45!black,fill=unirlgreen!50},
 srw/.style={sbox,draw=orange!75!black,fill=unirlorange},
 spklow/.style={sbox,draw=violet!70!black,thick,fill=violet!11},
 scpu/.style={sbox,draw=gray!65,densely dashed,fill=gray!8}]


\node[anchor=west,font=\footnotesize\bfseries,text=black!75,text width=4.30cm,align=left,inner sep=0pt] at (0.0,0.0) {Regime / Schedule};
\node[hdr,minimum width=5.08cm,text width=4.92cm,anchor=west] at (4.46,0.0) {1. Prepare \& Publish};
\node[hdr,minimum width=2.50cm,text width=2.36cm,anchor=west] at (9.60,0.0) {2. Generate};
\node[hdr,minimum width=3.00cm,text width=2.86cm,anchor=west] at (12.16,0.0) {3. Post \& Score};
\node[hdr,minimum width=2.00cm,text width=1.86cm,anchor=west] at (15.22,0.0) {4. Update};
\node[anchor=west,font=\footnotesize\bfseries,text=black!75,text width=5.40cm,align=left,inner sep=0pt] at (17.40,0.0) {Policy / Serving Residency};

\foreach \gx in {9.57,12.13,15.19} {
  \draw[gray!38,densely dotted] (\gx,-0.38) -- (\gx,-7.76);
}

\node[anchor=west,text width=4.30cm,align=left,inner sep=0pt] at (0.0,-0.88)
  {{\footnotesize\bfseries T1. Train-side live}\\[-1pt]{\scriptsize Diff., PE, 1-eng.\ Unified}};
\node[tr,minimum width=5.08cm,text width=4.92cm,anchor=west] at (4.46,-0.88) {Live FSDP shards\\[-1pt](opt.\ EMA shadow swap)};
\node[trgen,minimum width=2.50cm,text width=2.36cm,anchor=west] at (9.60,-0.88) {Generate live\\[-1pt](inference mode)};
\node[rw,minimum width=3.00cm,text width=2.86cm,anchor=west] at (12.16,-0.88) {Score frontier\\[-1pt](Train stays on GPU)};
\node[tr,minimum width=2.00cm,text width=1.86cm,anchor=west] at (15.22,-0.88) {Replay \&\\[-1pt]Opt step};
\node[anchor=west,text width=5.40cm,align=left,inner sep=0pt] at (17.40,-0.88)
  {{\footnotesize\bfseries $\text{Train}(M{+}O)$ throughout}\\[-1pt]{\scriptsize No serving engine or trainer offload}};

\draw[gray!55] (0.0,-1.44) -- (22.76,-1.44);

\node[anchor=west,text width=4.30cm,align=left,inner sep=0pt] at (0.0,-2.00)
  {{\footnotesize\bfseries C1. Default monolithic}\\[-1pt]{\scriptsize AR fallback, Agentic, PE}};
\node[pk,minimum width=3.40cm,text width=3.26cm,anchor=west] at (4.46,-2.00) {Wake($W{+}\text{KV}$) + Sync\\[-1pt](Train + full Engine)};
\node[cpu,minimum width=1.62cm,text width=1.48cm,anchor=west] at (7.92,-2.00) {Offload$^*$\\[-1pt]Train};
\node[ro,minimum width=2.50cm,text width=2.36cm,anchor=west] at (9.60,-2.00) {Generate\\[-1pt]($W{+}\text{KV}$)};
\node[cpu,minimum width=1.66cm,text width=1.52cm,anchor=west] at (12.16,-2.00) {Sleep $\to$\\[-1pt]Onload$^*$};
\node[rw,minimum width=1.28cm,text width=1.14cm,anchor=west] at (13.88,-2.00) {Score};
\node[tr,minimum width=2.00cm,text width=1.86cm,anchor=west] at (15.22,-2.00) {Replay \&\\[-1pt]Opt step};
\node[anchor=west,text width=5.40cm,align=left,inner sep=0pt] at (17.40,-2.00)
  {{\footnotesize\bfseries Sync: $\text{Train}(M{+}O){+}\text{Eng}(W{+}\text{KV})$}\\[-1pt]{\scriptsize $^*$When host offload is enabled}};

\node[anchor=west,text width=4.30cm,align=left,inner sep=0pt] at (0.0,-3.06)
  {{\footnotesize\bfseries C2. Staged wake}\\[-1pt]{\scriptsize SPMD AR + SGLang}};
\node[pklow,minimum width=2.16cm,text width=2.02cm,anchor=west] at (4.46,-3.06) {Wake($W$)\\[-1pt]+ Sync};
\node[cpu,minimum width=1.38cm,text width=1.24cm,anchor=west] at (6.68,-3.06) {Offload\\[-1pt]Train};
\node[row,minimum width=1.42cm,text width=1.28cm,anchor=west] at (8.12,-3.06) {Wake\\[-1pt](+KV)};
\node[ro,minimum width=2.50cm,text width=2.36cm,anchor=west] at (9.60,-3.06) {Generate\\[-1pt]($W{+}\text{KV}$)};
\node[cpu,minimum width=1.66cm,text width=1.52cm,anchor=west] at (12.16,-3.06) {Sleep $\to$\\[-1pt]Onload};
\node[rw,minimum width=1.28cm,text width=1.14cm,anchor=west] at (13.88,-3.06) {Score};
\node[tr,minimum width=2.00cm,text width=1.86cm,anchor=west] at (15.22,-3.06) {Replay \&\\[-1pt]Opt step};
\node[anchor=west,text width=5.40cm,align=left,inner sep=0pt] at (17.40,-3.06)
  {{\footnotesize\bfseries Sync: $\text{Train}(M{+}O){+}\text{Eng}(W)$}\\[-1pt]{\scriptsize Defers KV/graphs until offloaded}};

\node[anchor=west,text width=4.30cm,align=left,inner sep=0pt] at (0.0,-4.12)
  {{\footnotesize\bfseries C3. Split offload + IPC}\\[-1pt]{\scriptsize SPMD AR + native vLLM}};
\node[cpu,minimum width=1.18cm,text width=1.06cm,anchor=west] at (4.46,-4.12) {Offload\\[-1pt]Opt};
\node[pklow,minimum width=1.48cm,text width=1.34cm,anchor=west] at (5.69,-4.12) {Wake($W$)\\[-1pt]+ IPC};
\node[cpu,minimum width=1.14cm,text width=1.02cm,anchor=west] at (7.22,-4.12) {Offload\\[-1pt]Shard};
\node[row,minimum width=1.13cm,text width=1.01cm,anchor=west] at (8.41,-4.12) {Wake\\[-1pt](+KV)};
\node[ro,minimum width=2.50cm,text width=2.36cm,anchor=west] at (9.60,-4.12) {Generate\\[-1pt]($W{+}\text{KV}$)};
\node[cpu,minimum width=1.66cm,text width=1.52cm,anchor=west] at (12.16,-4.12) {Sleep$^\dagger$ $\to$\\[-1pt]Onload};
\node[rw,minimum width=1.28cm,text width=1.14cm,anchor=west] at (13.88,-4.12) {Score};
\node[tr,minimum width=2.00cm,text width=1.86cm,anchor=west] at (15.22,-4.12) {Replay \&\\[-1pt]Opt step};
\node[anchor=west,text width=5.40cm,align=left,inner sep=0pt] at (17.40,-4.12)
  {{\footnotesize\bfseries Sync: $\text{Shard}{+}\text{IPC}{+}\text{Eng}(W)$}\\[-1pt]{\scriptsize Evicts \texttt{fp32} Opt (+1 layer staged)}};

\node[anchor=west,text width=4.30cm,align=left,inner sep=0pt] at (0.0,-5.18)
  {{\footnotesize\bfseries C4. No-publication step}\\[-1pt]{\scriptsize SPMD AR, no due sync}};
\node[cpu,minimum width=2.51cm,text width=2.36cm,anchor=west] at (4.46,-5.18) {Offload Train\\[-1pt]before Wake};
\node[row,minimum width=2.51cm,text width=2.36cm,anchor=west] at (7.03,-5.18) {Wake($W{+}\text{KV}$)\\[-1pt](kept / base $W$)};
\node[ro,minimum width=2.50cm,text width=2.36cm,anchor=west] at (9.60,-5.18) {Generate\\[-1pt]($W{+}\text{KV}$)};
\node[cpu,minimum width=1.66cm,text width=1.52cm,anchor=west] at (12.16,-5.18) {Sleep$^\dagger$ $\to$\\[-1pt]Onload};
\node[rw,minimum width=1.28cm,text width=1.14cm,anchor=west] at (13.88,-5.18) {Score};
\node[tr,minimum width=2.00cm,text width=1.86cm,anchor=west] at (15.22,-5.18) {Replay \&\\[-1pt]Opt step};
\node[anchor=west,text width=5.40cm,align=left,inner sep=0pt] at (17.40,-5.18)
  {{\footnotesize\bfseries Exclusive: $\text{Train}$ vs.\ $\text{Eng}$}\\[-1pt]{\scriptsize Zero policy--serving co-residency}};

\node[anchor=west,text width=4.30cm,align=left,inner sep=0pt] at (0.0,-6.24)
  {{\footnotesize\bfseries C5. Extract then push}\\[-1pt]{\scriptsize Anchored AR; 2-eng.\ Unified}};
\node[tr,minimum width=1.64cm,text width=1.50cm,anchor=west] at (4.46,-6.24) {Onload +\\[-1pt]Extract};
\node[cpu,minimum width=1.46cm,text width=1.32cm,anchor=west] at (6.16,-6.24) {Offload\\[-1pt]Base};
\node[row,minimum width=1.86cm,text width=1.72cm,anchor=west] at (7.68,-6.24) {Wake + Push\\[-1pt]staged LoRA};
\node[ro,minimum width=2.50cm,text width=2.36cm,anchor=west] at (9.60,-6.24) {Generate\\[-1pt](AR / AR$\to$DiT)};
\node[cpu,minimum width=1.16cm,text width=1.04cm,anchor=west] at (12.16,-6.24) {Sleep\\[-1pt]Eng.};
\node[rw,minimum width=1.78cm,text width=1.66cm,anchor=west] at (13.38,-6.24) {Score (Unif.\\[-1pt]onload)};
\node[tr,minimum width=2.00cm,text width=1.86cm,anchor=west] at (15.22,-6.24) {Opt step $\to$\\[-1pt]Offload};
\node[anchor=west,text width=5.40cm,align=left,inner sep=0pt] at (17.40,-6.24)
  {{\footnotesize\bfseries Exclusive (when offloaded)}\\[-1pt]{\scriptsize Host-staged LoRA breaks overlap}};

\node[anchor=west,text width=4.30cm,align=left,inner sep=0pt] at (0.0,-7.30)
  {{\footnotesize\bfseries C6. 3-role planner}\\[-1pt]{\scriptsize Sync Diff.\ (parked train)}};
\node[tr,minimum width=1.64cm,text width=1.50cm,anchor=west] at (4.46,-7.30) {Extract$^\ddagger$\\[-1pt](miss)};
\node[cpu,minimum width=1.46cm,text width=1.32cm,anchor=west] at (6.16,-7.30) {Park\\[-1pt]idle};
\node[row,minimum width=1.86cm,text width=1.72cm,anchor=west] at (7.68,-7.30) {Wake Roll.\\[-1pt]+ Push};
\node[ro,minimum width=2.50cm,text width=2.36cm,anchor=west] at (9.60,-7.30) {Generate (opt.\\[-1pt]inline score)};
\node[cpu,minimum width=1.14cm,text width=1.02cm,anchor=west] at (12.16,-7.30) {Sleep\\[-1pt]Roll.};
\node[rw,minimum width=1.80cm,text width=1.68cm,anchor=west] at (13.36,-7.30) {Score ($\times K$;\\[-1pt]skip if inline)};
\node[tr,minimum width=2.00cm,text width=1.86cm,anchor=west] at (15.22,-7.30) {$1\times$ Onload\\[-1pt]\& Opt step};
\node[anchor=west,text width=5.40cm,align=left,inner sep=0pt] at (17.40,-7.30)
  {{\footnotesize\bfseries Parked: 1 role (inline: Roll+Rew)}\\[-1pt]{\scriptsize Default keeps Train+Rew resident}};

\draw[gray!55] (0.0,-7.86) -- (22.76,-7.86);

\node[anchor=west,text width=4.30cm,align=left,inner sep=0pt] at (0.0,-8.67)
  {{\footnotesize\bfseries D1. Sync separate slabs}\\[-1pt]{\scriptsize Disaggregated sync Diff.}};
\node[spklow,minimum width=2.66cm,text width=2.52cm,anchor=west] at (4.46,-8.32) {TX sync (NCCL / LoRA)};
\node[str,minimum width=4.98cm,text width=4.84cm,anchor=west] at (7.18,-8.32) {Slab A (Train): resident (idle)};
\node[srw,minimum width=2.94cm,text width=2.80cm,anchor=west] at (12.22,-8.32) {Score (Slab A / C)};
\node[str,minimum width=2.00cm,text width=1.86cm,anchor=west] at (15.22,-8.32) {Opt step};
\node[srow,minimum width=2.66cm,text width=2.52cm,anchor=west] at (4.46,-9.02) {Wake (non-res.) + RX};
\node[sro,minimum width=4.98cm,text width=4.84cm,anchor=west] at (7.18,-9.02) {Slab B (Rollout): Generate};
\node[scpu,minimum width=5.00cm,text width=4.86cm,anchor=west] at (12.22,-9.02) {Slab B: Sleep (non-resident) or idle};
\node[anchor=west,text width=5.40cm,align=left,inner sep=0pt] at (17.40,-8.67)
  {{\footnotesize\bfseries Slab A: Train (+Rew) $|$ B: Roll}\\[-1pt]{\scriptsize Opt.\ dedicated Slab C for Reward}};

\node[anchor=west,text width=4.30cm,align=left,inner sep=0pt] at (0.0,-10.25)
  {{\footnotesize\bfseries D2. Async separate slabs}\\[-1pt]{\scriptsize Async AR \& Diffusion}};
\node[spklow,minimum width=2.66cm,text width=2.52cm,anchor=west] at (4.46,-9.90) {Drained barrier TX};
\node[srw,minimum width=3.60cm,text width=3.46cm,anchor=west] at (7.18,-9.90) {Reap \& Score (Slab A / C)};
\node[str,minimum width=6.38cm,text width=6.24cm,anchor=west] at (10.84,-9.90) {Slab A (Train): Opt updates (overlaps B)};
\node[srow,minimum width=2.66cm,text width=2.52cm,anchor=west] at (4.46,-10.60) {Drained barrier RX};
\node[sro,minimum width=10.04cm,text width=9.90cm,anchor=west] at (7.18,-10.60) {Slab B (Rollout): 100\% resident (AR refills pre-score; Diff.\ post-score)};
\node[anchor=west,text width=5.40cm,align=left,inner sep=0pt] at (17.40,-10.25)
  {{\footnotesize\bfseries Slab A: Train (+Rew) $|$ B: Roll}\\[-1pt]{\scriptsize Both slabs 100\% resident; zero sleep}};

\draw[draw=unirlblue,fill=unirlcyan!75,rounded corners=1.5pt] (0.0,-11.51) rectangle (0.44,-11.17);
\node[anchor=west,font=\scriptsize] at (0.56,-11.34) {Train resident (FSDP shards $M$ + Opt $O$)};
\draw[draw=green!45!black,fill=unirlgreen,rounded corners=1.5pt] (7.65,-11.51) rectangle (8.09,-11.17);
\node[anchor=west,font=\scriptsize] at (8.21,-11.34) {Rollout engine resident (weights $W$ + KV)};
\draw[draw=orange!75!black,fill=unirlorange,rounded corners=1.5pt] (15.35,-11.51) rectangle (15.79,-11.17);
\node[anchor=west,font=\scriptsize] at (15.91,-11.34) {Reward evaluation (in-process / Slab C / HTTP)};

\draw[draw=red!70!black,thick,fill=red!12,rounded corners=1.5pt] (0.0,-11.99) rectangle (0.44,-11.65);
\node[anchor=west,font=\scriptsize] at (0.56,-11.82) {Full $\text{Train}(M{+}O)+\text{Eng}(W{+}\text{KV})$ sync};
\draw[draw=violet!70!black,thick,fill=violet!11,rounded corners=1.5pt] (7.65,-11.99) rectangle (8.09,-11.65);
\node[anchor=west,font=\scriptsize] at (8.21,-11.82) {Reduced co-residency or cross-slab sync};
\draw[draw=gray!65,densely dashed,fill=gray!8,rounded corners=1.5pt] (15.35,-11.99) rectangle (15.79,-11.65);
\node[anchor=west,font=\scriptsize] at (15.91,-11.82) {Host offload / Engine sleep transition};
\end{tikzpicture}%
}
\caption{Schematic training-step residency and weight-publication schedules across UniRL execution paths (block widths indicate phase ordering rather than wall-clock duration; $M$: local parameter shards; $O$: optimizer states; $W$: serving weights; KV: serving KV cache; $K$: rollouts accumulated per update; PE: prompt expansion; SPMD: single-program multiple-data). Under native GPU-streaming synchronization (\texttt{C3}/\texttt{C4}), Sleep$^\dagger$ retains engine weights whenever the following rollout or evaluation pass does not re-synchronize; in \texttt{C6} (illustrated for parked-trainer mode), Extract$^\ddagger$ stages the LoRA adapter in host memory on a cache miss before parking training states ahead of a due push.}
\label{fig:residency-schedules}
\end{sidewaysfigure}
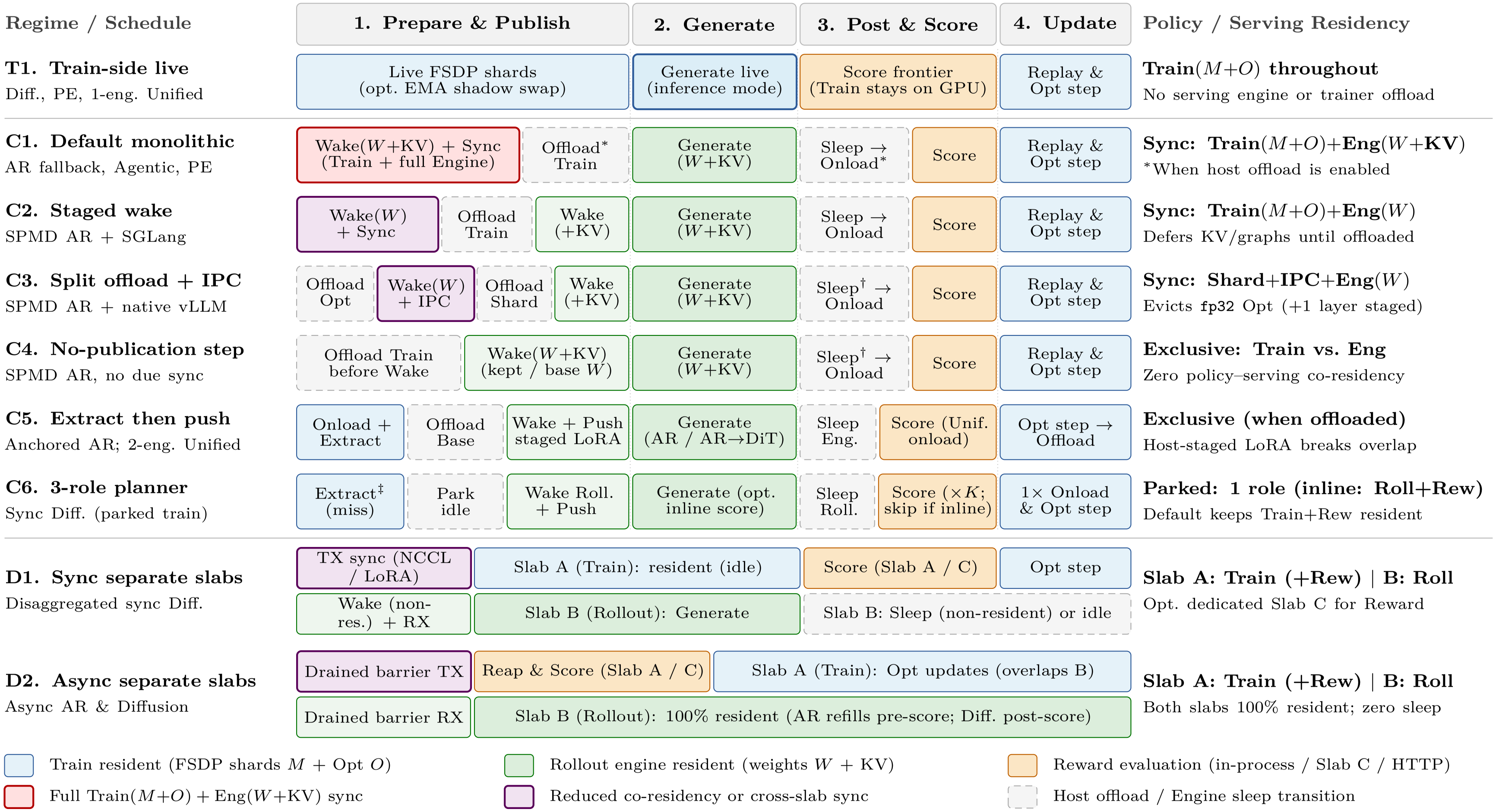

Across a training iteration---pre-rollout synchronization, generation, reward evaluation, and policy updates---the runtime arbitrates GPU high-bandwidth memory (HBM) among local FSDP training states (parameter shards $M$, gradients, and \texttt{fp32} optimizer moments $O$), serving states (engine weights $W$, KV caches, and graph workspaces), and GPU-resident reward models. Figure~\ref{fig:residency-schedules} summarizes nine representative schedules (\texttt{T1}, \texttt{C1}--\texttt{C6}, \texttt{D1}--\texttt{D2}) across UniRL's three placement regimes. When a dedicated serving engine time-shares GPUs with FSDP training, naive co-residency during weight publication holds full training states alongside full serving states in HBM; two ordering invariants govern these colocated training steps---any due publication finishes before generation begins, and a sleeping engine releases serving memory before offloaded training states return to GPU---while specialized schedules reduce publication-window co-residency and eliminate redundant host--device transfers.

\paragraph{In-process and disaggregated regimes (\texttt{T1}, \texttt{D1}, \texttt{D2}).}
Under train-side execution (\texttt{T1}), generation runs directly on live FSDP shards in inference mode, omitting serving runtimes, weight publication, and trainer host offload (since offloading shards would evict parameters read during generation, though a colocated reward model may still offload or use a dedicated slab). Diffusion objectives sampling from an exponential moving average (EMA) policy, such as DiffusionNFT, swap live weights to the EMA shadow across generation---and inline microbatched scoring when enabled---before restoring training weights for replay. Across disaggregated GPU slabs (\texttt{D1}, \texttt{D2}), training states stay resident on the training slab because offloading them frees no HBM on the rollout slab, while reward evaluation runs on the training slab, a dedicated third slab, or an external service. Synchronous disaggregated diffusion (\texttt{D1}) may still sleep a non-resident rollout engine between iterations, whereas asynchronous schedules (\texttt{D2}) eliminate sleep and offload across all slabs (with modality-specific concurrency rules in Appendix~\ref{app:async}).

\paragraph{Reducing publication co-residency in colocated serving (\texttt{C1}--\texttt{C4}).}
When a dedicated serving engine time-shares GPUs with FSDP training, schedules \texttt{C1}--\texttt{C4} progressively strip peak publication-window HBM overlap while preserving the two ordering invariants above (during evaluation passes, batches are scored while the engine remains awake before final sleep). The default monolithic path (\texttt{C1}; used when staged wake is unavailable or offload is disabled in autoregressive runs, at colocated agentic barriers with mandatory offload, and in dedicated-engine prompt expansion) holds $M{+}O{+}W{+}\text{KV}$ simultaneously during synchronization. Staged wake (\texttt{C2}; e.g., SGLang under tensor, checkpoint-engine IPC, or local LoRA sync with host offload) defers KV-cache and graph-workspace allocation until FSDP states offload, reducing overlap to $M{+}O{+}W$. Because \texttt{fp32} AdamW moments $O$ and gradients dominate full-parameter training memory yet play no role in weight export, split offload with streaming CUDA IPC (\texttt{C3}; implemented for \texttt{qwen3\_moe} models in \texttt{v0.2.0} on single-node native vLLM with matching per-GPU training and tensor-parallel ranks) clears gradients and offloads $O$ before waking $W$, streams lazily gathered FSDP layers through bounded IPC buffers, and offloads $M$ before waking the KV cache. On non-publishing steps---initial unresumed rollouts or intermediate steps under multi-step sync intervals---\texttt{C4} offloads training states before waking the engine to avoid co-residency altogether, paired with weight-preserving sleep under native vLLM streaming (\texttt{C3}/\texttt{C4}).

\paragraph{Host-staged LoRA extraction and per-role planning (\texttt{C5}, \texttt{C6}).}
In LoRA workflows where direct device-to-device transfer would force co-residency or rank-0 contention, \texttt{C5} and \texttt{C6} park the FSDP backbone in host memory between updates, briefly reload it on a due sync to stage the compact adapter on host, and evict it before waking and pushing to serving engines. Schedule \texttt{C5} applies this to non-zero-rank anchored autoregressive rollouts (reloading only around updates) and dual-engine multimodal pipelines such as HunyuanImage-3.0 (partitioning eight GPUs into TP=4 AR and TP=4 DiT sub-allocations, reloading ahead of scoring). In synchronous colocated diffusion, \texttt{C6} embeds the same mechanism inside a three-role residency planner that configures training, rollout, and reward as resident or offloaded when idle and issues only required phase transitions: by default training and reward stay resident while rollout sleeps, whereas with training parked, the host-staged adapter is cached across all $K$ rollouts of a gradient-accumulation window (and retained across multi-chunk evaluation without re-sync), reloading training once per update or checkpoint. Optional inline microbatched scoring (\texttt{RewardStack}, Appendix~\ref{sec:reward}) keeps rollout and resident reward co-resident during generation and skips post-rollout scoring. Because parking relies on host-staged LoRA extraction, this mode excludes monolithic full-weight synchronization and live-EMA diffusion recipes.

\paragraph{Collective weight export and publication channels.}
During weight publication, all training ranks participate collectively to gather sharded FSDP parameters---either extracted as LoRA adapters or materialized as full weights with optional LoRA merge---before transport-specific senders transmit payloads to the rollout role (rank~0 for cross-slab NCCL or remote LoRA, per-TP-group heads for SGLang, and per-rank streaming buffers for colocated native vLLM). Supported publication handlers (evaluated in Table~\ref{tab:parity-smoke}) span colocated and cross-slab LoRA (\texttt{LocalLora\allowbreak WeightSync}, \texttt{RemoteLora\allowbreak WeightSync}) and four full-weight handlers: serialized tensor buckets (\texttt{Tensor\allowbreak WeightSync}), CUDA IPC (\texttt{IPC\allowbreak WeightSync} via native vLLM packed buffers or ZMQ+IPC buckets for single-rank receivers such as vLLM-Omni, plus SGLang checkpoint-engine IPC), cross-slab NCCL broadcast (\texttt{NCCL\allowbreak WeightSync}), and filesystem checkpoint handoff (\texttt{Checkpoint\allowbreak WeightSync}, e.g., for FastVideo). Parameter-name remapping, MoE expert-layout transforms, and stage-prefixed routing across multi-engine composed rollouts apply automatically where required by the target engine.

\subsection{Asynchronous coordination}
\label{app:async}

Building on the disaggregated bounded-staleness schedule in Section~\ref{sec:lifecycle}, the asynchronous coordinator enforces additional assembly, version-accounting, barrier, and concurrency invariants.

\paragraph{Group assembly, version accounting, and root-atomic filtering.}
The rollout manager gates prompt dispatch on per-engine concurrency, in-flight batch capacity, the staleness horizon, and the batches remaining before the next evaluation, checkpoint, or final boundary. Returned sibling completions are buffered by root ID, releasing only complete root groups to the ready queue; every generated layer carries an explicit behavior-version stamp $v_b$, and training-batch assembly rejects unstamped layers or mixed behavior versions. In the policy-lag bound $\ell = v_t - v_b \leq U b$ (for $U$ configured updates per consumed batch and a $b$-batch staleness budget), the training version $v_t$ advances only on committed optimizer updates---skipping non-finite or skipped-backward steps---so $\ell$ measures actual parameter updates rather than elapsed rollout batches. Any generated layer with $v_b > v_t$ is rejected as invalid; otherwise, if $v_t - \min_i V_i > U b$ across a root's generated layers, the entire root tree is discarded atomically. These checks run when ready roots are collected into a training batch, before its first optimizer update. The batch's $U$ updates then advance $v_t$, so update $u \in \{0,\ldots,U-1\}$ replays data that is $\ell + u \le Ub + U - 1$ committed updates old; the bound $Ub$ therefore limits staleness at collection, not at every update.

\paragraph{Publication versus evaluation and checkpoint barriers.}
Before publishing weights, the manager pauses dispatch, withdraws undispatched prompt roots from its queue, drains running engine calls, and discards stale incomplete groups by root. To avoid splitting a training batch across behavior versions, if any retained request has already started or suspended under the old policy, all retained requests finish generation under the old weights; otherwise, only enough unstarted roots finish in queue order to round the buffered ready groups up to whole single-version training batches. Once no rollout requests remain queued or running, synchronization publishes updated weights, advances the engine stamp to $v_t$, and resubmits the remaining unstarted roots under the new version, while buffered ready groups are re-filtered against $v_t$ when collected. By contrast, because admission caps dispatch ahead of hard boundaries, evaluation, checkpoint, and final steps require all active queues and group buffers to be completely empty, and checkpoint resumption restores $v_t$ from the optimizer step count and forces weight publication before admitting new work.

\paragraph{Failure handling.}
The asynchronous path is fail-stop rather than fault-tolerant. Because only complete root groups enter the ready queue, a root with missing sibling completions never reaches training; its partial group remains buffered by root ID until the next publication barrier discards it. Scorer row failures raise at the reward boundary (Appendix~\ref{sec:reward-contract}), and because the shared Ray controller does not recover individual workers (Section~\ref{sec:limitations}), a worker failure stops the run instead of being retried or replaced. Runs restart from the last checkpoint: checkpoints are taken only after queues and group buffers have emptied, so a resumed run holds no partial groups, and it restores $v_t$ and republishes weights before admitting new work. Barrier drains wait for all dispatched requests to complete or raise.

\paragraph{Modality-specific concurrency limits.}
Autoregressive schedules allow multiple prompt batches in flight simultaneously and can refill rollout capacity before scoring a completed batch. Diffusion schedules allow at most one prompt batch in flight, require all roots in a training batch to originate from the same rollout submission so layer-wide noise schedules remain compatible, keep rollout and reward slabs permanently resident (Appendix~\ref{app:residency}), and set $b$ to one less than the publication interval in batches---constraints reflected in the short-horizon overlap pilots in Appendix~\ref{app:systems-pilots}.

\subsection{Rollout--replay and weight-publication verification}
\label{app:correctness}

Decoupling serving engines from training backends requires verifying that trainer replay reproduces rollout log probabilities under matching weights and that weight publication transfers updated parameters accurately across roles. Across four checks, we rule out weight-publication, alignment, packing, and container round-trip bugs as explanations for the learning outcomes in Section~\ref{sec:learning}: we verify cross-handler parity on smoke runs, isolate autoregressive $u=0$ \texttt{bf16} discrepancies across five execution layers, account for multi-update gauges in 800-rollout logs, and check container invariants on synthetic multi-stage trees.

\paragraph{Smoke parity across synchronization handlers.}
Table~\ref{tab:parity-smoke} reports diagnostic pre-update and post-publication rollout--replay log-probability differences across smoke configurations. Across diffusion runs spanning LoRA, CUDA IPC, serialized tensor, NCCL, pre-update checkpoint-handoff, and in-process train-side paths, element-averaged transition log-probability differences remain at most \EZeroDiffusionBeforeLargest{} before the first update and \EZeroDiffusionAfterLargest{} after publication, confirming parity across all tested diffusion synchronization channels. On the autoregressive SGLang configuration (\texttt{TensorWeightSync}), mean token-level differences remain small (\EZeroARBeforeMean{} pre-update, $0.0188$ post-publication), whereas single-token tail maxima reach $0.473$--$0.499$.

\begin{table}[t]
\centering\scriptsize\renewcommand{\arraystretch}{1.35}
\caption{Pre-update and post-publication rollout--replay log-probability differences across smoke configurations. Train-side generation shares live weights without a separate publication step.}
\label{tab:parity-smoke}
\begin{tabularx}{\textwidth}{@{}lYrrrr@{}}
\toprule
 & & \multicolumn{2}{c}{Before first update} & \multicolumn{2}{c}{After publication} \\
\cmidrule(lr){3-4}\cmidrule(l){5-6}
Handler & Recipe and topology & max & mean & max & mean \\
\midrule
\multicolumn{6}{@{}l}{Diffusion smoke runs (two samples per prompt)} \\
\texttt{CheckpointWeightSync} & \texttt{sd3\_vllmomni\_full\_tensor} (checkpoint handoff); colocated, 8 GPUs & $7.2\times10^{-6}$ & $4.3\times10^{-6}$ & -- & -- \\
\texttt{IPCWeightSync} & \texttt{sd3\_vllmomni\_full\_ipc}; colocated, 8 GPUs & $7.8\times10^{-6}$ & $3.8\times10^{-6}$ & $1.0\times10^{-5}$ & $4.4\times10^{-6}$ \\
\texttt{LocalLoraWeightSync} & \texttt{sd3\_vllmomni}; colocated, 8 GPUs & $1.0\times10^{-5}$ & $3.0\times10^{-6}$ & $1.1\times10^{-5}$ & $4.2\times10^{-6}$ \\
\texttt{NCCLWeightSync} & \texttt{sd3\_vllmomni\_full\_nccl\_separate}; separate, 4 + 4 GPUs & $5.4\times10^{-6}$ & $3.3\times10^{-6}$ & $8.7\times10^{-6}$ & $3.9\times10^{-6}$ \\
\texttt{RemoteLoraWeightSync} & \texttt{sd3\_vllmomni\_lora\_separate}; separate, 4 + 4 GPUs & $5.5\times10^{-6}$ & $2.3\times10^{-6}$ & $4.5\times10^{-6}$ & $2.6\times10^{-6}$ \\
\texttt{TensorWeightSync} & \texttt{sd3\_vllmomni\_full\_tensor}; colocated, 8 GPUs & $6.6\times10^{-6}$ & $4.9\times10^{-6}$ & $8.5\times10^{-6}$ & $4.3\times10^{-6}$ \\
Train-side engine & \texttt{sd3\_trainside}; colocated & $7.3\times10^{-6}$ & $1.7\times10^{-6}$ & -- & -- \\
\multicolumn{6}{@{}l}{Autoregressive smoke runs (8 GPUs, 256 new tokens)} \\
\texttt{TensorWeightSync} & \texttt{qwen3\_grpo\_4b\_base\_dapo\_sglang}; colocated with SGLang, 8 GPUs & 0.473 & 0.0152 & 0.499 & 0.0188 \\
\bottomrule
\end{tabularx}

\end{table}

\paragraph{Five-layer autoregressive rollout--replay audit.}
To determine why autoregressive \texttt{bf16} runs exhibit nonzero single-token differences prior to any parameter update ($u=0$), Table~\ref{tab:p0-1-isolation} isolates five execution layers on Qwen3-4B-Base across \POnePrompts{} DAPO-Math prompts (\POneSequences{} sequences, \POneActiveTokens{} active response tokens), summarized in three findings:
\begin{enumerate}[leftmargin=*,topsep=2pt,itemsep=2pt]
\item \textbf{Token alignment and sequence packing.} Chat-template formatting and response slicing align with zero padding leakage (a deliberate one-token shift raises mean/max error to \POneShiftMean{}/\POneShiftMax{}). Running packed \texttt{FlexAttention} with cross-shard sequence balancing (\texttt{balance\_shards}) in IEEE \texttt{fp32} agrees with single-sequence \texttt{fp32} eager replay within $\POneFPTwoPackedMean{}$ mean and \POneFPTwoPackedMax{} max (zero median; $\POneFPTwoBalanceMean{}$ mean and \POneFPTwoBalanceMax{} max with shard balancing off versus on), ruling out \texttt{BlockMask} or RoPE cross-sequence attention leakage.
\item \textbf{Cross-engine \texttt{bf16} precision.} The baseline $u=0$ discrepancy between live SGLang decode and packed \texttt{FlexAttention} (\POneStepOneMean{} mean, $\POneStepOneMedian{}$ median, \POneStepOnePNinetyNine{} 99th percentile, and \POneStepOneMax{} tail max on low-probability tokens) stems from \texttt{bf16} reduction order: each path exhibits comparable differences against the golden \texttt{fp32} reference, SGLang's own decode-versus-prefill check reaches \POneSGLangSelfMax{} max on identical weights, and aligned veRL logs comparable four-update-pooled rollout-1 vLLM-versus-FSDP differences across three seeds (\PTwoVeRLRollOneParityMeanMin{}--\PTwoVeRLRollOneParityMeanMax{} mean, \PTwoVeRLRollOneParityMaxMin{}--\PTwoVeRLRollOneParityMaxMax{} max). When importance ratios use rollout-recorded log probabilities directly, this rounding noise places $|\rho_t-1|>0.20$ on \POneLFiveClipPct{} (\POneLFiveClipCount{}) of active tokens at $\theta=\theta_{\text{old}}$, versus $0\%$ under trainer-recomputed anchors.
\item \textbf{Live weight publication and revision identity.} Direct inspection of \texttt{TensorWeightSync} verifies all \POneFSDPKeys{} FSDP state keys (\POneSyncedKeys{} emitted tensors across \POneSyncBuckets{} 64\,MiB buckets with $0.0$ round-trip error, tied \texttt{lm\_head}/\texttt{embed\_tokens}, and all \POneNormParams{} normalization parameters). After 12 AdamW updates and live weight publication (\POneStepTwelveTokens{} tokens), live-synced SGLang agrees with fresh disk-reloaded SGLang within \POneStepTwelveSyncMax{} max and with $u=0$ trainer replay within \POneStepTwelveTrainerMax{} max. Default packed replay is also bit-identical between the training revision and \texttt{fd344ad} (Appendix~\ref{app:source-audit}).
\end{enumerate}
These five layers thus eliminate token misalignment, attention-mask leakage, weight-synchronization drift, and revision mismatch on the autoregressive path, attributing the residual $u=0$ tail to cross-engine \texttt{bf16} arithmetic.

\begin{table}[t]
\centering\scriptsize\renewcommand{\arraystretch}{1.32}
\caption{Five-layer autoregressive rollout--replay consistency audit on Qwen3-4B-Base across \POnePrompts{} prompts (\POneSequences{} sequences). Entries report $|\log p_a - \log p_b|$ over active response tokens, isolating \texttt{bf16} reduction order at $u=0$ and confirming exact replay identity between the training revision and \texttt{fd344ad} in the final row (\texttt{CG} denotes CUDA graphs).}
\label{tab:p0-1-isolation}
\begin{tabularx}{\textwidth}{@{}Yrrrrr@{}}
\toprule
Isolation check & Tokens & Mean & Median & 99th pct. & Max \\
\midrule
Baseline ($u=0$): Live SGLang rollout vs.\ Trainer packed \texttt{FlexAttention} & 390{,}864 & 0.0106 & $4.59\times10^{-5}$ & 0.1621 & 1.25 \\
Token alignment: Prompt$\to$response boundary tokens ($t=0$) & 512 & 0.0616 & 0.0500 & 0.1911 & 0.32 \\
Token alignment: Interior response tokens ($0 < t < L-1$) & 389{,}840 & 0.0105 & $4.53\times10^{-5}$ & 0.1619 & 1.25 \\
Token alignment: Final / EOS / cap-truncated tokens ($t=L-1$) & 512 & 0.0219 & 0.0036 & 0.1467 & 0.25 \\
Sequence packing: Trainer padded vs.\ packed \texttt{FlexAttention} (\texttt{bf16}) & 390{,}864 & 0.0091 & $1.14\times10^{-5}$ & 0.1547 & 0.67 \\
Sequence packing: Trainer packed \texttt{balance\_shards} off vs.\ on (\texttt{bf16}) & 390{,}864 & 0.0085 & $7.63\times10^{-6}$ & 0.1548 & 0.64 \\
Sequence packing: Packed \texttt{FlexAttention} + \texttt{balance\_shards} vs.\ eager ref.\ (\texttt{fp32}) & 390{,}864 & $3.53\times10^{-6}$ & 0 & $4.00\times10^{-5}$ & 0.0044 \\
Sequence packing: Packed \texttt{balance\_shards} off vs.\ on (\texttt{fp32}) & 390{,}864 & $2.65\times10^{-6}$ & 0 & $3.43\times10^{-5}$ & 0.0015 \\
Kernel precision: Trainer \texttt{bf16} eager ($B=1$) vs.\ golden \texttt{fp32} eager ref. & 390{,}864 & 0.0110 & $9.15\times10^{-5}$ & 0.1236 & 1.08 \\
Kernel precision: Trainer \texttt{bf16} packed \texttt{FlexAttention} vs.\ golden \texttt{fp32} ref. & 390{,}864 & 0.0102 & $8.39\times10^{-5}$ & 0.1137 & 0.96 \\
Kernel precision: SGLang \texttt{bf16} live decode (TP=1, CG=on) vs.\ golden \texttt{fp32} ref. & 390{,}864 & 0.0099 & $7.82\times10^{-5}$ & 0.1094 & 0.40 \\
Kernel precision: SGLang \texttt{bf16} live decode vs.\ SGLang prefill (same TP=1 engine) & 390{,}864 & 0.0095 & $3.67\times10^{-5}$ & 0.1510 & 0.63 \\
Weight publication: Live \texttt{TensorWeightSync} SGLang vs.\ fresh disk SGLang (12 updates) & 505{,}841 & 0.0084 & $1.38\times10^{-5}$ & 0.1628 & 0.50 \\
Weight publication: Live \texttt{TensorWeightSync} SGLang vs.\ Trainer $u=0$ replay (12 updates) & 505{,}841 & 0.0095 & $1.78\times10^{-5}$ & 0.1732 & 0.69 \\
Revision parity: Training commit (\texttt{2055f2a2}) vs.\ \texttt{fd344ad} packed replay & 390{,}864 & 0 & 0 & 0 & 0 \\
\bottomrule
\end{tabularx}

\end{table}

\paragraph{Multi-update training gauges.}
Across the six primary 800-rollout autoregressive runs (\EOneParityChecks{} logged rollout summaries; Table~\ref{tab:parity-e1}), per-rollout mean differences stay small (run medians \EOneParityMedianMin{}--\EOneParityMedianMax{}, largest \EOneParityMeanLargest{}), whereas single-token maxima reach \EOneParityTokenLargest{}. These spikes reflect diagnostic pooling rather than weight-publication drift: in the training revision, the rollout-level metric reducer concatenated microbatches across all four optimizer updates ($u\in\{0,1,2,3\}$) per rollout, combining $u=0$ \texttt{bf16} rounding (\POneRollOneUZeroMax{} microbatch max in rollout~1) with within-rollout policy drift $|\log\pi_{\theta_{u\ge 1}}-\log\pi_{\theta_{\text{rollout}}}|$ after 1--3 AdamW steps (\POneRollOneAllMicrosMax{} pooled max in rollout~1; up to \PTwoUniRLParityPeak{} across multi-seed UniRL runs and \PTwoVeRLParityPeak{} in veRL's four-update logs), without affecting losses or gradients.

\begin{table}[t]
\centering\small
\caption{Logged rollout-level discrepancy gauges across the six primary 800-rollout autoregressive runs. Entries summarize within-run statistics pooled across all four updates per rollout ($u\in\{0,\ldots,3\}$), combining $u=0$ \texttt{bf16} differences with post-update parameter drift.}
\label{tab:parity-e1}
\begin{tabularx}{\textwidth}{@{}Xrrrrrr@{}}
\toprule
 & \multicolumn{3}{c}{Mean over tokens} & \multicolumn{3}{c}{Maximum over tokens} \\
\cmidrule(lr){2-4}\cmidrule(l){5-7}
Run & median & 95th pct. & largest & median & 95th pct. & largest \\
\midrule
GRPO, seed 11 & 0.0038 & 0.0091 & 0.0249 & 1.60 & 4.62 & 27.06 \\
GRPO, seed 22 & 0.0036 & 0.0077 & 0.0187 & 1.35 & 3.51 & 22.55 \\
GRPO, seed 33 & 0.0037 & 0.0081 & 0.0175 & 1.42 & 3.21 & 24.36 \\
DRPO, seed 11 & 0.0078 & 0.0115 & 0.0442 & 1.07 & 2.68 & 18.33 \\
DRPO, seed 22 & 0.0067 & 0.0107 & 0.0392 & 1.11 & 3.06 & 9.67 \\
DRPO, seed 33 & 0.0079 & 0.0104 & 0.0385 & 0.93 & 2.17 & 6.20 \\
\bottomrule
\end{tabularx}

\end{table}

\paragraph{Single-process CPU structural checks.}
Complementing runtime parity audits, a single-process CPU test suite verifies ten container invariants and operator round trips on synthetic three-stage fixtures (two AR children per root in correctness checks and four in timing benchmarks, with one observation per child, two diffusion leaves per observation, and a four-value leaf payload): lineage construction, exact \texttt{split}/\texttt{concat} payload round trips, complete-root selection, backward reward folding and group credit, rejection of malformed lineage or metadata, packed-text slicing, and lazy \texttt{TensorRef} contiguous slice coalescing versus strided selection. All ten checks pass, and Table~\ref{tab:cpu-ir} confirms that single-process metadata and reference-slicing overhead stays in the microsecond-to-low-millisecond range up to 1{,}024 leaf rows (medians $12.3\text{--}202.2\,\mu\text{s}$ for strided \texttt{TensorRef} selection and $0.12\text{--}8.15$\,ms for tree \texttt{split}/\texttt{concat} and selection; multi-process GPU transport is benchmarked separately in Appendix~\ref{app:systems-pilots}, and composed-rollout ID-join checks are reported in Appendix~\ref{app:e4-checks}).

\begin{table}[htbp]
\centering\scriptsize
\caption{Single-process CPU trajectory operation timings ($\mu$s) on macOS arm64 (Python 3.12.13, PyTorch 2.11.0, single thread, 10 warm-up and 100 timed repetitions).}
\label{tab:cpu-ir}
\begin{tabular}{@{}rrlrr@{}}
\toprule
Roots & Leaf rows & Operation & Median & p90 \\
\midrule
8 & 64 & \texttt{sample.split\_concat} & 120.8 & 142.6 \\
8 & 64 & \texttt{sample.select\_half} & 556.8 & 616.7 \\
8 & 64 & \texttt{tensorref.select\_strided} & 12.3 & 13.0 \\
32 & 256 & \texttt{sample.split\_concat} & 291.2 & 329.6 \\
32 & 256 & \texttt{sample.select\_half} & 2231.5 & 3126.8 \\
32 & 256 & \texttt{tensorref.select\_strided} & 47.0 & 52.4 \\
128 & 1024 & \texttt{sample.split\_concat} & 1435.5 & 2231.7 \\
128 & 1024 & \texttt{sample.select\_half} & 8152.4 & 8458.7 \\
128 & 1024 & \texttt{tensorref.select\_strided} & 202.2 & 226.4 \\
\bottomrule
\end{tabular}

\end{table}

\paragraph{Verification scope.}
Tables~\ref{tab:parity-smoke}--\ref{tab:cpu-ir} establish parameter synchronization, token/latent replay parity, and container round-trip integrity across UniRL's decoupled roles. Because element-averaged diffusion log-densities can still mask upstream conditioning discrepancies, multimodal serving paths pair these parity checks with the explicit conditioning-layout verification in Section~\ref{sec:fidelity-layout} and Appendix~\ref{sec:fidelity}.

\FloatBarrier

\section{Learning across workloads}
\label{app:learning}

This appendix gives recipes, full results, and diagnostics for the single-stage learning studies in Section~\ref{sec:learning} (RQ1): autoregressive math reasoning (Appendix~\ref{app:e1}), SD3.5-Medium text-to-image diffusion (Appendix~\ref{app:e2}), and the HunyuanImage-3.0 and MiniMax-H3 integration runs (Appendix~\ref{app:coverage}).

\subsection{Autoregressive learning}
\label{app:e1}

The autoregressive math study evaluates whether the configured training recipes improve held-out reasoning accuracy over the frozen base model. Standard GRPO degrades below the base model by rollout 800 in both matched-protocol UniRL and an aligned veRL reference, while three-seed normalization contrasts under symmetric clipping remain inconclusive; divergence-regularized DRPO finishes above base under default grading, with one seed sensitive to how truncated responses are scored.

\paragraph{Primary GRPO and DRPO recipes.}
Full-parameter Qwen3-4B-Base training uses DAPO-Math-17k prompts. Standard GRPO collects 64 prompts with eight responses each via SGLang (TP=1, thinking enabled, temperature $1.0$, top-$p$ $1.0$, top-$k$ disabled, 8,192-new-token cap). It uses population-standard-deviation group normalization, symmetric PPO clipping ($0.2$), per-sequence token-mean loss, rollout-engine old log probabilities, cross-shard balancing disabled, four optimizer updates per rollout, a 10,240-token per-GPU microbatch budget, AdamW (learning rate $10^{-6}$, weight decay $0.01$), and full-weight publication every rollout across four eight-H20 nodes (32 GPUs) for 800 rollouts with checkpoints every 200 rollouts (seeds 11, 22, and 33).

The divergence-regularized DRPO recipe shares the same dataset, 32-GPU allocation, 800-rollout budget, and seed IDs, while replacing PPO ratio clipping with an adaptive on-policy divergence penalty, removing group-standard-deviation division, switching to constant-horizon token normalization, enabling cross-shard token balancing, and clearing SGLang's FSDP on-policy kernel override (without which initial DRPO rollouts produced zero gradient).

\paragraph{Evaluation protocol.}
The frozen base and saved checkpoints are scored with \texttt{math-verify} 0.9.0 and \texttt{latex2sympy2-extended} 1.11.0. The primary held-out endpoint is rollout-800 MATH-500 avg@4; AIME 2024 and AIME 2025 avg@16 are reported as secondary endpoints (where avg@$k$ denotes mean per-prompt sample correctness, and the 60 AIME problems are also monitored periodically as internal validation diagnostics below). Decoding uses temperature $0.6$ and top-$p$ $0.95$, with a 16,384-token generation limit on MATH-500 and a 32,768-token request (clipped to remaining context window) on AIME. Table~\ref{tab:rq1-ar} reports all saved checkpoints from the primary comparison, separating within-checkpoint completion-sampling standard errors from training-seed variation.

\begin{table}[t]
\centering\scriptsize
\caption{External benchmark evaluations across three training seeds per recipe in the primary autoregressive comparison (unseeded decoding). Rollout-800 MATH-500 avg@4 is primary; $\pm$ denotes completion-sampling standard error across four samples per prompt. $^{\dagger}$~Averages two evaluations of the same DRPO seed-11 checkpoint.}
\label{tab:rq1-ar}
\begin{tabularx}{\textwidth}{@{}Xrrrrrr@{}}
\toprule
 & \multicolumn{4}{c}{MATH-500 avg@4 at rollout} & \multicolumn{2}{c}{AIME avg@16 at 800} \\
\cmidrule(lr){2-5}\cmidrule(l){6-7}
Run & 200 & 400 & 600 & 800 & 2024 & 2025 \\
\midrule
Frozen base (no training) & \multicolumn{4}{c}{0.6695 $\pm$ 0.0076} & 0.0729 & 0.0500 \\
GRPO, seed 11 & 0.8100 $\pm$ 0.0054 & 0.7875 $\pm$ 0.0050 & 0.5565 $\pm$ 0.0066 & 0.3580 $\pm$ 0.0067 & 0.0000 & 0.0000 \\
GRPO, seed 22 & 0.8145 $\pm$ 0.0052 & 0.6515 $\pm$ 0.0062 & 0.4455 $\pm$ 0.0064 & 0.3030 $\pm$ 0.0064 & 0.0000 & 0.0042 \\
GRPO, seed 33 & 0.7915 $\pm$ 0.0052 & 0.7515 $\pm$ 0.0052 & 0.6790 $\pm$ 0.0052 & 0.6315 $\pm$ 0.0056 & 0.0271 & 0.0229 \\
DRPO, seed 11 & 0.8435 $\pm$ 0.0044 & 0.8675 $\pm$ 0.0045 & 0.8605 $\pm$ 0.0046 & 0.8488 $\pm$ 0.0031$^{\dagger}$ & 0.1698$^{\dagger}$ & 0.1792$^{\dagger}$ \\
DRPO, seed 22 & 0.8710 $\pm$ 0.0043 & 0.8570 $\pm$ 0.0048 & 0.8440 $\pm$ 0.0046 & 0.8120 $\pm$ 0.0050 & 0.1792 & 0.1167 \\
DRPO, seed 33 & 0.8645 $\pm$ 0.0048 & 0.8310 $\pm$ 0.0050 & 0.8585 $\pm$ 0.0046 & 0.8240 $\pm$ 0.0051 & 0.1667 & 0.1479 \\
\bottomrule
\end{tabularx}

\end{table}

\paragraph{Endpoint outcomes and truncation grading sensitivity.}
Standard GRPO rollout-800 MATH-500 deficits span \EOneMathGRPODeficitMin{}--\EOneMathGRPODeficitMax{} ($3.8$--$36.6$ percentage points; mean deficit \EOneMathGRPODeficitMean{}) below base (\EOneMathBase{}), with scores declining after rollout 200 across all three seeds as mean training rewards fall from \EOneRewardEarlyEleven{}, \EOneRewardEarlyTwentyTwo{}, and \EOneRewardEarlyThirtyThree{} (rollouts 101--200) to \EOneRewardLateEleven{}, \EOneRewardLateTwentyTwo{}, and \EOneRewardLateThirtyThree{} (rollouts 701--800). Final cap-reaching shares rise to \EOneLimitGRPOEleven{}, \EOneLimitGRPOTwentyTwo{}, and \EOneLimitGRPOThirtyThree{} (versus \EOneLimitBase{} at base), with at most \EOneLimitCorrectGRPOMax{} of truncated GRPO responses graded correct. Accuracy also declines among terminating answers: from rollout 200 to 800, seed 22's cap share rises from \EOneLimitGRPOTwentyTwoEarly{} to \EOneLimitGRPOTwentyTwo{} while non-truncated accuracy drops from \EOneRestGRPOTwentyTwoEarly{} to \EOneRestGRPOTwentyTwoEnd{}; seed 33 changes from \EOneLimitGRPOThirtyThreeEarly{} to \EOneLimitGRPOThirtyThree{} and from \EOneRestGRPOThirtyThreeEarly{} to \EOneRestGRPOThirtyThreeEnd{} (accounting for \EOneLimitShareOfFallTwentyTwo{} and \EOneLimitShareOfFallThirtyThree{} of the respective overall drops under fixed early terminating accuracy).

Under default grading (which credits a valid boxed answer appearing prior to truncation), every saved DRPO checkpoint exceeds base by \EOneMathDRPOGainMin{}--\EOneMathDRPOGainMax{} percentage points, with rollout-800 95\% $t$ gain interval [\EOneMathDRPOChangeLow{}, \EOneMathDRPOChangeHigh{}] (exact one-sided unpaired Mann--Whitney $p=\EOneArmRankP{}$ against the three GRPO endpoints). Under a strict post-hoc rule counting every cap-reaching response ($\ge 97\%$ of the generation limit upon re-tokenization; Table~\ref{tab:e1-limit}) as wrong, final DRPO scores become \EOneStrictDRPOEleven{}, \EOneStrictDRPOTwentyTwo{}, and \EOneStrictDRPOThirtyThree{} versus GRPO's \EOneStrictGRPOEleven{}, \EOneStrictGRPOTwentyTwo{}, and \EOneStrictGRPOThirtyThree{} ($p=\EOneStrictArmRankP{}$), reflecting DRPO seed 22's late-stage length growth (\EOneCapDRPOTwentyTwo{} training cap rate from rollout 301 onward; \EOneLimitAimeDRPOTwentyTwoFirst{} and \EOneLimitAimeDRPOTwentyTwoSecond{} of 480 final AIME samples reaching cap). At rollouts 200, 400, and 600, DRPO exceeds GRPO across all seeds under either grading rule.

\begin{table}[t]
\centering\footnotesize
\caption{Token-limit sensitivity on MATH-500 in the primary autoregressive comparison. Strict accuracy counts every limit-reaching ($\ge 97\%$ cap) completion as incorrect; DRPO seed-11 pools its two evaluations.}
\label{tab:e1-limit}
\begin{tabularx}{\textwidth}{@{}Xrrrrrrr@{}}
\toprule
 & \multicolumn{4}{c}{Answers at the limit, by rollout} & \multicolumn{3}{c}{Final checkpoint} \\
\cmidrule(lr){2-5}\cmidrule(l){6-8}
Run & 200 & 400 & 600 & 800 & correct at the limit & correct elsewhere & limit counted wrong \\
\midrule
Frozen base & \multicolumn{4}{c}{3.0\%} & 6 of 59 & 0.687 & 0.6665 \\
GRPO, seed 11 & 6.2\% & 9.9\% & 16.4\% & 37.9\% & 71 of 758 & 0.519 & 0.3225 \\
GRPO, seed 22 & 9.4\% & 13.8\% & 20.0\% & 30.3\% & 39 of 606 & 0.407 & 0.2835 \\
GRPO, seed 33 & 4.6\% & 9.4\% & 10.1\% & 20.0\% & 25 of 399 & 0.773 & 0.6190 \\
DRPO, seed 11 & 3.8\% & 7.8\% & 0.6\% & 0.1\% & 1 of 5 & 0.850 & 0.8485 \\
DRPO, seed 22 & 1.2\% & 9.7\% & 1.6\% & 74.9\% & 1{,}128 of 1{,}498 & 0.988 & 0.2480 \\
DRPO, seed 33 & 0.4\% & 0.1\% & 0.6\% & 0.7\% & 1 of 14 & 0.829 & 0.8235 \\
\bottomrule
\end{tabularx}

\end{table}

\begin{figure}[t]
\centering
\includegraphics[width=\textwidth]{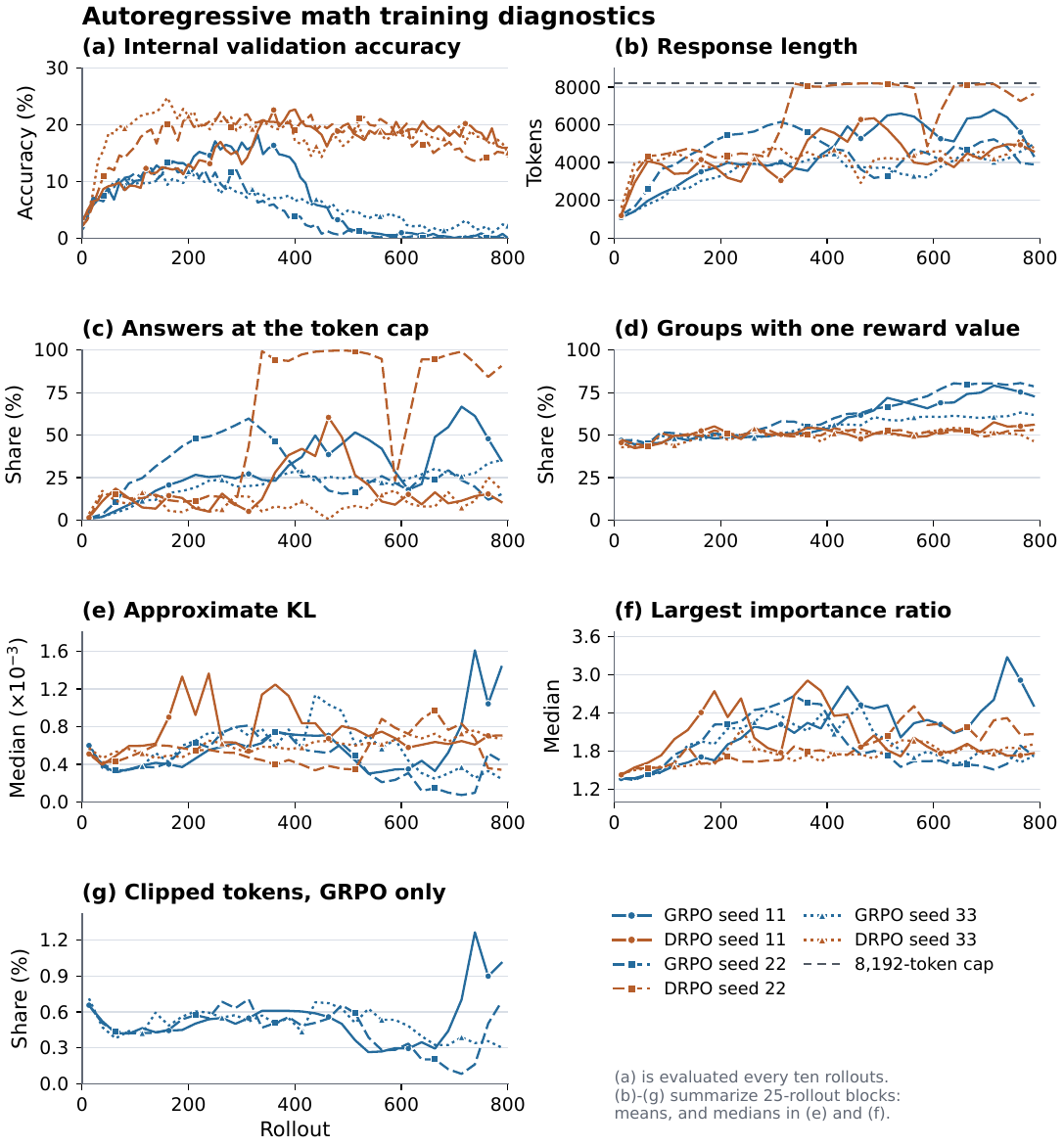}
\caption{Autoregressive training diagnostics across 800 rollouts. Validation is sampled every ten rollouts; other panels show 25-rollout block medians (for approximate KL and maximum importance ratio) or means. Clipping is plotted for GRPO only because DRPO's objective has no clipping term.}
\label{fig:e1-training}
\end{figure}

\paragraph{Internal validation and training diagnostics.}
Internal validation evaluates the 60 AIME 2024/2025 problems every ten rollouts (16 samples per problem at training temperature $1.0$). Table~\ref{tab:e1-validation} and Figure~\ref{fig:e1-training} summarize validation peaks, final values (\EOneValidGRPOEndMin{}--\EOneValidGRPOEndMax{} for GRPO; \EOneValidDRPOEndMin{}--\EOneValidDRPOEndMax{} vs.\ peaks of \EOneValidDRPOPeakMin{}--\EOneValidDRPOPeakMax{} for DRPO), and 25-rollout training diagnostics. Across the first and last 100 rollouts of standard GRPO, mean response lengths grow from \EOneLenGRPOEarlyMin{}--\EOneLenGRPOEarlyMax{} to \EOneLenGRPOLateMin{}--\EOneLenGRPOLateMax{} tokens, cap-reaching shares rise from \EOneCapGRPOEarlyMin{}--\EOneCapGRPOEarlyMax{} to \EOneCapGRPOLateMin{}--\EOneCapGRPOLateMax{}, and zero-variance prompt groups rise from \EOneZeroGRPOEarlyMin{}--\EOneZeroGRPOEarlyMax{} to \EOneZeroGRPOLateMin{}--\EOneZeroGRPOLateMax{}, while 25-rollout block medians stay within \EOneKLMedianLargest{} approximate KL and \EOneRatioMedianLargest{} maximum importance ratio (at most \EOneClipLargest{} clipped tokens per rollout; isolated maxima \EOneKLLargest{} KL and \EOneRatioLargest{} ratio).

\begin{table}[t]
\centering\scriptsize
\caption{Internal validation accuracy (mean accuracy across 960 completions on 60 AIME problems) and validation-selected MATH-500 checkpoints. $^{\dagger}$~Averages repeated evaluations of the same checkpoint.}
\label{tab:e1-validation}
\begin{tabularx}{\textwidth}{@{}Xrrrrrrr@{}}
\toprule
 & \multicolumn{3}{c}{Validation accuracy} & \multicolumn{3}{c}{Validation-selected checkpoint} & Final \\
\cmidrule(lr){2-4}\cmidrule(lr){5-7}\cmidrule(l){8-8}
Run & before & highest (rollout) & at 800 & rollout & validation & MATH-500 & MATH-500 \\
\midrule
GRPO, seed 11 & 0.0188 & 0.1823 (330) & 0.0000 & 400 & 0.1312 & 0.7875 & 0.3580 \\
GRPO, seed 22 & 0.0312 & 0.1333 (160) & 0.0010 & 200 & 0.1115 & 0.8145 & 0.3030 \\
GRPO, seed 33 & 0.0146 & 0.1177 (200) & 0.0219 & 200 & 0.1177 & 0.7915 & 0.6315 \\
DRPO, seed 11 & 0.0250 & 0.2271 (400) & 0.1594 & 400 & 0.2271 & 0.8675 & 0.8488$^{\dagger}$ \\
DRPO, seed 22 & 0.0208 & 0.2219 (260) & 0.1438 & 200 & 0.2135 & 0.8710 & 0.8120 \\
DRPO, seed 33 & 0.0344 & 0.2479 (160) & 0.1510 & 200 & 0.2156 & 0.8645 & 0.8240 \\
\bottomrule
\end{tabularx}

\end{table}

\paragraph{Trajectory provenance and train--evaluation overlap.}
In the primary comparison, seed IDs controlled data ordering while rollout and benchmark decoding were unseeded (Table~\ref{tab:e1-seeded} reports separate \texttt{{-}{-}seed 42} sensitivity reevaluations, which still exhibit small run-to-run decoding variation across repeats and evaluation-stack revisions relative to the matched \texttt{{-}{-}seed 42} base in Table~\ref{tab:p0-2-summary}). For GRPO seed~11, where rollout-200 and rollout-400 checkpoints from an initial launch were unavailable for external evaluation, all primary-comparison tables and figures report a single complete 800-rollout run (resumed cleanly at checkpoint 400); DRPO seed~22 similarly resumed from checkpoint 200 with full model, optimizer, and data-loader state restored. Across \EOneTrainPrompts{} training prompts, dataset auditing identifies \EOneOverlapMath{} MATH-500 matches (\EOneOverlapMathVerbatim{} verbatim and \EOneOverlapMathNear{} near-verbatim after normalization; \EOneOverlapTemplate{} additional template-similar items retained) and zero AIME matches; excluding the \EOneOverlapMath{} items changes no checkpoint's direction relative to base in either the primary runs (max shift \EOneOverlapShiftMax{}) or the \PTwoCheckpoints{} multi-seed attribution checkpoints below (max shift \PTwoOverlapShiftMax{}).

\begin{table}[t]
\centering\small
\caption{Seeded (\texttt{{-}{-}seed 42}) sensitivity reevaluations of selected checkpoints from the primary comparison.}
\label{tab:e1-seeded}
\begin{tabular}{@{}llrrr@{}}
\toprule
Weights / rollout & Repeat & MATH-500 & AIME 2024 & AIME 2025 \\
\midrule
DRPO 11 / 800 & 1 & 0.8425 & 0.1667 & 0.1750 \\
DRPO 11 / 800 & 2 & 0.8490 & 0.1708 & 0.1688 \\
GRPO 11 / 200 & 1 & 0.8030 & 0.2042 & 0.1417 \\
GRPO 11 / 400 & 1 & 0.7805 & 0.2083 & 0.1250 \\
Base & 1 & 0.6645 & 0.0896 & 0.0563 \\
Base & 2 & 0.6815 & 0.0938 & 0.0667 \\
\bottomrule
\end{tabular}

\end{table}

\begin{figure}[t]
\centering
\includegraphics[width=\textwidth]{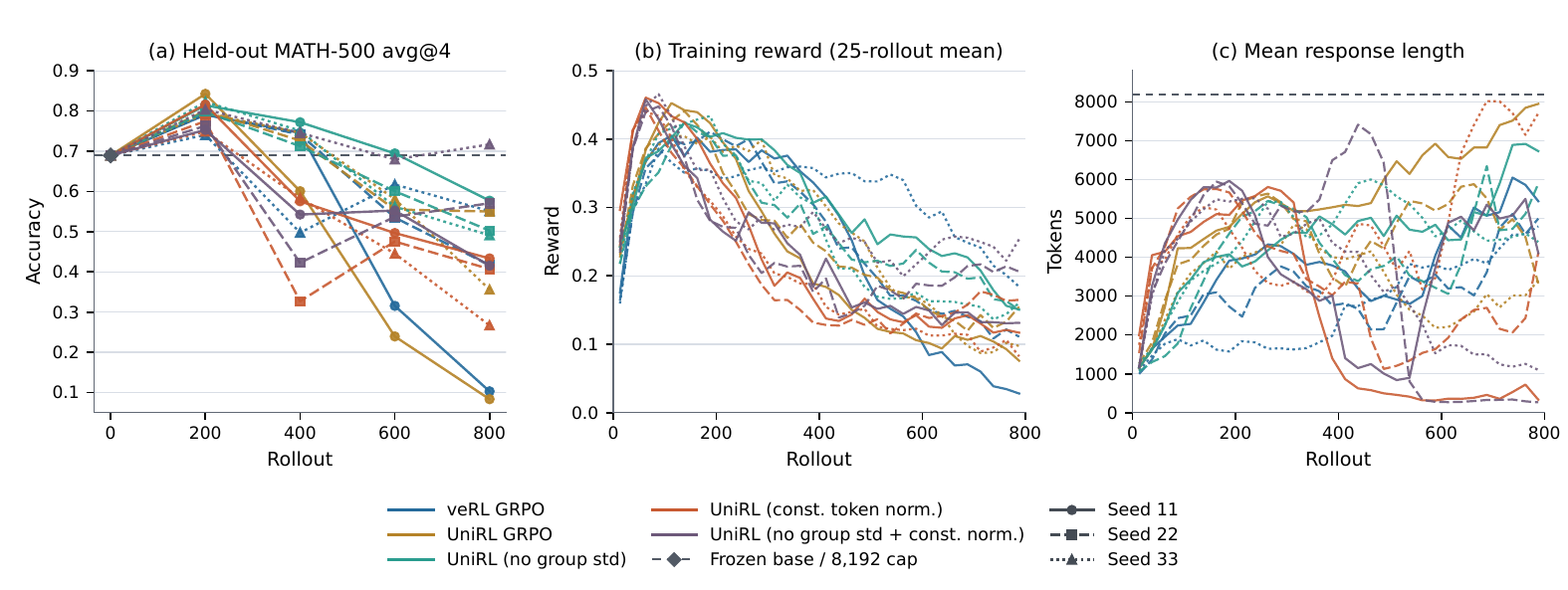}
\caption{Three-seed, 800-rollout trajectories for standard GRPO (aligned veRL and matched-protocol UniRL) and UniRL normalization ablations: (a)~held-out MATH-500 avg@4 (evaluation seed 42), (b)~25-rollout mean training reward, and (c)~25-rollout mean response length.}
\label{fig:p0-2-attribution}
\end{figure}

\paragraph{Multi-seed external reference and $2\times 2$ normalization ablations.}
To test whether standard GRPO's rollout-800 collapse is framework- or protocol-specific and isolate advantage versus token normalizations under symmetric $0.2$ clipping, we execute \PTwoRunsTotal{} 800-rollout runs across seeds 11, 22, and 33: aligned veRL standard GRPO (asynchronous vLLM TP=2, sample group standard deviation, batch balancing enabled) alongside a $2\times 2$ factorial in UniRL (SGLang TP=1 with seeded rollouts and FSDP cross-shard token balancing enabled, matching the primary GRPO serving layout while controlling rollout seeding and shard balancing). Across the four UniRL settings, matched standard GRPO and the three Dr.~GRPO~\citep{liu2025drgrpo} variants toggle group-standard-deviation division and constant 8,192-token horizon normalization separately and jointly, differing by a single resolved configuration flag along each factor. All \PTwoRunsTotal{} runs share identical global batch and update budgets on 32 H20 GPUs, except veRL seeds 11 and 22 (16 GPUs) and combined-ablation seed 22 (16 GPUs through rollout 200, then 32 GPUs); those two seed-22 runs resumed from checkpoint~200 ($^{\ddagger}$ in Table~\ref{tab:p0-2-seeds}). Tables~\ref{tab:p0-2-summary}--\ref{tab:p0-2-seeds} and Figure~\ref{fig:p0-2-attribution} evaluate all checkpoints at evaluation seed 42 against the matched frozen base (\PTwoMathBase{} on MATH-500, \PTwoMathBaseStrict{} strict).

Standard GRPO finishes below the frozen base in all three seeds in both frameworks: aligned veRL peaks at rollout 200 (mean \PTwoVeRLMeanTwoHundred{}) before falling to \PTwoVeRLMeanEightHundred{} at rollout 800 (seed range \PTwoVeRLEndEleven{}--\PTwoVeRLEndThirtyThree{}; \PTwoVeRLStrictMeanEightHundred{} strict), and matched-protocol UniRL GRPO peaks at \PTwoStdMeanTwoHundred{} before declining monotonically across every seed to \PTwoStdMeanEightHundred{} (\PTwoStdEndEleven{}, \PTwoStdEndTwentyTwo{}, and \PTwoStdEndThirtyThree{}; \PTwoStdStrictMeanEightHundred{} strict; paired veRL-minus-UniRL difference \PTwoPairVeRLMeanTwo{}, 95\% $t$ interval [\PTwoPairVeRLLow{}, \PTwoPairVeRLHigh{}]). The degradation therefore reproduces across the tested implementations and protocols, although its severity and generation diagnostics vary across seeds ($8.6\%\text{--}95.2\%$ cap share and $161\text{--}1{,}902$ loops across UniRL GRPO seeds in Table~\ref{tab:p0-2-seeds}). Within the $2\times 2$ UniRL factorial, removing group-standard-deviation division reaches \PTwoAOneMeanTwoHundred{} at rollout 200, \PTwoAOneMeanFourHundred{} at rollout 400, and \PTwoAOneMeanEightHundred{} at rollout 800 (paired difference vs.\ matched UniRL GRPO: \PTwoPairAOneMeanTwo{}, [\PTwoPairAOneLow{}, \PTwoPairAOneHigh{}]), with all three seeds below base. Constant-horizon token normalization alone degrades earlier (\PTwoATwoMeanFourHundred{} at rollout 400, \PTwoATwoMeanEightHundred{} at rollout 800; paired difference \PTwoPairATwoMeanTwo{}, [\PTwoPairATwoLow{}, \PTwoPairATwoHigh{}]), diverging between short-answer collapse in seed~11 (4.5\% cap-reaching) and elevated cap truncation and looping in seeds~22 and~33 (37.2\% and 62.2\% cap-reaching; 682 and 1{,}197 loops). Combining both changes dips at rollout 400 (\PTwoAThreeMeanFourHundred{}), rises slightly at rollout 600 (\PTwoAThreeMeanSixHundred{}), and finishes at \PTwoAThreeMeanEightHundred{} (\PTwoAThreeStrictMeanEightHundred{} strict; paired difference \PTwoPairAThreeMeanTwo{}, [\PTwoPairAThreeLow{}, \PTwoPairAThreeHigh{}]), where seed~33 recovers an above-base endpoint (\PTwoAThreeEndThirtyThree{}) with near-zero truncation and looping while seeds~11 and~22 remain below base (\PTwoAThreeEndEleven{} and \PTwoAThreeEndTwentyTwo{}). All three paired normalization intervals include zero, leaving their individual and combined effects unresolved across three seeds.

\begin{table}[t]
\centering\scriptsize
\caption{Three-seed, 800-rollout standard GRPO references (veRL and matched-protocol UniRL) and $2\times 2$ Dr.~GRPO normalization ablations (evaluation seed 42). On the base row, $\pm$ denotes completion-sampling standard error; rollout-800 $\Delta$ intervals use Student's $t$ distribution ($df=2$; per-seed endpoints in Table~\ref{tab:p0-2-seeds}). Strict counts cap-reaching ($\ge 97\%$) completions as incorrect.}
\label{tab:p0-2-summary}
\begin{tabularx}{\textwidth}{@{}Yrrrrrrr@{}}
\toprule
 & \multicolumn{4}{c}{MATH-500 avg@4 mean across 3 seeds} & \multicolumn{3}{c}{Rollout-800 summary} \\
\cmidrule(lr){2-5}\cmidrule(l){6-8}
Arm & 200 & 400 & 600 & 800 & $\Delta$ vs.\ base [95\% CI] & Strict & AIME 24 / 25 \\
\midrule
Frozen base (\texttt{{-}{-}seed 42}) & \multicolumn{4}{c}{0.6895 $\pm$ 0.0076} & --- & 0.6865 & 0.1000 / 0.0750 \\
veRL GRPO & 0.7742 & 0.6615 & 0.4892 & 0.3568 & $-$0.3327 [$-$0.90, +0.24] & 0.2842 & 0.0062 / 0.0049 \\
UniRL GRPO & 0.8122 & 0.6910 & 0.4585 & 0.3298 & $-$0.3597 [$-$0.94, +0.22] & 0.3065 & 0.0000 / 0.0021 \\
UniRL (no group std) & 0.8113 & 0.7452 & 0.6190 & 0.5235 & $-$0.1660 [$-$0.28, $-$0.05] & 0.4617 & 0.0090 / 0.0097 \\
UniRL (const. token norm.) & 0.7798 & 0.4953 & 0.4725 & 0.3692 & $-$0.3203 [$-$0.54, $-$0.10] & 0.3223 & 0.0069 / 0.0014 \\
UniRL (no group std + const. norm.) & 0.7732 & 0.5702 & 0.5897 & 0.5677 & $-$0.1218 [$-$0.50, +0.25] & 0.5090 & 0.0236 / 0.0111 \\
\bottomrule
\end{tabularx}

\end{table}

\begin{table}[t]
\centering\scriptsize
\caption{Per-seed checkpoint accuracies and rollout-800 generation diagnostics across all \PTwoRunsTotal{} multi-seed attribution runs. Cap reports the percentage of completions reaching $\ge 97\%$ of the 16{,}384-token MATH-500 limit; Loops counts completions (out of 2{,}000) exhibiting terminal repetition loops. $^{\ddagger}$~Resumed from checkpoint~200 with model and optimizer state restored (dataloader state restored on 16 GPUs for veRL; scheduler restored, seeded data source fast-forwarded, and resharded $16\to 32$ GPUs for the combined ablation).}
\label{tab:p0-2-seeds}
\begin{tabularx}{\textwidth}{@{}Yrrrrrrrr@{}}
\toprule
 & \multicolumn{4}{c}{MATH-500 avg@4 by rollout} & \multicolumn{4}{c}{Rollout-800 diagnostics \& AIME} \\
\cmidrule(lr){2-5}\cmidrule(l){6-9}
Run & 200 & 400 & 600 & 800 & Strict & Cap & Loops & AIME 24 / 25 \\
\midrule
veRL GRPO, s11 & 0.7905 & 0.7455 & 0.3155 & 0.1030 & 0.0565 & 86.2\% & 1{,}702 & 0.0000 / 0.0000 \\
veRL GRPO, s22$^{\ddagger}$ & 0.7915 & 0.7415 & 0.5350 & 0.4165 & 0.2720 & 52.2\% & 995 & 0.0104 / 0.0083 \\
veRL GRPO, s33 & 0.7405 & 0.4975 & 0.6170 & 0.5510 & 0.5240 & 24.9\% & 513 & 0.0083 / 0.0062 \\\addlinespace[2.5pt]
UniRL GRPO, s11 & 0.8425 & 0.6005 & 0.2395 & 0.0835 & 0.0300 & 95.2\% & 1{,}902 & 0.0000 / 0.0021 \\
UniRL GRPO, s22 & 0.8000 & 0.7265 & 0.5550 & 0.5500 & 0.5445 & 8.6\% & 161 & 0.0000 / 0.0021 \\
UniRL GRPO, s33 & 0.7940 & 0.7460 & 0.5810 & 0.3560 & 0.3450 & 26.8\% & 515 & 0.0000 / 0.0021 \\\addlinespace[2.5pt]
UniRL (no group std), s11 & 0.8140 & 0.7720 & 0.6945 & 0.5770 & 0.5095 & 38.2\% & 762 & 0.0146 / 0.0083 \\
UniRL (no group std), s22 & 0.7975 & 0.7125 & 0.6005 & 0.5025 & 0.3900 & 50.0\% & 976 & 0.0000 / 0.0042 \\
UniRL (no group std), s33 & 0.8225 & 0.7510 & 0.5620 & 0.4910 & 0.4855 & 21.0\% & 415 & 0.0125 / 0.0167 \\\addlinespace[2.5pt]
UniRL (const. token norm.), s11 & 0.8160 & 0.5755 & 0.4965 & 0.4335 & 0.4305 & 4.5\% & 82 & 0.0000 / 0.0021 \\
UniRL (const. token norm.), s22 & 0.7745 & 0.3270 & 0.4755 & 0.4070 & 0.3415 & 37.2\% & 682 & 0.0188 / 0.0021 \\
UniRL (const. token norm.), s33 & 0.7490 & 0.5835 & 0.4455 & 0.2670 & 0.1950 & 62.2\% & 1{,}197 & 0.0021 / 0.0000 \\\addlinespace[2.5pt]
UniRL (no group std + const. norm.), s11 & 0.7530 & 0.5425 & 0.5525 & 0.4155 & 0.2395 & 62.8\% & 1{,}250 & 0.0021 / 0.0000 \\
UniRL (no group std + const. norm.), s22$^{\ddagger}$ & 0.7630 & 0.4225 & 0.5370 & 0.5705 & 0.5705 & 0.0\% & 0 & 0.0312 / 0.0021 \\
UniRL (no group std + const. norm.), s33 & 0.8035 & 0.7455 & 0.6795 & 0.7170 & 0.7170 & 0.9\% & 17 & 0.0375 / 0.0312 \\
\bottomrule
\end{tabularx}

\end{table}

Table~\ref{tab:e1-attribution} summarizes single-seed checkpoint-200 exploratory continuations, including two DRPO overlong-response penalty variants through rollout~400 (\RefreshTThreeHardPenalty{} and \RefreshTThreeSoftPenalty{} on MATH-500), alongside initial single-seed pilots preceding the full three-seed attribution study in Tables~\ref{tab:p0-2-summary}--\ref{tab:p0-2-seeds}.

\begin{table}[t]
\centering\small
\caption{Single-seed pilot checkpoint accuracies, including DRPO overlong-response penalty continuations from checkpoint~200 to rollout~400.}
\label{tab:e1-attribution}
\begin{tabular}{@{}lrrrr@{}}
\toprule
Arm & Rollout & MATH-500 & AIME 2024 & AIME 2025 \\
\midrule
UniRL (no group std) & 400 & 0.7405 & 0.1313 & 0.0792 \\
UniRL (no group std) & 600 & 0.7260 & 0.0792 & 0.0563 \\
UniRL (const. token norm.) & 400 & 0.7780 & 0.1313 & 0.1062 \\
UniRL (const. token norm.) & 600 & 0.7320 & 0.0521 & 0.0542 \\
UniRL (no group std + const. norm.) & 400 & 0.7970 & 0.1875 & 0.1042 \\
UniRL (no group std + const. norm.) & 600 & 0.7115 & 0.0833 & 0.0417 \\
veRL GRPO & 200 & 0.7625 & 0.1271 & 0.1167 \\
veRL GRPO & 400 & 0.7235 & 0.0958 & 0.0938 \\
veRL GRPO & 600 & 0.7225 & 0.0917 & 0.0375 \\
UniRL DRPO (zero cap reward) & 400 & 0.8305 & 0.1688 & 0.1750 \\
UniRL DRPO (soft cap penalty) & 400 & 0.8395 & 0.2167 & 0.1896 \\
\bottomrule
\end{tabular}

\end{table}

\FloatBarrier
\subsection{Diffusion learning}
\label{app:e2}

\begin{figure}[t]
\centering
\includegraphics[width=\textwidth]{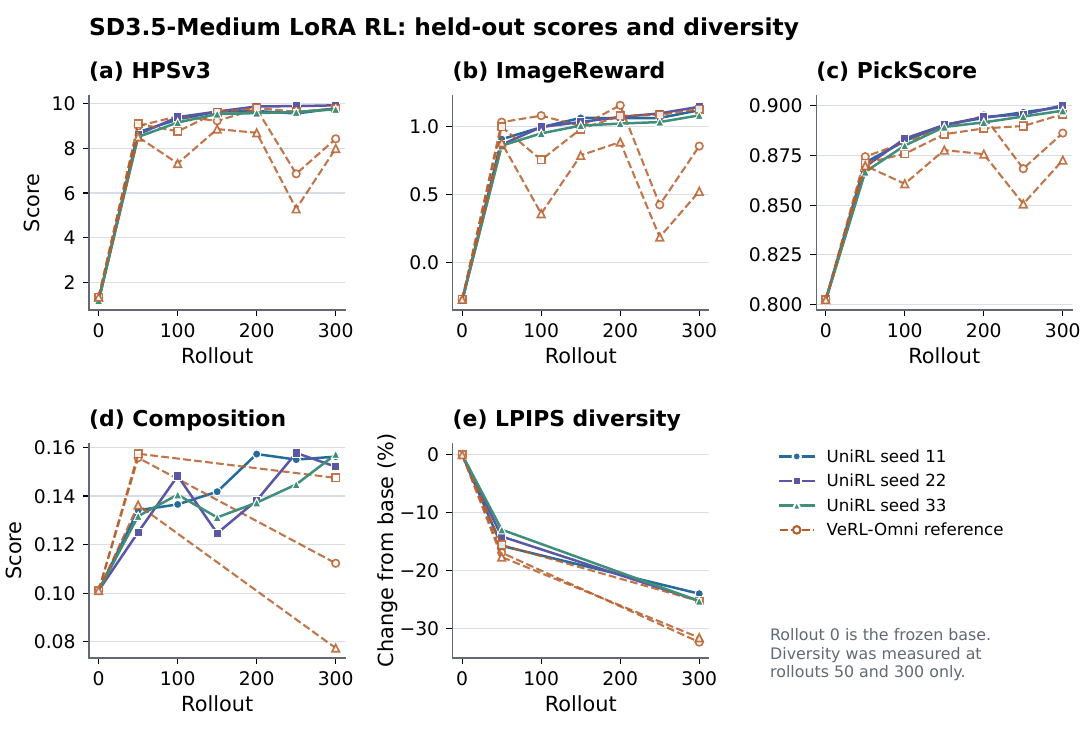}
\caption{SD3.5-Medium LoRA text-to-image held-out checkpoint trajectories in UniRL and native VeRL-Omni (orange dashed). Panels (a)--(c) score 1,632 held-out preference prompts (16 images/prompt at UniRL rollouts 0 and 300; sample index zero at intermediate UniRL checkpoints and across VeRL-Omni checkpoints; PickScore is also the training reward), panel~(d) evaluates Soft-TIFA compositional alignment over 800 prompts $\times$ 1 image, and panel~(e) reports relative change in 16-image within-prompt LPIPS at rollouts 50 and 300.}
\label{fig:e2-reported}
\end{figure}

Preference and composition gains in single-stage diffusion accompany reduced within-prompt sample diversity (Table~\ref{tab:rq1} and Figure~\ref{fig:e2-reported}). By rollout 50, within-prompt LPIPS has already changed by \ETwoDiversityEarly{} (\ETwoDiversityEarlyShare{} of its rollout-300 reduction) while single-image HPSv3 has reached \RefreshETwoHPSEarlyShare{}\% of its final gain, indicating that diversity reduction occurs early alongside reward optimization.

\paragraph{Training recipe.}
Single-stage text-to-image training uses SD3.5-Medium with 48 prompts and 16 images per prompt at $384\times384$ resolution, ten denoising steps with three early-window SDE transitions ($\eta=0.8$, guidance $1.0$, distinct initial noise), and PickScore reward. Advantages subtract the prompt-group mean and divide by batch-wide reward standard deviation. LoRA (rank/alpha 32/64 on eight attention projections) trains with two updates per rollout, microbatch eight, learning rate and weight decay $10^{-4}$, PPO clip $10^{-5}$, and weight publication every rollout across three seeds (11, 22, and 33) for 300 rollouts on one eight-H20 node.

\paragraph{Judge and evaluation protocols.}
The frozen base and 50-rollout checkpoints generate $512\times512$ images (40 steps, guidance $1.0$, seed 42) via a shared diffusers pipeline. PartiPrompts HPSv3~\citep{ma2025hpsv3} is primary, complemented by ImageReward~\citep{xu2023imagereward}, held-out PickScore, and compositional alignment scored by Soft-TIFA~\citep{kamath2025geneval2} with a Qwen3-VL-8B judge over 800 synthetic compositional prompts (not the official GenEval~2 prompt set). While base and rollout-300 preference exports evaluate 16 images across 1,632 prompts and intermediate checkpoints evaluate sample index zero, Table~\ref{tab:e2-one-image} reports the consistently scored sample-zero endpoint comparison at rollout 300 relative to the frozen base. Within-prompt LPIPS~\citep{zhang2018lpips} computes all pairwise AlexNet distances among the 16 images per prompt at rollouts 0, 50, and 300, with aggregate 95\% Student-$t$ intervals across the three training seeds.

\begin{table}[t]
\centering\small
\caption{Consistently scored single-image (sample index zero) SD3.5-Medium preference endpoints at rollout 300 across three training seeds.}
\label{tab:e2-one-image}
\begin{tabular}{@{}lrrrr@{}}
\toprule
Judge & Base & Rollout 300 & Change & 95\% seed interval \\
\midrule
HPSv3 & 1.3490 & 9.7973 & +8.4483 & [+8.2808, +8.6157] \\
ImageReward & $-$0.2711 & 1.0998 & +1.3709 & [+1.3068, +1.4350] \\
PickScore & 0.8024 & 0.8984 & +0.0960 & [+0.0929, +0.0992] \\
\bottomrule
\end{tabular}

\end{table}

\paragraph{Native VeRL-Omni reference.}
The three-seed native VeRL-Omni reference reaches final absolute LPIPS \ETwoRLPIPSEndAbs{} while improving held-out preference scores under its CPS transition estimator and native normalization semantics.

\paragraph{Unoptimized CLIP and pixel-level diagnostics.}
Across all \VisTotalAuditedImages{} sample-zero PartiPrompts images spanning the frozen base and all three seeds at rollouts 50 and 300 ($512\times 512$, 40 Euler steps, guidance $1.0$, seed 42), unoptimized CLIPScore (\texttt{ViT-L/14}, $100\times$ cosine similarity)~\citep{radford2021clip} increases from \VisClipBase{} to \VisClipRThreeMean{} ([\VisClipRThreeLow{}, \VisClipRThreeHigh{}]; gain \VisClipGainMean{}), while mean HSV saturation decreases by \VisSatDropPct{}\% (\VisSatBase{} to \VisSatRThreeMean{}) and high-saturation pixels ($S>0.95$) drop from \VisOversatBasePct{}\% to \VisOversatRThreePct{}\% alongside lower exact black/white RGB clipping. On the \VisStrictZeroCount{}-prompt strict zero-overlap subset, CLIPScore similarly rises from \VisStrictClipBase{} to \VisStrictClipRThreeMean{}.

\begin{figure}[htbp]
\centering
\includegraphics[width=\textwidth,height=0.82\textheight,keepaspectratio]{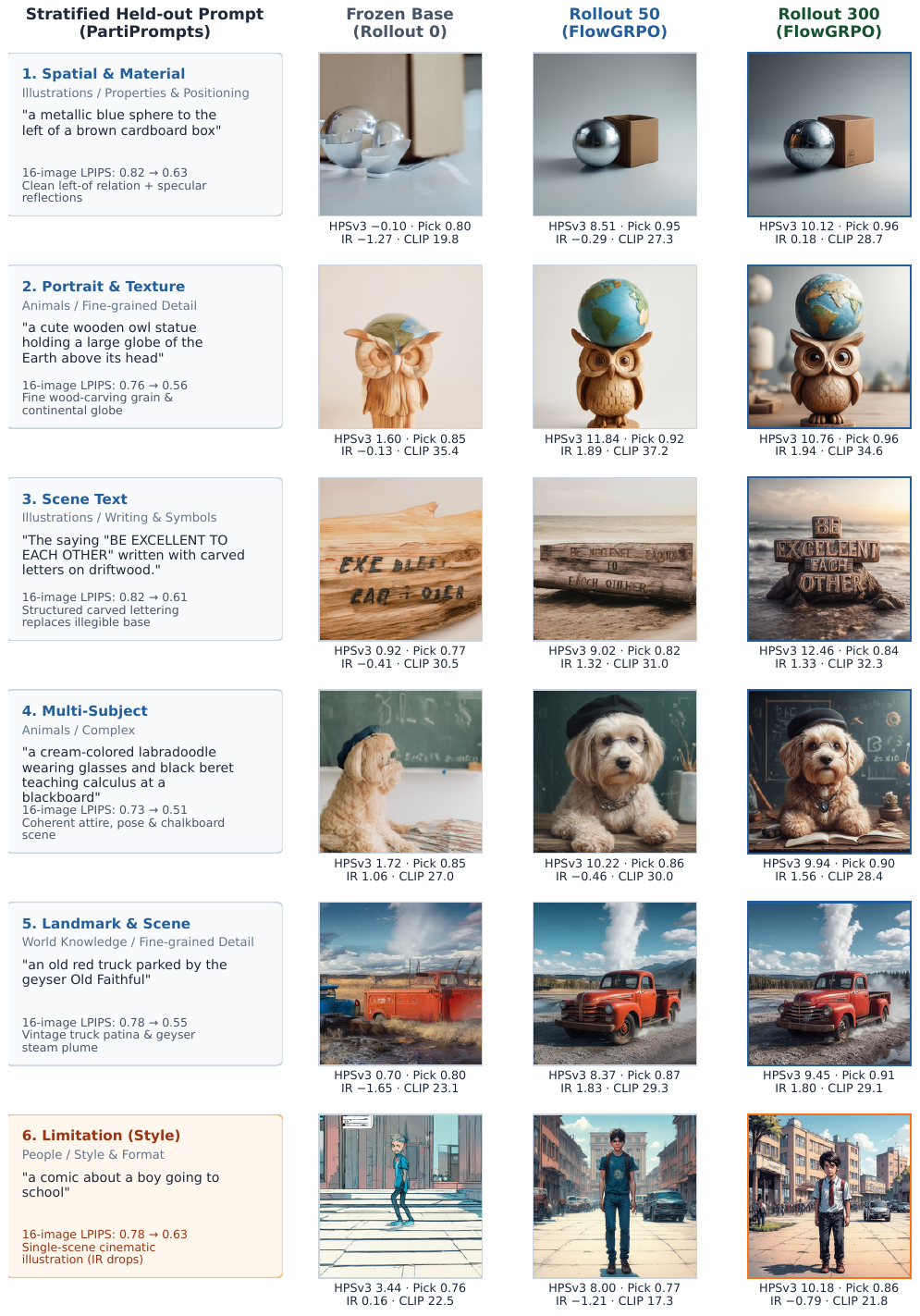}
\caption{Matched-noise qualitative progression on stratified zero-overlap PartiPrompts for SD3.5-Medium FlowGRPO (seed 22, sample index 0, $512\times 512$, 40 Euler steps, guidance $1.0$). Rows 1--5 show structural, material, and lettering improvements; Row 6 illustrates reward-model stylization bias where a single-scene cinematic illustration replaces a requested comic format.}
\label{fig:e2-progression}
\end{figure}

\begin{figure}[htbp]
\centering
\input{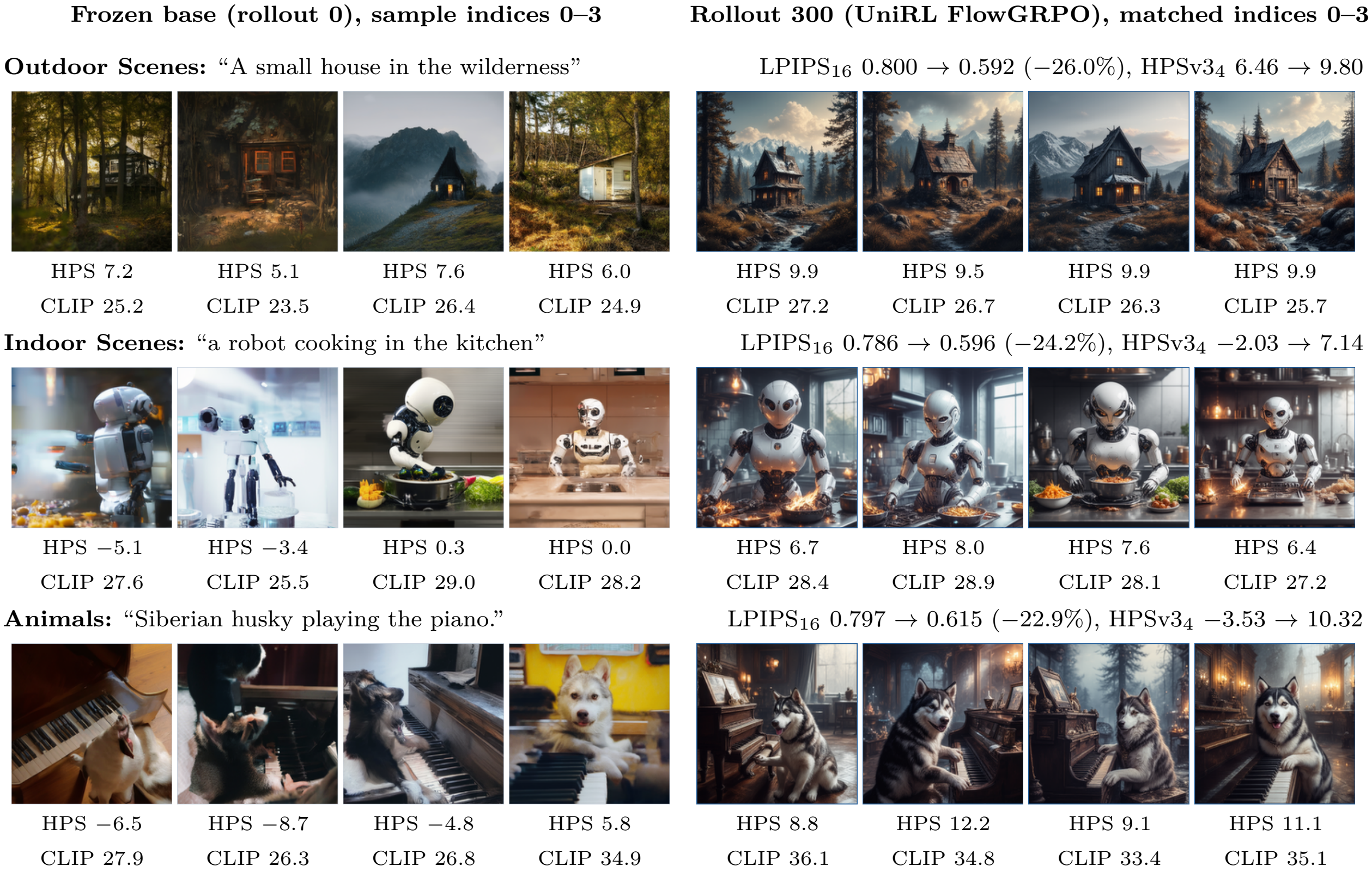}
\caption{Within-prompt sample variation across four matched noise draws (sample indices $0,\ldots,3$) before and after 300 FlowGRPO rollouts (seed 22, $512\times 512$, 40 Euler steps, guidance $1.0$). Labels under each image give HPSv3 and CLIPScore; LPIPS$_{16}$ is within-prompt LPIPS over 16 images and HPSv3$_{4}$ is the mean over the four samples shown. Across the evaluation set, 16-image LPIPS falls to ${\sim}0.60$ ($25.2\%$ reduction on seed 22; three-seed 95\% $t$ interval $23.0\%\text{--}26.6\%$ below base); in these examples, post-training removes incoherent base failures and narrows stylistic spread while retaining distinct viewpoints, poses, and layouts.}
\label{fig:e2-diversity}
\end{figure}

\paragraph{Matched-noise progression and diversity grids.}
Figure~\ref{fig:e2-progression} illustrates matched-noise progression across spatial relations, carved textures, scene lettering, classroom composition, and landmark scenes alongside a stylization limitation (Row~6, ``a comic about a boy going to school,'' where PickScore favors a single-scene cinematic illustration over a comic-strip layout, raising HPSv3 from \VisLimBaseHPS{} to \VisLimEndHPS{} while lowering ImageReward from \VisLimBaseIR{} to \VisLimEndIR{}). Figure~\ref{fig:e2-diversity} compares four matched noise draws (sample indices $0,\ldots,3$) per prompt on seed 22, showing that at LPIPS ${\sim}0.60$ post-training replaces incoherent base generations with sharper, stylistically narrower renderings while preserving distinct viewpoints, poses, and scene layouts (sample-zero HPSv3 likewise improves on \VisBlindImproved{}/\VisBlindTotal{} fixed prompt indices $0, 100, \ldots, 1500$).

\FloatBarrier
\subsection{Additional model coverage}
\label{app:coverage}

Single-run training trajectories on HunyuanImage-3.0-Instruct and MiniMax-H3 verify framework execution across additional image and audio--video architectures.

\begin{figure}[t]
\centering
\includegraphics[width=.94\textwidth]{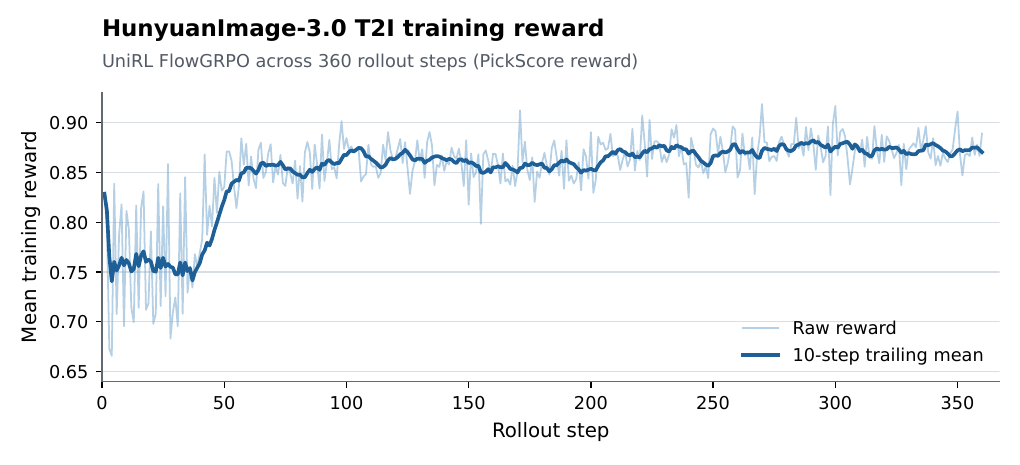}
\caption{Single-run HunyuanImage-3.0 training reward through rollout 360 (raw rollout values and trailing ten-rollout mean).}
\label{fig:hi3-reproduction}
\end{figure}

\paragraph{HunyuanImage-3.0.}
HunyuanImage-3.0-Instruct runs single-stage train-side diffusion on eight H20 GPUs (16 prompts $\times$ 4 images at $1{,}024\times1{,}024$, 16 inference steps, three SDE transitions, FlowGRPO, PickScore reward, seed 42). Mean training reward increases from \HiThreeRewardFirst{} over steps 1--10 to \HiThreeRewardFinal{} over steps 351--360 through rollout 360 (Figure~\ref{fig:hi3-reproduction}).

\begin{figure}[t]
\centering
\includegraphics[width=.94\textwidth]{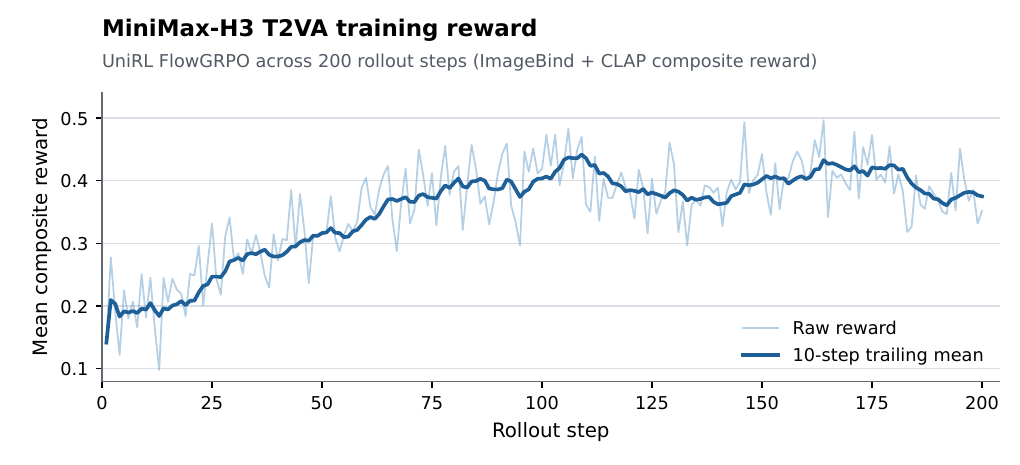}
\caption{Single-run MiniMax-H3 composite training reward through rollout 200 (raw rollout values and trailing ten-rollout mean).}
\label{fig:minimax-h3-reproduction}
\end{figure}

\paragraph{MiniMax-H3.}
MiniMax-H3 runs joint audio--video diffusion on eight H20 GPUs (8 prompts $\times$ 16 trajectories, $256\times384$, 124 frames, ten denoising/SDE steps, FlowGRPO, one update per rollout, learning rate $10^{-4}$, seed 42), scored by middle-frame ImageBind audio--video correspondence and CLAP text--audio alignment. Mean composite training reward rises from \HThreeRewardFirst{} over steps 1--10 to \HThreeRewardFinal{} over steps 191--200 through rollout 200 (Figure~\ref{fig:minimax-h3-reproduction}).

\FloatBarrier

\section{Compositional learning}
\label{app:composition}

This appendix supports the composed prompt--rewrite--image study in Section~\ref{sec:composition} (RQ2). Appendix~\ref{app:e4-grouping} gives the training and evaluation protocol and the per-judge grouping contrasts; Appendix~\ref{app:e4-checks} reports the structural checks showing that lineage-based grouping reproduces an explicit ID-join reference.

\subsection{Effect of advantage-grouping scope}
\label{app:e4-grouping}

We ask how advantage-grouping scope affects learning in a prompt $\to$ rewrite $\to$ image pipeline. Both grouping scopes freeze the Qwen3-0.6B rewriter and optimize only the SD3.5-Medium diffusion LoRA. Root scope groups image descendants of each original prompt; rewrite scope groups images under each rewrite. Both substantially outperform the frozen base, with comparable three-seed endpoints whose paired interval spans zero.

Each rollout starts with eight original prompts, four rewrites per prompt, and eight images per rewrite. Changing the scope changes the advantage-normalization population over the same trajectory tree geometry. Both settings share an identical configuration except for the grouping key, retaining a 512-token rewrite limit and enabling update shuffling. Within each seed pair, training rewrites and frozen-rewriter weights match across settings.

The primary contrast is the mean within-seed root-minus-rewrite difference in original-prompt HPSv3 at rollout 300, with a Student-$t$ interval across paired training seeds ($df=2$). Figure~\ref{fig:e4-checkpoints} and Table~\ref{tab:e4-grouping} show the untrained baseline and primary endpoint. All six runs improve over the frozen base without collapse, while the three-seed contrast interval spans zero.

The diffusion stage trains at $512\times512$ with ten denoising steps, one sampled SDE index among 0--8, noise parameter $\eta=0.7$, LoRA rank/alpha 16/32, learning rate $3\times10^{-4}$, zero weight decay, PPO clip $10^{-4}$, trainer-recomputed replay anchor, two updates per rollout, and microbatch one. Each run executes 300 rollouts on one eight-H20 node, saving checkpoints every 50 rollouts across seeds 11, 22, and 33 per scope.

\begin{figure}[htbp]
\centering
\includegraphics[width=\textwidth,height=0.82\textheight,keepaspectratio]{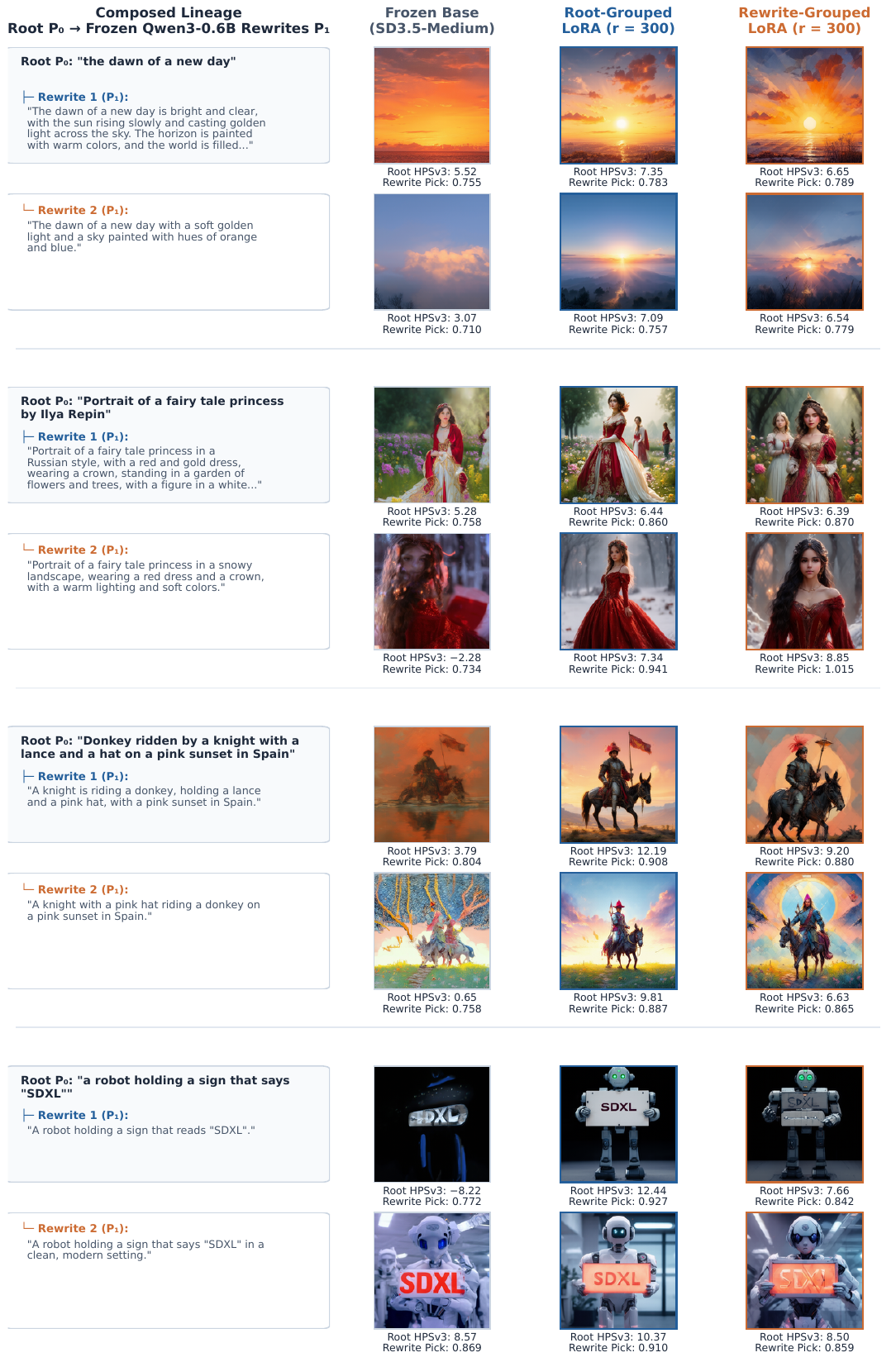}
\caption{Qualitative $P_0 \to P_1 \to P_2$ lineage branches from the composed prompt--rewrite--image workflow (seed 22, $512\times 512$, 40 Euler steps, guidance $1.0$, matched initial noise; two selected frozen Qwen3-0.6B rewrites $P_1$ per root prompt $P_0$). Root HPSv3 reports the archived seed-matched evaluation score, and Rewrite Pick evaluates the rendered checkpoint output directly.}
\label{fig:e4-qualitative}
\end{figure}

\begin{figure}[t]
\centering
\includegraphics[width=\textwidth]{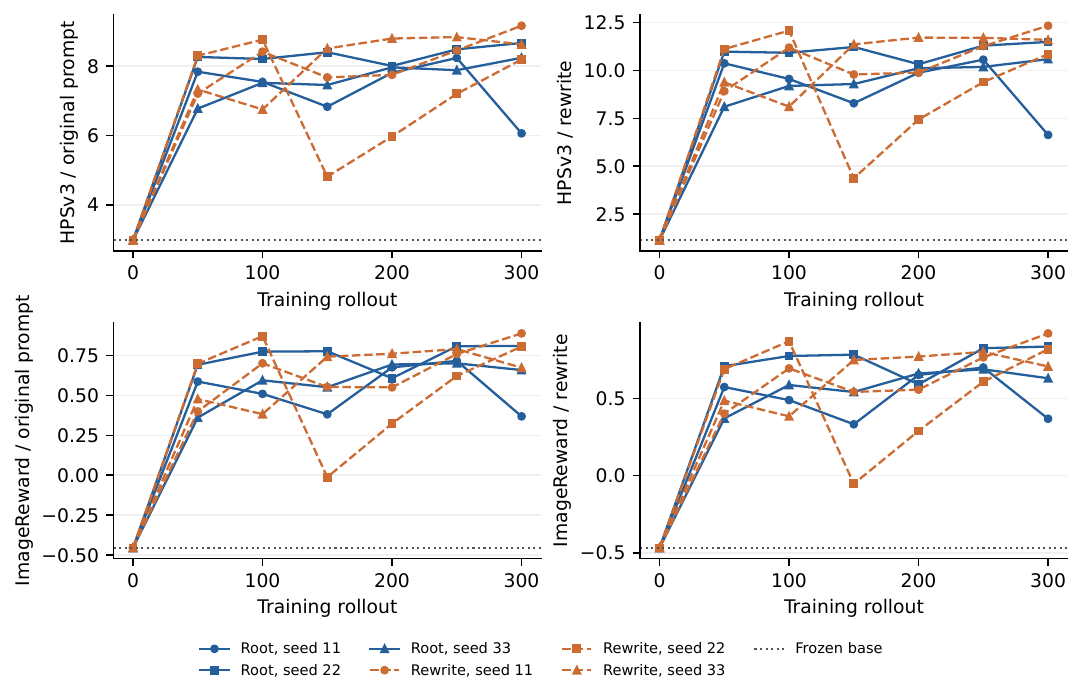}
\caption{Composed prompt--rewrite--image judge trajectories across checkpoints. Each curve shows one training run under root or rewrite credit grouping with a shared frozen rewriter; original-prompt HPSv3 at rollout 300 is the primary endpoint.}
\label{fig:e4-all-judges}
\end{figure}

PickScore training reward evaluates each rewritten prompt, whereas primary HPSv3 evaluation conditions on the original root prompt (the shipped PickScore splits share \EZeroSplitOverlap{} normalized texts). Held-out generation uses a shared cached manifest of 64 root prompts with four frozen rewrites per prompt and eight image seeds per rewrite (2{,}048 images per checkpoint) at $512\times512$, 40 denoising steps, guidance $1.0$, and evaluation seed 42. Figure~\ref{fig:e4-all-judges} and Table~\ref{tab:e4-all-contrasts} report all checkpoint judge trajectories and paired contrasts across original- and rewrite-conditioned HPSv3 and ImageReward, and Figure~\ref{fig:e4-qualitative} illustrates two frozen rewrites per root prompt alongside matched-noise checkpoint generations across both grouping scopes.

\begin{table}[t]
\centering\scriptsize
\caption{Paired checkpoint contrasts (root scope minus rewrite scope) across judges in the composed prompt--rewrite--image study. None of the \EFourVTwoIntervals{} three-seed $t$ intervals ($df=2$) excludes zero.}
\label{tab:e4-all-contrasts}
\begin{tabular}{llrrrrr}
\toprule
Rollout & Judge/context & Seed 11 & Seed 22 & Seed 33 & Mean & 95\% CI \\
\midrule
50 & HPSv3 / original prompt & +0.632 & $-$0.036 & $-$0.551 & +0.015 & [$-$1.46, +1.49] \\
50 & HPSv3 / rewrite & +1.455 & $-$0.137 & $-$1.278 & +0.013 & [$-$3.40, +3.42] \\
50 & ImageReward / original prompt & +0.187 & $-$0.007 & $-$0.116 & +0.021 & [$-$0.36, +0.40] \\
50 & ImageReward / rewrite & +0.172 & +0.019 & $-$0.115 & +0.025 & [$-$0.33, +0.38] \\
100 & HPSv3 / original prompt & $-$0.871 & $-$0.557 & +0.768 & $-$0.220 & [$-$2.38, +1.94] \\
100 & HPSv3 / rewrite & $-$1.635 & $-$1.157 & +1.080 & $-$0.571 & [$-$4.17, +3.03] \\
100 & ImageReward / original prompt & $-$0.192 & $-$0.097 & +0.212 & $-$0.026 & [$-$0.55, +0.50] \\
100 & ImageReward / rewrite & $-$0.205 & $-$0.096 & +0.203 & $-$0.033 & [$-$0.56, +0.49] \\
150 & HPSv3 / original prompt & $-$0.846 & +3.593 & $-$1.054 & +0.564 & [$-$5.96, +7.08] \\
150 & HPSv3 / rewrite & $-$1.500 & +6.854 & $-$2.073 & +1.094 & [$-$11.32, +13.51] \\
150 & ImageReward / original prompt & $-$0.171 & +0.789 & $-$0.192 & +0.142 & [$-$1.25, +1.53] \\
150 & ImageReward / rewrite & $-$0.209 & +0.837 & $-$0.207 & +0.140 & [$-$1.36, +1.64] \\
200 & HPSv3 / original prompt & +0.059 & +2.035 & $-$0.832 & +0.421 & [$-$3.22, +4.07] \\
200 & HPSv3 / rewrite & $-$0.010 & +2.888 & $-$1.602 & +0.426 & [$-$5.23, +6.08] \\
200 & ImageReward / original prompt & +0.125 & +0.284 & $-$0.068 & +0.114 & [$-$0.32, +0.55] \\
200 & ImageReward / rewrite & +0.095 & +0.301 & $-$0.110 & +0.095 & [$-$0.42, +0.61] \\
250 & HPSv3 / original prompt & $-$0.218 & +1.284 & $-$0.956 & +0.037 & [$-$2.80, +2.87] \\
250 & HPSv3 / rewrite & $-$0.705 & +1.903 & $-$1.522 & $-$0.108 & [$-$4.55, +4.34] \\
250 & ImageReward / original prompt & $-$0.043 & +0.187 & $-$0.089 & +0.018 & [$-$0.35, +0.39] \\
250 & ImageReward / rewrite & $-$0.066 & +0.217 & $-$0.113 & +0.013 & [$-$0.43, +0.46] \\
300 & HPSv3 / original prompt & $-$3.107 & +0.477 & $-$0.386 & $-$1.005 & [$-$5.65, +3.64] \\
300 & HPSv3 / rewrite & $-$5.702 & +0.641 & $-$1.005 & $-$2.022 & [$-$10.20, +6.15] \\
300 & ImageReward / original prompt & $-$0.520 & +0.004 & $-$0.015 & $-$0.177 & [$-$0.92, +0.56] \\
300 & ImageReward / rewrite & $-$0.553 & +0.017 & $-$0.076 & $-$0.204 & [$-$0.96, +0.56] \\
\bottomrule
\end{tabular}

\end{table}

\FloatBarrier
\subsection{Structural checks and module reuse}
\label{app:e4-checks}

\paragraph{Lineage equivalence and round-trip checks.}
To confirm that tree-based credit assignment and batching match an explicit flat-table ID-join reference without misaligning stage state, we check both synthetic trees and recorded training batches:
\begin{itemize}[leftmargin=*,topsep=2pt,itemsep=2pt]
\item \textbf{Synthetic fixtures:} Across all \EFourChecks/\EFourChecks{} multi-stage test cases per grouping scope, root-shard splitting, gathering, reward propagation, and group normalization agree bit-for-bit with a flat-row ID join.
\item \textbf{Captured training rollouts:} Across the first two rollouts of all six composed runs (\RefreshEFourCaptures{} captures, each verified under both 8 root groups of 32 images and 32 rewrite groups of 8 images), lineage-computed advantages match the flat ID-join reference exactly in \texttt{float32} (max absolute gap $\approx\RefreshEFourDoubleDifference{}$ vs.\ \texttt{float64}), and recorded conditions, latents, next latents, and transition log probabilities round-trip without error through \texttt{split}, \texttt{select}, and \texttt{concat}. Appendix~\ref{app:systems-pilots} repeats this advantage check on all \EFiveRVTwoRecordedRollouts{} capture summaries in single-process Python and verifies multi-process GPU tensor round trips on synthetic payloads of matching geometry.
\end{itemize}

\paragraph{Workflow code reuse.}
A static module line-count inventory (\texttt{wc -l} over a committed module list at revision \texttt{73e9b69}, listed in Table~\ref{tab:software-revisions}) counts \RefreshEFourPEWorkflowLOC{} lines of workflow-specific trainer and model-bundle wiring alongside \RefreshEFourSharedCoreLOC{} lines in the selected shared trajectory, batch and transport, and rollout-manager core modules (\RefreshEFourTotalLOC{} inventoried lines, excluding stage model and algorithm adapters).

\section{Execution efficiency and scheduling}
\label{app:systems}

This appendix expands the systems results in Section~\ref{sec:efficiency} (RQ3): the autoregressive framework comparison (Appendix~\ref{app:ar-current}), native diffusion and placement measurements (Appendix~\ref{app:systems-native}), and the trajectory-transport benchmark with short asynchronous pilots (Appendix~\ref{app:systems-pilots}).

\subsection{Autoregressive comparison}
\label{app:ar-current}

We compare standard GRPO execution on Qwen3-4B-Base across 500 rollouts in UniRL and veRL on 16 H20 GPUs (two 8-GPU nodes) per framework (Table~\ref{tab:ar-config}).

\begin{table}[htbp]
\centering\scriptsize
\caption{Aligned controls and framework-specific execution paths for the 16-GPU Qwen3-4B-Base GRPO benchmark (FSDP training~\citep{zhao2023fsdp}).}
\label{tab:ar-config}
\begin{tabularx}{\textwidth}{@{}L{0.19\textwidth}YY@{}}
\toprule
Setting & UniRL & veRL \\
\midrule
\multicolumn{3}{@{}l}{\textit{Aligned controls}} \\\addlinespace[2pt]
Workload \& sampling & \multicolumn{2}{L{\dimexpr0.81\textwidth-2\tabcolsep\relax}@{}}{64 DAPO-Math-17k prompts $\times$ 8 responses; 8,192-token cap, natural EOS, thinking on, temp./top-$p$ $1.0$, no top-$k$} \\\addlinespace[4pt]
Updates \& objective & \multicolumn{2}{L{\dimexpr0.81\textwidth-2\tabcolsep\relax}@{}}{4 updates/rollout, 10,240-token/GPU dynamic microbatch, AdamW lr $10^{-6}$, \texttt{fp32} master / \texttt{bf16} compute; group-standardized seq-mean-token-mean GRPO, $0.2$ clip (veRL dual-clip floor neutralized via \texttt{clip\_ratio\_c=10000.0}), rollout old $\log p$} \\
\addlinespace[5.5pt]\multicolumn{3}{@{}l}{\textit{Framework-specific paths and residual differences}} \\\addlinespace[2pt]
Rollout serving & 8$\times$ SGLang TP=2 (HTTP, concurrency 64, Triton prefill, FlashInfer decode; static mem.\ $0.3$ in 500-step run, $0.4$ in Table~\ref{tab:ar-short-refresh}) & 8$\times$ async vLLM TP=2 (GPU mem.\ util.\ $0.4$, CUDA graph on) \\\addlinespace[4pt]
FSDP training & Packed \texttt{FlexAttention}, shard balancing & Unpadded attention, batch balancing \\\addlinespace[4pt]
Group SD \& $\epsilon$ & Population SD, $\epsilon = 10^{-8}$ & Sample SD (adv.\ $\times\sqrt{7/8}$ vs.\ pop.\ at $G=8$), $\epsilon = 10^{-6}$ \\
\bottomrule
\end{tabularx}
\end{table}

\paragraph{Execution window and aggregation.}
The two 500-rollout runs executed concurrently on separate two-node H20 allocations. Excluding startup step~1 yields 499 measured steps (2--500). Phase token throughput divides total generated tokens by total phase duration,
\[
  v_p=\frac{\sum_t 512\,\overline{L}_t}{\sum_t T_{p,t}},
\]
weighting each step by its realized token work and elapsed time (producing the \EARGenerationThroughputPercent{}\% generation throughput gain and \EAREndToEndThroughputPercent{}\% end-to-end throughput gain in Table~\ref{tab:ar-systems}).

\begin{table}[t]
\centering\small
\caption{Autoregressive systems benchmark timer distributions (seconds) across rollouts 2--500 on 16 H20 GPUs per framework.}
\label{tab:ar-quantiles}
\begin{tabular}{llrrrr}
\toprule
System & Timer & Mean & Population SD & Median & $p_{90}$ \\
\midrule
UniRL & End-to-end & 143.519 & 28.601 & 147.710 & 172.628 \\
UniRL & Generation & 76.059 & 15.129 & 76.833 & 93.380 \\
UniRL & Training & 61.196 & 13.458 & 64.829 & 74.090 \\
veRL & End-to-end & 139.894 & 30.731 & 150.050 & 169.634 \\
veRL & Generation & 80.619 & 16.308 & 86.107 & 95.464 \\
veRL & Training & 55.743 & 14.577 & 60.399 & 70.393 \\
\bottomrule
\end{tabular}

\end{table}

\begin{table}[t]
\centering\scriptsize
\caption{Autoregressive systems comparison by 100-rollout band (rollouts 2--100 in the first row). Parentheses report mean response tokens; rate changes report $100(v_{\rm UniRL}/v_{\rm veRL}-1)$ from ratios of total tokens to total time.}
\label{tab:ar-bands}
\begin{tabular}{llrrrr}
\toprule
Rollouts & $n$ & veRL s (tokens) & UniRL s (tokens) & E2E rate $\Delta\%$ & Gen. rate $\Delta\%$ \\
\midrule
2--100 & 99 & 90.70 (2130) & 98.82 (2533) & 9.2 & 20.4 \\
101--200 & 100 & 132.51 (3418) & 153.19 (4557) & 15.3 & 27.7 \\
201--300 & 100 & 152.00 (4133) & 168.11 (4979) & 8.9 & 17.3 \\
301--400 & 100 & 164.38 (4668) & 152.22 (4501) & 4.1 & 11.9 \\
401--500 & 100 & 159.39 (4544) & 144.81 (4401) & 6.6 & 16.4 \\
2--500 & 499 & 139.89 (3782) & 143.52 (4198) & 8.2 & 17.6 \\
\bottomrule
\end{tabular}

\end{table}

\begin{figure}[t]
\centering
\includegraphics[width=\textwidth]{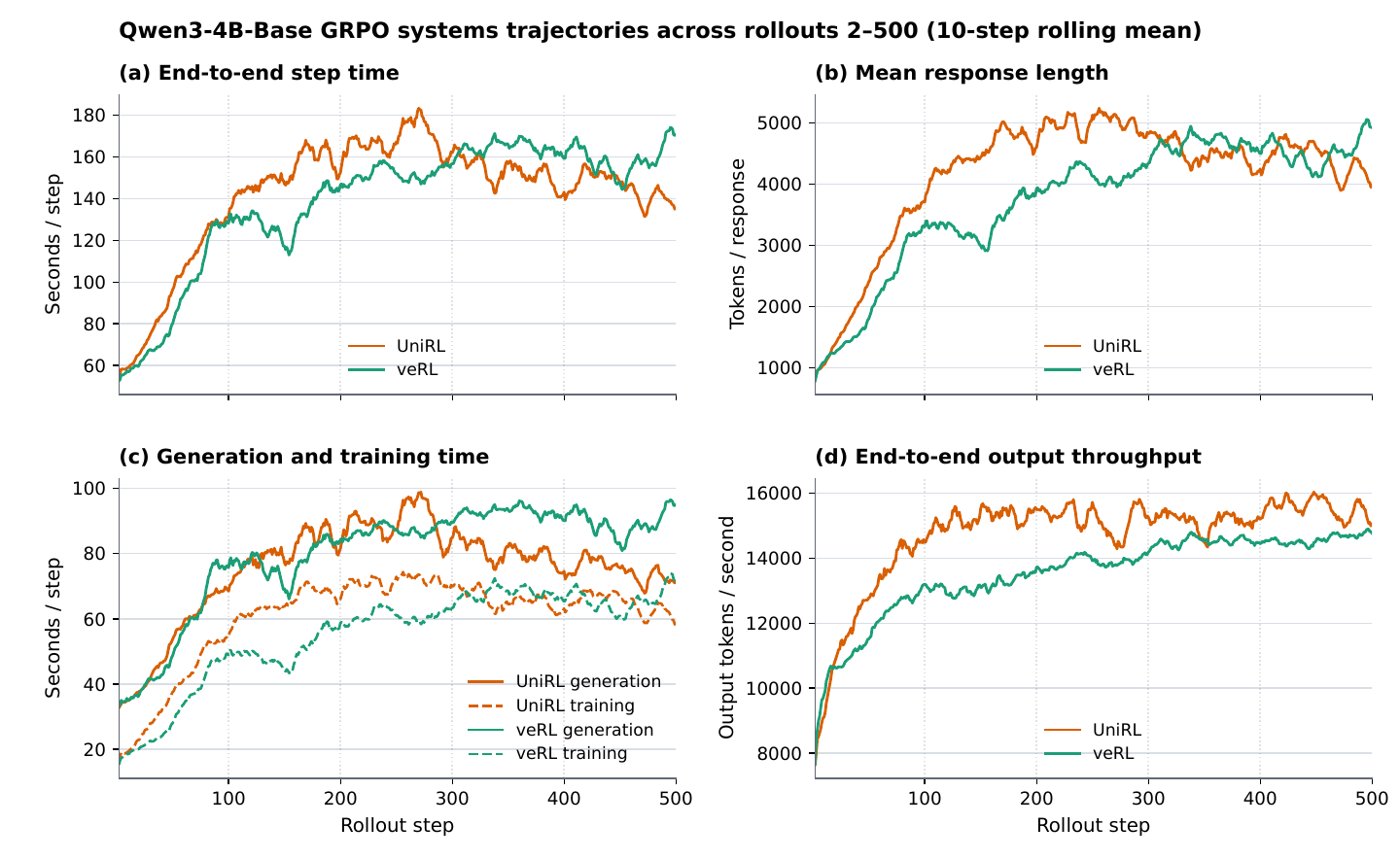}
\caption{500-rollout Qwen3-4B-Base GRPO systems trajectories (ten-step rolling means of per-step values across rollouts 2--500). Response-length trajectories cross near rollout 300 alongside raw step-time ordering, while output-token throughput favors UniRL across all bands (Table~\ref{tab:ar-bands}).}
\label{fig:ar-systems}
\end{figure}

\paragraph{Phase timings and same-allocation controls.}
Tables~\ref{tab:ar-quantiles}--\ref{tab:ar-bands} and Figure~\ref{fig:ar-systems} detail phase durations across bands: relative to veRL, UniRL's mean generation time changes by $\EARGenerationSecondsDifference{}$\,s ($\EARGenerationSecondsPercent{}\%$) while mean training time increases by $\EARTrainingSecondsDifference{}$\,s ($\EARTrainingSecondsPercent{}\%$, or \EARUniRLTrainingTokensPerSecond{} vs.\ \EARVeRLTrainingTokensPerSecond{} output tokens per training second, $+\EARTrainingThroughputPercent{}\%$) under \EARResponsePercent{}\% longer responses. UniRL logs reward (\EARUniRLRewardMean{}\,s) and weight publication (\EARUniRLPublicationMean{}\,s) as separate phases, whereas veRL executes reward scoring inside asynchronous rollout and folds weight sync into end-to-end residual time.

A common serving backend is unavailable for dense Qwen3-4B-Base at the pinned revisions: UniRL \texttt{v0.2.0}'s direct vLLM adapter (\texttt{C3} in Appendix~\ref{app:residency}) accepts only \texttt{qwen3\_moe} models at engine construction, whereas veRL \texttt{43803a66} requires a SGLang~$0.5.6+$ generation-resume interface whose PyTorch dependency (\texttt{torch >= 2.9.1}) exceeds the validated veRL environment (\texttt{torch 2.8.0}; UniRL \texttt{v0.2.0} runs SGLang~$0.5.19$). To reduce host and serving-configuration variation, Table~\ref{tab:ar-short-refresh} compares the supported SGLang and asynchronous vLLM paths sequentially on matched 16-H20 allocations at a $0.4$ serving-memory fraction, CUDA graphs enabled, equal retained step counts, and 15 verified effective-work identities. Across 16 pooled post-warm-up steps per fixed length (two launches of eight retained steps per framework in ABBA order at $2{,}048$, $4{,}096$, and $8{,}192$ tokens, emitting exact $512\times L$ output tokens per step), UniRL generates $\RefreshARFixedGenMinPct{}\%$--$\RefreshARFixedGenMaxPct{}\%$ faster, trains $\RefreshARFixedTrainMinDropPct{}\%$--$\RefreshARFixedTrainMaxDropPct{}\%$ slower, and achieves $+\RefreshARFixedTwoKEndPct{}\%$, $+\RefreshARFixedFourKEndPct{}\%$, and $+\RefreshARFixedEightKEndPct{}\%$ higher end-to-end token throughput as generation share grows with sequence length; replicating 10 of the 12 fixed-length cells on a second allocation agrees within $\le\RefreshARRepMaxDiffPct{}\%$ end-to-end ($\le 1.9\%$ in generation). On a separate two-node allocation, a sequential 50-step natural-length pair (48 retained steps per framework) yields $+\RefreshARNatGenPct{}\%$ higher generation throughput, $\RefreshARNatTrainDropPct{}\%$ lower training throughput, and $+\RefreshARNatEndPct{}\%$ higher end-to-end throughput ($+\RefreshARNatEndAltPct{}\%$ against the first allocation's veRL natural run). These controls locate the fixed-work advantage in rollout serving while reflecting both the serving engine and its framework integration.

\FloatBarrier
\begin{table}[htbp]
\centering\scriptsize
\caption{Same-allocation autoregressive controls on 16 H20 GPUs comparing UniRL \texttt{v0.2.0} (SGLang) with veRL (asynchronous vLLM) at a matched $0.4$ serving-memory fraction and CUDA graphs enabled. Fixed-length runs (\texttt{ignore\_eos=true}) use ABBA ordering across two launches of eight retained post-warm-up steps per framework ($n=16$); the natural-length comparison uses one 50-step run per framework on a second reserved allocation ($n=48$, mean response lengths in parentheses). Phase times report per-step means; token rates divide pooled output tokens by pooled phase time.}
\label{tab:ar-short-refresh}
\begin{tabular}{@{}llrrrrrrrr@{}}
\toprule
System & Length & $n$ & Step (s) & Gen (s) & Train (s) & Gen tok/s & Train tok/s & E2E tok/s & $\Delta$ E2E \\
\midrule
UniRL (SGLang) & 2048 & 16 & 55.29 & 14.36 & 35.03 & 73019 & 29935 & 18966 & +9.1\% \\
veRL (async vLLM) & 2048 & 16 & 60.32 & 23.62 & 32.91 & 44388 & 31867 & 17383 & -- \\
\addlinespace[2.5pt]UniRL (SGLang) & 4096 & 16 & 111.70 & 35.84 & 70.11 & 58510 & 29914 & 18774 & +16.0\% \\
veRL (async vLLM) & 4096 & 16 & 129.56 & 58.20 & 67.50 & 36033 & 31068 & 16187 & -- \\
\addlinespace[2.5pt]UniRL (SGLang) & 8192 & 16 & 257.83 & 107.61 & 144.62 & 38978 & 29001 & 16268 & +25.1\% \\
veRL (async vLLM) & 8192 & 16 & 322.42 & 175.24 & 142.79 & 23934 & 29374 & 13009 & -- \\
\midrule UniRL (SGLang) & Natural (1511) & 48 & 77.04 & 37.38 & 34.08 & 20697 & 22701 & 10041 & +15.4\% \\
veRL (async vLLM) & Natural (1321) & 48 & 77.71 & 47.51 & 26.25 & 14234 & 25763 & 8702 & -- \\
\bottomrule
\end{tabular}

\end{table}

\subsection{Native diffusion and placement measurements}
\label{app:systems-native}

\begin{figure}[t]
\centering
\includegraphics[width=\textwidth]{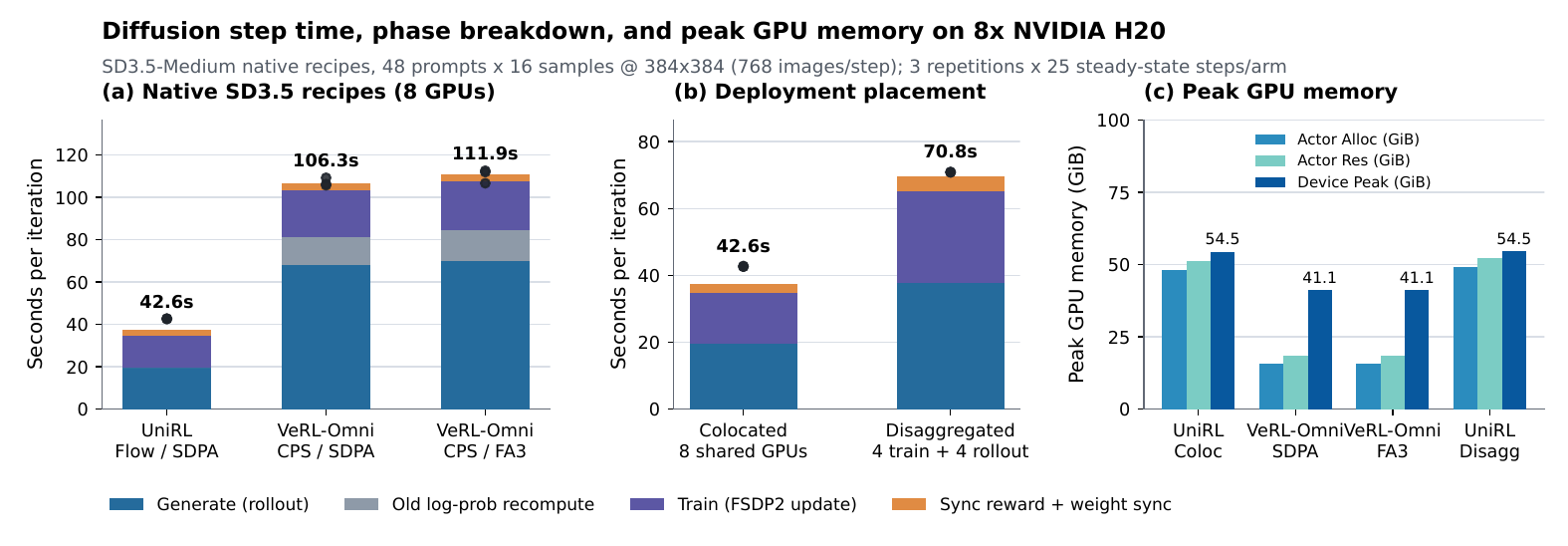}
\caption{SD3.5-Medium framework and placement topology timings across three repetitions of 25 steady-state steps per setting on an eight-GPU H20 node. In (a,b), black dots mark per-repetition medians, bar-top labels show the median of the three run medians, and stacked segments reflect non-overlapped phase timers (residual step gap reflects residency transitions); (c) shows three-repetition maximum memory (GiB).}
\label{fig:refresh-systems}
\end{figure}

We evaluate process-to-process execution stability across native SD3.5-Medium diffusion frameworks and compare colocated versus disaggregated GPU placement on an eight-GPU H20 node (Table~\ref{tab:diffusion-config}). Table~\ref{tab:native-repetitions} reports per-repetition steady-state medians with their three-run mean of medians and 95\% $t$ interval ($df=2$, matching Table~\ref{tab:diffusion-systems} and the phase means below), whereas Figure~\ref{fig:refresh-systems}(a,b) labels the median of the three run medians (\RefreshNativeRatio{}$\times$ step-time ratio for VeRL-Omni~\citep{verlomni2026} scaled dot-product attention (SDPA) and \RefreshTopologyRatio{}$\times$ for $4+4$ separate UniRL relative to colocated UniRL).

\begin{table}[htbp]
\centering\scriptsize
\caption{Aligned controls and configuration-specific execution paths for the 8-GPU SD3.5-Medium diffusion benchmarks across four settings (3 process runs $\times$ 30 steps/setting, 5 warm-up).}
\label{tab:diffusion-config}
\begin{tabularx}{\textwidth}{@{}L{0.17\textwidth}YYY@{}}
\toprule
Setting & UniRL colocated & UniRL separate & VeRL-Omni (2 configs) \\
\midrule
\multicolumn{4}{@{}l}{\textit{Aligned controls}} \\\addlinespace[2pt]
Workload \& LoRA & \multicolumn{3}{L{\dimexpr0.83\textwidth-2\tabcolsep\relax}@{}}{48 prompts $\times$ 16 images at $384^2$, 10 denoising steps, GPU VAE decode and CPU image conversion in Gen.; 2 updates/step, microbatch 8, LoRA $r/\alpha=32/64$, lr/wd $10^{-4}$, PPO clip $10^{-5}$} \\\addlinespace[4pt]
FSDP2 \& trainer & \multicolumn{3}{L{\dimexpr0.83\textwidth-2\tabcolsep\relax}@{}}{No activation checkpointing; \texttt{reshard\_after\_forward=false}, \texttt{forward\_prefetch=false}; mini-batch shuffle; trainer skips text encoder} \\
\addlinespace[5.5pt]\multicolumn{4}{@{}l}{\textit{Configuration-specific execution paths}} \\\addlinespace[2pt]
Placement \& DP & 8 colocated ($\text{DP}=8$) & 4 rollout + 4 train ($\text{DP}=4$/role) & 8 colocated ($\text{DP}=8$) \\\addlinespace[4pt]
Sampler \& attention & Flow-SDE (3 early), SDPA & Flow-SDE (3 early), SDPA & CPS; SDPA or FlashAttention-3 (FA3) \\\addlinespace[4pt]
Old-$\log p$ source & Segment reuse & Segment reuse & Separate recompute \\\addlinespace[4pt]
PickScore scoring & 8 sync post-Gen.\ (\texttt{fp32}, bs=8) & 4 sync train-slab (\texttt{fp32}, bs=8) & 1 async in Gen.\ (bs=1; $1/8$-scaled timer) \\
\bottomrule
\end{tabularx}
\end{table}

\paragraph{Phase timer boundaries and old-policy recomputation.}
In the colocated comparison, VeRL-Omni runs a separate old-log-probability recomputation pass timed at $13.43$\,s (SDPA) and $14.12$\,s (FA3) per step rather than reusing segment transition log probabilities, while the two frameworks' Reward columns reflect distinct timer boundaries. VeRL-Omni streams its single-worker PickScore scorer asynchronously inside Gen.\ ($68.03$\,s SDPA; $70.11$\,s FA3), so $\text{Gen.} + \text{Sync} + \text{Old-log}p + \text{Train}$ already accounts for nearly all step time; its exported Reward column ($7.00$\,s SDPA; $6.61$\,s FA3) divides cumulative scorer inference (${\sim}53\text{--}56$\,s) by eight GPUs plus extraction time, overlapping Gen.\ rather than adding to it. Stock UniRL (without \texttt{RewardStack} overlap) instead times a synchronous post-generation reward RPC barrier ($2.00$\,s). Even with synchronous scoring, colocated UniRL's median per-step Gen.$+$Reward duration ($21.48$\,s averaged over the three runs, matching the sum of the separate phase medians in Table~\ref{tab:diffusion-systems}; plus a $5.05$\,s full-step residency residual) is less than one-third of VeRL-Omni's generation window ($68.03$\,s SDPA).

The higher throughput of colocated UniRL comes with higher observed peak device memory usage: $54.5$\,GiB versus $41.1$\,GiB for both VeRL-Omni recipes (Figure~\ref{fig:refresh-systems}c).

\paragraph{Disaggregated placement scaling.}
Partitioning UniRL into 4 rollout + 4 training GPUs halves each role's data-parallel width, scaling three-run mean-of-medians generation ($19.48 \to 37.82$\,s, $1.94\times$), synchronous PickScore reward ($2.00 \to 3.81$\,s, $1.91\times$), and training ($15.40 \to 27.29$\,s, $1.77\times$) nearly linearly alongside a $0.68$\,s median cross-slab LoRA synchronization. Because dedicated slabs keep rollout and training resident without colocated residency transitions, the unattributed step residual falls from $5.05$\,s (colocated) to $1.09$\,s (disaggregated), limiting the overall synchronous step slowdown to $1.66\times$ ($42.66 \to 70.82$\,s; median ratio \RefreshTopologyRatio{}$\times$)---still faster than colocated VeRL-Omni ($107.09$\,s).

\begin{table}[t]
\centering\small
\caption{Per-repetition steady-state step-time medians (seconds, 25 post-warm-up steps per run) and three-run 95\% $t$ intervals for SD3.5-Medium framework and placement comparisons.}
\label{tab:native-repetitions}
\begin{tabular}{@{}lrrrrr@{}}
\toprule
Native recipe & Rep 1 & Rep 2 & Rep 3 & Mean median & 95\% interval \\
\midrule
UniRL colocated & 42.602 & 42.772 & 42.595 & 42.657 & [42.407, 42.906] \\
VeRL-Omni SDPA & 109.265 & 105.706 & 106.295 & 107.088 & [102.350, 111.827] \\
VeRL-Omni FA3 & 112.596 & 111.923 & 106.674 & 110.397 & [102.343, 118.452] \\
UniRL separate & 70.840 & 70.755 & 70.868 & 70.821 & [70.676, 70.966] \\
\bottomrule
\end{tabular}

\end{table}

\FloatBarrier
\subsection{Representation measurements and asynchronous pilots}
\label{app:systems-pilots}

We isolate multi-process trajectory coordination and reference-transport costs across topologies, followed by short-horizon asynchronous overlap pilots.

\begin{figure}[t]
\centering
\includegraphics[width=\textwidth]{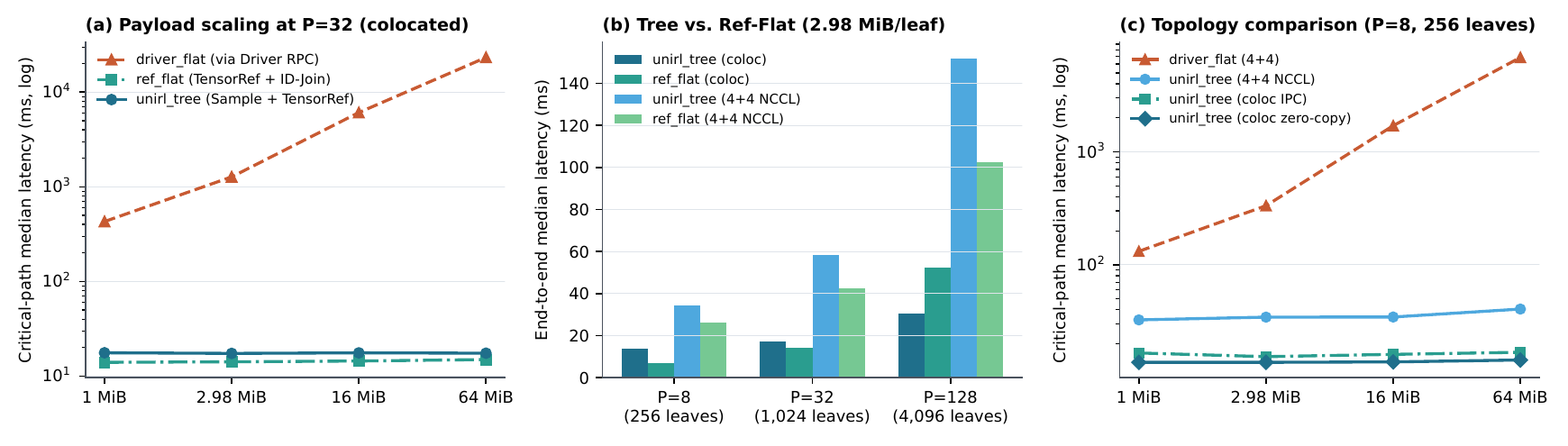}
\caption{Multi-process Ray distributed trajectory representation and transport benchmark on an eight-GPU H20 node, comparing \texttt{driver\_flat} (dense payloads routed via the coordinator and Ray Object Store), \texttt{ref\_flat} (worker-resident \texttt{TensorRef} flat tables with hash ID-joins), and \texttt{unirl\_tree} (UniRL's native \texttt{Sample}+\texttt{Part}+\texttt{TensorRef} trees). (a)~Critical-path latency vs.\ leaf payload at $P=32$ (colocated zero-copy). (b)~End-to-end median latency (control plane plus transport/materialization) of \texttt{unirl\_tree} vs.\ \texttt{ref\_flat} on $2.98$\,MiB/leaf payloads across $P\in\{8,32,128\}$ under colocated zero-copy and $4+4$ NCCL. (c)~Topology comparison across colocated zero-copy, colocated CUDA IPC, and $4+4$ NCCL for \texttt{unirl\_tree} versus $4+4$ \texttt{driver\_flat} at $P=8$ (256 leaves).}
\label{fig:e5r-overhead}
\end{figure}

\paragraph{Distributed representation and transport benchmark.}
On an eight-H20 node, our multi-process Ray single-controller benchmark coordinates one driver with GPU actors across three placement/transport modes: colocated $8\to 8$ in-process zero-copy (\texttt{colocate\_store}, 8 worker actors), colocated $8\to 8$ cross-process same-GPU CUDA IPC (\texttt{gpu\_store}, 16 slot-0/slot-1 worker actors + 8 \texttt{TensorWorker}s), and disaggregated $4\to 4$ cross-GPU NCCL (\texttt{gpu\_store}, 4 rollout + 4 training worker actors + 8 \texttt{TensorWorker}s).
It sweeps the three-stage composed branching geometry ($P \in \{8, 32, 128\}$ roots $\times 4$ rewrites $\times 8$ leaves $= 256$--$4{,}096$ leaves) across leaf payloads of $1$, composed $2.98$, $16$, and $64$\,MiB plus two colocated $128$\,MiB ($64$\,GiB/shard) boundary cells (\PThreeTotalTrials{} timed rows across \EFiveRVTwoCells{} configurations / \PThreeArmCells{} representation-configuration entries; Appendix~\ref{app:methods}).
We compare three trajectory-representation arms: (i)~\texttt{driver\_flat}, a flat-table baseline that routes dense tensor payloads through the coordinator and Ray Object Store (copying worker tensors to host memory on gather and re-materializing rebalanced shards onto worker GPUs); (ii)~\texttt{ref\_flat}, a flat-table baseline that keeps payloads worker-resident behind \texttt{TensorRef} handles and links prompt/rewrite lineage via hash-table ID joins; and (iii)~\texttt{unirl\_tree}, UniRL's native hierarchical \texttt{Sample}+\texttt{Part}+\texttt{TensorRef} tree representation with contiguous sibling slicing.
Each iteration times five stages across these arms---shard gather/concat, lineage reward propagation and prompt-/rewrite-scope advantages, cross-shard root permutation, shard-level contiguous split/scatter (preserving same-GPU locality when colocated and permuting across shards in $4\to 4$), and worker transport/materialization (Table~\ref{tab:transport-v2}, Figure~\ref{fig:e5r-overhead}):

\begin{enumerate}[leftmargin=*,topsep=2pt,itemsep=2pt]
\item \textbf{Eliminating coordinator payload traffic and colocated memory duplication (\texttt{TensorRef} vs.\ \texttt{driver\_flat}).} Routing dense tensors through the coordinator (\texttt{driver\_flat}) scales linearly with payload size (\EFiveRVTwoDriverFlatEExactColocTotalMs{}\,ms at $P=8$, $2.98$\,MiB/leaf to \EFiveRVTwoDriverFlatPThirtyTwoSixtyFourColocMs{}\,ms and \PThreeDriverFlatPThirtyTwoSixtyFourRpcGiB{}\,GiB serialized at $P=32$, $64$\,MiB/leaf), doubles peak worker GPU memory during colocated concatenation, and fails across all \PThreeOomArmCells{} \texttt{driver\_flat} cells at $P=128$, $\ge 64$\,MiB/leaf (three 186\,GiB Ray Object Store capacity-guard refusals at $64$\,MiB/leaf and two CUDA OOMs on $2\times 64$\,GiB eager GPU concat probes at $128$\,MiB/leaf). Both \texttt{TensorRef} representations keep control-plane latency nearly invariant to leaf size (\PThreeTreePEightOneColocCtrlMs{}\,ms at $1$\,MiB vs.\ \PThreeTreePEightSixtyFourColocCtrlMs{}\,ms at $64$\,MiB for \texttt{unirl\_tree} at $P=8$), cut $2.98$\,MiB/leaf coordinator metadata by ${\sim}10^4\times$ (to \EFiveRVTwoTreeEExactRpcKiB{}\,KiB and \EFiveRVTwoRefFlatEExactRpcKiB{}\,KiB), retain $1\times$ GPU memory, and complete all $P=128$ cells up to $128$\,MiB/leaf ($64$\,GiB/shard colocated) without OOM (Table~\ref{tab:transport-v2}).
\item \textbf{Tree slices versus flat ID-joins (\texttt{unirl\_tree} vs.\ \texttt{ref\_flat}).} Under shard-level contiguous root slicing, \texttt{unirl\_tree} incurs minor Python container overhead at $P=8$ (\EFiveRVTwoTreeEExactColocTotalMs{}\,ms vs.\ \EFiveRVTwoRefFlatEExactColocTotalMs{}\,ms on \texttt{colocate\_store}, or \EFiveRVTwoTreeEExactPctTwentyNine{} of a \PThreeRefEFourStepSec{}\,s reference composed step), approaches parity at $P=32$, and finishes faster than \texttt{ref\_flat} at $P=128$ ($4{,}096$ leaves) across both colocated backends as contiguous sibling slices avoid hash ID-joins (\PThreeTreePOneTwoEightSixtyFourCreditMs{}\,ms vs.\ \PThreeRefFlatPOneTwoEightSixtyFourCreditMs{}\,ms in credit/advantage) and shrink serialized metadata (\PThreeTreePOneTwoEightSixtyFourRpcKiB{}\,KiB vs.\ \PThreeRefFlatPOneTwoEightSixtyFourRpcMiB{}\,MiB). Under $4\to 4$ cross-GPU disaggregation, per-row \texttt{Part.select} span fragmentation adds modest localization overhead relative to explicit root-block slicing in \texttt{ref\_flat} (up to \EFiveRVTwoTreePOneTwoEightSixtyFourDisaggMs{}\,ms vs.\ \PThreeRefFlatPOneTwoEightSixtyFourDisaggMs{}\,ms, or $1.21\%$ vs.\ $1.05\%$ of \PThreeRefEFourStepSec{}\,s, at $P=128$, $64$\,MiB/leaf), while remaining $4.0\times\text{--}253\times$ (\texttt{unirl\_tree}) and $5.2\times\text{--}296\times$ (\texttt{ref\_flat}) faster than \texttt{driver\_flat} across non-OOM disaggregated cells (up to $1{,}336\times$ and $1{,}559\times$ colocated).
\end{enumerate}

\paragraph{Worker synchronization and payload verification.}
Gather and materialization boundaries invoke \texttt{torch.cuda.synchronize(worker\_device)} inside every participating Ray worker actor before returning to the coordinator. Across all 109 non-OOM entries, the initial measured trial verifies \texttt{float32} reward/advantage agreement (\texttt{torch.allclose} with $\text{atol}=10^{-6}$) and exact SHA-256 equality of materialized tokens, conditions, and latents across representations.

\begin{table}[t]
\centering\scriptsize
\setlength{\tabcolsep}{3.6pt}
\caption{Selected multi-process distributed transport medians (ms; ``Rebal+Split'' sums the rebalance and split/scatter stage medians), estimated coordinator serialized bytes, and maximum single-device summed worker/tensor-worker peak allocated GPU memory across colocated zero-copy, colocated CUDA IPC, and disaggregated $4\to 4$ NCCL topologies (50 timed iterations per standard cell, 10 at $128$\,MiB). Arms compare \texttt{driver\_flat} (dense payloads via the coordinator and Ray Object Store), \texttt{ref\_flat} (worker-resident \texttt{TensorRef} flat tables with hash ID-joins), and \texttt{unirl\_tree} (UniRL's native \texttt{Sample}+\texttt{Part}+\texttt{TensorRef} trees). $^{\ast}$On capacity-guard/OOM rows, Peak GPU records the pre-concatenation resident shard allocation ($1\times$) prior to failure.}
\label{tab:transport-v2}
\resizebox{\textwidth}{!}{
\begin{tabular}{@{}lrrlrrrrrrr@{}}
\toprule
Arm & $P$ & Leaves & Payload & Gather & Credit & Rebal+Split & Trans+Mat & Total (ms) & Coord.\ RPC & Peak GPU$^{\ast}$ \\
\midrule
\multicolumn{11}{@{}l}{\textbf{Colocated $8\to 8$ (\texttt{colocate\_store}, zero-copy)}} \\
\texttt{driver\_flat} & 8 & 256 & 2.98\,MiB & 132.20 & 1.43 & 140.83 & 18.38 & 293.34 & 1.49\,GiB & 0.19\,GiB \\
\texttt{ref\_flat} & 8 & 256 & 2.98\,MiB & 2.33 & 1.30 & 0.49 & 2.66 & 6.77 & 166.0\,KiB & 0.09\,GiB \\
\texttt{unirl\_tree} & 8 & 256 & 2.98\,MiB & 4.57 & 0.52 & 2.35 & 6.24 & 13.67 & 99.2\,KiB & 0.09\,GiB \\
\texttt{driver\_flat} & 32 & 1{,}024 & 64\,MiB & 11{,}469.35 & 5.13 & 10{,}783.83 & 1{,}048.12 & 23{,}291.88 & 128.00\,GiB & 16.00\,GiB \\
\texttt{ref\_flat} & 32 & 1{,}024 & 64\,MiB & 3.42 & 4.55 & 1.55 & 5.39 & 14.94 & 580.4\,KiB & 8.00\,GiB \\
\texttt{unirl\_tree} & 32 & 1{,}024 & 64\,MiB & 4.92 & 1.14 & 4.58 & 6.78 & 17.43 & 329.0\,KiB & 8.00\,GiB \\
\texttt{driver\_flat} & 128 & 4{,}096 & 2.98\,MiB & 2{,}240.04 & 19.11 & 2{,}379.78 & 250.83 & 5{,}105.21 & 23.85\,GiB & 2.98\,GiB \\
\texttt{ref\_flat} & 128 & 4{,}096 & 2.98\,MiB & 10.13 & 18.64 & 6.72 & 16.70 & 52.42 & 2.2\,MiB & 1.49\,GiB \\
\texttt{unirl\_tree} & 128 & 4{,}096 & 2.98\,MiB & 5.71 & 3.34 & 13.34 & 8.21 & 30.63 & 448.8\,KiB & 1.49\,GiB \\
\texttt{driver\_flat} & 128 & 4{,}096 & 64\,MiB & \multicolumn{5}{c}{Object-store capacity guard (256\,GiB $>$ 186\,GiB)} & --- & 32.00\,GiB \\
\texttt{ref\_flat} & 128 & 4{,}096 & 64\,MiB & 10.23 & 18.57 & 6.79 & 17.02 & 52.43 & 2.2\,MiB & 32.00\,GiB \\
\texttt{unirl\_tree} & 128 & 4{,}096 & 64\,MiB & 5.87 & 3.33 & 13.35 & 8.37 & 31.01 & 608.2\,KiB & 32.00\,GiB \\
\texttt{driver\_flat} & 128 & 4{,}096 & 128\,MiB & \multicolumn{5}{c}{CUDA OOM ($2\times$ eager GPU concat, 128\,GiB)} & --- & 64.00\,GiB \\
\texttt{ref\_flat} & 128 & 4{,}096 & 128\,MiB & 10.27 & 18.77 & 6.80 & 16.65 & 52.38 & 2.2\,MiB & 64.00\,GiB \\
\texttt{unirl\_tree} & 128 & 4{,}096 & 128\,MiB & 6.20 & 3.40 & 13.45 & 8.56 & 31.60 & 640.4\,KiB & 64.00\,GiB \\
\midrule
\multicolumn{11}{@{}l}{\textbf{Colocated $8\to 8$ (\texttt{gpu\_store}, same-GPU CUDA IPC)}} \\
\texttt{driver\_flat} & 8 & 256 & 2.98\,MiB & 139.69 & 1.46 & 157.06 & 22.06 & 321.55 & 1.49\,GiB & 0.19\,GiB \\
\texttt{ref\_flat} & 8 & 256 & 2.98\,MiB & 2.62 & 1.31 & 0.50 & 5.95 & 10.41 & 165.7\,KiB & 0.09\,GiB \\
\texttt{unirl\_tree} & 8 & 256 & 2.98\,MiB & 4.62 & 0.52 & 2.35 & 7.89 & 15.36 & 98.2\,KiB & 0.09\,GiB \\
\texttt{driver\_flat} & 32 & 1{,}024 & 64\,MiB & 11{,}159.55 & 5.19 & 10{,}942.07 & 1{,}002.19 & 23{,}425.11 & 128.00\,GiB & 16.00\,GiB \\
\texttt{ref\_flat} & 32 & 1{,}024 & 64\,MiB & 3.38 & 4.62 & 1.58 & 9.96 & 19.56 & 580.1\,KiB & 8.00\,GiB \\
\texttt{unirl\_tree} & 32 & 1{,}024 & 64\,MiB & 5.13 & 1.11 & 4.56 & 9.69 & 20.54 & 328.0\,KiB & 8.00\,GiB \\
\texttt{driver\_flat} & 128 & 4{,}096 & 2.98\,MiB & 2{,}270.90 & 19.04 & 2{,}374.49 & 323.83 & 5{,}091.79 & 23.85\,GiB & 2.98\,GiB \\
\texttt{ref\_flat} & 128 & 4{,}096 & 2.98\,MiB & 9.84 & 18.55 & 6.75 & 19.83 & 55.47 & 2.2\,MiB & 1.49\,GiB \\
\texttt{unirl\_tree} & 128 & 4{,}096 & 2.98\,MiB & 5.87 & 3.32 & 13.26 & 10.68 & 33.23 & 447.7\,KiB & 1.49\,GiB \\
\texttt{driver\_flat} & 128 & 4{,}096 & 64\,MiB & \multicolumn{5}{c}{Object-store capacity guard (256\,GiB $>$ 186\,GiB)} & --- & 32.00\,GiB \\
\texttt{ref\_flat} & 128 & 4{,}096 & 64\,MiB & 9.76 & 18.58 & 6.77 & 22.03 & 57.42 & 2.2\,MiB & 32.00\,GiB \\
\texttt{unirl\_tree} & 128 & 4{,}096 & 64\,MiB & 6.65 & 3.57 & 13.64 & 14.27 & 38.37 & 607.1\,KiB & 32.00\,GiB \\
\midrule
\multicolumn{11}{@{}l}{\textbf{Disaggregated $4\to 4$ (\texttt{gpu\_store}, cross-GPU NCCL)}} \\
\texttt{driver\_flat} & 8 & 256 & 2.98\,MiB & 167.84 & 1.47 & 135.20 & 25.98 & 333.38 & 1.49\,GiB & 0.19\,GiB \\
\texttt{ref\_flat} & 8 & 256 & 2.98\,MiB & 2.50 & 1.37 & 0.49 & 21.60 & 25.97 & 153.3\,KiB & 0.19\,GiB \\
\texttt{unirl\_tree} & 8 & 256 & 2.98\,MiB & 4.01 & 0.65 & 2.14 & 27.51 & 34.38 & 65.4\,KiB & 0.19\,GiB \\
\texttt{driver\_flat} & 32 & 1{,}024 & 64\,MiB & 14{,}321.29 & 5.28 & 10{,}402.72 & 1{,}269.07 & 26{,}394.14 & 128.00\,GiB & 16.00\,GiB \\
\texttt{ref\_flat} & 32 & 1{,}024 & 64\,MiB & 4.29 & 5.01 & 1.88 & 78.07 & 89.25 & 567.0\,KiB & 16.00\,GiB \\
\texttt{unirl\_tree} & 32 & 1{,}024 & 64\,MiB & 4.83 & 1.43 & 6.37 & 91.57 & 104.24 & 233.2\,KiB & 16.00\,GiB \\
\texttt{driver\_flat} & 128 & 4{,}096 & 2.98\,MiB & 2{,}810.88 & 19.25 & 2{,}218.21 & 374.71 & 5{,}574.85 & 23.85\,GiB & 2.98\,GiB \\
\texttt{ref\_flat} & 128 & 4{,}096 & 2.98\,MiB & 7.64 & 18.82 & 6.43 & 69.30 & 102.51 & 2.2\,MiB & 2.98\,GiB \\
\texttt{unirl\_tree} & 128 & 4{,}096 & 2.98\,MiB & 5.51 & 3.63 & 21.64 & 121.26 & 152.00 & 566.5\,KiB & 2.98\,GiB \\
\texttt{driver\_flat} & 128 & 4{,}096 & 64\,MiB & \multicolumn{5}{c}{Object-store capacity guard (256\,GiB $>$ 186\,GiB)} & --- & 64.00\,GiB \\
\texttt{ref\_flat} & 128 & 4{,}096 & 64\,MiB & 8.18 & 18.89 & 6.63 & 271.07 & 305.32 & 2.2\,MiB & 64.00\,GiB \\
\texttt{unirl\_tree} & 128 & 4{,}096 & 64\,MiB & 5.64 & 3.60 & 21.66 & 321.28 & 352.54 & 646.2\,KiB & 64.00\,GiB \\
\bottomrule
\end{tabular}
}
\end{table}

\paragraph{Asynchronous scheduling pilots.}
In an initial 32-GPU ($16+16$) disaggregated zero-lag Qwen3-4B-Base GRPO pilot (alternating generation and updates with zero allowed staleness), reported MATH-500 avg@4 fell from \ESixQualityEarly{} (rollout 150) to \ESixQualityLate{} (rollout 300) alongside declining training reward, consistent with standard GRPO's unregularized degradation rather than policy staleness (Section~\ref{sec:learning}), so longer staleness--quality sweeps were deferred. Across 12 steady-state steps (after three warm-up steps; Table~\ref{tab:async-refresh}), one- and two-batch overlap on 32-GPU ($16+16$) Qwen3-4B-Base GRPO reduces median exposed rollout wait to $0.00$\,s and cuts median step time by $46\%\text{--}48\%$ under bounded update lag (alongside shorter responses: $1{,}082$ to $983$/$965$ mean tokens), whereas on 8-GPU ($4+4$) SD3.5-Medium diffusion---executed on the same node and aligned configuration as the $70.84$\,s placement baseline, reproducing a $70.74$\,s synchronous median---single-batch admission (\texttt{max\_inflight=1}; Appendix~\ref{app:async}) leaves median lag at zero and step time nearly unchanged ($71.14$\,s).

\begin{table}[htbp]
\centering\scriptsize
\caption{Short-horizon asynchronous scheduling summaries. Phase times and lag report per-step medians; ``Gen/Wait'' reports exposed rollout collection wait for 32-GPU autoregressive runs and generation time for 8-GPU diffusion runs. Lag is measured in optimizer updates. The 75-step placement baselines report the median of three 25-step run medians. We report mean training rewards only for the 12-step pilots.}
\label{tab:async-refresh}
\resizebox{\textwidth}{!}{
\begin{tabular}{@{}lrrrrrrrr@{}}
\toprule
Schedule & Steps & Median (s) & Gen/Wait (s) & Reward (s) & Train (s) & Sync (s) & Lag (updates) & Mean reward \\
\midrule
AR disaggregated synchronous & 12 & 110.77 & 48.54 & 0.78 & 58.24 & 3.18 & 0 & 0.219 \\
AR asynchronous (1-batch lag bound) & 12 & 59.88 & 0.00 & 0.92 & 55.83 & 3.17 & 4 & 0.199 \\
AR asynchronous (2-batch lag bound) & 12 & 58.02 & 0.00 & 0.99 & 53.89 & 3.19 & 8 & 0.185 \\
Diffusion colocated (placement baseline) & 75 & 42.60 & 19.47 & 2.00 & 15.38 & 0.60 & 0 & -- \\
Diffusion separate (placement baseline) & 75 & 70.84 & 37.83 & 3.81 & 27.32 & 0.68 & 0 & -- \\
Diffusion separate synchronous & 12 & 70.74 & 37.81 & 3.81 & 27.26 & 0.69 & 0 & 0.753 \\
Diffusion separate asynchronous & 12 & 71.14 & 38.93 & 3.86 & 27.67 & 0.69 & 0 & 0.752 \\
\bottomrule
\end{tabular}
}
\end{table}

\FloatBarrier

\section{Experimental methods and reproducibility}
\label{app:methods}

This appendix collects the conventions shared by the studies in Section~\ref{sec:evaluation}: statistical units, endpoints, and timing rules (Appendix~\ref{app:shared-methods}), the evidence class and artifact availability of each study (Appendix~\ref{app:evidence-classes}), and software revisions with artifact provenance (Appendix~\ref{app:source-audit}).

\subsection{Shared methods and statistical units}
\label{app:shared-methods}

Table~\ref{tab:experiment-map} maps each experimental study to its evidence scope and detailed appendix section. Each study retains its recorded recipe, software revision, hardware allocation, and evaluation endpoint.

\paragraph{Rollouts and updates.}
In synchronous studies, one outer iteration (rollout) collects a batch of trajectories and applies the configured optimizer updates. Optimizer-step counts can exceed rollout counts (e.g., four updates per rollout in Qwen3-4B math training and two in SD3.5-Medium diffusion); asynchronous policy lag is measured in committed optimizer updates as defined in Appendix~\ref{app:async}.

\paragraph{Endpoints and uncertainty.}
Learning studies compare trained checkpoints against the frozen base model at fixed rollout budgets: rollout-800 MATH-500 avg@4 for autoregressive math, rollout-300 PartiPrompts HPSv3 for single-stage diffusion, and paired root-minus-rewrite original-prompt HPSv3 at rollout 300 for composed generation. Confidence intervals across three independent training seeds (or three paired seeds) use Student's $t$ distribution with $df=2$, kept distinct from within-checkpoint prompt/completion sampling standard errors.

\paragraph{Systems timing conventions.}
Autoregressive 500-rollout framework timings summarize steps 2--500 of one run per system via means, population standard deviations, medians, and 90th percentiles, computing token throughput as total generated tokens divided by total phase duration; companion same-allocation controls run sequentially at matched serving-memory fraction (ABBA-interleaved fixed-length launches plus a sequential 50-step natural-length pair). Native diffusion and placement benchmarks aggregate three independent process launches of 30 iterations (five warm-up, 25 steady-state) per setting. Multi-process distributed transport benchmarks execute 50 timed iterations after ten warm-up iterations per standard configuration (and 10 timed after three warm-up iterations at the $128$\,MiB boundary) with per-worker GPU barrier synchronization.

\paragraph{Hardware allocations.}
Full-parameter Qwen3-4B math training uses 32 H20 GPUs (four nodes) in the primary GRPO/DRPO study and 16--32 H20 GPUs across the \PTwoRunsTotal{} multi-seed attribution runs (Appendix~\ref{app:e1}); the 500-rollout autoregressive systems benchmark and same-allocation controls use 16 H20 GPUs (two nodes) per framework; asynchronous autoregressive pilots use 32 H20 GPUs; and all diffusion, composed workflow, rollout--replay audit, distributed transport, and reward/fidelity case studies use a single eight-H20 node (8 GPUs; with remote VLM judges served on a second eight-H20 node where noted).

\begin{table}[t]
\centering\scriptsize
\caption{Overview of experimental studies, evidence boundaries, and appendix locations.}
\label{tab:experiment-map}
\begin{tabularx}{\textwidth}{@{}lL{0.24\textwidth}Yl@{}}
\toprule
Study & Evidence and question & Scope and boundary & Section \\
\midrule
Parity \& CPU checks & Smoke gauges, 5-layer AR audit, CPU suite & Isolates 4-update gauge reducer; verifies alignment, packing \& sync & App.~\ref{app:correctness} \\\addlinespace[4pt]
AR GRPO \& ablations & 3-seed UniRL/veRL GRPO + $2\times 2$ norm.\ ablations & Standard GRPO degrades in both; 3-seed paired ablation CIs span zero & \S~\ref{sec:learning}, App.~\ref{app:e1} \\\addlinespace[4pt]
AR DRPO & 3-seed divergence-regularized recipe & Exceeds base under default grading; seed-22 cap-grading sensitive & \S~\ref{sec:learning}, App.~\ref{app:e1} \\\addlinespace[4pt]
Diffusion T2I & 3-seed UniRL/VeRL-Omni + visual/CLIP audit & Preference \& CLIPScore gains without oversaturation; reduced LPIPS diversity & \S~\ref{sec:learning}, App.~\ref{app:e2} \\\addlinespace[4pt]
Multimodal coverage & HunyuanImage-3.0 \& MiniMax-H3 runs & Single-run training-reward trajectories on image and audio--video & \S~\ref{sec:learning}, App.~\ref{app:coverage} \\\addlinespace[4pt]
Composed T2I & 3-pair root vs.\ rewrite credit grouping & Both exceed base behind frozen rewriter; 12 early captures verified & \S~\ref{sec:composition}, App.~\ref{app:composition} \\\addlinespace[4pt]
AR systems & 500-step GRPO + same-allocation controls & Higher SGLang-backed token throughput; native cross-engine serving paths & \S~\ref{sec:efficiency}, App.~\ref{app:ar-current} \\\addlinespace[4pt]
Diffusion systems & 3-rep native framework \& 4+4 placement runs & Native estimator differences; coupled DP/residency in 4+4 split & \S~\ref{sec:efficiency}, App.~\ref{app:systems-native} \\\addlinespace[4pt]
Distributed transport & Multi-process Ray 3-representation benchmark (38 configs) & Single 8-GPU node; multi-node TransferQueue scaling left to future work & \S~\ref{sec:efficiency}, App.~\ref{app:systems-pilots} \\\addlinespace[4pt]
Async scheduling & 32-GPU AR \& 8-GPU diffusion overlap pilots & Short-horizon step-time overlap; no staleness--quality frontier & App.~\ref{app:systems-pilots} \\\addlinespace[4pt]
Reward \& fidelity & Microbatch overlap \& BAGEL layout probes & 8-GPU H20 policy (+ remote judge node) mechanism studies & \S~\ref{sec:execution}, \S~\ref{sec:efficiency}, App.~\ref{sec:reward}--\ref{sec:fidelity} \\
\bottomrule
\end{tabularx}
\end{table}

\subsection{Evidence classes and artifact availability}
\label{app:evidence-classes}

Table~\ref{tab:evidence-classes} summarizes the four evidence classes accompanying this work; committed summaries and rendered outputs reproduce all reported tables and figures without external cluster access.

\begin{table}[htbp]
\centering\scriptsize
\caption{Evidence classes and verification scope across committed artifacts.}
\label{tab:evidence-classes}
\begin{tabularx}{\textwidth}{@{}lYY@{}}
\toprule
Class & Supports & Boundary \\
\midrule
Exported run records & Reproducible score, timing, and diagnostic aggregation from per-step/per-prompt rows & Raw completions, full-corpus generated images, and multi-GB checkpoints reside on external storage \\\addlinespace[4.5pt]
Report-derived summaries & Attributed transcription at reported precision (e.g., synthetic tree tally, child-engine sleep/wake, AR async pilots, and 1\,Hz device telemetry) & Summarized from external run reports and cluster logs \\\addlinespace[4.5pt]
Controlled microbenchmarks & Multi-process GPU transport/memory (Appendix~\ref{app:systems-pilots}) and CPU structural checks (Appendix~\ref{app:correctness}) & Scoped to single-node 8-GPU or single-process harnesses \\\addlinespace[4.5pt]
Source inspection & Architectural contracts and runtime guards at pinned revisions & Static interface contract; empirical behavior evaluated in runtime studies \\
\bottomrule
\end{tabularx}
\end{table}

\paragraph{Artifact completeness.}
Committed artifact bundles (indexed with SHA-256 manifests in the repository) preserve per-prompt scores, training/validation trajectories, and truncation counts across the autoregressive studies (including resolved configurations and checkpoint/completion digests for the multi-seed attribution runs), alongside judge scores, LPIPS/CLIP summaries, qualitative grids, and capture checks for diffusion and composed workflows, and step- or trial-level timings for all systems benchmarks.

\subsection{Software revisions and provenance}
\label{app:source-audit}

Table~\ref{tab:software-revisions} lists the primary revisions across core runtime modules and empirical campaigns, while run-level commits for the incremental reward-serving and BAGEL rollout-fidelity ablations (Appendices~\ref{sec:reward}--\ref{sec:fidelity}) are recorded in their committed run logs and bundle manifests. Quantitative macros, tables, and data plots are generated deterministically from the committed CSV/JSON summaries via scripted pipelines with SHA-256 provenance manifests.

\begin{table}[htbp]
\centering\scriptsize
\caption{Primary software revisions across core modules and experimental campaigns. Thirty-two-GPU autoregressive asynchronous pilot summaries do not carry separate execution SHAs; smoke parity commits predating \texttt{fd344ad} (Table~\ref{tab:parity-smoke}) are recorded in the parity bundle manifest.}
\label{tab:software-revisions}
\begin{tabularx}{\textwidth}{@{}L{0.28\textwidth}YY@{}}
\toprule
Study & UniRL revision & Baseline / evaluation stack \\
\midrule
Core runtime, CPU checks \& Ray transport & \texttt{fd344ad} (commit announcing v0.2.0; the published v0.2.0 tag is \texttt{6fd82cb}) & -- \\\addlinespace[4.5pt]
AR GRPO, DRPO \& \PTwoRunsTotal{}-run ablations & \texttt{2055f2a2} (replay audited vs.\ \texttt{fd344ad}) & veRL \texttt{43803a66}; eval \texttt{69df7c6} (seeded ref.\ \texttt{73e9b69}) \\\addlinespace[4.5pt]
AR 500-step \& same-allocation controls & \texttt{6148a5d} (500-step); \texttt{6fd82cb} (v0.2.0 tag, controls) & veRL \texttt{43803a66} (compat.\ \texttt{b170d4a6}); SGLang 0.5.19 vs.\ vLLM 0.11.0 \\\addlinespace[4.5pt]
SD3.5-Medium T2I \& composed workflows & \texttt{caabdfcf} (T2I), \texttt{0e538fcf} (composed); \texttt{73e9b69} (eval, capture checks \& line-count inventory) & VeRL-Omni checkpoints evaluated via UniRL \texttt{73e9b69} \\\addlinespace[4.5pt]
SD3.5-Medium native, placement \& 12-step async & \texttt{b3b41c6c} (post-v0.2.0 \texttt{main}) & VeRL-Omni \texttt{01c87ee5} (veRL \texttt{8a694930}, vLLM-Omni \texttt{fe478a95}) \\\addlinespace[4.5pt]
Multimodal coverage & \texttt{947632d} (HunyuanImage-3.0), \texttt{d8e4aefa} (MiniMax-H3) & -- \\\addlinespace[4.5pt]
Reward overlap, GC \& BAGEL fidelity studies & \texttt{73e9b69}/\allowbreak\texttt{97e83f6}/\allowbreak\texttt{d3757e6} (overlap); \texttt{73e9b69} \& \texttt{6fd82cb} ($2\times 3$ GC); BAGEL \texttt{9e14d00}, \texttt{cd7a772}, \texttt{a76976a}, \texttt{ffb38c9}/\allowbreak\texttt{61a39af}; layout check at \texttt{2feff98} & vLLM/\allowbreak vLLM-Omni 0.28.0; EditScore vLLM 0.19.0 (overlap) / 0.28.0 ($2\times 3$ GC) \\
\bottomrule
\end{tabularx}
\end{table}

\FloatBarrier


\section{Reward serving and generation--reward overlap}
\label{sec:reward}

This appendix expands the scoring role of Section~\ref{sec:roles} and the pipelined scoring of Section~\ref{sec:lifecycle}. Reward evaluation has two distinct execution questions: where the judge can run, and how much of its work can overlap generation. A contrastive preference model and a large vision--language judge can impose different costs and dependency requirements on the same generated outputs; a judge may need a separate environment or may not fit beside the policy on one accelerator. UniRL fixes the scoring interface at the trajectory boundary, allowing placement, environment isolation, and scheduling to be chosen separately. This case study follows that interface through deployment and microbatched overlap scheduling on single-node image-editing and text-to-image workloads, then examines the capacity and memory-collection limits of the measured gains.

\subsection{Scoring contract and failure semantics}
\label{sec:reward-contract}

Reward evaluation operates at the same root-complete sharding boundary as other distributed roles (Section~\ref{sec:execution}): each reward worker receives a shard of complete trajectory trees and returns it with scalar and named component rewards attached to $R_L$ in the frontier layer $P_L$. To score each generated row under its intended context, this interface supplies the frontier's decoded outputs $X_L$, non-text ancestor inputs (such as the source image in $P_0$ for image editing), original and rewritten generation prompts, and row and group identifiers. Each scorer chooses which prompt view to evaluate; when prompt rewriting precedes generation, that choice determines whether reward measures fidelity to the original request or alignment with its rewrite.

\paragraph{Failure and truncation semantics.}
Because a single corrupted score propagates to every sibling in group-relative normalization, the scoring boundary enforces strict validity rules. It rejects frontiers that already carry rewards, aborts scoring when a backend reports row-level failures, and---across the remote client and single-scorer HTTP server (Appendix~\ref{sec:reward-placement})---requires complete, finite outputs by default, while custom local scorers remain responsible for validating their own outputs. For free-length autoregressive outputs, a configurable truncation policy can zero, softly penalize, or retain the reward; fixed-length media outputs are exempt. For multimodal scorers that support prompt--video alignment (as in joint audio--video diffusion, Section~\ref{sec:learning} and Appendix~\ref{app:coverage}), training requires a positively weighted prompt--video term by default---because optimizing audio--video agreement alone need not preserve prompt fidelity---though this safeguard can be explicitly overridden and is relaxed during evaluation-only scoring.

\subsection{Scorer placement and isolation modes}
\label{sec:reward-placement}

The four modes below implement the same scoring contract while placing computation and lifecycle control differently across processes and GPU allocations.

\paragraph{In-process on colocated policy workers.}
In-process deployment loads the scorer directly inside the worker slot that hosts the training and rollout roles.
Its device memory in diffusion workflows is governed by the per-role residency policy described in Section~\ref{sec:lifecycle} and Appendix~\ref{app:residency}: each slab-local role (training, rollout, and reward) is configured as either resident or offloaded when idle, and the residency planner issues only the state transitions required between phases.
In the colocated arrangement with training offloaded, reward evaluation can immediately follow generation while the training state stays on host memory, avoiding redundant host--device transfers.

\paragraph{On a dedicated reward slab.}
The placement manager can allocate a fraction of the device pool as a separate GPU slab dedicated to the reward role.
The coordinator dispatches trajectory shards across the workers of that slab, which materialize the frontier layer's decoded media from \texttt{TensorRef} references via worker-to-worker transport (Section~\ref{sec:execution}), isolating heavier scorers from policy memory pressure while keeping the workflow within a single distributed program.

\paragraph{In a managed child process.}
Scorers that depend on dedicated serving engines or conflicting library versions often cannot run inside the trainer's Python environment.
Managed child isolation spawns one subprocess per reward worker under a separate Python interpreter, serving a single-scorer HTTP endpoint bound to a local loopback socket and that worker's assigned GPU.
Requests are sent in bounded chunks independent of the data-parallel shard size.
To guard against mismatched responses and redundant recomputation across retries, each item carries echoed identity and version metadata alongside a payload-fingerprinted idempotency key, enabling bounded in-memory deduplication for the lifetime of the child process.
The child process serializes scoring requests with GPU memory-lifecycle transitions and rejects non-finite outputs, allowing the parent worker either to keep the scorer resident or to wake it only during scoring for both text-to-image and image-editing workloads.
Because the subprocess runs in an isolated interpreter, it can host a full vLLM serving engine~\citep{kwon2023vllm}.
In the isolated child-engine lifecycle benchmark, EditScore vLLM offload takes \RSCChildOffloadSeconds{}\,s, reducing reported GPU memory from \RSCChildActiveGB{} to \RSCChildIdleGB{}\,GB, with a \RSCChildWakeSeconds{}\,s wake transition and bit-identical scores across the cycle.

\paragraph{In a standalone service.}
A standalone reward service places an HTTP gateway in front of Ray actor groups~\citep{moritz2018ray}.
Each configured scorer runs as a pool of replica actors that reserve dedicated GPUs and initialize their own package dependencies on startup.
The gateway decodes each incoming batch once, groups items by requested scorer, dispatches requests across replicas in round-robin order, and awaits each scorer under an independent timeout.
Scorer failures are reported per item and per scorer alongside successful results so that one failed backend does not abort the entire batch, while the training worker treats any missing score as a row failure.
Because actor groups within the Ray cluster share the base Python interpreter and PyTorch runtime, interpreter-level conflicts require either the rank-local managed child process or launching the standalone single-scorer HTTP server on a dedicated remote node, which is the deployment used for the remote judges in Appendix~\ref{sec:reward-results}.

\subsection{Overlapping reward evaluation with generation}
\label{sec:reward-overlap}

The whole-shard schedule waits for every data-parallel rank to finish generation before the coordinator dispatches reward scoring. With a remote judge, training GPUs then idle while all ranks' requests arrive together and form a burst queue. Serial microbatching starts scoring earlier even without concurrency; background scoring adds overlap with the next generation microbatch. These two changes affect the judge's queue in distinct ways.

\paragraph{Microbatching and ordered reassembly.}
Within a colocated rollout window, \texttt{RewardStack} pipelines generation and scoring at the microbatch level without altering the outer trajectory contract.
Executing in the same worker slot as the rollout engine and the reward role, it partitions each shard's frontier into fixed-size microbatches and scores each microbatch as soon as it is generated.
The scored microbatches are reassembled in their original row order so that sibling contiguity and downstream group credit assignment remain unchanged, eliminating the coordinator's separate post-generation scoring phase.
A microbatch may be as small as a single row; if a rollout engine requires complete sibling groups per request, the microbatch size rounds up to the group boundary (a constraint removed for the vLLM-Omni BAGEL adapter by the sibling-packing refinement in Appendix~\ref{sec:fidelity-shaping}).

\paragraph{Background scoring.}
Under overlapped execution, each worker dispatches completed microbatches in order to a dedicated background scoring thread so that generation of the next microbatch begins immediately; any scoring failure is surfaced once the in-flight generation microbatch finishes.

\paragraph{Topology and determinism constraints.}
Because inline pipelining shares a single-rank worker slot between rollout and scoring, configurations that place rollout or scoring on separate slabs, offload the reward model during generation, or span multiple ranks per shard (via sequence or tensor parallelism) are rejected at startup.
Overlapped execution also constrains local scorers: if an in-process scorer draws from the global PyTorch random number generator, background scoring threads would interleave with the diffusion sampler's noise draws and render rollouts non-deterministic, so stochastic local scorers remain on the serial microbatch schedule. An in-process GPU scorer also contends for the worker GPU (and shares the default CUDA stream under train-side rollout), so background execution primarily overlaps CPU-side preprocessing or remote HTTP requests.

\subsection{Empirical evaluation of microbatched and overlapped schedules}
\label{sec:reward-results}

The scheduling comparison tests whether earlier scoring and overlap reduce exposed reward latency. With spare judge capacity, overlap hides much of the scoring work; with a saturated judge, total service work limits the gain. Smaller requests can also increase judge work, and state left by rollout can slow the next training phase. The measurements below retain these effects separately.

\paragraph{Experimental setup.}
We evaluate the three scheduling modes on a single node of eight NVIDIA H20 GPUs while fine-tuning BAGEL~\citep{deng2025bagel} with Low-Rank Adaptation (LoRA) for instruction-guided image editing, using eight data-parallel vLLM-Omni rollout engines (TP=1).
Each rollout processes 32 root prompts with eight image edits per prompt (256 generated rows in total, or 32 rows per rank), which a microbatch size of eight partitions into four microbatches per rank.
On a second node, an 8B or 72B EditScore vision--language judge~\citep{luo2025editscore}---served by a single tensor-parallel (TP=8) vLLM instance behind the standalone single-scorer HTTP server---scores each source--edit image pair.
The primary 32-rows-per-rank settings each execute four rollouts, discarding the first as warm-up; secondary 16-row ablations retain two post-warm-up rollouts, and an in-process PickScore text-to-image control retains two post-warm-up rollouts.

\begin{figure}[htbp]
\centering
\includegraphics[width=0.85\textwidth]{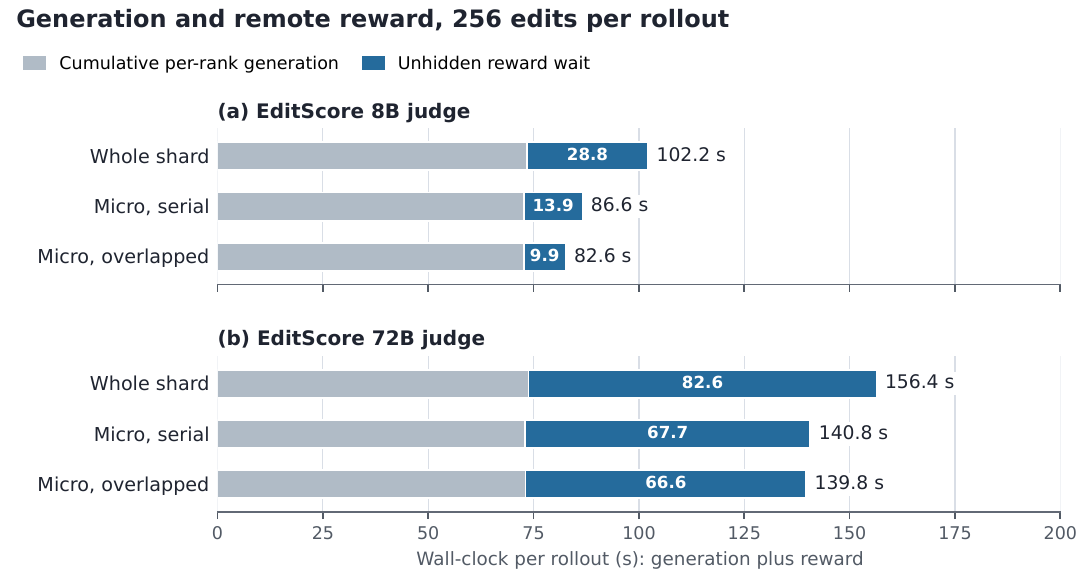}
\caption{Breakdown of rollout wall-clock time for the two remote EditScore judges in Table~\ref{tab:reward-overlap}. Cumulative per-rank generation compute is similar across schedules (\RSCSmallSerialGenSum{}--\RSCLargeBaseGenSum{}\,s); the schedules differ in unhidden reward wait (interleaved between microbatches under serial scheduling, or trailing generation under whole-shard and overlapped scheduling).}
\label{fig:reward-overlap}
\end{figure}

\begin{figure}[htbp]
\centering
\includegraphics[width=\textwidth]{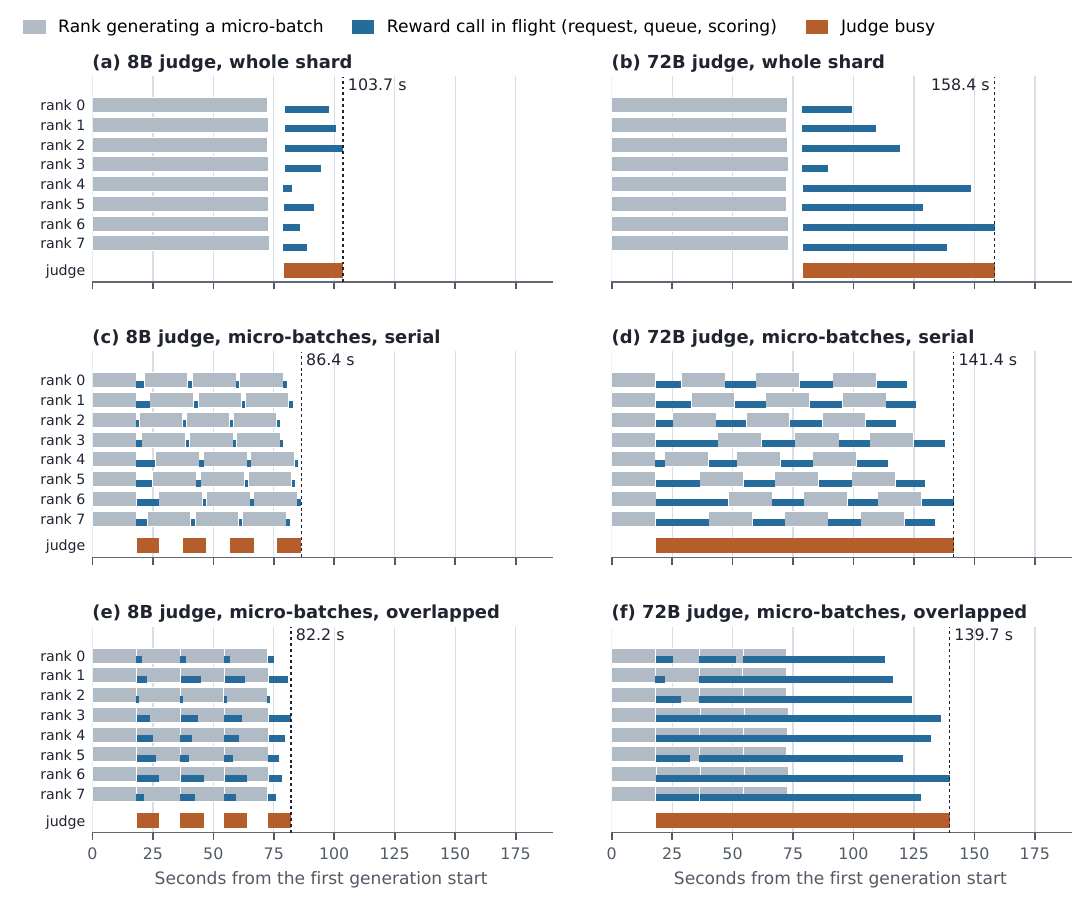}
\caption{Recorded per-rank generation intervals, in-flight HTTP reward calls, and judge-server service intervals on the second rollout of each schedule for the 8B (left) and 72B (right) EditScore judges. Continuous elapsed timestamps in (a,b) include the ${\sim}1$\,s inter-phase rollout-engine sleep transition between generation and scoring omitted from Table~\ref{tab:reward-overlap}'s phase-timer sums.}
\label{fig:reward-timeline}
\end{figure}

\paragraph{Timing instrumentation.}
Table~\ref{tab:reward-overlap} and Figure~\ref{fig:reward-overlap} report coordinator phase durations across all evaluated schedules (separate generation and scoring phases under whole-shard dispatch versus the combined rollout--scoring phase under \texttt{RewardStack}), while worker-side generation/HTTP timestamps and judge-side arrival/completion traces were recorded on the \RSCTracedRuns{} primary 32-row remote-judge configurations (Figure~\ref{fig:reward-timeline}).
Because continuous timelines in Figure~\ref{fig:reward-timeline} measure elapsed time from the first generation start, the whole-shard timelines (Figure~\ref{fig:reward-timeline}(a,b)) additionally span the ${\sim}1$\,s rollout-engine sleep transition between generation and scoring (\RSCSmallTimelineSleepGap{}\,s on 8B and \RSCLargeTimelineSleepGap{}\,s on 72B, omitted from Table~\ref{tab:reward-overlap}'s summed phase timers), followed by ${\sim}\RSCSmallWholeOverhead{}$\,s of shard dispatch and worker image-pair encoding during scoring before the first request reaches the judge (\RSCSmallWholeExposed{}\,s unhidden reward wait versus \RSSmallWholeWork{}\,s judge service work on 8B).

\begin{table}[htbp]
\caption{Generation plus reward wall-clock time per rollout across three scheduling modes (mean and min--max range over steady-state rollouts, recorded prior to enabling the rollout-boundary garbage-collection pass analyzed below). The upper two blocks pair BAGEL image editing with a remote EditScore judge (3 retained post-warm-up rollouts); the bottom block pairs BAGEL text-to-image generation with an in-process PickScore backend (2 retained rollouts).}
\label{tab:reward-overlap}
\centering
\small
\begin{tabularx}{\textwidth}{@{}Xrrrr@{}}
\toprule
Schedule & Rollouts & Generate + reward (s) & Range (s) & vs.\ whole shard \\
\midrule
\multicolumn{5}{@{}l}{EditScore 8B, remote node} \\
Whole shard, driver-dispatched reward & 3 & 102.2 & 101.9--102.5 & -- \\
Micro-batches, serial & 3 & 86.6 & 86.4--86.8 & $-$15.2\% \\
Micro-batches, overlapped & 3 & 82.6 & 82.5--82.8 & $-$19.1\% \\
\midrule
\multicolumn{5}{@{}l}{EditScore 72B, remote node} \\
Whole shard, driver-dispatched reward & 3 & 156.4 & 155.1--157.5 & -- \\
Micro-batches, serial & 3 & 140.8 & 140.1--141.8 & $-$10.0\% \\
Micro-batches, overlapped & 3 & 139.8 & 139.1--140.2 & $-$10.7\% \\
\midrule
\multicolumn{5}{@{}l}{PickScore, in-process} \\
Whole shard, driver-dispatched reward & 2 & 56.0 & 56.0--56.0 & -- \\
Micro-batches, serial & 2 & 52.4 & 52.4--52.5 & $-$6.3\% \\
Micro-batches, overlapped & 2 & 52.3 & 52.3--52.3 & $-$6.5\% \\
\bottomrule
\end{tabularx}

\end{table}

\paragraph{Regime 1: Judge with spare capacity.}
With the 8B EditScore judge, serial microbatching reduces combined generation and reward time from \RSSmallBase{}\,s to \RSSmallSerial{}\,s (\RSSmallSerialSaving{}), and overlapping generation with scoring further reduces it to \RSSmallOverlap{}\,s (\RSSmallOverlapSaving{}).
Cumulative per-rank generation requires approximately \RSGenEstimate{}\,s across all three schedules (Figure~\ref{fig:reward-overlap}); the schedules differ in how much reward wait remains unhidden outside generation compute---interleaved between microbatches under serial scheduling (extending final microbatch completion to \RSCSmallSerialGenEnd{}\,s on 8B and \RSCLargeSerialGenEnd{}\,s on 72B in Figure~\ref{fig:reward-timeline}(c,d)), or trailing the final microbatch under whole-shard and overlapped scheduling.
Under the whole-shard baseline, all eight ranks submit their 32-pair requests simultaneously after generation and shard dispatch; the server processes them sequentially at \RSSmallWholeService{}\,s per request, so the last rank waits \RSSmallWholeWaitMax{}\,s for a score that takes the judge \RSSmallWholeService{}\,s to compute (Figure~\ref{fig:reward-timeline}(a)).
Under serial microbatching, the eight ranks contend simultaneously only on their first microbatch, where the maximum wait is \RSSmallSerialFirstWaitMax{}\,s.
Those staggered completion times desynchronize the ranks on subsequent microbatches, allowing later requests to reach an idle judge and return in a median of \RSSmallSerialLaterWait{}\,s while other ranks generate (Figure~\ref{fig:reward-timeline}(c)).
Under overlapped microbatching, generation proceeds without waiting for reward responses, so the ranks remain synchronized and contend on every microbatch; however, those queueing delays occur concurrently with the generation of subsequent microbatches, leaving only the final microbatch's scoring latency exposed after generation finishes (Figure~\ref{fig:reward-timeline}(e)).
Total judge busy time is \RSSmallOverlapWork{}\,s per rollout, which fits within the measured \RSSmallOverlapWindow{}\,s window between the arrival of the first microbatch and the completion of generation.

\paragraph{Regime 2: Saturated judge.}
With the 72B EditScore judge, serial microbatching reduces combined generation and reward time from \RSLargeBase{}\,s to \RSLargeSerial{}\,s (\RSLargeSerialSaving{}), while overlapped microbatching yields \RSLargeOverlap{}\,s (range \RSLargeOverlapMin{}--\RSLargeOverlapMax{}\,s versus \RSLargeSerialMin{}--\RSLargeSerialMax{}\,s for serial), falling within rollout-to-rollout variation once the judge is saturated.
In both microbatched schedules, the 72B judge remains continuously busy from the arrival of the first microbatch (a measured \RSLargeFirstArrival{}\,s into the rollout) until the final request completes (Figures~\ref{fig:reward-timeline}(d) and~\ref{fig:reward-timeline}(f)).
Consequently, total rollout plus reward time is lower-bounded by the first request's arrival time plus the judge's total service work, regardless of whether subsequent requests are issued serially or overlapped.
Total judge service work per traced rollout ranged from \RSLargeSerialWorkMin{} to \RSLargeSerialWorkMax{}\,s under the serial schedule and from \RSLargeOverlapWorkMin{} to \RSLargeOverlapWorkMax{}\,s under the overlapped schedule, with variation between consecutive rollouts within the same setting; the small difference between the serial and overlapped means in Table~\ref{tab:reward-overlap} is within this rollout-to-rollout variation.
Once the judge is fully utilized throughout the overlap window, further wall-clock reductions require either additional judge replicas or lower per-request scoring cost.

\paragraph{Conditions for judge saturation.}
Whether a deployment enters the saturated regime depends on the ratio of total reward service work to the generation overlap window rather than on judge parameter count alone.
Pairing a 72B judge with a 7B-active-parameter policy and serving all eight data-parallel worker ranks from a single judge replica intentionally stresses the reward bottleneck.
Even if cross-request batching recovered the lower per-pair cost of whole-shard 32-pair requests (\RSLargeWholePerPair{}\,s per pair), a single 72B judge replica would require \RSLargeWholeWork{}\,s of service time per rollout, which already exceeds the measured \RSLargeWindow{}\,s window between the arrival of the first microbatch and the end of generation; smaller eight-pair microbatches without cross-request batching further increase total judge work to \RSLargeSerialWork{}\,s (analyzed below).
Operating the 72B judge with spare capacity at this rollout shape would therefore require multiple judge replicas, while cross-request continuous batching or prefill--decode separation would reduce the replica count needed.
We include the single-replica 72B configuration to characterize overlap behavior at judge saturation.

\paragraph{Batch-size overhead of microbatched requests.}
Because the standalone single-scorer server processes one HTTP request at a time without cross-request batching, splitting a 32-pair shard into four eight-pair requests trades per-request batching efficiency for an earlier start.
On the 72B judge, an eight-pair request takes \RSLargeSerialService{}\,s (\RSLargeMicroPerPair{}\,s per pair) whereas a 32-pair request takes \RSLargeWholeService{}\,s (\RSLargeWholePerPair{}\,s per pair), raising total judge work per rollout from \RSLargeWholeWork{}\,s to \RSLargeSerialWork{}\,s; on the 8B judge, per-pair cost rises from \RSSmallWholePerPair{}\,s to \RSSmallMicroPerPair{}\,s, raising total judge work from \RSSmallWholeWork{}\,s to \RSSmallMicroWork{}\,s.
Microbatched scheduling reduces end-to-end wall-clock time despite this overhead because judge evaluation begins one quarter of the way through generation rather than after the full shard finishes.
When requests are split into smaller chunks \emph{without} interleaving them with generation, only the batch-size penalty remains: in a post-generation ablation at 16 rows per rank, splitting the whole-shard call into two consecutive eight-pair requests increased combined generation and reward time from \RSSmallShallowBase{}\,s to \RSSmallShallowSplit{}\,s on the 8B judge and from \RSLargeShallowBase{}\,s to \RSLargeShallowSplit{}\,s on the 72B judge, whereas two-microbatch \texttt{RewardStack} schedules that interleaved scoring with generation reduced it to \RSSmallShallowSerial{}\,s (serial) and \RSSmallShallowOverlap{}\,s (overlapped) on the 8B judge and to \RSLargeShallowSerial{}\,s and \RSLargeShallowOverlap{}\,s on the 72B judge.
Cross-request continuous batching could further reduce this small-batch overhead while retaining an early start, an optimization left to future serving integration.

\paragraph{Sibling-packing configuration.}
Under a separate 32-rows-per-rank image-editing configuration with sibling packing enabled (8B judge, prior to boundary memory collection), whole-shard, serial, and overlapped schedules average \RSSmallPackedBase{}, \RSSmallPackedSerial{}, and \RSSmallPackedOverlap{}\,s in generation-plus-reward time, respectively (\RSSmallPackedSaving{} reduction with overlap), confirming consistent within-rollout overlap savings alongside sibling packing.

\paragraph{In-process scoring baseline.}
When PickScore runs in-process on the policy workers, reward evaluation is a small part of the rollout, and \texttt{RewardStack} reduces combined generation and reward time from \RSLocalBase{}\,s to \RSLocalSerial{}\,s primarily by eliminating the separate driver-level dispatch hop.
With in-process scoring small relative to generation, the two-rollout single-in-flight overlap control shows little additional reduction from background-thread execution over serial microbatching (\RSCLocalOverlap{}\,s overlapped versus \RSLocalSerial{}\,s serial).

\paragraph{Interaction with rollout-boundary memory collection.}
Colocated generation leaves Python objects and cached allocator blocks on rollout workers that slow the subsequent FSDP training phase if retained across phase transitions.
\texttt{RewardStack} therefore runs an explicit Python garbage-collection and CUDA allocator cache-flush pass at the end of each worker's rollout--scoring phase once the scored shard leaves the worker; because whole-shard dispatch bypasses this path, isolating scheduling from allocator cleanup requires applying the identical post-reward worker flush to the whole-shard baseline as well.
Table~\ref{tab:reward-gc} reports the resulting $2\times 3$ schedule-by-collection factorial (three steady-state rollouts per cell) on both the matched \texttt{73e9b69} revision and the \texttt{v0.2.0} release (\texttt{6fd82cb}), summing timed generation, scoring, training, and synchronization phases (Phase sum), outside which boundary collection executes.

On 8B-judge image editing, enabling boundary collection shortens FSDP training across every schedule---including whole-shard (\RSCRemoteBaseTrainNoCollect{} $\to$ \RSCRemoteBaseTrainCollect{}\,s) alongside serial (\RSCRemoteSerialTrainNoCollect{} $\to$ \RSCRemoteSerialTrainCollect{}\,s) and overlapped (\RSCRemoteOverlapTrainNoCollect{} $\to$ \RSCRemoteOverlapTrainCollect{}\,s) microbatching---showing that cleanup addresses a general colocated-rollout overhead rather than a microbatch-specific penalty.
With collection enabled, Phase sum falls from \RSCRemoteBaseFullCollect{}\,s under whole-shard dispatch to \RSCRemoteSerialFullCollect{}\,s ($-$\RSCRemoteSameFlushSerialPct{}\%) under serial microbatching and \RSCRemoteOverlapFullCollect{}\,s ($-$\RSCRemoteSameFlushOverlapPct{}\%) with background scoring, closely reproduced on \texttt{v0.2.0} (\RSCRemoteReleaseBaseFullCollect{} $\to$ \RSCRemoteReleaseOverlapFullCollect{}\,s, $-$\RSCRemoteReleaseSameFlushOverlapPct{}\%); end-to-end rollout wall-clock time, which includes the collection pass and untimed transitions, follows the same ordering (\RSCRemoteWallBaseCollect{} $\to$ \RSCRemoteWallOverlapCollect{}\,s on \texttt{73e9b69} and \RSCRemoteReleaseWallBaseCollect{} $\to$ \RSCRemoteReleaseWallOverlapCollect{}\,s on \texttt{v0.2.0}).
Earlier reward dispatch accounts for \RSCRemoteMicroSavingCollectSec{}\,s of the \RSCRemoteScheduleSavingCollectSec{}\,s matched-collection reduction, with background overlap contributing a further \RSCRemoteParallelSavingCollectSec{}\,s, while boundary collection itself saves \RSCRemoteBaseGCSavingSec{}\,s on whole-shard dispatch and \RSCRemoteOverlapGCSavingSec{}\,s under overlapped microbatching.
With in-process PickScore on text-to-image generation, matched-collection reductions are $-$\RSCLocalSameFlushOverlapPct{}\% to $-$\RSCLocalReleaseSameFlushOverlapPct{}\% and background overlap saves less than $0.5$\,s beyond serial microbatching, while baseline collection savings vary across revisions ($-$\RSCLocalBaseGCPct{}\% on \texttt{73e9b69} versus $-$\RSCLocalReleaseBaseGCPct{}\% on \texttt{v0.2.0}).

\begin{table}[htbp]
\caption{Summed iteration phase times (Phase sum: generation, scoring, training, and weight sync; boundary GC runs outside these phase timers) across the $2\times 3$ schedule-by-collection factorial (means in seconds over three steady-state rollouts per cell; ``vs.\ base'' compares against whole-shard dispatch at the \emph{same} GC setting). Rightmost columns replicate the factorial on the \texttt{v0.2.0} release (\texttt{6fd82cb}). Totals, differences, and percentages are computed before rounding.}
\label{tab:reward-gc}
\centering
\scriptsize
\begin{tabularx}{\textwidth}{@{}Xcrrrrrrr@{}}
\toprule
 & & \multicolumn{5}{c}{Matched revision (\texttt{73e9b69})} & \multicolumn{2}{c}{Release (\texttt{v0.2.0})} \\
\cmidrule(lr){3-7}\cmidrule(l){8-9}
Schedule & GC & Gen.+Rew. & Train & Sync & Phase sum & vs.\ base & Phase sum & vs.\ base \\
\midrule
\multicolumn{9}{@{}l}{\textit{BAGEL image editing (\texttt{it2i}), remote EditScore 8B judge}} \\\addlinespace[2pt]
Whole shard, driver-dispatched & Off & 101.7 & 189.2 & 2.0 & 292.9 & -- & 281.6 & -- \\
Micro-batches, serial & Off & 86.4 & 184.7 & 2.3 & 273.4 & $-$6.7\% & 261.1 & $-$7.3\% \\
Micro-batches, overlapped & Off & 82.3 & 184.8 & 2.5 & 269.6 & $-$8.0\% & 257.8 & $-$8.4\% \\
\addlinespace[3pt]
Whole shard, driver-dispatched & On & 101.9 & 178.3 & 1.9 & 282.1 & -- & 265.3 & -- \\
Micro-batches, serial & On & 86.7 & 177.6 & 1.9 & 266.3 & $-$5.6\% & 249.8 & $-$5.8\% \\
Micro-batches, overlapped & On & 81.8 & 177.8 & 2.3 & 262.0 & $-$7.1\% & 246.4 & $-$7.1\% \\
\midrule
\multicolumn{9}{@{}l}{\textit{BAGEL text-to-image (\texttt{t2i}), in-process PickScore}} \\\addlinespace[2pt]
Whole shard, driver-dispatched & Off & 56.4 & 63.2 & 2.3 & 121.9 & -- & 114.7 & -- \\
Micro-batches, serial & Off & 52.7 & 60.8 & 2.2 & 115.7 & $-$5.1\% & 112.1 & $-$2.3\% \\
Micro-batches, overlapped & Off & 52.5 & 61.7 & 2.1 & 116.3 & $-$4.5\% & 113.1 & $-$1.3\% \\
\addlinespace[3pt]
Whole shard, driver-dispatched & On & 56.4 & 54.7 & 2.2 & 113.3 & -- & 114.1 & -- \\
Micro-batches, serial & On & 52.5 & 55.4 & 2.1 & 110.0 & $-$2.8\% & 110.2 & $-$3.4\% \\
Micro-batches, overlapped & On & 52.3 & 55.1 & 2.2 & 109.6 & $-$3.2\% & 110.1 & $-$3.5\% \\
\bottomrule
\end{tabularx}

\end{table}

\FloatBarrier


\section{Conditioning fidelity and structured rollout}
\label{sec:fidelity}

This appendix expands the conditioning-layout check of Section~\ref{sec:fidelity-layout} and complements reward serving in Appendix~\ref{sec:reward}: beyond maintaining a structurally well-formed \texttt{Sample}, cross-engine multimodal execution requires explicit invariants and request-shaping contracts at the serving-engine boundary. We organize the case study in three parts: Appendix~\ref{sec:fidelity-context} explains why scalar importance ratios miss cross-engine conditioning drift and how structural layout verification closes that gap; Appendix~\ref{sec:fidelity-shaping} presents two group-aware request-shaping mechanisms (per-group output canvases and sibling request packing) together with the cumulative impact of conditioning restoration and request shaping; and Appendix~\ref{sec:fidelity-tail} evaluates cost-aware rank assignment for mixed-resolution batches, along with its judge-saturation and training-transfer limits.

\paragraph{Scope.}
All experiments examine the vLLM-Omni BAGEL rollout path on text-to-image (\texttt{t2i}) and instruction-guided image-to-image editing (\texttt{it2i}) workloads using one eight-H20 training node---paired with a remote EditScore judge on a second node for image editing and in-process PickScore for the text-to-image control---with 14 denoising steps, FlowGRPO/LoRA, and vLLM/vLLM-Omni 0.28.0.

\subsection{Conditioning fidelity and structural layout verification}
\label{sec:fidelity-context}

\paragraph{Silent conditioning drift across an engine boundary.}
In instruction-guided image editing (\texttt{it2i}), the policy conditions on a source image alongside the edit instruction.
To align generation and replay contexts, UniRL's rollout adapter builds this conditioning using the model bundle's image transforms and vision encoder, injecting the resulting key--value contexts directly into vLLM-Omni so that the training role replays against identical multimodal contexts.
When an interface-contract change across a serving-engine upgrade caused the engine pipeline to ignore the injected conditioning field, execution completed without raising an error: the engine silently fell back to its internal image-to-image preprocessing path---applying a different image transform at a fixed resolution, drawing a sampled rather than posterior-mean VAE latent encoding, and sizing the output canvas to the source image rather than the recipe target.
Consequently, the affected editing path generated samples under the engine's fallback conditioning (\RFWorkerKv{} context tokens) while the trainer replayed them under its intended conditioning (\RFTrainerKv{} context tokens at the same $512\times512$ source resolution).

\paragraph{Why the scalar importance ratio missed the mismatch.}
Standard importance-ratio monitoring did not flag this discrepancy.
Before the first optimizer update in synchronous probes, equal weights and matched conditioning make the importance ratio $\rho$ against the rollout behavior anchor equal to one up to numerical error, whereas weight equality alone does not guarantee matched conditioning.
In practice, the observed ratio remained close to 1 despite the mismatch: the maximum first-update deviation $|\rho - 1|$ was $\RFRatioBuggy\times10^{-5}$ under fallback conditioning versus $\RFRatioHealthy\times10^{-5}$ with injected conditioning, well within the $\RFRatioHealthyEdit\times10^{-5}$ deviation observed in healthy image-editing runs (Table~\ref{tab:fidelity-layout}).
This insensitivity stems from how denoising transition log probabilities are reduced.
Both the rollout engine and the trainer compute each transition's Gaussian log-density by averaging over all latent elements rather than summing across them, so the aggregate log-density difference is normalized by the latent-element count and local discrepancies are attenuated into the healthy numerical range even when generated images differ substantially.
Moreover, when a recipe uses the trainer-recomputed replay anchor (the default in several diffusion configurations), baseline log probabilities are recomputed on the trainer itself, making the first-update ratio identically 1 by construction.

\paragraph{Structural layout verification.}
To detect conditioning discrepancies directly, UniRL verifies conditioning token layouts across the rollout--replay boundary.
The engine hook that injects initial noise also records the conditioning layout and output canvas geometry---specifically, the generation-context token length, its positional offset, and the rendered height and width---which return through the capture channel into the frontier layer's model conditions $C_i$ and are compared row-by-row against the context reconstructed by the training role during replay.
Any mismatch raises an exception on the first replay pass and logs both layouts.
Because this check inspects compact layout metadata against the context already reconstructed for replay, it avoids full-tensor comparison while complementing tensor-level parity audits.
Table~\ref{tab:fidelity-layout} summarizes healthy runs alongside controlled fault-injection probes applying prompt-length and source-image perturbations prior to replay.
The importance-ratio check is retained as an optional secondary diagnostic for parameter desynchronization (such as stale weights or mismatched LoRA adapters), where model weights rather than conditioning layouts differ between rollout and replay.

\begin{table}[htbp]
\centering\scriptsize
\setlength{\tabcolsep}{3pt}
\caption{BAGEL rollout--replay conditioning checks for text-to-image (\texttt{t2i}) and image editing (\texttt{it2i}) with vLLM-Omni.
Engine/Trainer columns count context tokens; $|\rho-1|$ is the maximum first-update importance-ratio deviation.}
\label{tab:fidelity-layout}
\begin{tabularx}{\textwidth}{@{}Xlrrll@{}}
\toprule
Probe & Path & Engine & Trainer & Layout check & $|\rho-1|$ \\
\midrule
Fallback conditioning (uninjected) & it2i & 5,938 & 2,263 & raises at the first replay & $5.0\times10^{-5}$ \\
Trainer prompt lengthened by three tokens & t2i & 63 & 66 & raises at the first replay & -- \\
Trainer source image halved in width & it2i & 2,268 & 1,161 & raises at the first replay & -- \\
Injected conditioning & it2i & 2,263 & 2,263 & passes & $3.4\times10^{-5}$ \\
Healthy run (rollout anchor) & t2i & equal & equal & passes & $8.6\times10^{-6}$ \\
Healthy run (rollout anchor) & it2i & equal & equal & passes & $5.4\times10^{-5}$ \\
Healthy run (replay anchor) & it2i & equal & equal & passes & $0$ \\
\bottomrule
\end{tabularx}

\end{table}

\subsection{Structured request shaping and cumulative impact}
\label{sec:fidelity-shaping}

Once generation and replay share identical multimodal contexts, two engine-boundary request-shaping contracts exploit \texttt{Sample}'s group structure to preserve per-example geometry and eliminate redundant vision encoding without breaking dense segment storage or microbatched reward overlap.

\paragraph{Per-group output canvas resolution.}
The earlier uniform-resolution path passed a single canvas size to the engine because a layer's \texttt{LatentSegment} $Z_i$ stores latents in one dense tensor, which wastes compute on smaller targets or downsamples and distorts larger ones.
To support variable-resolution datasets without sacrificing dense segment storage, UniRL allows each root example to specify target canvas dimensions in its root metadata $M_0$.
During rollout, the adapter resolves each frontier row's target canvas from its root ancestor in $P_0$ (falling back to the recipe default) and groups adjacent sibling runs sharing the same canvas and output count into an engine call.
Smaller canvases are right-padded along the token dimension to match the recipe's maximum canvas size so that $Z_i$ remains dense across a mixed-resolution batch, and the trainer slices each row back to its true token count during replay; canvases with zero tokens or more latent tokens than the recipe maximum are rejected at admission.
Because all sibling samples forked from a root prompt share one canvas, group-relative credit assignment, the microbatched \texttt{RewardStack} of Appendix~\ref{sec:reward-overlap}, and downstream scorers require no modification, and datasets without per-example canvas metadata execute identically to the fixed-resolution path.
Rollout backends that support only one resolution per batch---including the train-side diffusion adapter, non-BAGEL serving adapters, and video pipelines---explicitly reject the per-row canvas metadata field rather than silently rendering at the default resolution.
This padding scheme applies to objectives whose replay anchor stores a single scalar per denoising transition (such as FlowGRPO), whereas objectives with per-token replay anchors or non-stackable latent lengths require uniform canvas dimensions within each rollout batch.

\paragraph{Sibling request packing.}
Group-relative credit assignment forks multiple sibling samples from each root prompt.
Whereas the text-to-image BAGEL adapter already packed sibling rows into one engine call, the original image-editing (\texttt{it2i}) adapter dispatched each sibling row independently, causing the engine to recompute the vision-encoder pass and key--value conditioning context for every sibling in the group.
With sibling request packing, when both text- and image-guidance scales are at most one, the \texttt{it2i} adapter consolidates contiguous sibling rows from the same prompt group into a single engine request so that the engine encodes the source conditioning once and broadcasts the resulting context across the group.
For a single eight-sibling group at $512\times512$, packing lowers generation time from \RFUnpackedGroupEight{}\,s to \RFPackedGroupEight{}\,s while increasing recorded peak memory from \RFCCanvasPeakGiB{} to \RFCPackedPeakGiB{}\,GiB (\RFCPackingExtraGiB{}\,GiB additional).
Because initial noise tensors are indexed per row, a packed request can span any contiguous subset of a sibling group rather than requiring the full group at once.
Consequently, the adapter no longer requires \texttt{RewardStack} (Appendix~\ref{sec:reward-overlap}) to round microbatch sizes up to full group boundaries: a four-row microbatch from an eight-sibling group executes as a single four-sample packed request.

\begin{table}[htbp]
\caption{Generation time (seconds) for one prompt group of four sibling samples across three output canvas resolutions on a single H20 rank, for image-to-image editing (\texttt{it2i}, which additionally encodes a $512\times512$ source image) and text-to-image generation (\texttt{t2i}).}
\label{tab:fidelity-canvas}
\centering
\small
\begin{tabular}{@{}lrrrr@{}}
\toprule
Canvas & Image tokens & it2i, one per sample & it2i, packed & t2i, packed \\
\midrule
$512\times512$ & 1,024 & 9.05 & 7.25 & 6.50 \\
$768\times768$ & 2,304 & 17.45 & 15.76 & 14.55 \\
$1{,}024\times1{,}024$ & 4,096 & 30.48 & 28.83 & 27.00 \\
\bottomrule
\end{tabular}

\end{table}

Table~\ref{tab:fidelity-canvas} compares per-group generation time across canvas resolutions and packing modes.
Sibling packing consistently speeds up \texttt{it2i} across resolutions, while generation latency scales approximately linearly with the output image-token count---creating a large cost gap between the smallest and largest canvases in a mixed batch.
When each data-parallel rank receives two prompt groups drawn in dataset order from a mixed-resolution set, the slowest rank therefore takes \RFTailMin{}--\RFTailMax{}$\times$ the mean per-rank generation time, idling peer ranks at the synchronous rollout barrier (addressed in Appendix~\ref{sec:fidelity-tail}).

\begin{figure}[htbp]
\centering
\includegraphics[width=\textwidth]{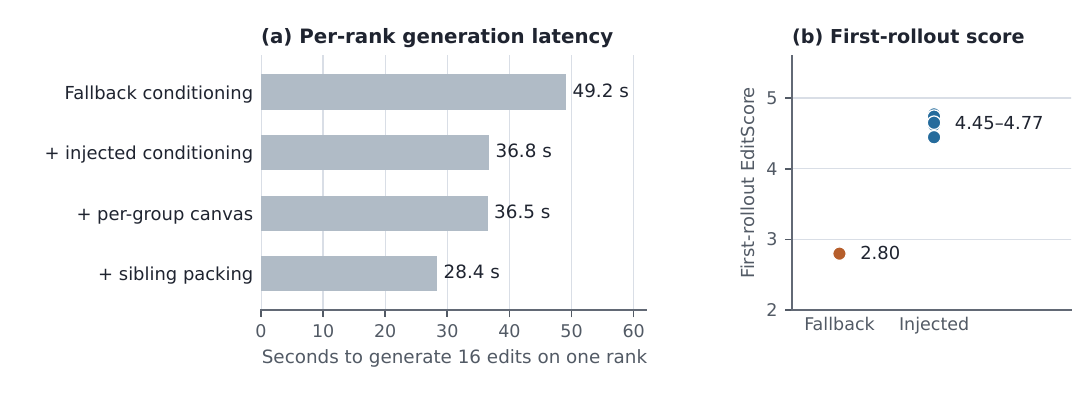}
\caption{Cumulative effect of conditioning restoration and request shaping on BAGEL image editing (\texttt{it2i}) on one eight-GPU H20 node with a remote EditScore 8B judge. Left: slowest-rank generation time for 16 edits across stages. Right: mean judge score on the first rollout prior to any optimizer step; points under injected conditioning represent independent first-rollout evaluations on the same initial prompt batch.}
\label{fig:fidelity-chain}
\end{figure}

\paragraph{Cumulative effect of conditioning restoration and request shaping.}
Figure~\ref{fig:fidelity-chain} and Table~\ref{tab:fidelity-chain} quantify the end-to-end progression on $512\times512$ BAGEL image editing (\texttt{it2i}) as conditioning restoration (paired with the structural layout check) and the two request-shaping mechanisms are enabled in sequence:
\begin{itemize}
  \item \textbf{Restoring injected conditioning} cuts slowest-rank generation time for 16 edits per rank from \RFMainGenerate{}\,s to \RFFixGenerate{}\,s (\RFFixSaving{}), reflecting the reduction from \RFWorkerKv{} to \RFTrainerKv{} context tokens. Simultaneously, the mean EditScore reward on the first rollout---evaluated on identical prompts prior to any optimizer update---rises from \RFMainReward{} to \RFFixReward{}, isolating the immediate quality impact of matching the intended conditioning path before learning begins.
  \item \textbf{Enabling per-group canvases} (with layout verification active and microbatched reward scheduling enabled) preserves generation latency at \RFCanvasGenerate{}\,s while maintaining pre-update quality.
  \item \textbf{Adding sibling request packing} further cuts slowest-rank generation time from \RFCanvasGenerate{}\,s to \RFPackGenerate{}\,s (\RFPackSaving{} over the unpacked canvas path, and \RFTotalSaving{} overall relative to the fallback baseline), with pre-update EditScore means in \RFPostFixRewardMin{}--\RFPostFixRewardMax{} across the refined configurations.
\end{itemize}
Logged first-update importance-ratio deviations remain $< 10^{-4}$ across all refined configurations, including when \texttt{RewardStack} splits an eight-sibling group across microbatches.
These short single-node runs (1--4 rollouts per setting) isolate mechanism-level effects rather than multi-seed training variance.

\begin{table}[htbp]
\caption{Cumulative ablation across conditioning restoration and request shaping on BAGEL image-to-image editing (\texttt{it2i}) with LoRA on one eight-GPU H20 node (vLLM-Omni rollout, 16 prompts $\times$ 8 samples at $512\times512$, remote EditScore 8B judge). ``Generation'' reports the slowest rank's generation time for its 16 rows; ``First-rollout reward'' reports the mean judge score before the first optimizer update; structural layout verification adds no separate timing row and remains active alongside the microbatched reward schedule from per-group canvas onward.}
\label{tab:fidelity-chain}
\centering
\small
\begin{tabularx}{\textwidth}{@{}Xrrrr@{}}
\toprule
Rollout path & Rollouts & Generation (s) & vs.\ baseline & First-rollout reward \\
\midrule
Fallback conditioning & 1 & 49.2 & -- & 2.80 \\
+ injected it2i conditioning & 1 & 36.8 & $-$25\% & 4.62 \\
+ per-group canvas & 1 & 36.5 & $-$26\% & 4.77 \\
+ sibling packing & 4 & 28.4 & $-$42\% & 4.45--4.74 \\
\bottomrule
\end{tabularx}

\end{table}

\subsection{Mitigating mixed-resolution stragglers via cost-aware assignment}
\label{sec:fidelity-tail}

Supporting per-group canvases (Appendix~\ref{sec:fidelity-shaping}) introduces a scheduling question: whether redistributing mixed-resolution generation work shortens the full iteration once reward queues and training transfers are included.
When a rollout batch mixes output canvas resolutions, static data-parallel sharding---assigning prompts in dataset order with equal row counts per rank---creates severe load imbalance across ranks.
On a mixed-resolution dataset whose canvases span a $4\times$ range in image tokens, the default static split left at least one GPU rank idle for \RFTtoiIdle{} of the text-to-image rollout window while waiting for the rank assigned the largest canvases.

To quantify how much of this straggler tail can be recovered without changing trajectory semantics, we evaluated a cost-aware work-assignment prototype.
A driver-side coordinator orders prompt groups by estimated token cost and dispatches work units to ranks from a shared queue; when a rank finishes its assigned queue, work stealing allows it to claim the lowest-cost remaining unit from the busiest rank's queue.
Before credit assignment, completed rows are restored to their canonical parent-contiguous order by sample identifier $I_i$, leaving the trajectory structure consumed by the trainer unchanged.
Table~\ref{tab:fidelity-tail} reports steady-state rollout measurements across static, balanced, and work-stealing assignments.

\begin{table}[htbp]
\caption{Comparison of rank-assignment strategies on mixed-canvas batches (second rollout of each strategy on one eight-GPU H20 node) for text-to-image (\texttt{t2i}) and image-to-image editing (\texttt{it2i}). ``Idle'' denotes the fraction of the rollout window during which at least one rank has finished generation and waits at the barrier. Except in the row-count ablation discussed in the text, the cost model estimates work by output image tokens.}
\label{tab:fidelity-tail}
\centering
\small
\begin{tabularx}{\textwidth}{@{}Xrrrr@{}}
\toprule
Assignment & Rollout + reward (s) & Slowest rank (s) & Mean rank (s) & Idle \\
\midrule
\multicolumn{5}{@{}l}{t2i, in-process PickScore} \\
Prompt-order shards (default) & 150.2 & 147.2 & 103.8 & 29\% \\
Cost-balanced shards & 108.6 & 105.8 & 103.7 & 2\% \\
Cost-balanced shards with stealing & 108.7 & 105.8 & 103.6 & 2\% \\
\midrule
\multicolumn{5}{@{}l}{it2i, EditScore 8B on another node} \\
Prompt-order shards (default) & 99.3 & 91.0 & 63.7 & 29\% \\
Prompt-order shards, reward overlapped & 93.7 & 91.2 & 63.7 & 30\% \\
Cost-balanced shards with stealing & 77.4 & 68.0 & 63.7 & 6\% \\
Cost-balanced with stealing, reward overlapped & 71.5 & 68.1 & 63.8 & 5\% \\
\midrule
\multicolumn{5}{@{}l}{it2i, EditScore 72B on another node} \\
Prompt-order shards (default) & 128.4 & 90.8 & 63.7 & 21\% \\
Cost-balanced with stealing, reward overlapped & 131.1 & 68.4 & 63.8 & 8\% \\
\bottomrule
\end{tabularx}

\end{table}

Table~\ref{tab:fidelity-tail} and the companion two-rollout traces yield three findings:
\begin{enumerate}
  \item \textbf{Static cost balancing eliminates most straggler idle time when the cost model is accurate.} In text-to-image (\texttt{t2i}) generation, cost-balanced assignment reduces combined rollout-plus-reward time from \RFTtoiBase{}\,s to \RFTtoiBalanced{}\,s and cuts the barrier idle fraction from \RFTtoiIdle{} to the near-zero level in Table~\ref{tab:fidelity-tail}, while mean per-rank generation time stays nearly unchanged across the three \texttt{t2i} rows, consistent with redistributing work rather than reducing it.
  \item \textbf{Work stealing recovers part of the penalty from a misspecified cost model.} Under the image-token cost model, dynamic stealing was never triggered in \texttt{t2i} and transferred at most \RFStealPixelsEditMax{} prompt groups per rollout in \texttt{it2i}. Under a deliberately misspecified cost model that counts only rows and ignores canvas resolution---forfeiting \RFNaiveGap{}\,s of the \texttt{t2i} balancing gain---work stealing recovers \RFStealRecovered{}\,s of that penalty, reducing combined rollout-plus-reward time from \RFNaiveBalanced{}\,s to \RFNaiveSteal{}\,s.
  \item \textbf{The benefit of combining assignment and overlap depends on judge capacity.} In \texttt{it2i} with the 8B EditScore judge, generation--reward overlap alone reduces combined rollout-plus-reward time from \RFSmallBase{}\,s to \RFSmallOverlap{}\,s, cost-balanced assignment with stealing reduces it to \RFSmallSteal{}\,s, and combining both mechanisms reduces it to \RFSmallBoth{}\,s (\RFSmallBothSaving{} total reduction).
\end{enumerate}

\paragraph{Counterexample: a saturated judge.}
When paired with the saturated single-replica 72B EditScore judge, cost-aware assignment \emph{increases} combined rollout-plus-reward time relative to the static baseline: in the steady-state rollout, duration rises from \RFLargeBase{}\,s to \RFLargeSteal{}\,s with overlap (and to \RFLargeStealNoOverlap{}\,s without overlap); in the first rollout, it rises from \RFLargeFirstBase{}\,s to \RFLargeFirstSteal{}\,s with overlap (and to \RFLargeFirstStealNoOverlap{}\,s without overlap).
Although cost balancing still reduces the slowest rank's generation time from \RFLargeTail{}\,s to \RFLargeTailSteal{}\,s, equalizing rank completion times causes all eight ranks to submit their final reward requests nearly simultaneously, concentrating the judge queueing delay that the imbalanced static baseline had naturally staggered.
This is the converse of the request-staggering effect analyzed in Appendix~\ref{sec:reward-results} and implies that generation load balancing should be gated on reward-service headroom (or paired with additional judge replicas and cross-request batching).

\paragraph{Training-transfer cost.}
A second interaction remains unaddressed in this prototype: in every strategy that reordered prompt groups across ranks, the subsequent training phase ran \RFTrainSlowSteadyMin{}--\RFTrainSlowSteadyMax{}\% slower in the steady-state rollout and \RFTrainSlowFirstMin{}--\RFTrainSlowFirstMax{}\% slower in the first rollout.
Text-to-image control rollouts that routed dataset-order shards through the same coordinator queue without cross-rank reassignment incurred a \RFTrainSlowOwnerMin{}--\RFTrainSlowOwnerMax{}\% training slowdown, reflecting coordinator queue overhead alongside an additional cross-worker \texttt{TensorRef} transfer cost when completed rows are restored to canonical parent-contiguous order before training.
While total iteration time in the steady-state rollout remained shorter whenever balancing reduced rollout-plus-reward time, in the first rollout under the 8B judge without overlap the training slowdown outweighed the rollout gain, increasing total iteration time by \RFSmallFirstStepSteal{}\,s.
Propagating the cost-balanced shard assignment directly into the training phase across single-node and multi-seed runs remains future work.

\end{document}